\documentclass[10pt,twocolumn,letterpaper]{article}

\RequirePackage{etoolbox}
\providecommand{\PaperMode}{arxiv}

\ifdefstring{\PaperMode}{final}{%
  \usepackage{cvpr}               %
}{\ifdefstring{\PaperMode}{arxiv}{%
  \usepackage[pagenumbers]{cvpr}  %
}{%
  \usepackage[review]{cvpr}       %
}}

\usepackage{cuted}     %
\usepackage{currfile}  %

\usepackage[T1]{fontenc}
\usepackage[utf8]{inputenc}

\usepackage{multirow}
\usepackage{makecell}
\usepackage{tabularx}
\usepackage{array}
\usepackage{colortbl}       %
\IfFileExists{siunitx.sty}{%
  \usepackage{siunitx}
  \sisetup{group-separator={,}, group-minimum-digits=4, detect-weight=true}}{}

\usepackage{bm}
\usepackage{mathtools}

\usepackage{needspace}

\usepackage{pifont}    %
\usepackage{wrapfig}
\usepackage{tikz}
\usetikzlibrary{positioning,arrows.meta,calc,fit,backgrounds,decorations.pathreplacing}

\usepackage{algorithm}
\usepackage{algpseudocode}

\definecolor{cvprblue}{rgb}{0.21,0.49,0.74}
\usepackage[pagebackref,breaklinks,colorlinks,allcolors=cvprblue]{hyperref}

\newcommand{\ours}{EgoPVA\xspace}          %
\newcommand{\pva}{PVA\xspace}               %
\newcommand{\taskdet}{Task~1\xspace}            %
\newcommand{\taskloc}{Task~2\xspace}            %
\newcommand{\taskeeg}{Task~3\xspace}            %

\newcommand{\TODO}[1]{\textbf{\color{red}[TODO: #1]}}
\newcommand{\todo}[1]{{\color{red}#1}}
\newcommand{\kevin}[1]{{\color{blue}[Kevin: #1]}}
\newcommand{\new}[1]{{\color{ForestGreen}#1}}   %
\newcommand{\placeholder}{{\color{gray}\textit{--}}}
\newcommand{\anonhide}[2]{\ifdefstring{\PaperMode}{final}{#2}{\ifdefstring{\PaperMode}{arxiv}{#2}{#1}}}

\ifdefstring{\PaperMode}{submit}{%
  \renewcommand{\todo}[1]{{\color{black}#1}}%
  \renewcommand{\new}[1]{{\color{black}#1}}%
}{}
\ifdefstring{\PaperMode}{review}{}{\ifdefstring{\PaperMode}{submit}{}{%
  \renewcommand{\TODO}[1]{}%
  \renewcommand{\todo}[1]{#1}%
  \renewcommand{\kevin}[1]{}%
  \renewcommand{\new}[1]{#1}%
}}

\newcommand{\cmark}{\ding{51}}
\newcommand{\xmark}{\ding{55}}

\definecolor{oursrow}{gray}{0.92}
\newcommand{\oursrow}{\rowcolor{oursrow}}

\newcommand{\para}[1]{\vspace{2pt}\noindent\textbf{#1.}~}

\DeclareMathOperator*{\argmax}{arg\,max}
\newcommand{\R}{\mathbb{R}}

\newcommand{\pred}[1]{\hat{#1}}
\newcommand{\event}{e}
\newcommand{\tstart}{t_{s}}
\newcommand{\tend}{t_{e}}
\newcommand{\tgtpt}{\mathbf{p}}          %
\newcommand{\tgtreg}{\mathcal{R}}        %
\newcommand{\eeg}{\mathbf{x}}            %

\AtBeginDocument{%
  \crefname{figure}{Fig.}{Figs.}%
  \Crefname{figure}{Figure}{Figures}%
  \crefname{equation}{Eq.}{Eqs.}%
  \Crefname{equation}{Equation}{Equations}%
  \crefname{appendix}{Supp.}{Supp.}%
  \crefname{algorithm}{Alg.}{Algs.}%
  \Crefname{algorithm}{Algorithm}{Algorithms}%
}

\newcommand{\eegNsubj}{9\xspace}            %
\newcommand{\eegNtrials}{3,561\xspace}      %
\newcommand{\eegRawAFz}{$0.233 \pm 0.029$}  \newcommand{\eegCorAFz}{$0.083 \pm 0.009$}
\newcommand{\eegRedAFz}{64.2}        \newcommand{\eegWinAFz}{79.2}
\newcommand{\eegRawFp}{$0.222 \pm 0.040$}   \newcommand{\eegCorFp}{$0.086 \pm 0.012$}
\newcommand{\eegRedFp}{60.3}         \newcommand{\eegWinFp}{77.5}
\newcommand{\eegClusterAFz}{564--798\,ms}
\newcommand{\eegClusterP}{0.031}
\newcommand{\eegNperm}{512}
\newcommand{\svmAcc}{77.9}  \newcommand{\svmFone}{77.6}    
\newcommand{\eegnetAcc}{78.5} \newcommand{\eegnetFone}{78.2}

\ifdefstring{\PaperMode}{arxiv}{\newcommand{\supp}[1]{Supp.~\ref{#1}}\newcommand{\suppfig}[1]{Supp.\ Fig.~\ref{#1}}\newcommand{\supptab}[1]{Supp.\ Tab.~\ref{#1}}}{%
  \usepackage{xr}\externaldocument[S-]{suppl}\newcommand{\supp}[1]{Supp.~\ref*{S-#1}}%
  \newcommand{\suppfig}[1]{Supp.\ Fig.~\ref*{S-#1}}\newcommand{\supptab}[1]{Supp.\ Tab.~\ref*{S-#1}}}

\def\paperID{0000}
\def\confName{Conference}
\def\confYear{2027}

\title{EgoPVA: When and Where Must We Look? Benchmarking Precise Visual Attention on Egocentric AI Glasses}

\author{%
Yuhong Zhang$^{1}$ \quad Ye Tian$^{1}$ \quad Guanhua Chen$^{2}$ \quad Anthony L. Hu$^{1}$ \quad Tiantian Xie$^{3}$\\
Ci-Jun Gao$^{4}$ \quad Elina Wang$^{1}$ \quad Jie Cui$^{1}$ \quad Yuchen Xu$^{1}$ \quad Lalith Kumar Sree Datta Sasubilli$^{1}$\\
Ying Choon Wu$^{1}$ \quad Derek F. Wong$^{2}$ \quad Tajana Rosing$^{1}$ \quad Gert Cauwenberghs$^{1}$ \quad Tzyy-Ping Jung$^{1}$\\[4pt]
{\normalsize $^{1}$University of California, San Diego \quad $^{2}$University of Macau}\\
{\normalsize $^{3}$City University of Hong Kong \quad $^{4}$University of Michigan}
}

\begin{document}
\newcommand{\tsr}[2]{\begin{minipage}[t]{.162\linewidth}\centering
  \includegraphics[width=\linewidth]{figures/teaser/#1}\\[-1.5pt]
  \makebox[\linewidth][c]{\scriptsize #2}\end{minipage}}
\twocolumn[{\renewcommand\twocolumn[1][]{#1}\maketitle
\vspace*{-19pt}
\centering
\tsr{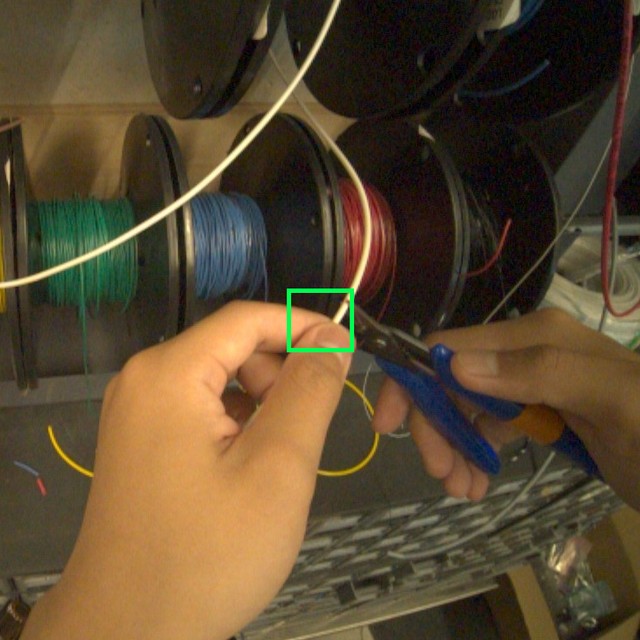}{{\color{ForestGreen}\cmark} (a) Cutting at a dot mark}\hfill
\tsr{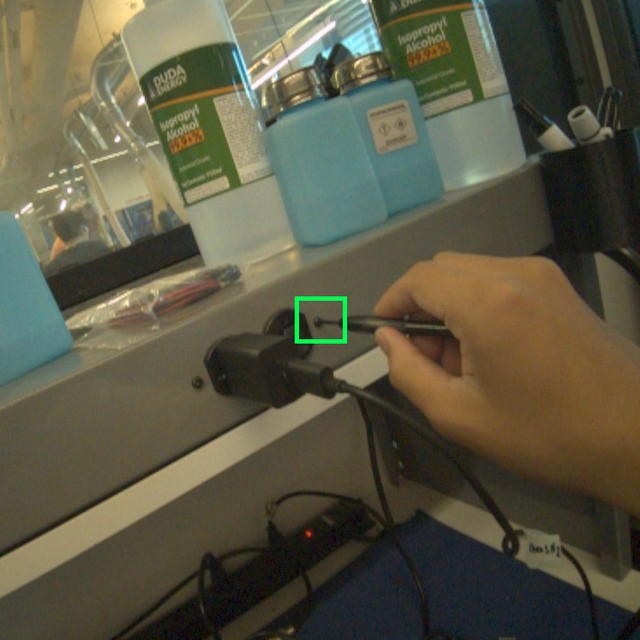}{{\color{ForestGreen}\cmark} (b) Driving a screw}\hfill
\tsr{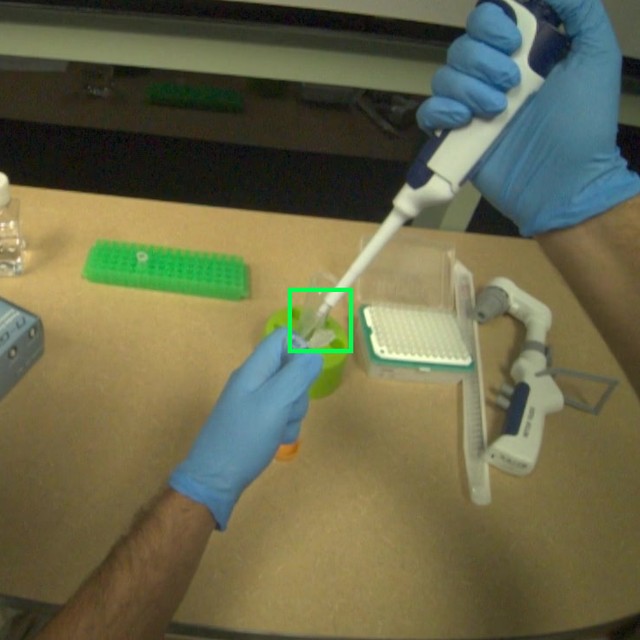}{{\color{ForestGreen}\cmark} (c) Pipetting into a tube}\hfill
\tsr{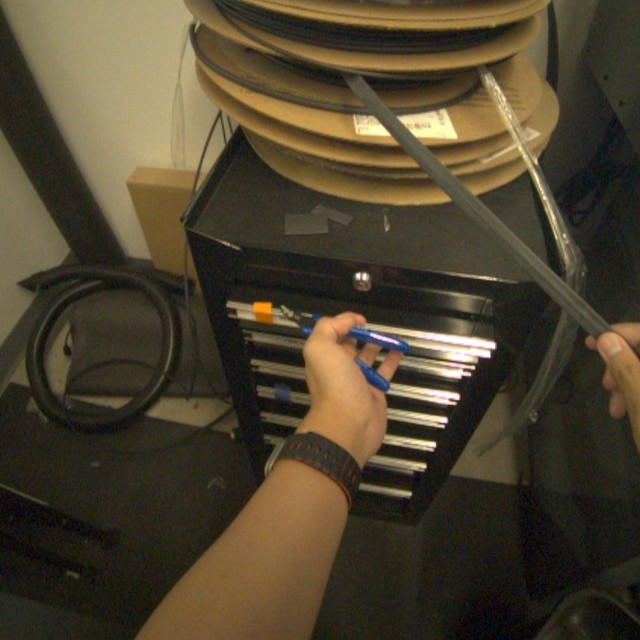}{{\color{BrickRed}\xmark} (d) Pushing a drawer}\hfill
\tsr{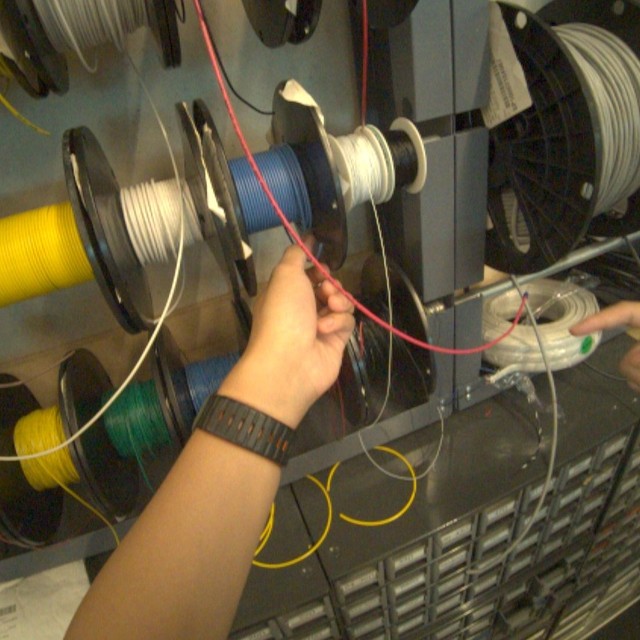}{{\color{BrickRed}\xmark} (e) Grasping a wire}\hfill
\tsr{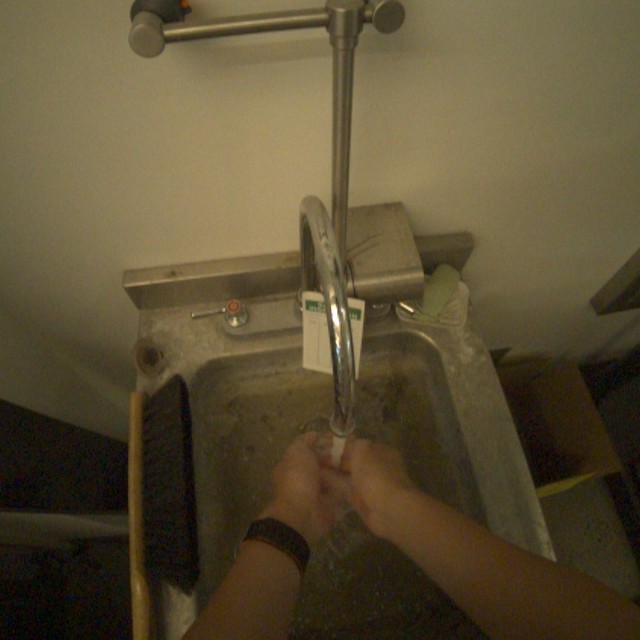}{{\color{BrickRed}\xmark} (f) Washing hands}\\[4pt]
\definecolor{pipIn}{HTML}{E8EEF7}    %
\definecolor{pipS1}{HTML}{EEF5EA}    %
\definecolor{pipS2}{HTML}{FBF0E4}    %
\definecolor{pipOut}{HTML}{F3E8F5}   %
\definecolor{pipLine}{HTML}{3F4A5A}
\definecolor{pipAcc}{HTML}{C0392B}
\definecolor{pipOK}{HTML}{2E8B57}
\definecolor{pipKey}{HTML}{E67E22}
\pgfdeclarelayer{pipmid}\pgfsetlayers{background,pipmid,main}   %
\tikzset{pipicon/.style={baseline=-0.6ex, scale=0.82, solid, sharp corners, line width=0.45pt, draw=pipLine, line cap=round, line join=round}}
\newcommand{\icGaze}{\tikz[pipicon]{%
  \draw[line width=0.6pt] (-0.23,0) .. controls (-0.09,0.17) and (0.09,0.17) .. (0.23,0) .. controls (0.09,-0.17) and (-0.09,-0.17) .. cycle;
  \draw[line width=0.6pt] (0,0) circle (0.085); \fill[pipLine] (0,0) circle (0.05); \fill[white] (0.017,0.018) circle (0.015);}}
\newcommand{\icIMU}{\tikz[pipicon, >={Stealth[length=1.6pt, width=1.6pt]}]{%
  \draw (0,0.12) -- (0.15,0.05) -- (0,-0.02) -- (-0.15,0.05) -- cycle;
  \draw (-0.15,0.05) -- (-0.15,-0.05) -- (0,-0.12) -- (0.15,-0.05) -- (0.15,0.05); \draw (0,-0.02) -- (0,-0.12);
  \draw[->] (0,0.05) -- (0,0.25); \draw[->] (-0.05,-0.08) -- (-0.21,-0.17); \draw[->] (0.05,-0.08) -- (0.21,-0.17);}}
\newcommand{\icHand}{\tikz[pipicon]{%
  \coordinate (w) at (0,-0.20);
  \foreach \b/\t/\m in {{(-0.09,-0.09)}/{(-0.21,0.02)}/{(-0.16,-0.03)}, {(-0.05,-0.01)}/{(-0.08,0.20)}/{(-0.065,0.10)},
                        {(0,0)}/{(0,0.23)}/{(0,0.115)}, {(0.05,-0.01)}/{(0.08,0.20)}/{(0.065,0.10)}, {(0.09,-0.05)}/{(0.15,0.13)}/{(0.12,0.04)}}{
    \draw (w) -- \b -- \t;
    \foreach \q in {\b,\m,\t}{\filldraw[fill=white, line width=0.35pt] \q circle (0.022);}}
  \filldraw[fill=white, line width=0.35pt] (w) circle (0.026);}}
\newcommand{\icEEG}{\tikz[pipicon]{%
  \draw[line width=0.6pt] plot[smooth, tension=0.6] coordinates {(0.10,-0.24) (0.13,-0.10) (0.18,0.03) (0.12,0.17) (-0.02,0.22) (-0.14,0.13) (-0.17,0.03)
        (-0.215,-0.04) (-0.17,-0.065) (-0.18,-0.10) (-0.16,-0.15) (-0.10,-0.16) (-0.09,-0.24)};
  \draw[line width=0.4pt] (-0.15,0.04) -- (-0.09,0.04) -- (-0.07,0.10) -- (-0.045,-0.03) -- (-0.02,0.15) -- (0.005,-0.01) -- (0.03,0.09) -- (0.055,0.02) -- (0.075,0.05) -- (0.16,0.05);}}
\begin{tikzpicture}[
  font=\scriptsize,
  >={Stealth[length=4pt, width=3.2pt]},
  box/.style={draw=pipLine, rounded corners=2pt, line width=0.5pt, align=center,
              inner sep=1.3pt, minimum height=6.0mm, anchor=center},
  arr/.style={->, draw=pipLine, line width=0.6pt},
  panel/.style={draw=pipLine!45, rounded corners=4pt, line width=0.4pt, inner sep=1.2mm},
  ptitle/.style={font=\scriptsize\bfseries, text=pipLine, anchor=north west, inner sep=1.3pt},
  cost/.style={font=\tiny\sffamily, text=pipLine, inner sep=1pt},
  task/.style={draw=pipAcc, fill=white, rounded corners=1.5pt, line width=0.5pt,
               font=\tiny\bfseries, text=pipAcc, inner sep=0.8pt},
  num/.style={circle, fill=pipLine, text=white, font=\tiny\bfseries, inner sep=0pt, minimum size=2.6mm},
  sub/.style={inner sep=0pt, outer sep=0pt, minimum size=0pt, sharp corners, draw=pipLine!55, line width=0.4pt},
]
\def\yA{0.66}\def\yB{0}\def\yC{-0.66}\def\yD{-1.34}\def\hB{19mm}\def\yS{-0.25}\def\hS{23.4mm}   %
\node[inner sep=0pt] (imuI) at (0.40,\yA) {\icIMU};
\node[align=center, inner sep=0.6pt, text width=12.6mm] (imuT) at (1.22,\yA) {\textbf{IMU}\\[-1.5pt] {\tiny$\mathbf{a}(t)$, $\boldsymbol{\omega}(t)$}};
\begin{pgfonlayer}{pipmid}\node[draw=pipLine, rounded corners=2pt, line width=0.5pt, fill=pipIn, inner sep=1.1pt, minimum height=6.0mm, fit=(imuI)(imuT)] (imu) {};\end{pgfonlayer}
\node[inner sep=0pt] (gazeI) at (0.40,\yB) {\icGaze};
\node[align=center, inner sep=0.6pt, text width=12.6mm] (gazeT) at (1.22,\yB) {\textbf{Gaze} $K(t)$\\[-1.5pt] {\tiny(uncalibrated)}};
\begin{pgfonlayer}{pipmid}\node[draw=pipLine, rounded corners=2pt, line width=0.5pt, fill=pipIn, inner sep=1.1pt, minimum height=6.0mm, fit=(gazeI)(gazeT)] (gaze) {};\end{pgfonlayer}
\node[inner sep=0pt] (handI) at (0.40,\yC) {\icHand};
\node[align=center, inner sep=0.6pt, text width=12.6mm] (handT) at (1.22,\yC) {\textbf{Hand}\\[-1.5pt] \textbf{skeleton}};
\begin{pgfonlayer}{pipmid}\node[draw=pipLine, rounded corners=2pt, line width=0.5pt, fill=pipIn, inner sep=1.1pt, minimum height=6.0mm, fit=(handI)(handT)] (hand) {};\end{pgfonlayer}
\node[inner sep=0pt] (eegI) at (0.40,\yD) {\icEEG};
\node[align=center, inner sep=0.6pt, text width=12.6mm] (eegT) at (1.22,\yD) {\textbf{EEG}\\[-1.5pt] {\tiny AFz, Fp2}};
\begin{pgfonlayer}{pipmid}\node[draw=pipLine, rounded corners=2pt, line width=0.5pt, fill=pipIn, dashed, inner sep=1.1pt, minimum height=6.0mm, fit=(eegI)(eegT)] (eeg) {};\end{pgfonlayer}
\node[box, fill=pipS1, text width=22.5mm] (fH) at (3.31,\yA) {\textbf{head stability} $S^H_i$\\[-1.5pt] {\tiny accel.\ var.\ + angular velocity}};
\node[box, fill=pipS1, text width=22.5mm] (fG) at (3.31,\yB) {\textbf{gaze stability} $S^G_i$\\[-1.5pt] {\tiny $\lVert \mathrm{d}K/\mathrm{d}t \rVert$, dispersion}};
\node[box, fill=pipS1, text width=22.5mm] (fC) at (3.31,\yC) {\textbf{hand gesture} $N_i$, $C_i$\\[-1.5pt] {\tiny + partner-hand suppression}};
\node[box, fill=pipOut, dashed, text width=22.5mm] (erp) at (3.31,\yD) {\textbf{ERP} at onset $t_0$ \ {\color{pipAcc}\textbf{\taskeeg}}\\[-1.5pt] {\tiny epoch ${-}0.2$ to ${+}0.8$\,s}};
\node[box, fill=pipS1, text width=18mm, minimum height=\hB] (fuse) at (5.69,\yB)
  {\textbf{Multimodal}\\[-1pt] \textbf{fusion}\\[1.5pt] {\tiny $z_i{=}\mathbb{I}[S^H_i{\ge}.5 \wedge$}\\[0.5pt] {\tiny $S^G_i{\ge}.4 \wedge N_i{\ge}1 \wedge$}\\[0.5pt] {\tiny $C_i{\ge}.5]$ + temporal filter}};
\node[box, fill=pipS1, text width=16mm, minimum height=\hB] (cand) at (7.81,\yB)
  {\textbf{Candidate}\\[-1pt] \textbf{PVA events}\\[1pt] \includegraphics[width=8.5mm]{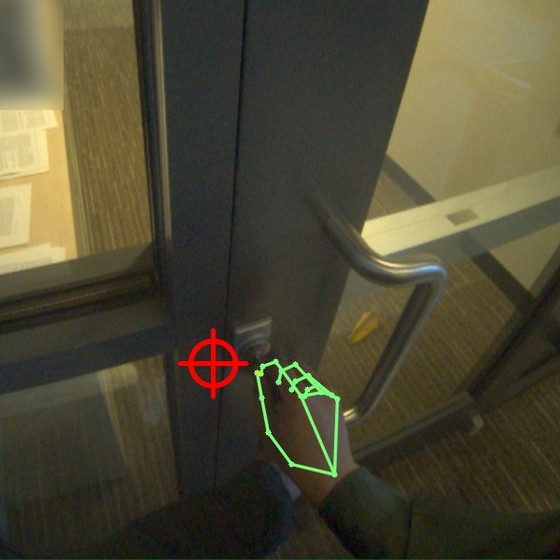}\\[-0.5pt] {\tiny interval $E_e$, keyframe $i^*_e$}};
\foreach \s/\f in {imu/fH, gaze/fG, hand/fC}{
  \draw[arr] (\s.east) -- (\f.west);
  \draw[arr] (\f.east) -- (\f.east -| fuse.west);
}
\draw[arr] (fuse.east) -- (cand.west);
\draw[arr, dashed] (eeg.east) -- (erp.west);
\begin{scope}[on background layer]
  \coordinate (p1t) at ($(imu.north)+(0,0.36)$);
  \coordinate (p1b) at (7.81,-1.74);   %
  \node[panel, fill=pipS1!35, fit=(imu)(eeg)(fuse)(cand)(p1t)(p1b)] (P1) {};
\end{scope}
\node[ptitle] at (P1.north west) {Stage 1: always-on \todo{behavior detector}};
\node[box, fill=pipS2, text width=16mm, minimum height=\hS] (comp) at (10.15,\yS)
  {\textbf{Frame}\\[-1pt] \textbf{compression}\\[1.5pt]
   \tikz{\foreach \k in {2,1,0}{\node[sub] at (\k*0.10,\k*0.075) {\includegraphics[width=7.5mm]{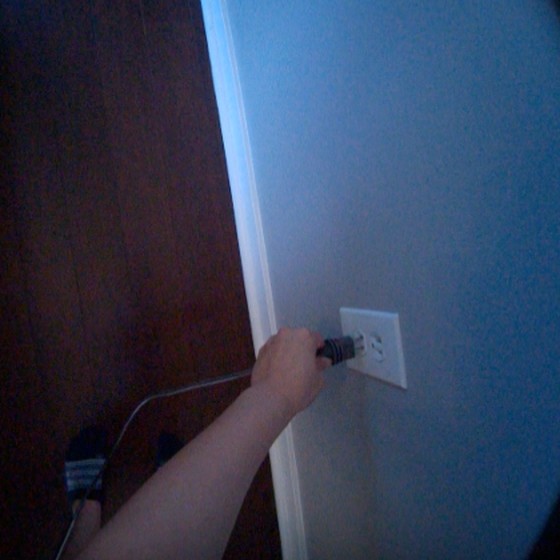}};}}\\[0pt]
   {\tiny similarity-based:}\\[-1.5pt] {\tiny 20\,fps $\rightarrow$ ${\sim}$1.7\,fps}};
\node[box, fill=pipS2, text width=17mm, minimum height=\hS] (val) at (12.21,\yS)
  {\textbf{VLM}\\[-1pt] \textbf{validation}\\[2pt]
   {\tiny\setlength{\tabcolsep}{1pt}%
   \begin{tabular}{@{}cc@{\hspace{3pt}}cc@{}}
     \includegraphics[height=3.2mm]{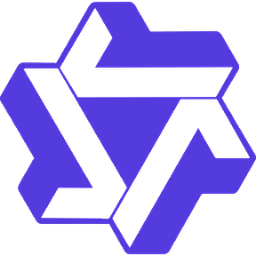} & \includegraphics[height=3.2mm]{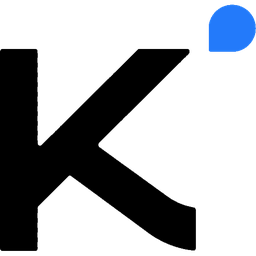} &
     \includegraphics[height=3.2mm]{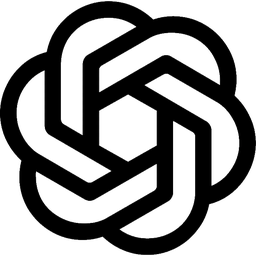} & \includegraphics[height=3.2mm]{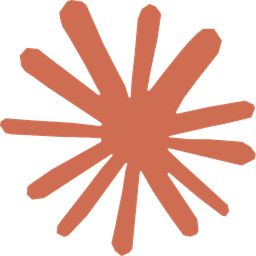}\\[-0.5pt]
     \multicolumn{2}{c}{open} & \multicolumn{2}{c}{closed}
   \end{tabular}}\\[2pt]
   {\tiny\setlength{\tabcolsep}{0.7pt}\renewcommand{\arraystretch}{0.95}%
   \begin{tabular}{@{}llllllll@{}}
     C1 & {\color{pipOK}\cmark} & C2 & {\color{pipOK}\cmark} & C3 & {\color{pipOK}\cmark} & C4 & {\color{pipOK}\cmark}\\
     C5 & {\color{pipOK}\cmark} & C6 & {\color{pipOK}\cmark} & C7 & -- & C8 & --
   \end{tabular}}\\[1pt]
   {\tiny accept / reject}};
\node[box, fill=pipOut, draw=pipOK, line width=0.8pt, text width=16.5mm, minimum height=\hS] (pva) at (14.295,\yS)
  {\textbf{PVA event}\\[1pt] \includegraphics[width=13mm,height=13mm]{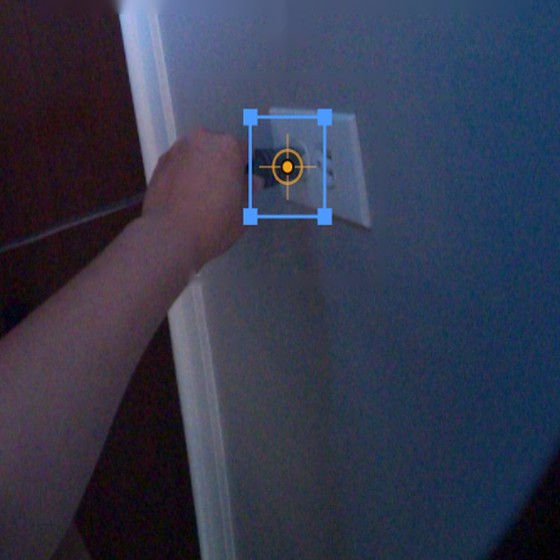}\\[-0.5pt] {\tiny ROI $\tgtreg$, center $\tgtpt$}};
\node[box, fill=pipOut, draw=pipAcc, line width=0.8pt, text width=16.5mm, minimum height=\hS] (neg) at (16.275,\yS)
  {\textbf{Non-\pva}\\[1pt] \includegraphics[width=13mm,height=13mm]{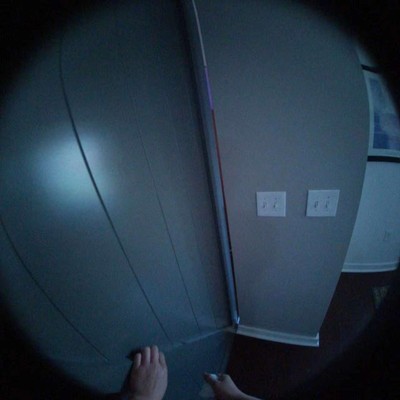}\\[-0.5pt] {\tiny rejected candidate \pva event}};
\draw[arr] (cand.east) -- (cand.east -| comp.west);
\draw[arr] (comp.east) -- (val.west);
\draw[arr] (val.east) -- node[above, inner sep=0.4pt] {\tiny{\color{pipOK}\cmark}} (pva.west);
\coordinate (rj) at ($(val.south)+(0,-0.15)$);
\draw[arr, dashed, rounded corners=2pt] (val.south) -- (rj) -- node[below, font=\tiny, inner sep=0.4pt, pos=0.86] {{\color{pipAcc}\xmark}\ reject} (rj -| neg.south) -- (neg.south);
\begin{scope}[on background layer]
  \coordinate (p2t) at ($(comp.north |- P1.north)+(0,-0.12)$);   %
  \coordinate (p2b) at ($(val.south |- P1.south)+(0,0.12)$);   %
  \node[panel, fill=pipS2!35, fit=(comp)(val)(pva)(neg)(p2t)(p2b)] (P2) {};
\end{scope}
\fill[pipS2!35] ($(pva.south |- rj)+(-0.06,-0.05)$) rectangle ($(pva.south |- rj)+(0.06,0.05)$);   %
\draw[arr, dashed, rounded corners=2pt] (pva.south) -- (pva.south |- 0,-1.74) -- node[above, font=\tiny, inner sep=0.6pt, pos=0.75] {onset $t_0$ of validated \pva events} (4.85,-1.74) |- (erp.east);
\node[ptitle] at (P2.north west) {Stage 2: sparse validation and localization};
\node[task] at (val.north) {\taskdet};
\node[task] at (pva.north) {\taskloc};
\node[task] at (neg.north) {\taskdet\ neg.};
\foreach \n/\at in {1/imu, 2/fH, 3/fuse, 4/cand, 5/comp, 6/val, 7/pva}{
  \node[num] at (\at.north west) {\n};
}
\end{tikzpicture}

\captionsetup{hypcap=false}

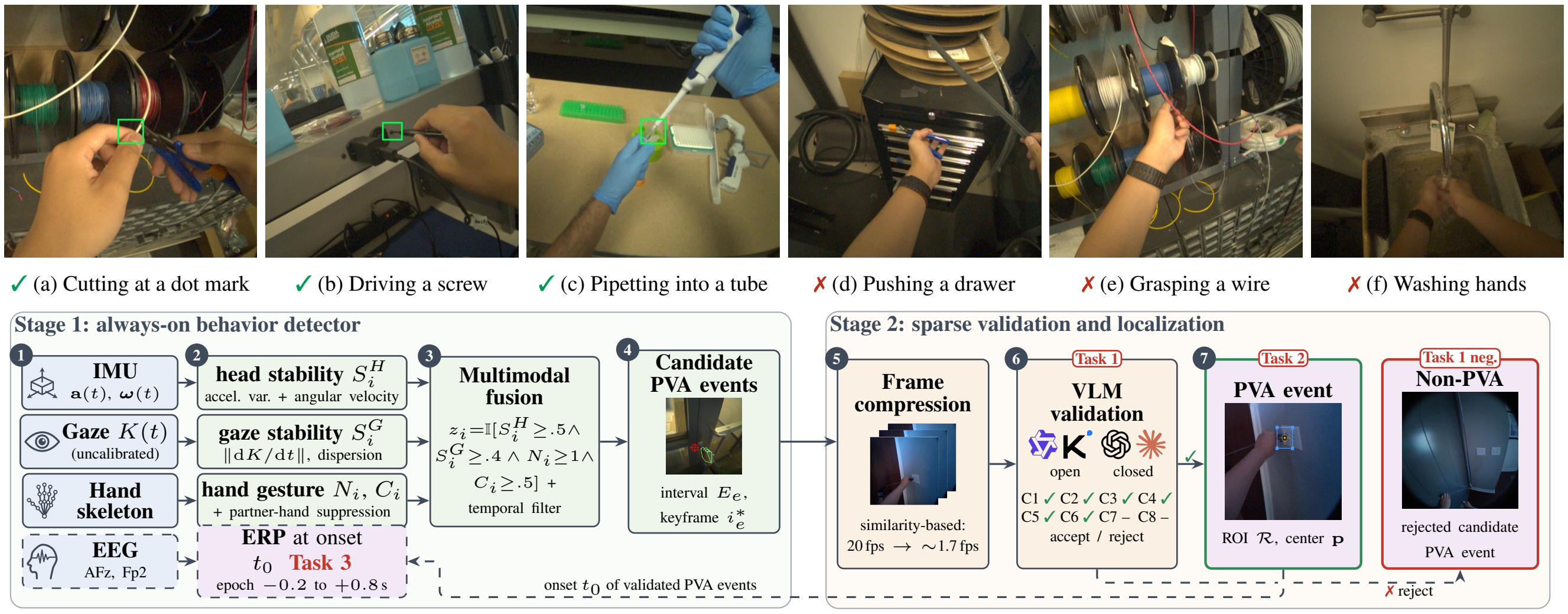
\captionof{figure}{\new{\textbf{\pva events and the detect-then-verify pipeline of \ours.}
\emph{Top:} \pva events (a--c) need inspection of a small foveal target (green box: a dot mark, a screw head, a tube opening); candidate \pva events judged non-\pva (d--f) also pass the \todo{lightweight multimodal behavior detector algorithm (hereafter, behavior detector)}, with a stable head and gaze and an engaged hand, but are coarse actions that peripheral vision can guide, so validation rejects them.
\emph{Bottom:} In Stage~1, (1) IMU, gaze, and hand-skeleton streams give (2) head stability, gaze stability, and wearer-hand engagement, which are (3) fused (\cref{eq:fusion,eq:keyframe}) into (4) candidate \pva events. Only candidate \pva events reach Stage~2: (5) each clip is compressed based on frame similarity, (6) a VLM validates it against eight criteria (Task~1), and (7) accepted events get their target localized (Task~2). EEG is used in neither stage; ERP epochs are cut at the keyframe onset $t_0$ of each validated \pva event for Task~3.}}
\captionsetup{hypcap=true}
\label{fig:teaser}\label{fig:pipeline}
\vspace*{12pt}
}]
\begin{abstract}
Many everyday actions, such as inserting a key or threading a needle, succeed only if the wearer looks closely at one small target at the right moment. Existing egocentric datasets annotate actions, gaze, and intent, but none marks when and where such close looking is needed. We call these moments precise visual attention (\pva) events.
\new{\ours contains \todo{220 recordings (23.9\,h)}: our own recordings of scripted tasks in four scenes (an office, an electrical engineering bench, a biochemistry wet lab, and a gym) and annotated recordings from Aria Everyday Activities (AEA).
Each recording has synchronized egocentric video, inertial measurement unit (IMU), and gaze streams from Meta Project Aria AI glasses, and our recordings add simultaneous mobile electroencephalography (EEG).}
Each \pva event is annotated with its temporal boundaries and a tight bounding box around the target (\eg the keyhole), whose center is the task-critical image coordinate.
The benchmark has three tasks:
(1)~deciding, from the video clip of a candidate \pva event, whether the wearer's action requires precise visual attention;
(2)~localizing, in the same clip, the image coordinate of the small \pva target; and
(3)~classifying \pva and non-\pva intervals from EEG.
\todo{We evaluate eight open-source and two closed-source vision-language models on the first two tasks. Without task-specific training, most open models fail to beat a trivial baseline that marks every clip as \pva, and they locate the target poorly; fine-tuning one on \ours raises its accuracy from 67.2\% to 87.2\% and puts 71\% of its predicted targets within 5\% of the image width (26\% before).}
\new{We present two downstream applications of \ours: implicit eye-tracking calibration for egocentric AI glasses, where each detected \pva event provides a \todo{pseudo-calibration target}, and EEG-based \pva classification toward brain--computer interfaces that sense when the wearer needs precise vision.}
\end{abstract}

\section{Introduction}
\label{sec:intro}

Threading a needle, inserting a key, or reading the fill line of a measuring cup requires looking closely at one small target at exactly the right moment.
\todo{Because only the small central region of the eye, the fovea, sees fine detail~\cite{strasburger2011peripheral,rosenholtz2016capabilities},} people move their gaze to such spots just in time to locate, guide, and check the next action, and the eyes reach a contact point before the hand does~\cite{land1999roles,land2001ways,hayhoe2005eye,johansson2001eyehand}.
We refer to such moments as \emph{precise visual attention} (\pva) events.
An AI system that understands, assists, or predicts first-person activity, for example on always-on AI glasses, should therefore know \emph{when} precise vision is needed and \emph{where} the wearer must look.

Egocentric video--language models describe activities~\cite{lin2022egovlp,zhao2023lavila} and \todo{are tested on} answering questions about long videos~\cite{mangalam2023egoschema,chandrasegaran2024hourvideo,yang2025egolife}, and world models predict future observations or their latent features~\cite{ha2018world,hafner2025dreamerv3,lecun2022path,bardes2024vjepa,assran2025vjepa2,bar2025navigation,bai2025peva}; both use objectives spread uniformly over the frame, whereas biological vision \todo{is predictive and} samples the scene where upcoming information will be needed~\cite{bajcsy1988active,rao1999predictive,henderson2017gaze}.
Multimodal large language models (MLLMs) also \todo{miss small visual details~\cite{tong2024eyes} and handle them best when guided toward them~\cite{wu2024vstar}}.
Benchmarks have advanced the component skills separately: video question answering and reasoning in MVBench, Video-MME, EgoSchema, and EgoTaskQA~\cite{li2024mvbench,fu2025videomme,mangalam2023egoschema,jia2022egotaskqa}, and object localization in referring-expression, large-vocabulary, and egocentric object benchmarks~\cite{yu2016modeling,gupta2019lvis,zhu2023egoobjects,grauman2022ego4d}.
\todo{None asks whether the wearer's own action requires close looking at that moment.}

Eye tracking, recorded by recent egocentric datasets~\cite{grauman2022ego4d,grauman2024egoexo4d,lv2024aea} \todo{and used in egocentric benchmarks~\cite{peng2025eye}}, seems a natural source of this signal.
A fixation is an interval of low gaze velocity and dispersion, typically a few hundred milliseconds long, about three per second~\cite{salvucci2000identifying,henderson2003human}.
Visual information is taken in during fixations, but a fixation alone does not reveal what is processed or why: most serve search or monitoring, a fixated location is not necessarily attended~\cite{oregan2000picture}, and with a moving head, head and target motion confound the velocity signal~\cite{hessels2018eye,lappi2016eye,kothari2020gaze}.
A \pva event is a stricter, task-level notion: an interval, often spanning several fixations, in which the action requires foveal resolution of one small target.
Stable gaze is therefore necessary but not sufficient; \todo{a stable-gaze interval is judged against eight criteria (\cref{sec:task_def})}.

\begin{table}[t]
  \centering
  \setlength{\tabcolsep}{1.2pt}
  \scriptsize
  \begin{tabular}{l r r r r c c c c c c}
    \toprule
    Dataset & \todo{Rec.} & Hours & Subj. & \todo{Scn.} & Video & IMU & Gaze & EEG & \pva & Target \\
    \midrule
    \multicolumn{11}{l}{\textit{Egocentric activity}} \\
    EGTEA Gaze+~\cite{li2018eye}               & \todo{86} & 28    & 32    & \todo{1} & \cmark & \xmark & \cmark & \xmark & \xmark & \xmark \\ %
    EPIC-100~\cite{damen2022rescaling} & \todo{700} & 100   & 37    & \todo{45} & \cmark & \xmark & \xmark & \xmark & \xmark & \xmark \\ %
    Ego4D~\cite{grauman2022ego4d}              & \todo{\placeholder} & 3,670 & 931   & \todo{74$^\S$} & \cmark & \cmark$^\dagger$ & \cmark$^\dagger$ & \xmark & \xmark & \xmark \\ %
    Ego-Exo4D~\cite{grauman2024egoexo4d}       & \todo{5,035} & 1,286 & 740   & \todo{123} & \cmark & \cmark & \cmark & \xmark & \xmark & \xmark \\ %
    HoloAssist~\cite{wang2023holoassist}       & \todo{2,221} & 166   & 350$^\ddagger$ & \todo{\placeholder} & \cmark & \cmark & \cmark & \xmark & \xmark & \xmark \\ %
    AEA~\cite{lv2024aea}                       & \todo{143} & \todo{7.3}   & \placeholder & \todo{5} & \cmark & \cmark & \cmark & \xmark & \xmark & \xmark \\ %
    Nymeria~\cite{ma2024nymeria}               & \todo{1,200} & 300   & 264   & \todo{50} & \cmark & \cmark & \cmark & \xmark & \xmark & \xmark \\ %
    EgoLife~\cite{yang2025egolife}             & \todo{\placeholder} & 300   & 6     & \todo{1} & \cmark & \todo{\cmark} & \placeholder & \xmark & \xmark & \xmark \\ %
    egoEMOTION~\cite{jammot2025egoemotion}     & \todo{43} & 50    & 43    & \todo{1} & \cmark & \cmark & \cmark & \xmark & \xmark & \xmark \\ %
    \midrule
    \multicolumn{11}{l}{\textit{EEG-included egocentric video datasets}} \\
    \todo{EgoBrain~\cite{lin2026egobrain}} & \todo{40} & \todo{61} & \todo{40} & \todo{\placeholder} & \todo{\cmark} & \todo{\xmark} & \todo{\xmark} & \todo{\cmark} & \todo{\xmark} & \todo{\xmark} \\ %
    \midrule
    \oursrow \textbf{\ours (ours)}              & \todo{220$^\ast$} & \todo{23.9$^\ast$} & \todo{$>$23$^{\ast\ddagger}$} & \todo{9$^\ast$} & \cmark & \cmark & \cmark & \cmark & \cmark & \cmark \\
    \bottomrule
  \end{tabular}
  \par\vspace{2pt}
  \begin{minipage}{\linewidth}\scriptsize\raggedright
  \todo{Rec.: recordings;} Subj.: camera wearers or participants; Scn.: recording scenes; \pva: \pva events; Target: spatial target; \placeholder: not reported.
  $^\dagger$Available for a subset of recordings. $^\ddagger$Instructor--performer pairs. \todo{$^\S$Locations (cities).}
  \todo{$^\ast$Current release: our 77 recordings (16.3\,h, 23 participants aged 19--26, 11 female, 4 scenes) plus the 143 AEA recordings we annotate (7.6\,h in the released files, against 7.3\,h reported by AEA; 5 locations, wearer count not reported by AEA); collection of our part is ongoing and these counts will be updated.}
  \end{minipage}
  \caption{\textbf{Comparison with egocentric datasets.} \todo{\ours combines} egocentric video, IMU, gaze, and EEG with \pva events and spatial targets.}
  \label{tab:dataset_comparison}
\end{table}

\new{Existing egocentric datasets, including Aria Everyday Activities (AEA)~\cite{lv2024aea}, cover diverse everyday activities at scale, with annotations of actions, objects, and gaze \todo{(\cref{tab:dataset_comparison})}.
Because they record unscripted behavior, however, whether a moment required precise vision has no ground truth and can only be estimated by annotator majority vote, and the role of visual attention in action, especially hand--eye coordination with the environment, remains largely unaddressed.}
To our knowledge, no benchmark marks the intervals and image locations at which a real-world action depends on precise vision.

\todo{Electroencephalography (EEG) measures brain activity with millisecond resolution and now works outside the laboratory~\cite{gramann2011cognition,ladouce2017understanding}; combined with eye tracking, it links where the eyes land to how the input is processed~\cite{dimigen2011coregistration}. EEG--eye-tracking benchmarks such as EEGEyeNet, however, are screen-based~\cite{kastrati2021eegeyenet}, and egocentric EEG data lack gaze and \pva events~\cite{lin2026egobrain}.}

We introduce \ours, a dataset and benchmark focused on when and where visual attention is required (\cref{fig:teaser}), in two parts.
The first consists of our own recordings of scripted activities with Meta Project Aria AI glasses~\cite{engel2023project} and a mobile EEG headset recorded simultaneously; its recording protocols define the \pva tasks in advance, which gives each event a ground truth, and it is one of the first datasets to pair EEG with AI-glasses video, gaze, and IMU.
The second part is derived from AEA~\cite{lv2024aea}, whose unscripted recordings have no EEG; its candidate \pva events are labeled by \todo{majority vote of five human annotators}.
Because \pva events are sparse, a \todo{lightweight multimodal behavior detector algorithm (hereafter, behavior detector)} fuses IMU, gaze, and wearer-hand signals to propose candidate \pva events, and \todo{computationally expensive} vision--language validation runs only on them, a design that suits always-on edge AI.
\todo{In total, \ours has 220 recordings totaling 23.9\,h, with 3,837 candidate \pva events (\cref{sec:stats}).}\footnote{Counts reflect the current release; collection is ongoing and the final release will add recordings under the same protocol.}

\todo{On these candidate \pva events, \ours poses three tasks, \pva event validation, target localization, and EEG-based classification; the first two test what current MLLMs lack, and the third} makes \ours a testbed for NeuroAI~\cite{zador2023catalyzing,cichy2016comparison,sartzetaki2026human}.
\todo{Our experiments show that current VLMs struggle with this: used without task-specific training, most open models do no better than labeling every clip \pva and often point far from the target, whereas fine-tuning on \ours brings their accuracy to \todo{85--90\%}, close to the best closed-source model.}

\new{We summarize our contributions as follows:}
\begin{itemize}
  \item \textbf{Definition.} We formalize \pva events as task-level intervals of required foveal inspection (\cref{sec:task_def}).
  \item \textbf{Dataset.} \ours: synchronized egocentric video, IMU, gaze, and EEG \todo{with annotated} \pva events (\cref{sec:dataset}).
  \item \todo{\textbf{Framework.} A new framework in which a \todo{behavior detector} proposes candidate \pva events from IMU, gaze, and hands, and a VLM verifies only these, cutting VLM cost 75-fold against per-frame VLM queries (\cref{sec:candidates}).}
  \item \textbf{Benchmark.} \new{Three tasks that test whether models can tell when and where precise vision is needed, from video and from EEG} (\cref{sec:benchmark}), \todo{on which fine-tuning closes much of the gap left by VLMs used without training}.
\end{itemize}

\section{Related Work}
\label{sec:related}

\new{\para{Egocentric datasets and benchmarks}
EPIC-KITCHENS-100 and Ego4D annotate actions and narrations~\cite{damen2022rescaling,grauman2022ego4d}, Ego-Exo4D and HoloAssist add skilled activity, mistakes, and assistance~\cite{grauman2024egoexo4d,wang2023holoassist}, and EGTEA Gaze+, AEA, and Nymeria add eye gaze and body motion~\cite{li2018eye,lv2024aea,ma2024nymeria} (\cref{tab:dataset_comparison}).
Benchmarks built on them evaluate episodic memory and object localization~\cite{grauman2022ego4d,zhu2023egoobjects}, long-video question answering~\cite{mangalam2023egoschema,chandrasegaran2024hourvideo,yang2025egolife}, and task understanding~\cite{jia2022egotaskqa}.

\para{Gaze, fixations, and attention}
Egocentric gaze has been used to recognize and anticipate actions and to predict where the wearer looks~\cite{fathi2012learning,li2013learning,li2018eye,huang2018predicting,lai2022eye,lai2024listen,peng2025eye}.
Fixation detectors segment gaze into oculomotor events with velocity or dispersion thresholds~\cite{salvucci2000identifying,andersson2017one}, and head-mounted variants compensate for head motion~\cite{kinsman2012ego,larsson2016head,drews2024strategies} \todo{or use the similarity of the fixated scene content}~\cite{steil2018fixation}.

\para{Localizing task-critical detail}
Saliency models predict likely fixations~\cite{itti1998model,bylinskii2019metrics}, gaze-following models estimate where a person in the scene looks~\cite{recasens2015where,chong2020detecting}, and referring-expression and large-vocabulary benchmarks localize a named object~\cite{yu2016modeling,gupta2019lvis}.
In our localization task the target is not named: a model must infer from the action the single small feature whose detail the task requires.

\para{EEG, eye tracking, and NeuroAI}
Mobile EEG enables recording during natural behavior~\cite{gramann2011cognition,ladouce2017understanding}, and co-registration with eye tracking yields fixation-related potentials~\cite{dimigen2011coregistration} \new{that reflect word-level neural states during reading~\cite{zhang2024integrating,zhang2024word}}; EEGEyeNet provides a screen-based EEG--eye-tracking benchmark~\cite{kastrati2021eegeyenet}\todo{, and EgoBrain pairs EEG with egocentric video~\cite{lin2026egobrain}}.
NeuroAI studies align model representations with brain activity~\cite{zador2023catalyzing,cichy2016comparison,sartzetaki2026human,xiao2026lvlmeeg}, mostly under passive viewing, where \todo{experimental-design confounds, such as presenting stimuli of one class in a block,} are a known risk~\cite{li2021perils}.
An extended review is in \supp{supp:related}.}

\section{The \ours Dataset}
\label{sec:dataset}

\subsection{Precise Visual Attention Events}
\label{sec:task_def}
\begin{table}[t]
  \centering
  \scriptsize
  \setlength{\tabcolsep}{2.5pt}
  \renewcommand{\arraystretch}{1.05}
  \begin{tabularx}{\linewidth}{@{}l >{\raggedright\arraybackslash}X l >{\raggedright\arraybackslash}X@{}}
    \toprule
    ID & Criterion: question for each candidate \pva event & Role & Example: pass\,/\,fail \\
    \midrule
    C1 & \textbf{Task necessity:} would the step fail or become error-prone without looking at the target? & necessary & key into a lock\,/\,grasping a mug \\
    C2 & \textbf{Small foveal target:} is the feature acted on small in the field of view? & \todo{necessary} & dot mark on a wire\,/\,lifting a box \\
    C3 & \textbf{Temporal window:} is there a sustained look-and-act interval (${\gtrsim}0.6$\,s)? & \todo{supplemental} & pipetting into a tube\,/\,passing glance \\
    C4 & \textbf{Hand--eye consistency:} does the wearer's own hand act on the fixated target? & core & wearer seats a plug\,/\,instructor's hand acts \\
    C5 & \textbf{Reachability effort:} does reaching the target need extra positioning? & supplemental & plugging a cable under a desk\,/\,item on the bench \\
    C6 & \textbf{Foveal demand:} does the step need central rather than peripheral vision? & core & reading a pipette dial\,/\,pushing a drawer shut \\
    C7 & \textbf{Practice discount:} could familiarity remove the need to look? & supplemental & screwdriver into a screw head (no discount)\,/\,washing hands \\
    C8 & \textbf{Motion stability:} are head and gaze stable (no walking or posture change)? & \todo{supplemental} & seated at the bench\,/\,walking \\
    \bottomrule
  \end{tabularx}
  \caption{\textbf{Criteria for \pva events.} Each row gives the question asked of every candidate \pva event, the criterion's role in the decision, and a passing and a failing example.}
  \label{tab:pva_criteria_main}
\end{table}

\new{We denote a \pva event as $\event = (\tstart, \tend, \tgtpt, \tgtreg)$, with temporal boundaries $[\tstart, \tend]$, a tight region of interest (ROI) $\tgtreg$ around the \emph{foveal target}, the small feature that must be inspected with foveal vision for the action to succeed (\eg the keyhole, not the door), and its center $\tgtpt \in \R^2$, the task-critical image coordinate.

\para{Criteria}
\todo{Each candidate \pva event is judged against eight criteria (\cref{tab:pva_criteria_main}) with different roles:} \todo{task necessity and a small foveal target (C1, C2) are required, since a step that succeeds without looking, or acts on a large object, is not a \pva event however stable the gaze; hand--eye consistency and foveal demand (C4, C6) are the core evidence;} \todo{and temporal window, reachability, practice, and motion stability (C3, C5, C7, C8) are supplemental, C3 and C8 because Stage~1 already keeps only long, steady intervals.}
Precision is judged relative to the foveal target rather than with a fixed angular cutoff.
\Cref{fig:teaser} shows accepted and rejected candidate \pva events; more are in \supp{supp:examples}.}

\subsection{Recording Protocol and Data Collection}
\label{sec:collection}
\new{\para{Protocol}
Participants wore Meta Project Aria Gen~1 glasses~\cite{engel2023project} \new{with recording profile~5: upright $1408{\times}1408$ RGB video at 20\,fps (auto exposure), $640{\times}480$ eye-tracking cameras at 20\,fps, and two IMUs at 1000 and 800\,Hz}, together with a two-channel CGX Patch EEG~\cite{cgxpatch} (AFz and Fp2, 500\,Hz) \todo{over the frontal lobe, which supports planning and cognitive control~\cite{miller2001integrative,cavanagh2014frontal}}; EEG is aligned to the glasses by cross-correlating the headset's accelerometer with the Aria IMU (offset and drift per recording, median residual 10\,ms).
\new{EEG is masked for artifacts, band-pass (0.5--45\,Hz) and notch (60\,Hz) filtered, quality-checked, and corrected for motion by ridge regression on the headset IMU (\cref{fig:eeg_pipeline}; \supp{supp:eeg_preproc}).}
After the Aria eye-tracking calibration on a phone screen, the participant performs a script, a continuous flow of steps with a location, a task, and designed \pva targets, interleaved with lower-attention steps such as walking.
An instructor follows the participant and instructs every step; participants may ask questions whenever an action or operation is unclear.
\new{Nine scripts cover four scenes: (1)~a multi-space office (GS1--GS4; GS3 and GS4 add disturbances such as jogging), (2)~an electrical engineering bench (MS1--MS3), (3)~a biochemistry wet lab with gloves (WL1), and (4)~a gym weight room (GYM)}; \new{\supp{supp:scripts} lists every step of each script.}
Because the scripts fix which steps contain \pva targets, they provide the ground truth used in \cref{sec:annotation}.
Recordings last 6.1--24.4\,min (mean 12.7\,min), and each session ends with a debrief.

}
\new{To protect bystanders and participants, faces in the RGB stream are blurred with EgoBlur~\cite{raina2023egoblur} before any frame is annotated or given to a model (\supp{supp:egoblur}).}

\subsection{Candidate \pva Event and Keyframe Detection}
\label{sec:candidates}
\begin{figure}[t]
  \centering
  \includegraphics[width=\linewidth]{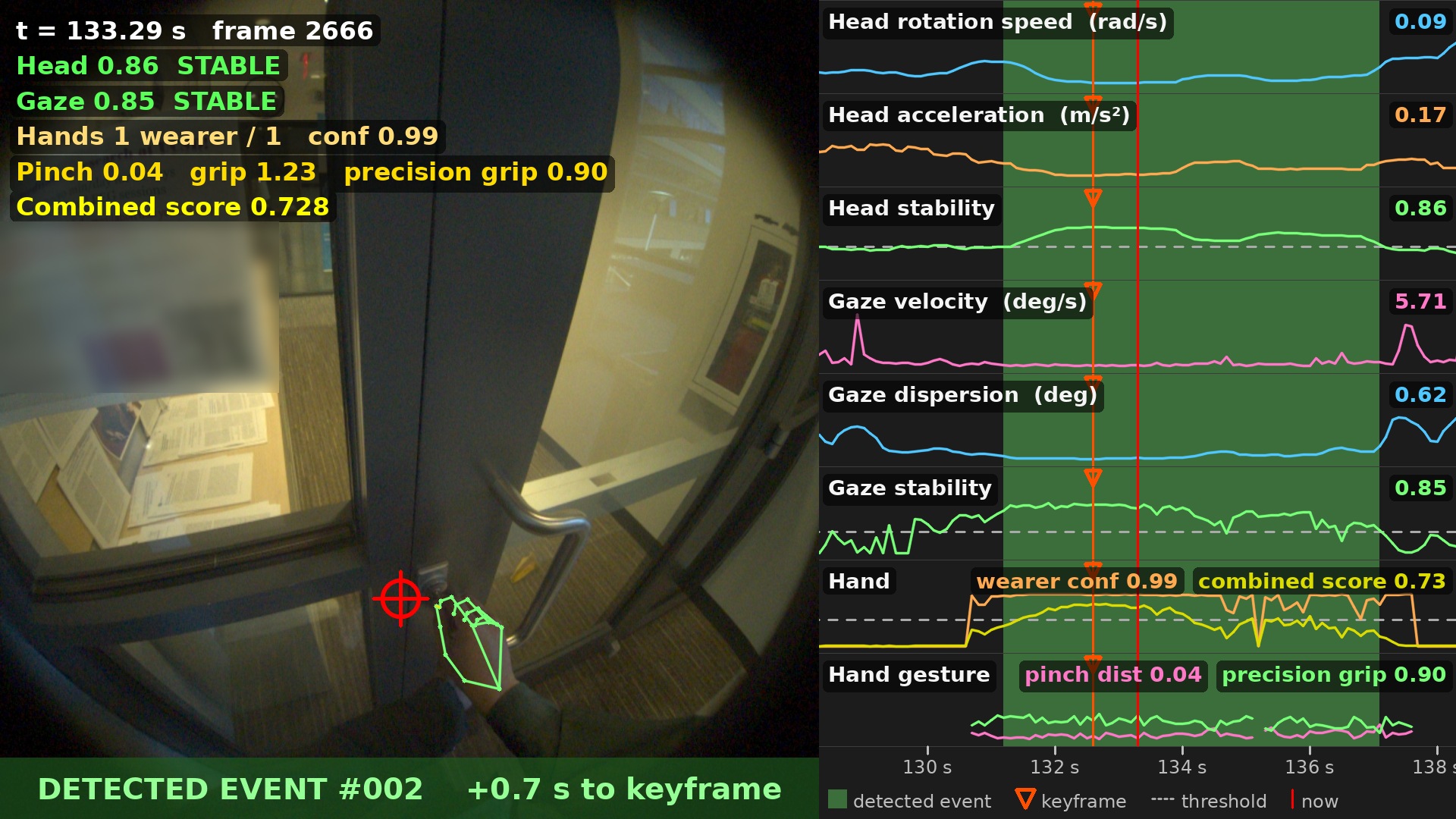}
  \caption{\textbf{\todo{The behavior detector} during key insertion.}
  \todo{Left: frame 0.7\,s after the keyframe with gaze (red) and wearer hand (green). Right: cue signals; green band: interval $E_e$ (\cref{eq:fusion}); orange marker: keyframe $i^*_e$.}}
  \label{fig:detector_example}
\end{figure}

\begin{figure}[t]
  \centering
  \includegraphics[width=0.88\linewidth]{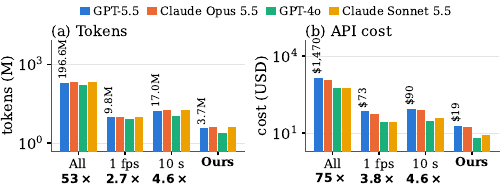}
  \caption{\todo{\textbf{VLM cost of dense querying vs.\ detect-then-verify} on 5 recordings (54\,min) at API list prices. Dense querying sends all frames, 1\,fps, or a 10\,s window every 5\,s; ours sends one clip per candidate \pva event. Bold: times more than ours (GPT-5.5).}}
  \label{fig:vlm_cost}
\end{figure}

\new{Searching hours of video for \pva events with a vision--language or other multimodal model alone is \todo{computationally impractical}, so the \todo{behavior detector} first proposes candidate \pva events (\cref{fig:pipeline}; \supp{supp:alg}).
False positives are acceptable, whereas a missed event cannot be recovered later.
It fuses three behavioral time series, a steady head (IMU), \todo{eye tracking}, and an engaged wearer hand, \todo{without} scene understanding such as object or action recognition, which keeps it computationally efficient.}

\para{Behavioral cues}
RGB frames, gaze, and IMU are aligned to a 10\,Hz timeline indexed by $i$.
Head stability $S^H_i \in [0,1]$ is computed from acceleration variation and RMS angular velocity over a centered 1.0\,s window, and gaze stability $S^G_i \in [0,1]$ from \new{the angular gaze velocity $\lVert \mathrm{d}K/\mathrm{d}t \rVert_2$ and the dispersion of the gaze direction $K$} over 0.8\,s.
\todo{$K$ is the gaze direction from Meta's pre-trained general gaze-prediction DNN~\cite{projectariaeyetracking,projectariaeyetrackingdocs}, a deep network trained on a large population of wearers and not calibrated to the individual wearer. For one wearer, its error is close to a fixed angular offset, which shifts every gaze sample equally and therefore changes neither the gaze velocity nor the dispersion; the behavior detector thus needs no personalized eye-tracking calibration, a key practical advantage for deployment.}
A \todo{hand-tracking model} gives the number of wearer hands $N_i$ and the confidence $C_i \in [0,1]$ of the strongest detection.

\para{\todo{Multimodal fusion and keyframe selection}}
\todo{Multimodal fusion} marks a sample as active when all cues pass their thresholds,
\begin{equation}
  z_i = \mathbb{I}\big[S^H_i \ge \tau_H \,\wedge\, S^G_i \ge \tau_G \,\wedge\, N_i \ge 1 \,\wedge\, C_i \ge \tau_C\big],
  \label{eq:fusion}
\end{equation}
with $\tau_H{=}0.5$, $\tau_G{=}0.4$, and $\tau_C{=}0.5$, chosen to favor recall.
After a 0.5\,s median filter, gaps ${\le}0.7$\,s are bridged, runs ${<}0.6$\,s dropped, and runs ${<}2$\,s apart merged into intervals $\{E_e\}$, the candidate \pva events.
The keyframe maximizes the \todo{fusion score}
\begin{equation}
  Q_i = (S^H_i + \epsilon)(S^G_i + \epsilon)(C_i + \epsilon), \qquad
  i^*_e = \argmax_{i \,:\, t_i \in E_e,\, z_i = 1} Q_i .
  \label{eq:keyframe}
\end{equation}
\todo{A long candidate \pva event can contain several separate moments of close looking, such as cutting three wires one after another; each appears as a local maximum of $Q_i$ and becomes its own keyframe, which gives 9,824 keyframes for 3,837 candidate \pva events (\supp{supp:alg}).}
\todo{Throughout the paper, a \emph{candidate \pva event} is such a Stage-1 interval $E_e$ with its keyframes; it becomes a \pva event only after validation (\cref{sec:annotation}).} \new{\Cref{fig:detector_example} shows these cues around one key insertion.}
\todo{Only Stage~1 runs continuously; the VLM is called once per candidate \pva event, on the compressed clip around its keyframe. On five sample recordings totaling 54\,min, validating their 141 candidate \pva events with GPT-5.5 costs about \$19, which is 75, 3.8, and 4.6 times less than querying every frame, one frame per second, or a 10\,s window every 5\,s (\cref{fig:vlm_cost}).}

\subsection{Ground Truth}
\label{sec:annotation}
\new{\para{\ours recordings: script-anchored}
\todo{When the scripts of each scene were written (\cref{sec:collection}), a task step was included as a scripted \pva event only if five human experts unanimously agreed that it requires precise visual attention and satisfies C1--C8.
A VLM, checked by a human, then decides for every keyframe of a candidate \pva event which scripted \pva event it shows, if any: keyframes that show a scripted \pva event are labeled true positives (TP), and all others false positives (FP).
Scripted \pva events that no candidate \pva event covers are counted as events that Stage~1 missed.
For each TP, a tight ROI $\tgtreg$ around the foveal target is drawn on the keyframe, and its center is the target point $\tgtpt$; the full protocol is in \supp{supp:labeling}.}

\para{AEA: \todo{majority vote}}
\todo{Five annotators independently reviewed all 1,212 candidate \pva events that Stage~1 found in the 143 AEA recordings. For each candidate \pva event, they judged C1--C8, decided whether it is a \pva event, and drew a tight ROI around the foveal target, whose center is that annotator's target point.
A candidate \pva event is labeled \pva when at least three of the five annotators accept it, which gives 621 \pva events; all five annotators accept 231 of them.
In the benchmark, an AEA keyframe counts as \pva only if all five annotators accepted its event (protocol: \supp{supp:aea_annotation}).}}
\textbf{Boundaries.} \todo{In both parts, the event boundaries $[\tstart, \tend]$ are those of the interval $E_e$ of the candidate \pva event (\cref{sec:candidates}). Annotators accept or reject each candidate \pva event as a whole without moving its start or end, so $\tstart$ and $\tend$ mark when head, gaze, and hand were all steady. Analyses that need one time point per event, such as the EEG epochs, therefore use the keyframe time (\supp{supp:boundaries}).}

\subsection{Dataset Statistics \todo{and Analysis}}
\label{sec:stats}
\begin{figure}[t]
  \centering
  \includegraphics[width=\linewidth]{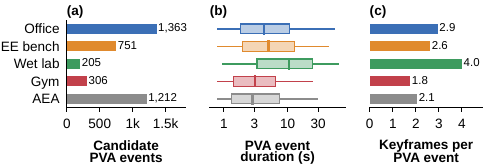}\\[3pt]
  \includegraphics[width=0.72\linewidth]{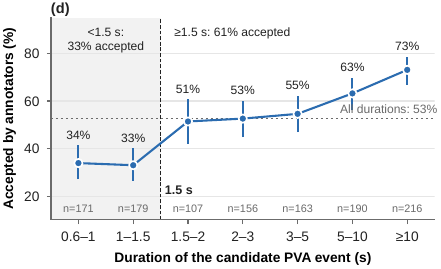}
  \caption{\todo{\textbf{Candidate \pva events per scene and their acceptance by duration.} (a)~Number, (b)~duration (box: quartiles; whiskers: 5th--95th percentiles), and (c)~mean keyframes of candidate \pva events per scene (per script: \supp{supp:stats}). (d)~Share of the 1,182 AEA candidate \pva events with five annotators that at least three accept, by duration (bars: 95\% Wilson intervals): it jumps at 1.5\,s from 33\% to 61\% (Fisher's exact test, $p=8{\times}10^{-18}$), also within each third of the fusion score (\supp{supp:criteria_predict}).}}
  \label{fig:stats}\label{fig:duration_main}
  \vspace{-2pt}
\end{figure}

\todo{\ours contains 220 recordings totaling 23.9\,h.
Our 77 recordings, 16.3\,h in total, come from 23 participants aged 19 to 26, 11 female and 12 male, and 73 of them have synchronized EEG, the other four having lost the headset signal; AEA adds 143 recordings totaling 7.6\,h from 5 locations.
Stage~1 yields 2,625 candidate \pva events with 7,338 keyframes in our recordings and 1,212 candidate \pva events with 2,486 keyframes in AEA (\cref{fig:stats}).

\para{Human labels on AEA}
Without a script, AEA annotators often disagree: the number of \pva votes per candidate \pva event is spread almost evenly from zero to five, and their agreement is fair, with a Fleiss $\kappa$ of 0.38.
Duration matters to them: 61\% of candidate \pva events longer than 1.5\,s are accepted, against 33\% of shorter ones (\cref{fig:stats}d), even within each third of the fusion score (\supp{supp:criteria_predict}).}
\begin{table}[t]
  \centering
  \scriptsize
  \setlength{\tabcolsep}{2.4pt}
  \begin{tabular}{@{}lc cc ccr c@{}}
    \toprule
    & & \multicolumn{2}{c}{\shortstack{Criterion holds\\(\% of candidate\\\pva events)}} & \multicolumn{3}{c}{\shortstack{AEA candidate\\\pva events\\accepted (\%)}} & Sensor \\
    \cmidrule(lr){3-4}\cmidrule(lr){5-7}
    Criterion & $\kappa$ & \ours & AEA & holds & fails & gain & AUC \\
    \midrule
    C1 necessity    & 0.81 & 67 & 26 & 86 & 48 & \textbf{+38} & -- \\
    C2 small target & 0.84 & 71 & 29 & 80 & 48 & \textbf{+32} & 0.71 \\
    C3 duration     & 0.59 & 88 & 88 & 62 & 32 & \textbf{+30} & 0.66 \\
    C4 hand--eye    & 0.86 & 83 & 74 & 73 & 15 & \textbf{+58} & 0.70 \\
    C5 reach        & 0.64 &  6 &  4 & 48 & 59 & $-$11        & -- \\
    C6 foveal       & 0.87 & 67 & 24 & 82 & 49 & \textbf{+33} & 0.69 \\
    C7 non-routine  & 0.80 & 67 & 26 & 81 & 50 & \textbf{+31} & -- \\
    C8 stable       & 0.56 & 89 & 85 & 59 & 52 & +7           & 0.68 \\
    \bottomrule
  \end{tabular}
  \caption{\todo{\textbf{C1--C8 scored by Claude Opus~5.5 and AEA acceptance.} $\kappa$: agreement between two scoring runs. Holds: share of candidate \pva events that meet the criterion. Accepted: share of AEA candidate \pva events accepted by at least three of five annotators when the criterion holds or fails; bold gain: significant (Fisher's exact test, Holm-corrected). Sensor AUC: how well one sensor measurement separates accepted from rejected candidate \pva events (fusion score $Q$: 0.70). Details: \supp{supp:criteria}.}}
  \label{tab:criteria_summary}
\end{table}

\todo{\para{Testing the criteria}
To test which criteria matter to people, Claude Opus~5.5, a vision--language model, scored C1--C8 for a random half of all candidate \pva events from strips of frames, without seeing the annotators' votes (\cref{tab:criteria_summary}; \supp{supp:criteria_scoring}).
Two independent scoring runs agree well on C1, C2, C4, C6, and C7, with Cohen's $\kappa$ of 0.80 to 0.87, and less on C5 and on C3 and C8, which are judged from plots of motion over time.
Our scripted recordings meet the content criteria C1, C2, C6, and C7 far more often than AEA, 67 to 71\% against 24 to 29\% of candidate \pva events, because the scripts were built around precise steps, whereas everyday AEA activity is mostly coarse.
On AEA, a candidate \pva event for which C1, C2, C3, C4, C6, or C7 holds is more likely to be accepted by the annotators, by 30 to 58 percentage points.
Hand--eye consistency, C4, matters most: candidate \pva events for which it holds are accepted 73\% of the time, against 15\% for the rest.
C8 holds for 85 to 89\% of candidate \pva events, because Stage~1 already requires a steady head and gaze, and C5 applies to only 4 to 6\%, so neither separates accepted from rejected candidate \pva events; C3 also holds for 88\%, but the few short candidate \pva events that fail it are mostly rejected.
Among the unanimously accepted candidate \pva events, 94\% meet C4 but only 49\% meet C1, so annotators accept vision that guides the wearer's hand, while our labels, which require C1, are stricter.
Simple sensor measurements already carry part of this signal: a small target box and a short distance between gaze and the wearer's hand separate accepted from rejected AEA candidate \pva events as well as the fusion score does, with an AUC of about 0.70, and both add information that the fusion score lacks, which makes a hand--eye term the most promising extension of the behavior detector (\supp{supp:criteria_predict}).

\para{Behavior during precise attention}
Accepted AEA candidate \pva events show a consistent behavior: the gaze first searches and then settles, its spread shrinking 2.13-fold at the start against 1.49-fold for rejected ones; the head turns half as fast (0.10 \vs 0.20\,rad/s); fixations last longer (1.10 \vs 0.71\,s); and one second after the keyframe the gaze has already left the target in two thirds of them, while the hand finishes the action. \todo{The more of C1, C2, C4, and C6} a candidate \pva event meets, the stiller the head and the closer gaze and hand, which suggests a graded rather than binary notion of precise attention. Our scripted candidate \pva events match accepted, not rejected, AEA ones in head rotation, gaze--hand distance, duration, and gaze settling (\supp{supp:insights}). A manual inspection adds that Stage~1 reliably finds the eye-tracking calibration but does not check whether the engaged hand acts on the fixated target (\supp{supp:inspection}).}

\section{The \ours Benchmark}
\label{sec:benchmark}\label{sec:experiments}

\subsection{Tasks}
\label{sec:tasks}

\new{\textbf{\taskdet: \pva event validation.} Decide whether \todo{the $\pm$5\,s clip around a keyframe of a candidate \pva event} contains a \pva event (\cref{sec:task_def}); the output is a binary label, optionally with a short description of the action and its target.
\textbf{\taskloc: \pva target localization.} For a clip that contains a \pva event, predict the foveal-target ROI $\tgtreg$ and its center $\tgtpt$ on the keyframe.
\textbf{\taskeeg: EEG-based \pva classification.} Classify \pva events and non-\pva control segments from EEG epochs $\eeg$ cut at the keyframe (\cref{fig:eeg_pipeline}).}

\subsection{Metrics and Splits}
\label{sec:metrics}
\label{sec:splits}
\taskdet is scored with accuracy and with F1 and recall for the \pva class.
\taskloc is scored on clips that contain a \pva event, \todo{with the distance $d$ between the predicted and annotated target points, in \% of the image width, and with the percentage of correct keypoints (PCK): the share of targets whose predicted point lies within 5\% or 10\% of the image width of the annotated one, where a missing point counts as a miss (\supp{supp:metrics}); $d$ is the median over predicted points, and 1\% of the image width is about 14\,px}.
\taskeeg is scored with \todo{accuracy, macro-F1, and per-class recall under leave-one-subject-out cross-validation}.

\todo{The split is by recording: the test split holds 1,009 keyframes from 21 recordings, 404 from 3 office, 190 from 3 EE bench, and 93 from 1 wet-lab recording and 322 from 14 AEA recordings, and no keyframe of these recordings is used for fine-tuning or as a few-shot example. Other recordings of the same participants, and of the same AEA sequences, can appear in the training split.}

\begin{table}[t]
  \centering
  \footnotesize
  \setlength{\tabcolsep}{2.5pt}
  \begin{tabular}{@{}l ccc ccc@{}}
    \toprule
    & \multicolumn{3}{c}{\taskdet (\%)} & \multicolumn{3}{c}{\taskloc} \\
    \cmidrule(lr){2-4}\cmidrule(l){5-7}
    Model & Acc.$\uparrow$ & F1$\uparrow$ & Rec.$\uparrow$ & P@5$\uparrow$ & P@10$\uparrow$ & $d$\,(\%)$\downarrow$ \\
    \midrule
    Baseline: all \pva / center & 58.3 & 73.6 & 100 & 7.6 & 37.3 & 12.9 \\
    \midrule
    \multicolumn{7}{@{}l}{\textit{Open-source VLMs, zero-shot}} \\
    \todo{Qwen3.5-2B$^\dagger$~\cite{qwen2026qwen35}}      & \todo{45.0} & \todo{10.6} & \todo{5.6} & \todo{9.0} & \todo{30.6} & \todo{12.5} \\
    Qwen3.5-4B~\cite{qwen2026qwen35}      & 83.7 & 85.5 & 82.3 & 6.1 & 47.8 & 8.5 \\
    Qwen3-VL-8B$^\dagger$~\cite{bai2025qwen3vl}    & 67.2 & 64.5 & 51.2 & 25.7 & 63.3 & \todo{7.8} \\
    Qwen3.5-9B$^\dagger$~\cite{qwen2026qwen35}     & 43.3 & 5.6 & 2.9 & 10.8 & 34.7 & 12.8 \\
    MiniCPM-V-4.5$^\dagger$~\cite{yu2025minicpmv45}  & 62.1 & 61.0 & 50.9 & 6.1 & 16.6 & 18.8 \\
    InternVL3.5-8B$^\dagger$~\cite{wang2025internvl35} & 66.9 & 71.4 & 70.7 & 6.4 & 27.1 & 15.7 \\
    \todo{Molmo2-8B$^\dagger$~\cite{clark2026molmo2}} & \todo{41.7} & \todo{0.0} & \todo{0.0} & \todo{6.4} & \todo{30.3} & \todo{10.3} \\
    \todo{LLaVA-OV-1.5-8B$^\dagger$~\cite{an2025llavaov15}} & \todo{62.2} & \todo{66.0} & \todo{62.9} & \todo{0.6} & \todo{3.2} & \todo{28.4} \\
    \midrule
    \multicolumn{7}{@{}l}{\textit{Open-source VLMs, 4-shot}} \\
    Qwen3.5-2B~\cite{qwen2026qwen35}      & 68.3 & 69.5 & 61.9 & \todo{9.0} & \todo{48.1} & \todo{7.4} \\
    Qwen3.5-4B~\cite{qwen2026qwen35}      & \todo{79.8} & \todo{84.8} & \textbf{97.1} & 11.7 & 41.4 & 9.2 \\
    Qwen3-VL-8B~\cite{bai2025qwen3vl}     & 67.6 & 75.9 & 87.8 & 9.6 & 53.1 & 7.3 \\
    Qwen3.5-9B~\cite{qwen2026qwen35}      & 87.5 & 89.4 & 90.3 & 9.3 & 53.9 & 7.1 \\
    MiniCPM-V-4.5~\cite{yu2025minicpmv45}   & 59.9 & 70.5 & 82.1 & -- & -- & -- \\
    InternVL3.5-8B~\cite{wang2025internvl35}  & 65.7 & 75.4 & 90.0 & -- & -- & -- \\
    \midrule
    \multicolumn{7}{@{}l}{\textit{\todo{Closed-source} VLMs, zero-shot}} \\
    Qwen3.8-Max~\cite{qwen2026qwen38max}       & \textbf{89.6} & \todo{\textbf{91.3}} & \todo{93.4} & \todo{61.8} & \todo{\textbf{92.7}} & \todo{3.8} \\
    Claude Sonnet 5.5~\cite{anthropic2026sonnet55} & 78.2 & \todo{80.5} & \todo{77.2} & \todo{6.4} & \todo{40.5} & \todo{9.2} \\
    \midrule
    \multicolumn{7}{@{}l}{\textit{Fine-tuned on \ours with LoRA}~\cite{hu2022lora}} \\
    \oursrow \todo{Qwen3.5-2B~\cite{qwen2026qwen35} + LoRA}  & \todo{84.6} & \todo{87.5} & \todo{92.3} & \todo{11.7} & \todo{17.2} & \todo{4.4} \\
    \oursrow Qwen3.5-4B~\cite{qwen2026qwen35} + LoRA  & \todo{88.9} & \todo{90.4} & \todo{90.0} & \todo{48.1} & \todo{65.0} & \todo{3.2} \\
    \oursrow \todo{Qwen3.5-4B~\cite{qwen2026qwen35} + LoRA$^\ddagger$} & \todo{89.5} & \todo{91.1} & \todo{92.5} & -- & -- & -- \\
    \oursrow Qwen3-VL-8B~\cite{bai2025qwen3vl} + LoRA & 87.2 & 88.5 & 84.0 & \textbf{71.4} & 72.3 & \textbf{1.0} \\
    \bottomrule
  \end{tabular}
  \caption{\todo{\textbf{\taskdet and \taskloc results} on the 1,009 test keyframes (343 with a target ROI for \taskloc). Baseline: every keyframe \pva, target at the image center. P@5, P@10: share of targets predicted within 5\% or 10\% of the image width; $d$: median error in \% of the image width. $^\dagger$Second version of the evaluation code. \todo{$^\ddagger$Trained for \taskdet only.} --: \taskdet only. LLaVA-OV: LLaVA-OneVision. Per scene: \supp{supp:task1_results}.}}
  \label{tab:main_results}
\end{table}

\subsection{\todo{Experimental Setup}}
\label{sec:baselines}
\todo{In the \emph{4-shot} setting, the prompt adds two \pva and two non-\pva keyframes from training recordings of the same scene. Closed-source models are listed separately in \cref{tab:main_results}, as they may share data or training with the model that helped with labeling (\cref{sec:annotation}).
Each model sees only the RGB frames sampled from a $\pm$5\,s clip around the keyframe, compressed by frame similarity (\supp{supp:sampling}), and a prompt that defines \pva events, and answers in a fixed JSON format (\pva decision, target box, and C1--C8 judgments).
All results are on the 1,009 test keyframes of \cref{sec:splits}, 588 of them \pva.
Seven zero-shot open models ($^\dagger$) were run with a second version of the evaluation code, which asks each task separately (\supp{supp:task1_results}).}

\subsection{Zero-Shot and Few-Shot Results}
\label{sec:main_results}
\todo{\emph{Deciding when precise vision is needed is hard} (\cref{tab:main_results}).
Labeling every keyframe \pva already gives an F1 of 73.6\%, since 58\% of the test keyframes are \pva.
Zero-shot, only Qwen3.5-4B among the open models clearly beats this (F1 85.5\%); the others reach F1 0--71.4\%, and Qwen3.5-2B, Qwen3.5-9B, and Molmo2-8B reject almost every keyframe.
The closed-source Qwen3.8-Max is best (accuracy 89.6\%, F1 91.3\%), ahead of Claude Sonnet 5.5 (78.2\%, F1 80.5\%).
Four examples mainly lift the models that rejected almost every keyframe, most of all Qwen3.5-9B (F1 from 5.6\% to 89.4\%), but push most others toward labeling nearly every keyframe \pva (recall 82--97\%), which hurts most on AEA, where only 19\% of keyframes are \pva.
\emph{Locating the target is harder still}: zero-shot, at most 26\% of an open model's points lie within 5\% of the image width of the target, and for five of eight open models the median error (12.5--28.4\%) is \todo{not clearly better} than the image center (12.9\%); only Qwen3.8-Max does well (61.8\% within 5\%, median 3.8\%).
Per-scene results and the gym recordings, \todo{on which every tested model, fine-tuned Qwen3-VL-8B included, misjudges many steps}, are in \supp{supp:task1_results} and \supp{supp:gym_test}.}

\subsection{Fine-Tuning}
\label{sec:posttrain}
\todo{We fine-tune Qwen3.5-2B, Qwen3.5-4B, and Qwen3-VL-8B on the training split with LoRA, learning the C1--C8 judgments, the \pva label, and the target box together.
\taskdet accuracy rises from 45.0\% to 84.6\% (Qwen3.5-2B), from 83.7\% to 88.9\% (Qwen3.5-4B; F1 90.4\%), and from 67.2\% to 87.2\% (Qwen3-VL-8B), close to Qwen3.8-Max, \todo{and a \taskdet-only Qwen3.5-4B run reaches 89.5\%.}
\taskloc gains most: Qwen3-VL-8B places 71.4\% of targets within 5\% of the image width (25.7\% before; 61.8\% for Qwen3.8-Max), with a median error of 1.0\% (about 1.3$^\circ$), close to what implicit calibration needs (\cref{sec:app_calib}); most remaining misses are keyframes it judges non-\pva and gives no box for.
Results per scene, the LoRA models' \taskloc behavior, and compute are detailed in \supp{supp:task1_results}.}

\section{\todo{\ours Applications}}
\label{sec:applications}
\new{

\subsection{Implicit Eye-Tracking Calibration}
\label{sec:app_calib}
Head-worn eye trackers drift as the glasses slip~\cite{niehorster2020slippage,liu2026drift}, and explicit calibration interrupts the wearer, so prior work recalibrates from moments with an inferable gaze target, such as smooth pursuit or salient regions~\cite{pfeuffer2013pursuit,sugano2013appearance}.
In a \pva event the wearer must look directly at the foveal target, so its coordinate $\tgtpt$ serves as a pseudo-calibration target for the gaze measured during the event.
\todo{Unlike explicit calibration, this never interrupts the wearer, and because \pva events recur during everyday activity, the correction runs continuously and adapts whenever the glasses frame slips, \eg due to motion.}
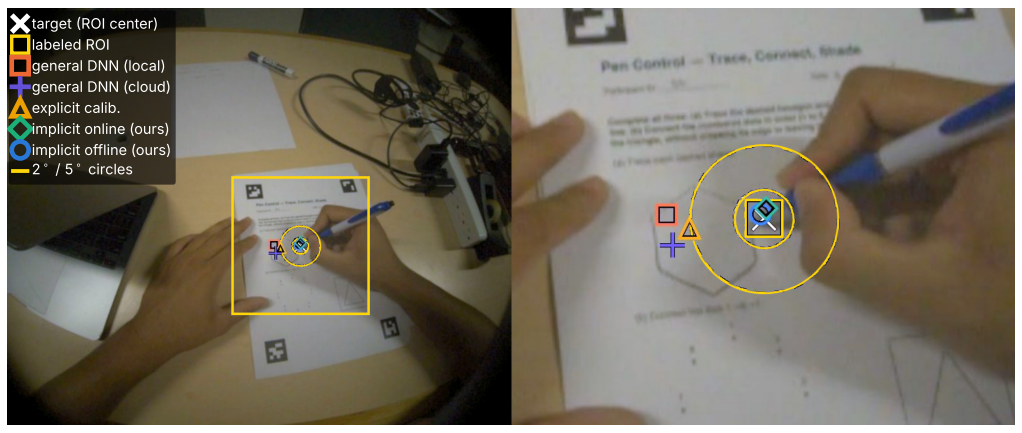
\begin{figure}[t]
  \centering
  {\footnotesize (a) Comparison of eye-tracking calibration methods}\\[1pt]
  \resizebox{0.8\linewidth}{!}{\begin{tikzpicture}[x=1pt,y=1pt,font=\fontsize{8}{9}\selectfont]
    \def\sx{0.739}\def\sy{0.62}
    \node[anchor=south west,inner sep=0] at (0,0) {\includegraphics[width=198.0pt,height=83.1pt]{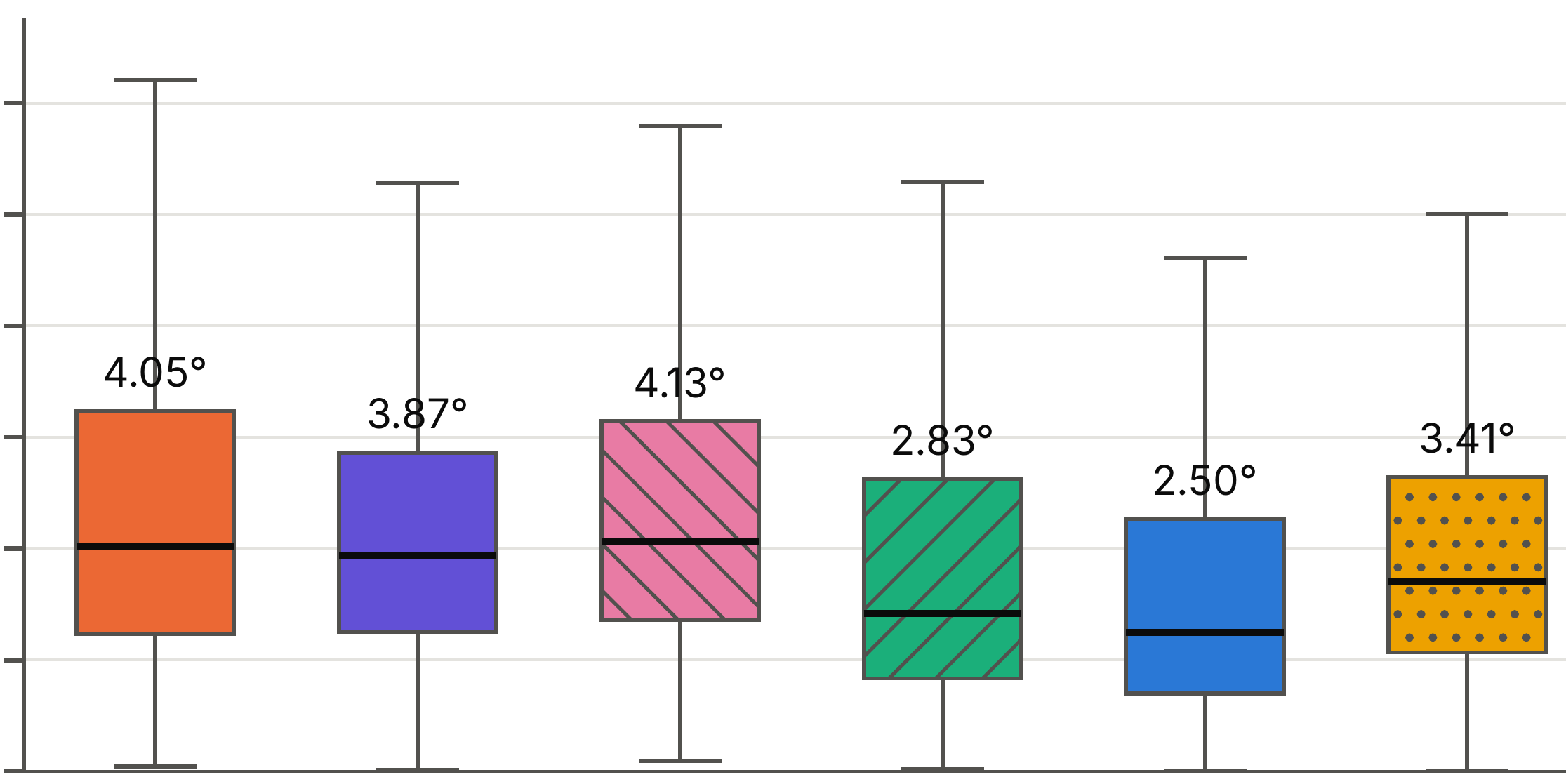}};
    \foreach \v in {0,2,4,6,8,10,12} \node[anchor=east,inner sep=1.5pt] at (0.5*\sx,{(2.25+\v*9.52)*\sy}) {\v};
    \node[rotate=90,anchor=south,align=center] at (-11,{(2.25+6*9.52)*\sy}) {gaze angular error\\to the \pva target ($^\circ$)};
    \foreach \c/\t in {247.6/{general\\DNN\\(local)},292.4/{general\\DNN\\(cloud)},337.4/{\textbf{implicit,}\\\textbf{before own}\\\textbf{events}},382.1/{\textbf{implicit}\\\textbf{online}},427.1/{\textbf{implicit}\\\textbf{offline}},471.9/{explicit\\calib.}}
      \node[anchor=north,align=center,inner sep=1pt,font=\fontsize{7.6}{8.2}\selectfont] at ({(\c-221)*\sx},-1) {\t};
  \end{tikzpicture}}\\[3pt]
  {\footnotesize (b) A sample keyframe: the user is tracing the hexagon; the correct target is at the pen tip}\\[1pt]
  \includegraphics[width=0.8\linewidth]{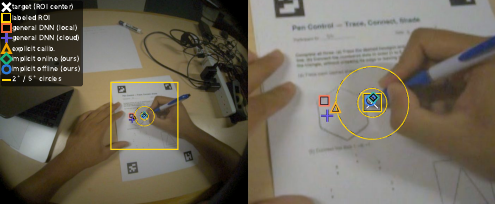}
  \caption{\todo{\textbf{Implicit calibration from \pva events.} (a)~Gaze error on all keyframes of the recordings with every method (median labeled). General DNN: Meta's pre-trained general gaze-prediction DNN without calibration to the wearer~\cite{projectariaeyetracking,projectariaeyetrackingdocs}, run locally or in Meta's cloud~\cite{projectariaeyegazeformat}. (b)~Keyframe and zoom; a perfect estimate sits on the $\times$.}}
  \label{fig:calibration}
\end{figure}

Each validated event pairs the measured gaze $(x,y)$ with the target center $\tgtpt=(u,v)$, and the required horizontal correction $\Delta x = u - x$ is modeled as
\begin{equation}
  \Delta x = A^{x}x + B^{x}y + C^{x} + N^{x}(x,y),
  \label{eq:calib}
\end{equation}
and likewise $\Delta y = v - y$ with coefficients $A^{y}, B^{y}, C^{y}$ and term $N^{y}$.
Here $(x,y)$ is the uncalibrated gaze direction in angular coordinates; the six user-specific coefficients form an affine correction for offset, scale, and cross-axis error, shrunk toward zero when few pairs exist, and $N^{x}, N^{y}$ are population-level terms (an affine map plus 25 Gaussian basis functions) fitted on other recordings~\cite{zhang2026gazeagent}.
\todo{In use (\emph{online}), the wearer's coefficients are first estimated after four events and then updated after every three more. On the 3,452 keyframes of our recordings labeled \pva with a target ROI (2,924 where explicit calibration can be compared fairly; \supp{supp:calibration}), with each recording replayed in time order, implicit calibration lowers the median error from $4.05^\circ$ with the pre-trained general gaze-prediction DNN to $2.83^\circ$ online and $2.50^\circ$ offline, below the $3.41^\circ$ of explicit calibration (\cref{fig:calibration}; \supp{supp:calibration}).}
Since Stage~1 needs no calibrated gaze (\cref{sec:candidates}), \taskdet and \taskloc measure exactly the two steps such a system performs.
}
\definecolor{eegIn}{HTML}{E8EEF7}   %
\definecolor{eegProc}{HTML}{EEF5EA} %
\definecolor{eegOut}{HTML}{FBF0E4}  %
\definecolor{eegLine}{HTML}{3F4A5A}
\definecolor{eegAcc}{HTML}{C0392B}

\begin{figure}[t]
\centering
\resizebox{\linewidth}{!}{%
\begin{tikzpicture}[
  font=\scriptsize,
  >={Stealth[length=3.5pt, width=3pt]},
  box/.style={draw=eegLine, rounded corners=2pt, line width=0.45pt, align=center,
              inner sep=1pt, minimum height=11.5mm, text width=18mm, anchor=center},
  arr/.style={->, draw=eegLine, line width=0.55pt},
  note/.style={font=\tiny\itshape, text=eegAcc, align=center, inner sep=1pt},
]
\def\dx{2.08}\def\yA{0}\def\yB{-1.55}
\node[box, fill=eegIn]   (in)   at (0*\dx,\yA) {\textbf{EEG input}\\ AFz, Fp2, 500\,Hz\\ gaps, drops\\ $\to$ segments};
\node[box, fill=eegProc] (art)  at (1*\dx,\yA) {\textbf{Artifact mask}\\ NaN, flat $\ge$\,2\,s\\ near rail\\ jump $\ge$\,500\,\textmu V};
\node[box, fill=eegProc] (filt) at (2*\dx,\yA) {\textbf{Filter}\\ Butterworth\\ 0.5--45\,Hz\\ 60\,Hz notch};
\node[box, fill=eegProc] (qc)   at (3*\dx,\yA) {\textbf{Quality control}\\ p--p $>$\,500\,\textmu V\\ slope $>$\,50\,mV/s\\ $\to$ update mask};
\node[box, fill=eegProc] (ref)  at (4*\dx,\yA) {\textbf{Refilter}\\ raw EEG with\\ updated mask};
\node[box, fill=eegProc] (imu)  at (4*\dx,\yB) {\textbf{IMU correction}\\ ridge, $\lambda$\,=\,100\\ acc.\ + lags\\ $\to$ subtract};
\node[box, fill=eegIn]   (ali)  at (3*\dx,\yB) {\textbf{Align}\\ IMU cross-corr.\\ with Aria};
\node[box, fill=eegProc] (ep)   at (2*\dx,\yB) {\textbf{Epochs}\\ \textminus200 to 800\,ms\\ at keyframe\\ \pva vs.\ control};
\path (in.west) ++(0,0) coordinate (L);
\node[box, fill=eegOut, minimum height=5mm, text width=33mm, anchor=west] (cls) at (L |- 0,\yB+0.31) {\textbf{(1) \taskeeg} classification};
\node[box, fill=eegOut, minimum height=5mm, text width=33mm, anchor=west] (erp) at (L |- 0,\yB-0.31) {\textbf{(2) ERP\,/\,PSD} analysis};
\foreach \a/\b in {in/art, art/filt, filt/qc, qc/ref} \draw[arr] (\a.east) -- (\b.west);
\draw[arr] (ref.south) -- (imu.north);
\foreach \a/\b in {imu/ali, ali/ep} \draw[arr] (\a.west) -- (\b.east);
\coordinate (fork) at ($(ep.west)!0.5!(ep.west -| cls.east)$);
\draw[draw=eegLine, line width=0.55pt] (ep.west) -- (fork); \fill[eegLine] (fork) circle (0.9pt);
\draw[arr] (fork) |- (cls.east); \draw[arr] (fork) |- (erp.east);
\end{tikzpicture}}\\[0pt]
{\footnotesize (a) Preprocessing and epoching}\\[2pt]
\includegraphics[width=\linewidth]{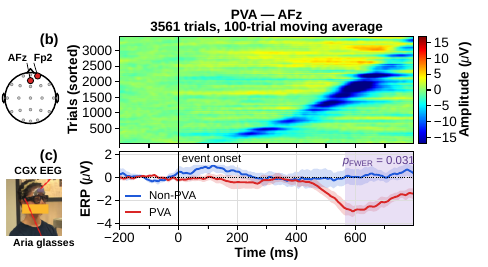}
\caption{\new{\textbf{EEG pipeline and the \pva response.} (a)~Preprocessing and epoching at \pva keyframes and control segments (labels defined without EEG; parameters in \supp{supp:eeg_preproc}). (b)~All \eegNtrials \pva epochs at AFz, sorted by peak latency; 0\,ms is the event onset (keyframe). (c)~Grand-average ERPs over \eegNsubj participants ($\pm$SEM); shaded: significant cluster (\eegClusterAFz, $p_\mathrm{FWER}=\eegClusterP$). Insets: AFz and Fp2 in the 10--20 system, and the worn CGX EEG patch and Aria glasses. Fp2 and control epochs: \supp{supp:eeg_erp}.}}
\label{fig:eeg_pipeline}\label{fig:eeg_erp}
\end{figure}

\subsection{EEG-Based Detection of Precise Attention}
\label{sec:eeg_results}
A passive brain--computer interface~\cite{zander2011passive} that decodes \pva moments \todo{could let always-on glasses keep the camera and VLM idle until the brain signals that precise vision is needed, saving power and limiting recording; \taskeeg evaluates such a decoder.}
Epochs of $-200$ to $+800$\,ms are cut at each keyframe and, as negatives, at non-\pva control segments at least 2\,s from any \pva event (\eegNtrials per class, \eegNsubj participants; \cref{fig:eeg_pipeline}a). \todo{Because participants move freely, we regress the headset IMU out of the EEG to remove motion artifacts, lowering the EEG--motion correlation by 60--64\% (\supp{supp:eeg_imu}).}
At AFz, \pva events evoke a late negativity absent in controls (cluster \eegClusterAFz, $p_\mathrm{FWER}=\eegClusterP$; \cref{fig:eeg_erp}b,c); Fp2, above the eye, shows no significant cluster.
\todo{On held-out participants, \todo{EEGNet~\cite{lawhern2018eegnet} reaches \eegnetAcc\% accuracy (macro-F1 \eegnetFone\%) and a linear SVM \svmAcc\% (macro-F1 \svmFone\%).} Per-class recall and confusion matrices are in \supptab{tab:eeg_cls} and \suppfig{fig:eeg_confusion}.}

\section{Discussion and Conclusion}
\label{sec:conclusion}
\todo{In this work, we introduced \ours, to our knowledge the first dataset and benchmark that marks when and where everyday actions require precise visual attention, with synchronized egocentric video, IMU, gaze, and EEG from 220 recordings; it lets AI glasses learn when and where the wearer must look.
Without task-specific training, most open VLMs do no better than labeling every clip \pva, whereas fine-tuning on \ours raises accuracy to \todo{85--90\%} and cuts the best model's median target error to 1.0\% of the image width.
The labeled events also calibrate eye tracking without interrupting the wearer. \todo{Beyond \pva detection, \taskeeg points toward cognitive monitoring, such as telling active processing from mind wandering during a fixation~\cite{smallwood2008going,reichle2010eye}.}}

\todo{Precise attention is hard to judge, even for humans: five AEA annotators watching the same video agree only fairly (Fleiss $\kappa=0.38$), for two reasons (\supp{supp:aea_consistency}).
First, everyday \pva events are less distinct than scripted ones: they are shorter and involve mostly large targets, so many are borderline.
Second, deciding from video whether someone needed to look closely is subjective; people are poor judges even of their own eye movements~\cite{clarke2017people,kok2017even}, and in our debriefs some participants said they had not looked at a scripted \pva target that their recorded gaze shows they fixated.
A system should therefore detect precise attention from sensors such as gaze and EEG, not from self-reports or human impressions; for this reason the scripts, not human judgment, define our ground truth, and we read the AEA votes as graded rather than binary.
\supp{supp:insights} gives more insights into how people behave during precise attention.
\todo{Looking ahead, a processed fixation and a mind-wandering glance look the same to gaze and head sensors, so the synchronized EEG of \ours can test whether brain activity separates them, with rejected Stage-1 candidate \pva events as fixation-matched negatives.}
Extending the recordings to more participants, age groups, and fast activities such as ball sports \todo{will further test generalization.} \todo{More broadly, physical AI faces the same question: robots that manipulate objects could learn from \ours when to slow down and where to look closely~\cite{kim2021gaze,kareer2025egomimic}.}
\todo{\supp{supp:ethics} covers data privacy protection.}}

\label{paper:textend}

\section*{LLM Usage Statement}
\todo{We used large language and vision--language models in three ways.
(1)~\emph{Labeling assistance.} Claude Opus~5.5 (Anthropic) and GPT-5.5 (OpenAI) assisted in labeling our scripted recordings: they wrote reference descriptions of the scripted \pva events, matched each keyframe of a candidate \pva event to a scripted \pva event, judged C1--C8, and proposed target boxes, and a human checked every label as the final judge (\cref{sec:annotation}; \supp{supp:labeling}). The AEA labels come from human annotators only.
(2)~\emph{Analysis.} Claude Opus~5.5 scored C1--C8 for a random half of the candidate \pva events to test which criteria predict the human AEA labels (\cref{sec:stats}; \supp{supp:criteria_scoring}), and GPT-5.5 list prices were used to estimate the VLM cost in \cref{fig:vlm_cost}. The VLMs in \cref{tab:main_results} are the subjects of the benchmark, not tools.
(3)~\emph{Writing and code.} Claude Opus~5.5 (Anthropic) assisted in editing and revising the manuscript text, checking citations and numbers against the results files, and writing analysis and plotting scripts. All scientific content, experimental design, and final text were decided and verified by the authors, who take full responsibility for the paper.}

\nocite{agarwal2025cosmos,lawhern2018eegnet,zheng2024llamafactory,%
  lugaresi2019mediapipe,%
  aquino2025brain2model,%
  bajcsy2018revisiting,%
  benchetrit2024brain,%
  bruce2024genie,%
  caucheteux2023evidence,%
  donoso2026human,%
  fong2018using,%
  foxe2011alpha,%
  gebru2021datasheets,%
  gifford2022large,%
  girdhar2021avt,%
  hassabis2017neuroscience,%
  hojjati2025eegvjepa,%
  jiang2024labram,%
  kriegeskorte2008rsa,%
  liu2024eeg2video,%
  mnih2014recurrent,%
  moon2023imu2clip,%
  schrimpf2020integrative,%
  song2024decoding,%
  yamins2014performance,%
  yang2024unisim,%
  zhang2022actionformer}
{
    \small
    \bibliographystyle{ieeenat_fullname}
    \bibliography{main}

\begin{thebibliography}{126}
\providecommand{\natexlab}[1]{#1}
\providecommand{\url}[1]{\texttt{#1}}
\expandafter\ifx\csname urlstyle\endcsname\relax
  \providecommand{\doi}[1]{doi: #1}\else
  \providecommand{\doi}{doi: \begingroup \urlstyle{rm}\Url}\fi

\bibitem[An et~al.(2025)An, Xie, Yang, Zhang, Zhao, Cheng,
  et~al.]{an2025llavaov15}
Xiang An, Yin Xie, Kaicheng Yang, Wenkang Zhang, Xiuwei Zhao, Zheng Cheng,
  et~al.
\newblock {LLaVA-OneVision-1.5}: Fully open framework for democratized
  multimodal training.
\newblock \emph{arXiv preprint arXiv:2509.23661}, 2025.

\bibitem[Andersson et~al.(2017)Andersson, Larsson, Holmqvist, Stridh, and
  Nystr{\"o}m]{andersson2017one}
Richard Andersson, Linn{\'e}a Larsson, Kenneth Holmqvist, Martin Stridh, and
  Marcus Nystr{\"o}m.
\newblock One algorithm to rule them all? {A}n evaluation and discussion of ten
  eye movement event-detection algorithms.
\newblock \emph{Behavior Research Methods}, 49\penalty0 (2):\penalty0 616--637,
  2017.

\bibitem[{Anthropic}(2026)]{anthropic2026sonnet55}
{Anthropic}.
\newblock System card: {Claude Sonnet 5.5}.
\newblock \url{https://www.anthropic.com/system-cards}, 2026.

\bibitem[Aquino et~al.(2025)Aquino, Mathura, Hayden, Liu, Watrous, Sajda, Azab,
  Bartoli, Sheth, and Rungratsameetaweemana]{aquino2025brain2model}
Tomas~Gallo Aquino, Raissa Mathura, Benjamin~Y. Hayden, Victoria Liu, Andrew~J.
  Watrous, Paul Sajda, Habiba Azab, Eleonora Bartoli, Sameer~A. Sheth, and
  Nuttida Rungratsameetaweemana.
\newblock {Brain2Model} transfer: Training sensory and decision models with
  human neural activity as a teacher.
\newblock \emph{arXiv preprint arXiv:2506.20834}, 2025.

\bibitem[Assran et~al.(2025)Assran, Bardes, Fan, Garrido, Howes, Komeili,
  et~al.]{assran2025vjepa2}
Mido Assran, Adrien Bardes, David Fan, Quentin Garrido, Russell Howes, Mojtaba
  Komeili, et~al.
\newblock {V-JEPA 2}: Self-supervised video models enable understanding,
  prediction and planning.
\newblock \emph{arXiv preprint arXiv:2506.09985}, 2025.

\bibitem[Bai et~al.(2025{\natexlab{a}})Bai, Cai, Chen, Chen, Chen, Cheng, Deng,
  Ding, et~al.]{bai2025qwen3vl}
Shuai Bai, Yuxuan Cai, Ruizhe Chen, Keqin Chen, Xionghui Chen, Zesen Cheng,
  Lianghao Deng, Wei Ding, et~al.
\newblock {Qwen3-VL} technical report.
\newblock \emph{arXiv preprint arXiv:2511.21631}, 2025{\natexlab{a}}.

\bibitem[Bai et~al.(2025{\natexlab{b}})Bai, Tran, Bar, LeCun, Darrell, and
  Malik]{bai2025peva}
Yutong Bai, Danny Tran, Amir Bar, Yann LeCun, Trevor Darrell, and Jitendra
  Malik.
\newblock Whole-body conditioned egocentric video prediction.
\newblock In \emph{Advances in Neural Information Processing Systems
  (NeurIPS)}, 2025{\natexlab{b}}.

\bibitem[Bajcsy(1988)]{bajcsy1988active}
Ruzena Bajcsy.
\newblock Active perception.
\newblock \emph{Proceedings of the IEEE}, 76\penalty0 (8):\penalty0 966--1005,
  1988.

\bibitem[Bajcsy et~al.(2018)Bajcsy, Aloimonos, and
  Tsotsos]{bajcsy2018revisiting}
Ruzena Bajcsy, Yiannis Aloimonos, and John~K. Tsotsos.
\newblock Revisiting active perception.
\newblock \emph{Autonomous Robots}, 42\penalty0 (2):\penalty0 177--196, 2018.

\bibitem[Bar et~al.(2025)Bar, Zhou, Tran, Darrell, and
  LeCun]{bar2025navigation}
Amir Bar, Gaoyue Zhou, Danny Tran, Trevor Darrell, and Yann LeCun.
\newblock Navigation world models.
\newblock In \emph{Proceedings of the IEEE/CVF Conference on Computer Vision
  and Pattern Recognition (CVPR)}, pages 15791--15801, 2025.

\bibitem[Bardes et~al.(2024)Bardes, Garrido, Ponce, Chen, Rabbat, LeCun,
  Assran, and Ballas]{bardes2024vjepa}
Adrien Bardes, Quentin Garrido, Jean Ponce, Xinlei Chen, Michael Rabbat, Yann
  LeCun, Mido Assran, and Nicolas Ballas.
\newblock Revisiting feature prediction for learning visual representations
  from video.
\newblock \emph{Transactions on Machine Learning Research (TMLR)}, 2024.

\bibitem[Benchetrit et~al.(2024)Benchetrit, Banville, and
  King]{benchetrit2024brain}
Yohann Benchetrit, Hubert Banville, and Jean-R{\'e}mi King.
\newblock Brain decoding: Toward real-time reconstruction of visual perception.
\newblock In \emph{International Conference on Learning Representations
  (ICLR)}, 2024.

\bibitem[Bruce et~al.(2024)Bruce, Dennis, Edwards, Parker-Holder, Shi, Hughes,
  et~al.]{bruce2024genie}
Jake Bruce, Michael~D. Dennis, Ashley Edwards, Jack Parker-Holder, Yuge Shi,
  Edward Hughes, et~al.
\newblock Genie: Generative interactive environments.
\newblock In \emph{Proceedings of the International Conference on Machine
  Learning (ICML)}, pages 4603--4623, 2024.

\bibitem[Bylinskii et~al.(2019)Bylinskii, Judd, Oliva, Torralba, and
  Durand]{bylinskii2019metrics}
Zoya Bylinskii, Tilke Judd, Aude Oliva, Antonio Torralba, and Fr{\'e}do Durand.
\newblock What do different evaluation metrics tell us about saliency models?
\newblock \emph{IEEE Transactions on Pattern Analysis and Machine
  Intelligence}, 41\penalty0 (3):\penalty0 740--757, 2019.

\bibitem[Caucheteux et~al.(2023)Caucheteux, Gramfort, and
  King]{caucheteux2023evidence}
Charlotte Caucheteux, Alexandre Gramfort, and Jean-R{\'e}mi King.
\newblock Evidence of a predictive coding hierarchy in the human brain
  listening to speech.
\newblock \emph{Nature Human Behaviour}, 7\penalty0 (3):\penalty0 430--441,
  2023.

\bibitem[Cavanagh and Frank(2014)]{cavanagh2014frontal}
James~F. Cavanagh and Michael~J. Frank.
\newblock Frontal theta as a mechanism for cognitive control.
\newblock \emph{Trends in Cognitive Sciences}, 18\penalty0 (8):\penalty0
  414--421, 2014.

\bibitem[{CGX}(2026)]{cgxpatch}
{CGX}.
\newblock {CGX Patch}: Wearable {EEG} patch.
\newblock \url{https://cgxsystems.com/patcheeg}, 2026.
\newblock Accessed November 2026.

\bibitem[Chandrasegaran et~al.(2024)Chandrasegaran, Gupta, Hadzic, Kota, He,
  Eyzaguirre, Durante, Li, Wu, and Fei-Fei]{chandrasegaran2024hourvideo}
Keshigeyan Chandrasegaran, Agrim Gupta, Lea~M. Hadzic, Taran Kota, Jimming He,
  Cristobal Eyzaguirre, Zane Durante, Manling Li, Jiajun Wu, and Li Fei-Fei.
\newblock {HourVideo}: 1-hour video-language understanding.
\newblock In \emph{Advances in Neural Information Processing Systems
  (NeurIPS)}, 2024.

\bibitem[Chong et~al.(2020)Chong, Wang, Ruiz, and Rehg]{chong2020detecting}
Eunji Chong, Yongxin Wang, Nataniel Ruiz, and James~M. Rehg.
\newblock Detecting attended visual targets in video.
\newblock In \emph{Proceedings of the IEEE/CVF Conference on Computer Vision
  and Pattern Recognition (CVPR)}, 2020.

\bibitem[Cichy et~al.(2016)Cichy, Khosla, Pantazis, Torralba, and
  Oliva]{cichy2016comparison}
Radoslaw~Martin Cichy, Aditya Khosla, Dimitrios Pantazis, Antonio Torralba, and
  Aude Oliva.
\newblock Comparison of deep neural networks to spatio-temporal cortical
  dynamics of human visual object recognition reveals hierarchical
  correspondence.
\newblock \emph{Scientific Reports}, 6:\penalty0 27755, 2016.

\bibitem[Clark et~al.(2026)Clark, Zhang, Ma, Park, Salehi, Tripathi,
  et~al.]{clark2026molmo2}
Christopher Clark, Jieyu Zhang, Zixian Ma, Jae~Sung Park, Mohammadreza Salehi,
  Rohun Tripathi, et~al.
\newblock {Molmo2}: Open weights and data for vision-language models with video
  understanding and grounding.
\newblock \emph{arXiv preprint arXiv:2601.10611}, 2026.

\bibitem[Clarke et~al.(2017)Clarke, Mahon, Irvine, and Hunt]{clarke2017people}
Alasdair D.~F. Clarke, Aoife Mahon, Alex Irvine, and Amelia~R. Hunt.
\newblock People are unable to recognize or report on their own eye movements.
\newblock \emph{Quarterly Journal of Experimental Psychology}, 70\penalty0
  (11):\penalty0 2251--2270, 2017.

\bibitem[Damen et~al.(2022)Damen, Doughty, Farinella,
  et~al.]{damen2022rescaling}
Dima Damen, Hazel Doughty, Giovanni~Maria Farinella, et~al.
\newblock Rescaling egocentric vision: Collection, pipeline and challenges for
  {EPIC-KITCHENS-100}.
\newblock \emph{International Journal of Computer Vision (IJCV)}, 130:\penalty0
  33--55, 2022.

\bibitem[Dimigen et~al.(2011)Dimigen, Sommer, Hohlfeld, Jacobs, and
  Kliegl]{dimigen2011coregistration}
Olaf Dimigen, Werner Sommer, Annette Hohlfeld, Arthur~M. Jacobs, and Reinhold
  Kliegl.
\newblock Coregistration of eye movements and {EEG} in natural reading:
  Analyses and review.
\newblock \emph{Journal of Experimental Psychology: General}, 140\penalty0
  (4):\penalty0 552--572, 2011.

\bibitem[Donoso(2026)]{donoso2026human}
Ma{\"e}l Donoso.
\newblock Human brain data: A valuable and open-ended resource for artificial
  intelligence.
\newblock \emph{Frontiers in Human Neuroscience}, 20:\penalty0 1808115, 2026.

\bibitem[Drews and Dierkes(2024)]{drews2024strategies}
Michael Drews and Kai Dierkes.
\newblock Strategies for enhancing automatic fixation detection in head-mounted
  eye tracking.
\newblock \emph{Behavior Research Methods}, 56\penalty0 (6):\penalty0
  6276--6298, 2024.

\bibitem[Engel et~al.(2023)Engel, Somasundaram, Goesele,
  et~al.]{engel2023project}
Jakob Engel, Kiran Somasundaram, Michael Goesele, et~al.
\newblock Project {Aria}: A new tool for egocentric multi-modal {AI} research.
\newblock \emph{arXiv preprint arXiv:2308.13561}, 2023.

\bibitem[Fathi et~al.(2012)Fathi, Li, and Rehg]{fathi2012learning}
Alireza Fathi, Yin Li, and James~M. Rehg.
\newblock Learning to recognize daily actions using gaze.
\newblock In \emph{Proceedings of the European Conference on Computer Vision
  (ECCV)}, pages 314--327, 2012.

\bibitem[Fong et~al.(2018)Fong, Scheirer, and Cox]{fong2018using}
Ruth~C. Fong, Walter~J. Scheirer, and David~D. Cox.
\newblock Using human brain activity to guide machine learning.
\newblock \emph{Scientific Reports}, 8:\penalty0 5397, 2018.

\bibitem[Foxe and Snyder(2011)]{foxe2011alpha}
John~J. Foxe and Adam~C. Snyder.
\newblock The role of alpha-band brain oscillations as a sensory suppression
  mechanism during selective attention.
\newblock \emph{Frontiers in Psychology}, 2:\penalty0 154, 2011.

\bibitem[Fu et~al.(2025)Fu, Dai, Luo, Li, Ren, Zhang, Wang, Zhou, Shen, Zhang,
  et~al.]{fu2025videomme}
Chaoyou Fu, Yuhan Dai, Yongdong Luo, Lei Li, Shuhuai Ren, Renrui Zhang, Zihan
  Wang, Chenyu Zhou, Yunhang Shen, Mengdan Zhang, et~al.
\newblock {Video-MME}: The first-ever comprehensive evaluation benchmark of
  multi-modal {LLMs} in video analysis.
\newblock In \emph{CVPR}, 2025.

\bibitem[Gebru et~al.(2021)Gebru, Morgenstern, Vecchione, Vaughan, Wallach,
  Daum{\'e}~III, and Crawford]{gebru2021datasheets}
Timnit Gebru, Jamie Morgenstern, Briana Vecchione, Jennifer~Wortman Vaughan,
  Hanna Wallach, Hal Daum{\'e}~III, and Kate Crawford.
\newblock Datasheets for datasets.
\newblock \emph{Communications of the ACM}, 64\penalty0 (12):\penalty0 86--92,
  2021.

\bibitem[Gifford et~al.(2022)Gifford, Dwivedi, Roig, and
  Cichy]{gifford2022large}
Alessandro~T. Gifford, Kshitij Dwivedi, Gemma Roig, and Radoslaw~M. Cichy.
\newblock A large and rich {EEG} dataset for modeling human visual object
  recognition.
\newblock \emph{NeuroImage}, 264:\penalty0 119754, 2022.

\bibitem[Girdhar and Grauman(2021)]{girdhar2021avt}
Rohit Girdhar and Kristen Grauman.
\newblock Anticipative video transformer.
\newblock In \emph{Proceedings of the IEEE/CVF International Conference on
  Computer Vision (ICCV)}, pages 13505--13515, 2021.

\bibitem[Gramann et~al.(2011)Gramann, Gwin, Ferris, Oie, Jung, Lin, Liao, and
  Makeig]{gramann2011cognition}
Klaus Gramann, Joseph~T. Gwin, Daniel~P. Ferris, Kelvin Oie, Tzyy-Ping Jung,
  Chin-Teng Lin, Lun-De Liao, and Scott Makeig.
\newblock Cognition in action: Imaging brain/body dynamics in mobile humans.
\newblock \emph{Reviews in the Neurosciences}, 22\penalty0 (6):\penalty0
  593--608, 2011.

\bibitem[Grauman et~al.(2022)Grauman, Westbury, Byrne,
  et~al.]{grauman2022ego4d}
Kristen Grauman, Andrew Westbury, Eugene Byrne, et~al.
\newblock {Ego4D}: Around the world in 3,000 hours of egocentric video.
\newblock In \emph{Proceedings of the IEEE/CVF Conference on Computer Vision
  and Pattern Recognition (CVPR)}, pages 18995--19012, 2022.

\bibitem[Grauman et~al.(2024)Grauman, Westbury, Torresani,
  et~al.]{grauman2024egoexo4d}
Kristen Grauman, Andrew Westbury, Lorenzo Torresani, et~al.
\newblock {Ego-Exo4D}: Understanding skilled human activity from first- and
  third-person perspectives.
\newblock In \emph{Proceedings of the IEEE/CVF Conference on Computer Vision
  and Pattern Recognition (CVPR)}, pages 19383--19400, 2024.

\bibitem[Gupta et~al.(2019)Gupta, Doll{\'a}r, and Girshick]{gupta2019lvis}
Agrim Gupta, Piotr Doll{\'a}r, and Ross Girshick.
\newblock {LVIS}: A dataset for large vocabulary instance segmentation.
\newblock In \emph{CVPR}, 2019.

\bibitem[Ha and Schmidhuber(2018)]{ha2018world}
David Ha and J{\"u}rgen Schmidhuber.
\newblock Recurrent world models facilitate policy evolution.
\newblock In \emph{Advances in Neural Information Processing Systems
  (NeurIPS)}, pages 2450--2462, 2018.

\bibitem[Hafner et~al.(2025)Hafner, Pasukonis, Ba, and
  Lillicrap]{hafner2025dreamerv3}
Danijar Hafner, Jurgis Pasukonis, Jimmy Ba, and Timothy Lillicrap.
\newblock Mastering diverse control tasks through world models.
\newblock \emph{Nature}, 640:\penalty0 647--653, 2025.

\bibitem[Hassabis et~al.(2017)Hassabis, Kumaran, Summerfield, and
  Botvinick]{hassabis2017neuroscience}
Demis Hassabis, Dharshan Kumaran, Christopher Summerfield, and Matthew
  Botvinick.
\newblock Neuroscience-inspired artificial intelligence.
\newblock \emph{Neuron}, 95\penalty0 (2):\penalty0 245--258, 2017.

\bibitem[Hayhoe and Ballard(2005)]{hayhoe2005eye}
Mary Hayhoe and Dana Ballard.
\newblock Eye movements in natural behavior.
\newblock \emph{Trends in Cognitive Sciences}, 9\penalty0 (4):\penalty0
  188--194, 2005.

\bibitem[Henderson(2003)]{henderson2003human}
John~M. Henderson.
\newblock Human gaze control during real-world scene perception.
\newblock \emph{Trends in Cognitive Sciences}, 7\penalty0 (11):\penalty0
  498--504, 2003.

\bibitem[Henderson(2017)]{henderson2017gaze}
John~M. Henderson.
\newblock Gaze control as prediction.
\newblock \emph{Trends in Cognitive Sciences}, 21\penalty0 (1):\penalty0
  15--23, 2017.

\bibitem[Hessels et~al.(2018)Hessels, Niehorster, Nystr{\"o}m, Andersson, and
  Hooge]{hessels2018eye}
Roy~S. Hessels, Diederick~C. Niehorster, Marcus Nystr{\"o}m, Richard Andersson,
  and Ignace T.~C. Hooge.
\newblock Is the eye-movement field confused about fixations and saccades? {A}
  survey among 124 researchers.
\newblock \emph{Royal Society Open Science}, 5\penalty0 (8):\penalty0 180502,
  2018.

\bibitem[Hojjati et~al.(2025)Hojjati, Li, Hameed, Yazidi, Lind, and
  Khadka]{hojjati2025eegvjepa}
Amirabbas Hojjati, Lu Li, Ibrahim Hameed, Anis Yazidi, Pedro~G. Lind, and
  Rabindra Khadka.
\newblock From video to {EEG}: Adapting joint embedding predictive architecture
  to uncover spatiotemporal dynamics in brain signal analysis.
\newblock \emph{arXiv preprint arXiv:2507.03633}, 2025.

\bibitem[Hu et~al.(2022)Hu, Shen, Wallis, Allen-Zhu, Li, Wang, Wang, and
  Chen]{hu2022lora}
Edward~J. Hu, Yelong Shen, Phillip Wallis, Zeyuan Allen-Zhu, Yuanzhi Li, Shean
  Wang, Lu Wang, and Weizhu Chen.
\newblock {LoRA}: Low-rank adaptation of large language models.
\newblock In \emph{International Conference on Learning Representations
  (ICLR)}, 2022.

\bibitem[Huang et~al.(2018)Huang, Cai, Li, and Sato]{huang2018predicting}
Yifei Huang, Minjie Cai, Zhenqiang Li, and Yoichi Sato.
\newblock Predicting gaze in egocentric video by learning task-dependent
  attention transition.
\newblock In \emph{Proceedings of the European Conference on Computer Vision
  (ECCV)}, 2018.

\bibitem[Itti et~al.(1998)Itti, Koch, and Niebur]{itti1998model}
Laurent Itti, Christof Koch, and Ernst Niebur.
\newblock A model of saliency-based visual attention for rapid scene analysis.
\newblock \emph{IEEE Transactions on Pattern Analysis and Machine
  Intelligence}, 20\penalty0 (11):\penalty0 1254--1259, 1998.

\bibitem[Jammot et~al.(2025)Jammot, Braun, Streli, Wampfler, and
  Holz]{jammot2025egoemotion}
Matthias Jammot, Bj{\"o}rn Braun, Paul Streli, Rafael Wampfler, and Christian
  Holz.
\newblock {egoEMOTION}: Egocentric vision and physiological signals for emotion
  and personality recognition in real-world tasks.
\newblock In \emph{Advances in Neural Information Processing Systems
  (NeurIPS)}, 2025.

\bibitem[Jia et~al.(2022)Jia, Lei, Zhu, and Huang]{jia2022egotaskqa}
Baoxiong Jia, Ting Lei, Song-Chun Zhu, and Siyuan Huang.
\newblock {EgoTaskQA}: Understanding human tasks in egocentric videos.
\newblock In \emph{NeurIPS Datasets and Benchmarks}, 2022.

\bibitem[Jiang et~al.(2024)Jiang, Zhao, and Lu]{jiang2024labram}
Weibang Jiang, Liming Zhao, and Bao-Liang Lu.
\newblock Large brain model for learning generic representations with
  tremendous {EEG} data in {BCI}.
\newblock In \emph{International Conference on Learning Representations
  (ICLR)}, 2024.

\bibitem[Johansson et~al.(2001)Johansson, Westling, B{\"a}ckstr{\"o}m, and
  Flanagan]{johansson2001eyehand}
Roland~S. Johansson, G{\"o}ran Westling, Anders B{\"a}ckstr{\"o}m, and
  J.~Randall Flanagan.
\newblock Eye--hand coordination in object manipulation.
\newblock \emph{The Journal of Neuroscience}, 21\penalty0 (17):\penalty0
  6917--6932, 2001.

\bibitem[Kareer et~al.(2025)Kareer, Patel, Punamiya, Mathur, Cheng, Wang,
  Hoffman, and Xu]{kareer2025egomimic}
Simar Kareer, Dhruv Patel, Ryan Punamiya, Pranay Mathur, Shuo Cheng, Chen Wang,
  Judy Hoffman, and Danfei Xu.
\newblock {EgoMimic}: Scaling imitation learning via egocentric video.
\newblock In \emph{IEEE International Conference on Robotics and Automation
  (ICRA)}, 2025.

\bibitem[Kastrati et~al.(2021)Kastrati, Plomecka, Pascual, Wolf, Gillioz,
  Wattenhofer, and Langer]{kastrati2021eegeyenet}
Ard Kastrati, Martyna Plomecka, Dami{\'a}n Pascual, Lukas Wolf, Victor Gillioz,
  Roger Wattenhofer, and Nicolas Langer.
\newblock {EEGEyeNet}: A simultaneous electroencephalography and eye-tracking
  dataset and benchmark for eye movement prediction.
\newblock In \emph{Proceedings of the Neural Information Processing Systems
  Track on Datasets and Benchmarks}, 2021.

\bibitem[Kim et~al.(2021)Kim, Ohmura, and Kuniyoshi]{kim2021gaze}
Heecheol Kim, Yoshiyuki Ohmura, and Yasuo Kuniyoshi.
\newblock Gaze-based dual resolution deep imitation learning for high-precision
  dexterous robot manipulation.
\newblock \emph{IEEE Robotics and Automation Letters}, 6\penalty0 (2), 2021.

\bibitem[Kinsman et~al.(2012)Kinsman, Evans, Sweeney, Keane, and
  Pelz]{kinsman2012ego}
Thomas Kinsman, Karen Evans, Glenn Sweeney, Tommy Keane, and Jeff Pelz.
\newblock Ego-motion compensation improves fixation detection in wearable eye
  tracking.
\newblock In \emph{Proceedings of the Symposium on Eye Tracking Research \&
  Applications (ETRA)}, pages 221--224, 2012.

\bibitem[Kok et~al.(2017)Kok, Aizenman, V{\~o}, and Wolfe]{kok2017even}
Ellen~M. Kok, Avi~M. Aizenman, Melissa L.-H. V{\~o}, and Jeremy~M. Wolfe.
\newblock Even if {I} showed you where you looked, remembering where you just
  looked is hard.
\newblock \emph{Journal of Vision}, 17\penalty0 (12):\penalty0 2, 2017.

\bibitem[Kothari et~al.(2020)Kothari, Yang, Kanan, Bailey, Pelz, and
  Diaz]{kothari2020gaze}
Rakshit Kothari, Zhizhuo Yang, Christopher Kanan, Reynold Bailey, Jeff~B. Pelz,
  and Gabriel~J. Diaz.
\newblock Gaze-in-wild: A dataset for studying eye and head coordination in
  everyday activities.
\newblock \emph{Scientific Reports}, 10:\penalty0 2539, 2020.

\bibitem[Kriegeskorte et~al.(2008)Kriegeskorte, Mur, and
  Bandettini]{kriegeskorte2008rsa}
Nikolaus Kriegeskorte, Marieke Mur, and Peter Bandettini.
\newblock Representational similarity analysis -- connecting the branches of
  systems neuroscience.
\newblock \emph{Frontiers in Systems Neuroscience}, 2:\penalty0 4, 2008.

\bibitem[Ladouce et~al.(2017)Ladouce, Donaldson, Dudchenko, and
  Ietswaart]{ladouce2017understanding}
Simon Ladouce, David~I. Donaldson, Paul~A. Dudchenko, and Magdalena Ietswaart.
\newblock Understanding minds in real-world environments: Toward a mobile
  cognition approach.
\newblock \emph{Frontiers in Human Neuroscience}, 10:\penalty0 694, 2017.

\bibitem[Lai et~al.(2022)Lai, Liu, Ryan, and Rehg]{lai2022eye}
Bolin Lai, Miao Liu, Fiona Ryan, and James~M. Rehg.
\newblock In the eye of transformer: Global-local correlation for egocentric
  gaze estimation.
\newblock In \emph{British Machine Vision Conference (BMVC)}, 2022.

\bibitem[Lai et~al.(2024)Lai, Ryan, Jia, Liu, and Rehg]{lai2024listen}
Bolin Lai, Fiona Ryan, Wenqi Jia, Miao Liu, and James~M. Rehg.
\newblock Listen to look into the future: Audio-visual egocentric gaze
  anticipation.
\newblock In \emph{Proceedings of the European Conference on Computer Vision
  (ECCV)}, 2024.

\bibitem[Land et~al.(1999)Land, Mennie, and Rusted]{land1999roles}
Michael Land, Neil Mennie, and Jennifer Rusted.
\newblock The roles of vision and eye movements in the control of activities of
  daily living.
\newblock \emph{Perception}, 28\penalty0 (11):\penalty0 1311--1328, 1999.

\bibitem[Land and Hayhoe(2001)]{land2001ways}
Michael~F. Land and Mary Hayhoe.
\newblock In what ways do eye movements contribute to everyday activities?
\newblock \emph{Vision Research}, 41\penalty0 (25--26):\penalty0 3559--3565,
  2001.

\bibitem[Lappi(2016)]{lappi2016eye}
Otto Lappi.
\newblock Eye movements in the wild: Oculomotor control, gaze behavior \&
  frames of reference.
\newblock \emph{Neuroscience \& Biobehavioral Reviews}, 69:\penalty0 49--68,
  2016.

\bibitem[Larsson et~al.(2016)Larsson, Schwaller, Nystr{\"o}m, and
  Stridh]{larsson2016head}
Linn{\'e}a Larsson, Andrea Schwaller, Marcus Nystr{\"o}m, and Martin Stridh.
\newblock Head movement compensation and multi-modal event detection in
  eye-tracking data for unconstrained head movements.
\newblock \emph{Journal of Neuroscience Methods}, 274:\penalty0 13--26, 2016.

\bibitem[Lawhern et~al.(2018)Lawhern, Solon, Waytowich, Gordon, Hung, and
  Lance]{lawhern2018eegnet}
Vernon~J. Lawhern, Amelia~J. Solon, Nicholas~R. Waytowich, Stephen~M. Gordon,
  Chou~P. Hung, and Brent~J. Lance.
\newblock {EEGNet}: A compact convolutional neural network for {EEG}-based
  brain--computer interfaces.
\newblock \emph{Journal of Neural Engineering}, 15\penalty0 (5):\penalty0
  056013, 2018.

\bibitem[LeCun(2022)]{lecun2022path}
Yann LeCun.
\newblock A path towards autonomous machine intelligence.
\newblock OpenReview preprint, Version 0.9.2, 2022.

\bibitem[Li et~al.(2024)Li, Wang, He, Li, Wang, Liu, Wang, Xu, Chen, Luo, Wang,
  and Qiao]{li2024mvbench}
Kunchang Li, Yali Wang, Yinan He, Yizhuo Li, Yi Wang, Yi Liu, Zun Wang, Jilan
  Xu, Guo Chen, Ping Luo, Limin Wang, and Yu Qiao.
\newblock {MVBench}: A comprehensive multi-modal video understanding benchmark.
\newblock In \emph{CVPR}, 2024.

\bibitem[Li et~al.(2021)Li, Johansen, Ahmed, Ilyevsky, Wilbur, Bharadwaj, and
  Siskind]{li2021perils}
Ren Li, Jared~S. Johansen, Hamad Ahmed, Thomas~V. Ilyevsky, Ronnie~B. Wilbur,
  Hari~M. Bharadwaj, and Jeffrey~Mark Siskind.
\newblock The perils and pitfalls of block design for {EEG} classification
  experiments.
\newblock \emph{IEEE Transactions on Pattern Analysis and Machine
  Intelligence}, 43\penalty0 (1):\penalty0 316--333, 2021.

\bibitem[Li et~al.(2013)Li, Fathi, and Rehg]{li2013learning}
Yin Li, Alireza Fathi, and James~M. Rehg.
\newblock Learning to predict gaze in egocentric video.
\newblock In \emph{Proceedings of the IEEE International Conference on Computer
  Vision (ICCV)}, 2013.

\bibitem[Li et~al.(2018)Li, Liu, and Rehg]{li2018eye}
Yin Li, Miao Liu, and James~M. Rehg.
\newblock In the eye of beholder: Joint learning of gaze and actions in first
  person video.
\newblock In \emph{Proceedings of the European Conference on Computer Vision
  (ECCV)}, 2018.

\bibitem[Lin et~al.(2022)Lin, Wang, Soldan, Wray, Yan, Xu, Gao, Tu, Zhao, Kong,
  Cai, Wang, Damen, Ghanem, Liu, and Shou]{lin2022egovlp}
Kevin~Qinghong Lin, Jinpeng Wang, Mattia Soldan, Michael Wray, Rui Yan, Eric~Z.
  Xu, Difei Gao, Rong-Cheng Tu, Wenzhe Zhao, Weijie Kong, Chengfei Cai, Hongfa
  Wang, Dima Damen, Bernard Ghanem, Wei Liu, and Mike~Zheng Shou.
\newblock Egocentric video-language pretraining.
\newblock In \emph{Advances in Neural Information Processing Systems
  (NeurIPS)}, 2022.

\bibitem[Lin et~al.(2026)Lin, Wang, Han, Jiang, Li, Furuta, Sato, and
  Li]{lin2026egobrain}
Nie Lin, Yansen Wang, Dongqi Han, Weibang Jiang, Jingyuan Li, Ryosuke Furuta,
  Yoichi Sato, and Dongsheng Li.
\newblock {EgoBrain}: Synergizing minds and eyes for human action
  understanding.
\newblock In \emph{International Conference on Learning Representations
  (ICLR)}, 2026.

\bibitem[Liu et~al.(2026)Liu, Wang, Zhang, Liang, Li, Jung, and
  Cauwenberghs]{liu2026drift}
Jiaqi Liu, Zixuan Wang, Yuhong Zhang, Dingkang Liang, Jane~Hanqi Li, Tzyy-Ping
  Jung, and Gert Cauwenberghs.
\newblock Drift calibration in geometric eye tracking systems.
\newblock \emph{arXiv preprint arXiv:2608.29739}, 2026.

\bibitem[Liu et~al.(2024)Liu, Liu, Wang, Ren, Shi, Wang, Li, Lu, and
  Zheng]{liu2024eeg2video}
Xuan-Hao Liu, Yan-Kai Liu, Yansen Wang, Kan Ren, Hanwen Shi, Zilong Wang,
  Dongsheng Li, Bao-Liang Lu, and Wei-Long Zheng.
\newblock {EEG2Video}: Towards decoding dynamic visual perception from {EEG}
  signals.
\newblock In \emph{Advances in Neural Information Processing Systems
  (NeurIPS)}, 2024.

\bibitem[Lugaresi et~al.(2019)Lugaresi, Tang, Nash, McClanahan, Uboweja, Hays,
  Zhang, Chang, Yong, Lee, Chang, Hua, Georg, and
  Grundmann]{lugaresi2019mediapipe}
Camillo Lugaresi, Jiuqiang Tang, Hadon Nash, Chris McClanahan, Esha Uboweja,
  Michael Hays, Fan Zhang, Chuo-Ling Chang, Ming~Guang Yong, Juhyun Lee,
  Wan-Teh Chang, Wei Hua, Manfred Georg, and Matthias Grundmann.
\newblock {MediaPipe}: A framework for building perception pipelines.
\newblock \emph{arXiv preprint arXiv:1906.08172}, 2019.

\bibitem[Lv et~al.(2024)Lv, Charron, Moulon, Gamino, et~al.]{lv2024aea}
Zhaoyang Lv, Nicholas Charron, Pierre Moulon, Alexander Gamino, et~al.
\newblock Aria everyday activities dataset.
\newblock \emph{arXiv preprint arXiv:2402.13349}, 2024.

\bibitem[Ma et~al.(2024)Ma, Ye, Postyeni, Gamino, Baiyya, Pesqueira, Bailey,
  Fosas, Hong, Guzov, Jiang, Kim, Engel, Liu, Liu, De~Nardi, and
  Newcombe]{ma2024nymeria}
Lingni Ma, Yuting Ye, Rowan Postyeni, Alexander~J. Gamino, Vijay Baiyya, Luis
  Pesqueira, Kevin~M. Bailey, David~Soriano Fosas, Fangzhou Hong, Vladimir
  Guzov, Yifeng Jiang, Hyo~Jin Kim, Jakob Engel, C.~Karen Liu, Ziwei Liu, Renzo
  De~Nardi, and Richard Newcombe.
\newblock Nymeria: A massive collection of egocentric multi-modal human motion
  in the wild.
\newblock In \emph{Proceedings of the European Conference on Computer Vision
  (ECCV)}, 2024.

\bibitem[Mangalam et~al.(2023)Mangalam, Akshulakov, and
  Malik]{mangalam2023egoschema}
Karttikeya Mangalam, Raiymbek Akshulakov, and Jitendra Malik.
\newblock {EgoSchema}: A diagnostic benchmark for very long-form video language
  understanding.
\newblock In \emph{Advances in Neural Information Processing Systems
  (NeurIPS)}, 2023.

\bibitem[{Meta Reality Labs
  Research}(2026{\natexlab{a}})]{projectariaeyegazeformat}
{Meta Reality Labs Research}.
\newblock Project aria {MPS} output: Eye gaze.
\newblock
  \url{https://facebookresearch.github.io/projectaria_tools/docs/data_formats/mps/mps_eye_gaze},
  2026{\natexlab{a}}.

\bibitem[{Meta Reality Labs
  Research}(2026{\natexlab{b}})]{projectariaeyetracking}
{Meta Reality Labs Research}.
\newblock Project aria eye tracking.
\newblock \url{https://github.com/facebookresearch/projectaria_eyetracking},
  2026{\natexlab{b}}.
\newblock GitHub repository.

\bibitem[{Meta Reality Labs
  Research}(2026{\natexlab{c}})]{projectariaeyetrackingdocs}
{Meta Reality Labs Research}.
\newblock Project aria eye tracking: Open model.
\newblock
  \url{https://facebookresearch.github.io/projectaria_tools/docs/open_models/eye_tracking},
  2026{\natexlab{c}}.

\bibitem[Miller and Cohen(2001)]{miller2001integrative}
Earl~K. Miller and Jonathan~D. Cohen.
\newblock An integrative theory of prefrontal cortex function.
\newblock \emph{Annual Review of Neuroscience}, 24:\penalty0 167--202, 2001.

\bibitem[Mnih et~al.(2014)Mnih, Heess, Graves, and
  Kavukcuoglu]{mnih2014recurrent}
Volodymyr Mnih, Nicolas Heess, Alex Graves, and Koray Kavukcuoglu.
\newblock Recurrent models of visual attention.
\newblock In \emph{Advances in Neural Information Processing Systems
  (NeurIPS)}, pages 2204--2212, 2014.

\bibitem[Moon et~al.(2023)Moon, Madotto, Lin, Saraf, Bearman, and
  Damavandi]{moon2023imu2clip}
Seungwhan Moon, Andrea Madotto, Zhaojiang Lin, Aparajita Saraf, Amy Bearman,
  and Babak Damavandi.
\newblock {IMU2CLIP}: Language-grounded motion sensor translation with
  multimodal contrastive learning.
\newblock In \emph{Findings of the Association for Computational Linguistics:
  EMNLP 2023}, pages 13246--13253, 2023.

\bibitem[Niehorster et~al.(2020)Niehorster, Santini, Hessels, Hooge, Kasneci,
  and Nystr{\"o}m]{niehorster2020slippage}
Diederick~C. Niehorster, Thiago Santini, Roy~S. Hessels, Ignace T.~C. Hooge,
  Enkelejda Kasneci, and Marcus Nystr{\"o}m.
\newblock The impact of slippage on the data quality of head-worn eye trackers.
\newblock \emph{Behavior Research Methods}, 52:\penalty0 1140--1160, 2020.

\bibitem[{NVIDIA} et~al.(2025){NVIDIA}, Agarwal, Ali, Bala,
  et~al.]{agarwal2025cosmos}
{NVIDIA}, Niket Agarwal, Arslan Ali, Maciej Bala, et~al.
\newblock Cosmos world foundation model platform for physical {AI}.
\newblock \emph{arXiv preprint arXiv:2501.03575}, 2025.

\bibitem[O'Regan et~al.(2000)O'Regan, Deubel, Clark, and
  Rensink]{oregan2000picture}
J.~Kevin O'Regan, Heiner Deubel, James~J. Clark, and Ronald~A. Rensink.
\newblock Picture changes during blinks: Looking without seeing and seeing
  without looking.
\newblock \emph{Visual Cognition}, 7:\penalty0 191--211, 2000.

\bibitem[Peng et~al.(2025)Peng, Hua, Liu, and Lu]{peng2025eye}
Taiying Peng, Jiacheng Hua, Miao Liu, and Feng Lu.
\newblock In the eye of {MLLM}: Benchmarking egocentric video intent
  understanding with gaze-guided prompting.
\newblock In \emph{Advances in Neural Information Processing Systems
  (NeurIPS)}, 2025.

\bibitem[Pfeuffer et~al.(2013)Pfeuffer, Vidal, Turner, Bulling, and
  Gellersen]{pfeuffer2013pursuit}
Ken Pfeuffer, Melodie Vidal, Jayson Turner, Andreas Bulling, and Hans
  Gellersen.
\newblock Pursuit calibration: Making gaze calibration less tedious and more
  flexible.
\newblock In \emph{UIST}, 2013.

\bibitem[{Qwen Team}(2026{\natexlab{a}})]{qwen2026qwen35}
{Qwen Team}.
\newblock {Qwen3.5}: Towards native multimodal agents.
\newblock
  \url{https://www.alibabacloud.com/blog/qwen3-5-towards-native-multimodal-agents_602894},
  2026{\natexlab{a}}.

\bibitem[{Qwen Team}(2026{\natexlab{b}})]{qwen2026qwen38max}
{Qwen Team}.
\newblock {Qwen3.8-Max}: A new bar for coding and cowork.
\newblock \url{https://qwen.ai/blog?id=qwen3.8}, 2026{\natexlab{b}}.

\bibitem[Raina et~al.(2023)Raina, Somasundaram, Zheng, Miglani, Saarinen,
  Meissner, Schwesinger, Pesqueira, Prasad, Miller, Gupta, Yan, Newcombe, Ren,
  and Parkhi]{raina2023egoblur}
Nikhil Raina, Guruprasad Somasundaram, Kang Zheng, Sagar Miglani, Steve
  Saarinen, Jeff Meissner, Mark Schwesinger, Luis Pesqueira, Ishita Prasad,
  Edward Miller, Prince Gupta, Mingfei Yan, Richard Newcombe, Carl Ren, and
  Omkar~M. Parkhi.
\newblock {EgoBlur}: Responsible innovation in {Aria}.
\newblock \emph{arXiv preprint arXiv:2308.13093}, 2023.

\bibitem[Rao and Ballard(1999)]{rao1999predictive}
Rajesh P.~N. Rao and Dana~H. Ballard.
\newblock Predictive coding in the visual cortex: A functional interpretation
  of some extra-classical receptive-field effects.
\newblock \emph{Nature Neuroscience}, 2\penalty0 (1):\penalty0 79--87, 1999.

\bibitem[Recasens et~al.(2015)Recasens, Khosla, Vondrick, and
  Torralba]{recasens2015where}
Adria Recasens, Aditya Khosla, Carl Vondrick, and Antonio Torralba.
\newblock Where are they looking?
\newblock In \emph{Advances in Neural Information Processing Systems
  (NeurIPS)}, pages 199--207, 2015.

\bibitem[Reichle et~al.(2010)Reichle, Reineberg, and Schooler]{reichle2010eye}
Erik~D. Reichle, Andrew~E. Reineberg, and Jonathan~W. Schooler.
\newblock Eye movements during mindless reading.
\newblock \emph{Psychological Science}, 21\penalty0 (9):\penalty0 1300--1310,
  2010.

\bibitem[Rosenholtz(2016)]{rosenholtz2016capabilities}
Ruth Rosenholtz.
\newblock Capabilities and limitations of peripheral vision.
\newblock \emph{Annual Review of Vision Science}, 2:\penalty0 437--457, 2016.

\bibitem[Salvucci and Goldberg(2000)]{salvucci2000identifying}
Dario~D. Salvucci and Joseph~H. Goldberg.
\newblock Identifying fixations and saccades in eye-tracking protocols.
\newblock In \emph{Proceedings of the Symposium on Eye Tracking Research \&
  Applications (ETRA)}, pages 71--78, 2000.

\bibitem[Sartzetaki et~al.(2026)Sartzetaki, Zonneveld, Oyarzo, Gifford, Cichy,
  Mettes, and Groen]{sartzetaki2026human}
Christina Sartzetaki, Anne~W. Zonneveld, Pablo Oyarzo, Alessandro~Thomas
  Gifford, Radoslaw~Martin Cichy, Pascal Mettes, and Iris Groen.
\newblock The human brain as a dynamic mixture of expert models in video
  understanding.
\newblock In \emph{International Conference on Learning Representations
  (ICLR)}, 2026.

\bibitem[Schrimpf et~al.(2020)Schrimpf, Kubilius, Lee, Murty, Ajemian, and
  DiCarlo]{schrimpf2020integrative}
Martin Schrimpf, Jonas Kubilius, Michael~J. Lee, N.~Apurva~Ratan Murty, Robert
  Ajemian, and James~J. DiCarlo.
\newblock Integrative benchmarking to advance neurally mechanistic models of
  human intelligence.
\newblock \emph{Neuron}, 108\penalty0 (3):\penalty0 413--423, 2020.

\bibitem[Smallwood et~al.(2008)Smallwood, Beach, Schooler, and
  Handy]{smallwood2008going}
Jonathan Smallwood, Emily Beach, Jonathan~W. Schooler, and Todd~C. Handy.
\newblock Going {AWOL} in the brain: Mind wandering reduces cortical analysis
  of external events.
\newblock \emph{Journal of Cognitive Neuroscience}, 20\penalty0 (3):\penalty0
  458--469, 2008.

\bibitem[Song et~al.(2024)Song, Liu, Li, Shi, Wang, and Gao]{song2024decoding}
Yonghao Song, Bingchuan Liu, Xiang Li, Nanlin Shi, Yijun Wang, and Xiaorong
  Gao.
\newblock Decoding natural images from {EEG} for object recognition.
\newblock In \emph{International Conference on Learning Representations
  (ICLR)}, 2024.

\bibitem[Steil et~al.(2018)Steil, Huang, and Bulling]{steil2018fixation}
Julian Steil, Michael~Xuelin Huang, and Andreas Bulling.
\newblock Fixation detection for head-mounted eye tracking based on visual
  similarity of gaze targets.
\newblock In \emph{Proceedings of the ACM Symposium on Eye Tracking Research \&
  Applications (ETRA)}, 2018.

\bibitem[Strasburger et~al.(2011)Strasburger, Rentschler, and
  J{\"u}ttner]{strasburger2011peripheral}
Hans Strasburger, Ingo Rentschler, and Martin J{\"u}ttner.
\newblock Peripheral vision and pattern recognition: A review.
\newblock \emph{Journal of Vision}, 11\penalty0 (5):\penalty0 13, 2011.

\bibitem[Sugano et~al.(2013)Sugano, Matsushita, and Sato]{sugano2013appearance}
Yusuke Sugano, Yasuyuki Matsushita, and Yoichi Sato.
\newblock Appearance-based gaze estimation using visual saliency.
\newblock \emph{IEEE TPAMI}, 35\penalty0 (2):\penalty0 329--341, 2013.

\bibitem[Tong et~al.(2024)Tong, Liu, Zhai, Ma, LeCun, and Xie]{tong2024eyes}
Shengbang Tong, Zhuang Liu, Yuexiang Zhai, Yi Ma, Yann LeCun, and Saining Xie.
\newblock Eyes wide shut? {E}xploring the visual shortcomings of multimodal
  {LLMs}.
\newblock In \emph{Proceedings of the IEEE/CVF Conference on Computer Vision
  and Pattern Recognition (CVPR)}, pages 9568--9578, 2024.

\bibitem[Wang et~al.(2025)Wang, Gao, Gu, Pu, Cui, Wei,
  et~al.]{wang2025internvl35}
Weiyun Wang, Zhangwei Gao, Lixin Gu, Hengjun Pu, Long Cui, Xingguang Wei,
  et~al.
\newblock {InternVL3.5}: Advancing open-source multimodal models in
  versatility, reasoning, and efficiency.
\newblock \emph{arXiv preprint arXiv:2508.18265}, 2025.

\bibitem[Wang et~al.(2023)Wang, Kwon, Rad, Pan, Chakraborty, Andrist, Bohus,
  Feniello, Tekin, Frujeri, Joshi, and Pollefeys]{wang2023holoassist}
Xin Wang, Taein Kwon, Mahdi Rad, Bowen Pan, Ishani Chakraborty, Sean Andrist,
  Dan Bohus, Ashley Feniello, Bugra Tekin, Felipe~Vieira Frujeri, Neel Joshi,
  and Marc Pollefeys.
\newblock {HoloAssist}: an egocentric human interaction dataset for interactive
  {AI} assistants in the real world.
\newblock In \emph{Proceedings of the IEEE/CVF International Conference on
  Computer Vision (ICCV)}, pages 20270--20281, 2023.

\bibitem[Wu and Xie(2024)]{wu2024vstar}
Penghao Wu and Saining Xie.
\newblock {V*}: Guided visual search as a core mechanism in multimodal {LLMs}.
\newblock In \emph{Proceedings of the IEEE/CVF Conference on Computer Vision
  and Pattern Recognition (CVPR)}, pages 13084--13094, 2024.

\bibitem[Xiao et~al.(2026)Xiao, Lei, Zeng, Sun, Jiang, Tian, Wu, Wei, and
  Zhong]{xiao2026lvlmeeg}
Xin Xiao, Yang Lei, Haoyang Zeng, Xiao Sun, Xinyi Jiang, Yu Tian, Hao Wu,
  Kaiwen Wei, and Jiang Zhong.
\newblock Do models see in line with human vision? {P}robing the correspondence
  between {LVLM} representations and {EEG} signals.
\newblock \emph{arXiv preprint arXiv:2603.08303}, 2026.

\bibitem[Yamins et~al.(2014)Yamins, Hong, Cadieu, Solomon, Seibert, and
  DiCarlo]{yamins2014performance}
Daniel L.~K. Yamins, Ha Hong, Charles~F. Cadieu, Ethan~A. Solomon, Darren
  Seibert, and James~J. DiCarlo.
\newblock Performance-optimized hierarchical models predict neural responses in
  higher visual cortex.
\newblock \emph{Proceedings of the National Academy of Sciences}, 111\penalty0
  (23):\penalty0 8619--8624, 2014.

\bibitem[Yang et~al.(2025)Yang, Liu, Guo, Dong, Zhang, Zhang,
  et~al.]{yang2025egolife}
Jingkang Yang, Shuai Liu, Hongming Guo, Yuhao Dong, Xiamengwei Zhang, Sicheng
  Zhang, et~al.
\newblock {EgoLife}: Towards egocentric life assistant.
\newblock In \emph{Proceedings of the IEEE/CVF Conference on Computer Vision
  and Pattern Recognition (CVPR)}, pages 28885--28900, 2025.

\bibitem[Yang et~al.(2024)Yang, Du, Ghasemipour, Tompson, Kaelbling,
  Schuurmans, and Abbeel]{yang2024unisim}
Sherry Yang, Yilun Du, Seyed Kamyar~Seyed Ghasemipour, Jonathan Tompson,
  Leslie~Pack Kaelbling, Dale Schuurmans, and Pieter Abbeel.
\newblock Learning interactive real-world simulators.
\newblock In \emph{International Conference on Learning Representations
  (ICLR)}, 2024.

\bibitem[Yu et~al.(2016)Yu, Poirson, Yang, Berg, and Berg]{yu2016modeling}
Licheng Yu, Patrick Poirson, Shan Yang, Alexander~C. Berg, and Tamara~L. Berg.
\newblock Modeling context in referring expressions.
\newblock In \emph{ECCV}, 2016.

\bibitem[Yu et~al.(2025)Yu, Wang, Wang, Huang, Ma, He,
  et~al.]{yu2025minicpmv45}
Tianyu Yu, Zefan Wang, Chongyi Wang, Fuwei Huang, Wenshuo Ma, Zhihui He, et~al.
\newblock {MiniCPM-V 4.5}: Cooking efficient {MLLMs} via architecture, data,
  and training recipe.
\newblock \emph{arXiv preprint arXiv:2509.18154}, 2025.

\bibitem[Zador et~al.(2023)Zador, Escola, Richards, {\"O}lveczky, Bengio,
  et~al.]{zador2023catalyzing}
Anthony Zador, Sean Escola, Blake Richards, Bence {\"O}lveczky, Yoshua Bengio,
  et~al.
\newblock Catalyzing next-generation artificial intelligence through {NeuroAI}.
\newblock \emph{Nature Communications}, 14:\penalty0 1597, 2023.

\bibitem[Zander and Kothe(2011)]{zander2011passive}
Thorsten~O. Zander and Christian Kothe.
\newblock Towards passive brain--computer interfaces: Applying brain--computer
  interface technology to human--machine systems in general.
\newblock \emph{Journal of Neural Engineering}, 8\penalty0 (2):\penalty0
  025005, 2011.

\bibitem[Zhang et~al.(2022)Zhang, Wu, and Li]{zhang2022actionformer}
Chen-Lin Zhang, Jianxin Wu, and Yin Li.
\newblock {ActionFormer}: Localizing moments of actions with transformers.
\newblock In \emph{Proceedings of the European Conference on Computer Vision
  (ECCV)}, 2022.

\bibitem[Zhang et~al.(2024{\natexlab{a}})Zhang, Li, Nahata, Jamal, Cheng,
  Cauwenberghs, and Jung]{zhang2024integrating}
Yuhong Zhang, Qin Li, Sujal Nahata, Tasnia Jamal, Shih-Kuen Cheng, Gert
  Cauwenberghs, and Tzyy-Ping Jung.
\newblock Integrating large language model, {EEG}, and eye-tracking for
  word-level neural state classification in reading comprehension.
\newblock \emph{IEEE Transactions on Neural Systems and Rehabilitation
  Engineering}, 32:\penalty0 3465--3475, 2024{\natexlab{a}}.

\bibitem[Zhang et~al.(2024{\natexlab{b}})Zhang, Yang, Cauwenberghs, and
  Jung]{zhang2024word}
Yuhong Zhang, Shilai Yang, Gert Cauwenberghs, and Tzyy-Ping Jung.
\newblock From word embedding to reading embedding using large language model,
  {EEG} and eye-tracking.
\newblock In \emph{Annual International Conference of the IEEE Engineering in
  Medicine and Biology Society (EMBC)}, pages 1--4, 2024{\natexlab{b}}.

\bibitem[Zhang et~al.(2026)Zhang, Nguyen, Tian, Chang, Padua, Xu, Wu,
  Cauwenberghs, and Jung]{zhang2026gazeagent}
Yuhong Zhang, Khanh~An Nguyen, Xinyu Tian, KungYi Chang, Abraham Padua, Yuchen
  Xu, Ying~Choon Wu, Gert Cauwenberghs, and Tzyy-Ping Jung.
\newblock {GazeAgent}: {VLM}-guided implicit gaze calibration from egocentric
  multimodal behavior for {AI} glasses.
\newblock \emph{arXiv preprint arXiv:2610.24364}, 2026.

\bibitem[Zhao et~al.(2023)Zhao, Misra, Kr{\"a}henb{\"u}hl, and
  Girdhar]{zhao2023lavila}
Yue Zhao, Ishan Misra, Philipp Kr{\"a}henb{\"u}hl, and Rohit Girdhar.
\newblock Learning video representations from large language models.
\newblock In \emph{Proceedings of the IEEE/CVF Conference on Computer Vision
  and Pattern Recognition (CVPR)}, pages 6586--6597, 2023.

\bibitem[Zheng et~al.(2024)Zheng, Zhang, Zhang, Ye, Luo, Feng, and
  Ma]{zheng2024llamafactory}
Yaowei Zheng, Richong Zhang, Junhao Zhang, Yanhan Ye, Zheyan Luo, Zhangchi
  Feng, and Yongqiang Ma.
\newblock {LlamaFactory}: Unified efficient fine-tuning of 100+ language
  models.
\newblock In \emph{Proceedings of the 62nd Annual Meeting of the Association
  for Computational Linguistics (Volume 3: System Demonstrations)}, pages
  400--410, 2024.

\bibitem[Zhu et~al.(2023)Zhu, Xiao, Alvarado, Babaei, Hu, El-Mohri, Culatana,
  Sumbaly, and Yan]{zhu2023egoobjects}
Chenchen Zhu, Fanyi Xiao, Andr{\'e}s Alvarado, Yasmine Babaei, Jiabo Hu, Hichem
  El-Mohri, Sean Culatana, Roshan Sumbaly, and Zhicheng Yan.
\newblock {EgoObjects}: A large-scale egocentric dataset for fine-grained
  object understanding.
\newblock In \emph{ICCV}, 2023.

\end{thebibliography}
}

\ifdefstring{\PaperMode}{arxiv}{%
  \clearpage
  \setcounter{page}{1}
  \maketitlesupplementary
  \appendix
  \section{Extended Related Work and Significance of \ours}
\label{supp:related}

\para{Egocentric and multimodal activity datasets}
Large-scale egocentric datasets have driven progress in first-person video understanding.
Ego4D~\cite{grauman2022ego4d} and EPIC-KITCHENS-100~\cite{damen2022rescaling} provide thousands of hours of daily-life and kitchen activity with action and narration annotations, and Ego-Exo4D~\cite{grauman2024egoexo4d} pairs egocentric and exocentric views of skilled activities with eye tracking and expert commentary.
HoloAssist~\cite{wang2023holoassist} records assistive interactions, including mistakes and interventions.
Devices such as Project Aria~\cite{engel2023project} have enabled recordings that add eye gaze and inertial sensing to egocentric video~\cite{lv2024aea,ma2024nymeria}, and IMU signals can be aligned with video and language representations~\cite{moon2023imu2clip}.
egoEMOTION~\cite{jammot2025egoemotion} adds physiological signals for affect recognition.
\new{These resources label what people do, where they look, and how they feel. None of them marks when an action's success depends on foveal inspection of a specific target, and none pairs AI-glasses streams with EEG; \ours adds both, with script-anchored or consensus labels for every such moment.}

\para{Egocentric gaze, attention, and intent}
Gaze has long been used as a cue for egocentric action recognition~\cite{fathi2012learning,li2018eye}.
Egocentric gaze prediction has progressed from models based on head motion and hand cues~\cite{li2013learning} to task-dependent attention transitions~\cite{huang2018predicting}, transformers with global--local correlation~\cite{lai2022eye}, and audio-visual gaze anticipation~\cite{lai2024listen}.
More recently, gaze has been used to prompt MLLMs for egocentric intent understanding~\cite{peng2025eye}.
\new{Fixation detectors threshold gaze velocity or dispersion~\cite{salvucci2000identifying}, and head-mounted variants compensate ego-motion or compare gaze-target appearance~\cite{kinsman2012ego,drews2024strategies,steil2018fixation}, yet they agree poorly on dynamic scenes~\cite{andersson2017one}.}
\new{These works predict, segment, or exploit \emph{where} gaze lands and treat every fixation alike. Whether a fixation is necessary for the task is a separate question, and it is the one \ours labels: a \pva event marks an interval in which the action needs foveal vision, however many fixations it contains.}

\para{Visual saliency and attention-target localization}
Saliency models predict where observers are likely to look from image content~\cite{itti1998model}, and the choice of evaluation metric strongly affects how such predictions are compared~\cite{bylinskii2019metrics}.
Gaze-following methods infer what a person in the scene is looking at from a third-person view~\cite{recasens2015where,chong2020detecting}.
\new{Both describe where attention is likely to go. The localization task of \ours (\taskloc) instead asks for the single image coordinate whose fine detail the action requires, scored against a tight target ROI.}

\para{World models and predictive egocentric perception}
World models learn to predict how the environment evolves and are proposed as a core component of autonomous agents~\cite{ha2018world,hafner2025dreamerv3,lecun2022path}.
Generative interactive environments and learned simulators extend this idea to rich visual worlds~\cite{bruce2024genie,yang2024unisim,agarwal2025cosmos}, and self-supervised video models predict future representations to support understanding, prediction, and planning~\cite{bardes2024vjepa,assran2025vjepa2}.
In the egocentric setting, models anticipate future actions~\cite{girdhar2021avt} and predict future first-person video conditioned on navigation actions~\cite{bar2025navigation} or whole-body motion~\cite{bai2025peva}, while egocentric video--language models address retrieval and narration~\cite{lin2022egovlp,zhao2023lavila}, temporal action localization finds when actions occur~\cite{zhang2022actionformer}, and recent benchmarks test long-horizon question answering on egocentric video~\cite{mangalam2023egoschema,chandrasegaran2024hourvideo,yang2025egolife}.
\new{These models predict and describe what happens across the whole frame. \ours poses a complementary question: when and where perception must be precise for the next action to succeed, with labels that can serve as both supervision and evaluation.}

\para{Fine-grained and active perception}
Classic work on active perception argues that sensing should be controlled by the task~\cite{bajcsy1988active,bajcsy2018revisiting}, and predictive accounts of vision cast perception and gaze control as prediction~\cite{rao1999predictive,henderson2017gaze}.
In machine learning, glimpse-based models process only selected high-resolution regions~\cite{mnih2014recurrent}, and recent work shows that MLLMs need guided visual search to resolve small details in high-resolution images~\cite{wu2024vstar} and fail systematically on fine visual patterns~\cite{tong2024eyes}.
\new{\ours grounds this question in real egocentric behavior by recording when people need precise vision during natural tasks and where they direct it, which gives models of active or glimpse-based perception a human reference.}

\para{Mobile EEG and neural correlates of attention}
Mobile brain/body imaging has made it possible to record EEG during natural movement and real-world tasks~\cite{gramann2011cognition,ladouce2017understanding}.
Co-registering eye movements with EEG enables fixation-related analyses but requires careful handling of ocular artifacts~\cite{dimigen2011coregistration}; \new{combined with eye tracking and language models, fixation-locked EEG has been used to classify word-level neural states and to learn reading embeddings during reading comprehension~\cite{zhang2024integrating,zhang2024word}}, and alpha-band oscillations have been linked to attentional selection~\cite{foxe2011alpha}.
EEGEyeNet~\cite{kastrati2021eegeyenet} benchmarks gaze prediction from EEG in screen-based paradigms, and compact convolutional networks such as EEGNet~\cite{lawhern2018eegnet} are standard EEG decoders.
\todo{EgoBrain~\cite{lin2026egobrain} is the closest egocentric dataset: 61\,h of synchronized 32-channel EEG and first-person video from 40 participants across 29 daily activities, used for multimodal action recognition. It records neither eye tracking nor IMU, so it cannot relate brain activity to where and how steadily the wearer looks, and it defines no \pva events or targets.}
\new{Most of this work uses screen-based or reading paradigms\todo{ or, in EgoBrain, video without gaze}; \ours records EEG during natural egocentric tasks and evaluates decoding against \pva labels defined without EEG (\taskeeg).}

\para{EEG and NeuroAI}
NeuroAI holds that neuroscience can catalyze the next generation of AI~\cite{hassabis2017neuroscience,zador2023catalyzing}.
A central tool is model--brain alignment: task-optimized networks predict neural responses along the visual hierarchy~\cite{yamins2014performance}, integrative benchmarks score models by their match to brain and behavior~\cite{schrimpf2020integrative}, and representational similarity analysis compares representations across brains and models~\cite{kriegeskorte2008rsa}.
Time-resolved M/EEG shows that this correspondence unfolds over time~\cite{cichy2016comparison}, and comparisons with language models indicate that the brain predicts over multiple timescales and levels of representation~\cite{caucheteux2023evidence}.
EEG has become a practical interface for this program: large stimulus-rich datasets~\cite{gifford2022large} enable decoding images~\cite{song2024decoding} and videos~\cite{liu2024eeg2video} from EEG, MEG decoding approaches real-time reconstruction of visual perception~\cite{benchetrit2024brain}, EEG foundation models learn generic representations from large corpora~\cite{jiang2024labram}, and the predictive architecture behind video world models has been adapted to EEG~\cite{hojjati2025eegvjepa}.
Recent studies compare EEG with video models~\cite{sartzetaki2026human} and vision--language models, reporting that models with stronger visual performance align more closely with EEG~\cite{xiao2026lvlmeeg}, while other work uses, or argues for using, human neural activity to guide or teach artificial networks~\cite{fong2018using,aquino2025brain2model,donoso2026human}.
These efforts, however, rely on passive viewing of screen-based stimuli with image- or clip-level labels, and EEG decoding is vulnerable to confounds from experimental design and ocular artifacts~\cite{li2021perils,dimigen2011coregistration}.
\new{\ours complements them with EEG recorded during natural egocentric tasks and temporally precise \pva labels defined without EEG, so that neural signatures of precise attention can be compared with when and where models must perceive precisely.}
\section{\todo{Example Candidate \pva events}}
\label{supp:dataset}
\label{supp:examples}
\Cref{fig:pva_examples_full} shows further accepted and rejected candidate \pva events \todo{from each of our four scenes and from AEA}, all of which passed the \todo{lightweight multimodal behavior detector algorithm of Stage~1 (hereafter, behavior detector)}, \todo{each with its foveal target and the criteria that decide it}.
\providecommand{\exok}{{\color{ForestGreen}\cmark}}
\providecommand{\exno}{{\color{BrickRed}\xmark}}
\providecommand{\oex}[2]{\includegraphics[width=\linewidth]{#1}\par\vspace{0.5pt}{\scriptsize\raggedright #2\par}}
\providecommand{\scn}[1]{\rotatebox[origin=c]{90}{\scriptsize\textbf{#1}}}
\newcommand{\OU}{figures/pva_examples_ours/}
\newcommand{\AEdir}{figures/pva_examples/}
\begin{figure*}[p]
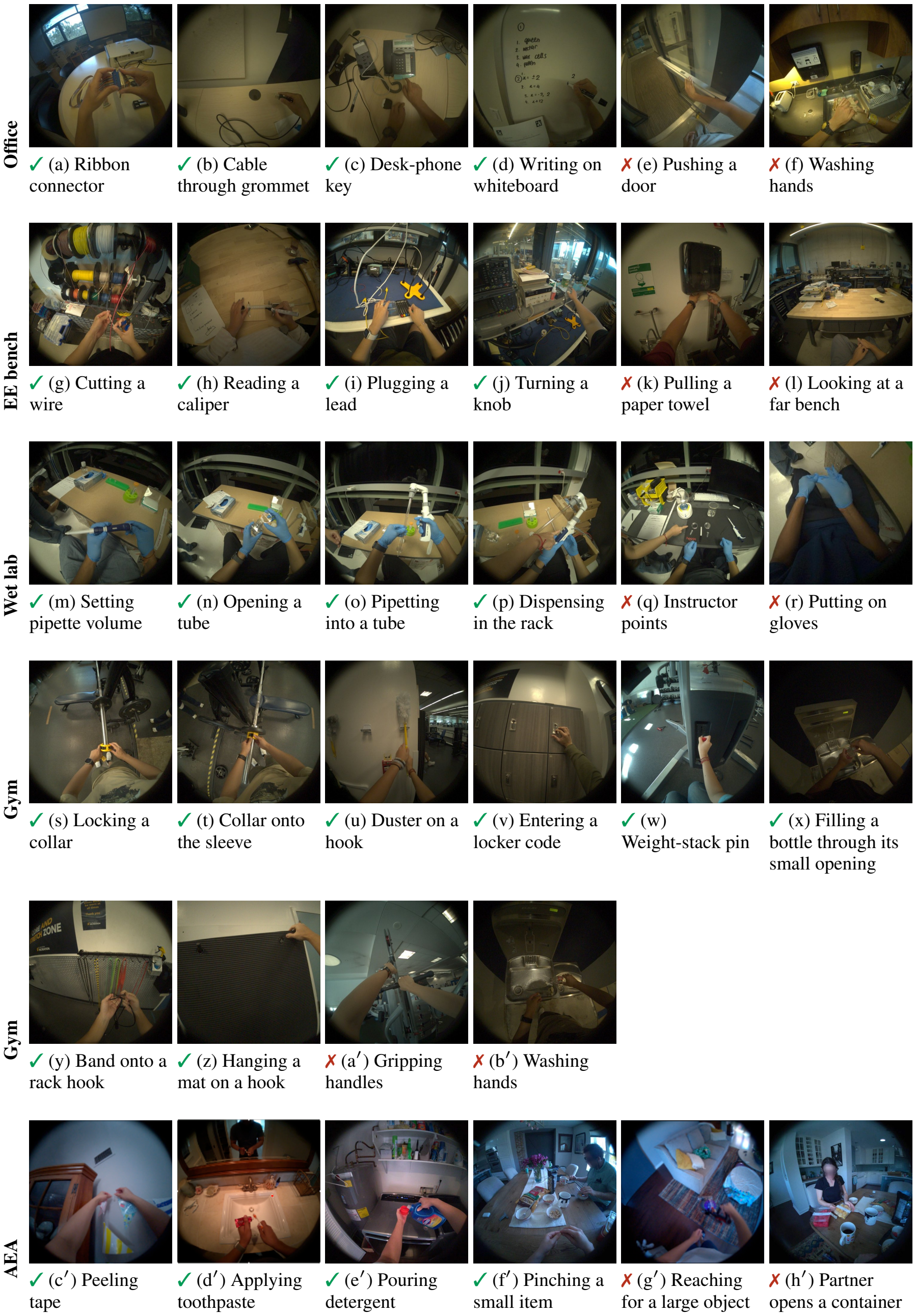

  \centering
  \setlength{\tabcolsep}{1pt}
  \begin{tabular}{@{}m{2.6mm}*{6}{p{0.106\linewidth}}@{}}
    \scn{Office} &
    \oex{\OU D032.jpg}{\exok\ (a) Ribbon connector} & \oex{\OU D016.jpg}{\exok\ (b) Cable through grommet} &
    \oex{\OU D060.jpg}{\exok\ (c) Desk-phone key} & \oex{\OU D102.jpg}{\exok\ (d) Writing on whiteboard} &
    \oex{\OU D050.jpg}{\exno\ (e) Pushing a door} & \oex{\OU D018.jpg}{\exno\ (f) Washing hands} \\[-4pt]
    \scn{EE bench} &
    \oex{\OU D033.jpg}{\exok\ (g) Cutting a wire} & \oex{\OU D010.jpg}{\exok\ (h) Reading a caliper} &
    \oex{\OU D056.jpg}{\exok\ (i) Plugging a lead} & \oex{\OU D044.jpg}{\exok\ (j) Turning a knob} &
    \oex{\OU D092.jpg}{\exno\ (k) Pulling a paper towel} & \oex{\OU D039.jpg}{\exno\ (l) Looking at a far bench} \\[-4pt]
    \scn{Wet lab} &
    \oex{\OU D074.jpg}{\exok\ (m) Setting pipette volume} & \oex{\OU D043.jpg}{\exok\ (n) Opening a tube} &
    \oex{\OU B26.jpg}{\exok\ (o) Pipetting into a tube} & \oex{\OU D064.jpg}{\exok\ (p) Dispensing in the rack} &
    \oex{\OU B29.jpg}{\exno\ (q) Instructor points} & \oex{\OU W49c.jpg}{\exno\ (r) Putting on gloves} \\[-4pt]
    \scn{Gym} &
    \oex{\OU D028.jpg}{\exok\ (s) Locking a collar} & \oex{\OU D051.jpg}{\exok\ (t) Collar onto the sleeve} &
    \oex{\OU D066.jpg}{\exok\ (u) Duster on a hook} & \oex{\OU G00.jpg}{\exok\ (v) Entering a locker code} &
    \oex{\OU G29.jpg}{\exok\ (w) Weight-stack pin} & \oex{\OU G15.jpg}{\exok\ (x) Filling a bottle through its small opening} \\[-4pt]
    \scn{Gym} &
    \oex{\OU G46.jpg}{\exok\ (y) Band onto a rack hook} & \oex{\OU G19.jpg}{\exok\ (z) Hanging a mat on a hook} &
    \oex{\OU D082.jpg}{\exno\ (a$'$) Gripping handles} &
    \oex{\OU D047.jpg}{\exno\ (b$'$) Washing hands} & & \\[-4pt]
    \scn{AEA} &
    \oex{\AEdir acc_tape_peel.png}{\exok\ (c$'$) Peeling tape} & \oex{\AEdir acc_toothpaste.png}{\exok\ (d$'$) Applying toothpaste} &
    \oex{\AEdir acc_detergent_pour.jpg}{\exok\ (e$'$) Pouring detergent} & \oex{\AEdir acc_small_item_pinch.jpg}{\exok\ (f$'$) Pinching a small item} &
    \oex{\AEdir rej_reach_large_object.png}{\exno\ (g$'$) Reaching for a large object} & \oex{\AEdir rej_partner_manipulation.jpg}{\exno\ (h$'$) Partner opens a container} \\
  \end{tabular}
  \caption{\textbf{More candidate \pva events judged \pva and non-\pva} \todo{from our four scenes and from AEA}, one row per scene (complements \cref{fig:teaser} of the main paper). All passed the \todo{behavior detector} (\cref{sec:candidates}). \exok: \pva event; \exno: not \pva; criteria from \cref{tab:pva_criteria_main} of the main paper.
  \todo{\pva targets and deciding criteria: (a)~connector pins (C1, C2, C4); (b)~grommet hole (C1, C2); (c)~one phone key (C1, C2); (d)~marker tip (C1, C6); (g)~wire between the plier jaws (C1, C2); (h)~caliper scale (C2, C6); (i)~bench socket (C1, C2, C4); (j)~small knob reached upward (C2, C5); (m)~volume display (C1, C2); (n)~tube cap, gloved grip (C2, C4); (o)~tube opening (C1--C3); (p)~tip at the tube, sustained (C3, C4); (s, t)~barbell collar and sleeve (C1, C2, C4); (u)~wall hook (C1, C2); (v)~locker keys (C1, C2); (w)~hole of the selected weight plate (C1, C2); (x)~the bottle's small opening under the spout, and the water level (C1--C3); (y)~rack hook (C1, C2); \todo{(z)~the mat's grommet over the small wall hook (C1, C2, C4)}.
  Not \pva: (e)~door panel and (k)~paper towel are broad or practiced targets (C1, C2, C7 fail); (f, b$'$)~washing hands and (r)~putting on gloves have no small target (C2, C7 fail); (l)~the hands are idle (C4 fails); (q)~the instructor, not the wearer, acts (C4 fails); (a$'$)~machine handles take a whole-hand grip (C1, C2 fail).}
  \emph{AEA:} (c$'$--f$'$)~tape edge, brush head, cap opening, and small item; (g$'$)~reaching for a large object needs no precise vision; (h$'$)~another person performs the precise manipulation.
  \todo{For our recordings, the judgments illustrate the criteria and are not the released labels, which follow the protocol tied to the scripted steps (\cref{supp:labeling}).}}
  \label{fig:pva_examples_full}
\end{figure*}

\section{Recording Scripts}
\label{supp:scripts}
\new{Every recording of \ours follows one of the nine scripts below (\cref{sec:collection} of the main paper).
A script is an ordered list of steps; each step has a location (italic group rows), a task, the number of scripted \pva events it is designed to contain, and its foveal target; for GS3 and GS4 the movement done during the step is given in parentheses.
Steps with no scripted event are the lower-attention parts of the flow (walking, carrying, cleaning up) or coarse actions that need no foveal guidance.
The tables were checked against at least two recordings per script (GYM not yet), and video is treated as the ground truth: steps the videos showed but the documents lacked are added ($^\dagger$), steps no participant performed are kept with no scripted event ($^{\circ}$), steps not confirmed at the sampled frames are marked ($^{\ast}$), and MS3, which has no script document, is drafted from its videos ($^\ddagger$).
\Cref{tab:supp_scripts_overview} summarizes the scripts and their Stage~1 candidate \pva events\footnote{Counts in this supplement reflect the current release; collection is ongoing and the final release will add recordings under the same protocol.}; \cref{tab:supp_script_JS1,tab:supp_script_JS2,tab:supp_script_JS3,tab:supp_script_JS4,tab:supp_script_MS1,tab:supp_script_MS2,tab:supp_script_MS3,tab:supp_script_WL1,tab:supp_script_GYM} list every step, and \cref{tab:supp_exercises} the pen-and-paper exercises that end the JS scripts.
Place names, room numbers, and a phone number in the scripts are replaced by generic descriptions for anonymity.}

\begin{center}
\scriptsize
\setlength{\tabcolsep}{2.2pt}
\begin{tabular}{@{}lrrrrrrr@{}}
\toprule
Script & Steps & \shortstack{Scripted\\\pva events} & Rec. & Subj. & Hours & Events & Keyframes \\
\midrule
GS1 & 23 & 23 & 10 & 9 & 2.72 & 397 & 1,414 \\
GS2 & 20 & 22 & 8 & 8 & 2.19 & 327 & 1,132 \\
GS3 & 26 & 27 & 6 & 5 & 2.06 & 375 & 913 \\
GS4 & 24 & 24 & 4 & 4 & 1.32 & 264 & 557 \\
MS1 & 26 & 20 & 12 & 11 & 1.89 & 346 & 793 \\
MS2 & 19 & 19 & 14 & 13 & \todo{2.04} & 339 & 950 \\
MS3 & 13 & 11 & 3 & 3 & 0.53 & 66 & 223 \\
WL1 & 16 & 19 & 8 & 8 & \todo{1.34} & 205 & 820 \\
GYM & 21 & 28 & \todo{12} & \todo{10} & \todo{2.25} & \todo{306} & \todo{536} \\
\midrule
Total & & & \todo{77} & \todo{23} & \todo{16.35} & \todo{2,625} & \todo{7,338} \\
\bottomrule
\end{tabular}
\captionsetup{font=scriptsize,hypcap=false}
\captionof{table}{\new{\textbf{Scripts and Stage~1 candidate \pva events.} Steps and scripted \pva events are per script; recordings, participants (subjects), hours, events, and keyframes are over all recordings of the script. Participants can record several scripts, so the total counts unique participants.}}
\label{tab:supp_scripts_overview}
\end{center}

\begin{center}\scriptsize\setlength{\tabcolsep}{2.5pt}\renewcommand{\arraystretch}{0.95}\captionsetup{font=scriptsize,hypcap=false}
\begin{tabular}{@{}r>{\raggedright\arraybackslash}p{3.85cm}c>{\raggedright\arraybackslash}p{2.55cm}@{}}
\toprule \# & Task & \shortstack{Scripted\\\pva events} & Precise visual target \\ \midrule
\multicolumn{4}{@{}l}{\textit{Library}} \\
1 & Calibration on the phone app$^\dagger$ & 1 & Calibration dot \\
\multicolumn{4}{@{}l}{\textit{Building entrance}} \\
2 & Plug the key into the building door and open it & 1 & Keyhole \\
3 & Hold the door open and anchor it with the door wedge & 1 & Wedge under the door \\
\multicolumn{4}{@{}l}{\textit{Office}} \\
4 & Open the office door with the key & 1 & Keyhole \\
5 & Plug in the scooter cable and connect it to the socket on the table & 1 & Socket / plug \\
6 & Pull the chair and sit down & 0 &  \\
7 & Assemble the SD card and plug it into the connector & 1 & SD slot \\
8 & Copy the book name onto the paper & 1 & Pen tip / book title \\
9 & Pin the paper on the wall with the green pin, right under the 3 pins & 1 & Pin point on the wall \\
10 & Put the AirPods back into the case & 1 & AirPods slot in the case \\
11 & Dial a given phone number on the phone & 1 & Keypad digits \\
12 & Stand up and take the SD card to the library & 0 &  \\
\multicolumn{4}{@{}l}{\textit{Library}} \\
13 & Pull the chair and sit down at the table & 0 &  \\
14 & Connect the SD-card connector to the laptop & 1 & Laptop port \\
15 & Copy the note from the whiteboard onto the paper & 1 & Whiteboard words / pen tip \\
16 & Erase the words on the whiteboard & 1 & The words being erased \\
17 & Stand up & 0 &  \\
\multicolumn{4}{@{}l}{\textit{Tea room}} \\
18 & Turn on both light switches$^{\ast}$ & 1 & Switches \\
19 & Put the trash into the bin$^{\ast}$ & 0 &  \\
20 & Come to the table and sit down & 0 &  \\
21 & Wire the motherboard on the table & 1 & Connector / ribbon-cable header \\
22 & Put the batteries in the correct order & 1 & Battery polarity marks \\
\multicolumn{4}{@{}l}{\textit{Library}} \\
23 & Do the exercises (set A) at the table & 7 & Pen tip on the sheet (see Exercises) \\
\bottomrule
\end{tabular}
\captionof{table}{\new{\textbf{GS1 (Scene 1, multi-space office): offices, library and tea room (low disturbance).}}}\label{tab:supp_script_JS1}
\end{center}
\par\medskip

\begin{center}\scriptsize\setlength{\tabcolsep}{2.5pt}\renewcommand{\arraystretch}{0.95}\captionsetup{font=scriptsize,hypcap=false}
\begin{tabular}{@{}r>{\raggedright\arraybackslash}p{3.85cm}c>{\raggedright\arraybackslash}p{2.55cm}@{}}
\toprule \# & Task & \shortstack{Scripted\\\pva events} & Precise visual target \\ \midrule
\multicolumn{4}{@{}l}{\textit{Meeting room}} \\
1 & Calibration on the phone app$^\dagger$ & 1 & Calibration dot \\
\multicolumn{4}{@{}l}{\textit{Office}} \\
2 & Hang the penguin figurine on the wall & 1 & Hook on the wall \\
3 & Pull out the chair and sit down & 0 &  \\
4 & Erase the words on the paper with blue white-out & 1 & Words under the white-out tip \\
5 & Slide a paperclip onto a specific page at the marked line & 1 & Marked line on the page \\
6 & Insert a paper bookmark into the book at the exact target line & 1 & Target line \\
7 & Remove the bookmark by pinching only its top edge & 1 & Top edge of the bookmark \\
8 & Insert a wire into the small hole in the table & 1 & Hole in the table \\
9 & Connect the HDMI cable to the monitor & 1 & HDMI port \\
10 & Turn off the external electrical outlet & 1 & Outlet switch \\
11 & Unplug the charger and wrap the cable around it & 0 &  \\
12 & Pack up the motherboard & 1 & Board edge / connector \\
13 & Insert the key into the keyring$^{\ast}$ & 1 & Keyring gap \\
14 & Staple two pages together & 1 & Page corner under the stapler \\
\multicolumn{4}{@{}l}{\textit{Kitchen}} \\
15 & Pour water into the teapot up to the target line & 1 & Target line on the teapot \\
16 & Open the cabinet, find the box of rice, check its expiration date, put it back & 1 & Expiration date print \\
17 & Fridge: take out the strawberries, wash one, remove its stem, put it back in the dish & 1 & Stem base of the strawberry \\
18 & Wash hands and dry them with a paper towel & 0 &  \\
19 & Throw the paper towel into the trash bin & 0 &  \\
\multicolumn{4}{@{}l}{\textit{Meeting room}} \\
20 & Do the exercises (set B) at the table & 7 & Pen tip on the sheet (see Exercises) \\
\bottomrule
\end{tabular}
\captionof{table}{\new{\textbf{GS2 (Scene 1, multi-space office): office, kitchen and meeting room (low disturbance).} The two kitchen steps (rice box, strawberry) are done in either order.}}\label{tab:supp_script_JS2}
\end{center}
\par\medskip

\begin{center}\scriptsize\setlength{\tabcolsep}{2.5pt}\renewcommand{\arraystretch}{0.95}\captionsetup{font=scriptsize,hypcap=false}
\begin{tabular}{@{}r>{\raggedright\arraybackslash}p{3.85cm}c>{\raggedright\arraybackslash}p{2.55cm}@{}}
\toprule \# & Task & \shortstack{Scripted\\\pva events} & Precise visual target \\ \midrule
\multicolumn{4}{@{}l}{\textit{Library}} \\
1 & Calibration on the phone app$^\dagger$ & 1 & Calibration dot \\
\multicolumn{4}{@{}l}{\textit{Building entrance}} \\
2 & Plug the key into the building door and open it & 1 & Keyhole \\
\multicolumn{4}{@{}l}{\textit{Corridor}} \\
3 & Anchor the door with the wedge, then go to the office reading the room number on each door \emph{(light jog)} & 1 & Room-number plates \\
\multicolumn{4}{@{}l}{\textit{Office}} \\
4 & Open the office door with the key & 1 & Keyhole \\
5 & Turn on only one of the two light switches (room stays dim)$^{\ast}$ & 1 & Switch \\
6 & Pull the chair and sit down & 0 &  \\
7 & Slide a paperclip onto a specific page at the marked line \emph{(rock the chair side to side)} & 1 & Marked line \\
8 & Eyes on the marked line, take the glasses off and put them back on$^{\ast}$ & 0 &  \\
9 & Insert the bookmark at the target line, remove it by pinching its top edge & 2 & Target line; bookmark top edge \\
10 & Copy the book name onto the paper \emph{(shift weight hip to hip)} & 1 & Pen tip / title \\
11 & Dial a given phone number on the phone \emph{(walk in a circle)} & 1 & Keypad digits \\
12 & Assemble the SD card and plug it into the connector \emph{(stand on one leg)} & 1 & SD slot \\
13 & Stand up, pin the paper on the wall under the 3 pins & 1 & Pin point \\
\multicolumn{4}{@{}l}{\textit{Corridor}} \\
14 & Take the SD card to the library, reading its label on the way$^{\ast}$ \emph{(light jog)} & 1 & SD-card label \\
\multicolumn{4}{@{}l}{\textit{Library}} \\
15 & Pull the chair and sit down & 0 &  \\
16 & Connect the SD-card connector to the laptop \emph{(swivel the chair half a turn and back)} & 1 & Laptop port \\
17 & Copy the whiteboard note onto the paper, alternating board and paper 6 times \emph{(stand and march in place)} & 1 & Whiteboard words / pen tip \\
18 & Erase the words on the whiteboard & 1 & Words being erased \\
19 & Eyes on the last word written, take the glasses off and put them back on$^{\ast}$ & 0 &  \\
20 & Stand up & 0 &  \\
\multicolumn{4}{@{}l}{\textit{Tea room}} \\
21 & Turn on both light switches and put the trash into the bin \emph{(walk in place)} & 1 & Switches \\
22 & Sit at the table, pour water into the teapot up to the target line$^{\ast}$ \emph{(stand on one leg)} & 1 & Target line \\
23 & Put the batteries in the correct order & 1 & Polarity marks \\
24 & Wire the motherboard on the table & 1 & Connector \\
\multicolumn{4}{@{}l}{\textit{Library}} \\
25 & Do the exercises (set A); copy each answer onto the whiteboard & 7 & Pen tip on the sheet; marker on the board \\
26 & Tell the recorder, sit still and look straight ahead for 30 s & 0 &  \\
\bottomrule
\end{tabular}
\captionof{table}{\new{\textbf{GS3 (Scene 1, multi-space office): GS1 rooms with disturbances (high disturbance).} Steps with a movement are done while performing it. The whiteboard copy happens before or after the tea room depending on the participant.}}\label{tab:supp_script_JS3}
\end{center}
\par\medskip

\begin{center}\scriptsize\setlength{\tabcolsep}{2.5pt}\renewcommand{\arraystretch}{0.95}\captionsetup{font=scriptsize,hypcap=false}
\begin{tabular}{@{}r>{\raggedright\arraybackslash}p{3.85cm}c>{\raggedright\arraybackslash}p{2.55cm}@{}}
\toprule \# & Task & \shortstack{Scripted\\\pva events} & Precise visual target \\ \midrule
\multicolumn{4}{@{}l}{\textit{Library}} \\
1 & Calibration on the phone app$^\dagger$ & 1 & Calibration dot \\
\multicolumn{4}{@{}l}{\textit{Hallway}} \\
2 & Read the lab poster on the hallway board \emph{(jog lightly in place)} & 1 & Poster text \\
\multicolumn{4}{@{}l}{\textit{Kitchen}} \\
3 & Open the cabinet, find the box of rice, check its expiration date, put it back \emph{(march in place)} & 1 & Expiration date print \\
4 & Eyes on the expiration date, take the glasses off and put them back on$^{\ast}$ & 0 &  \\
5 & Pour water into the teapot up to the target line \emph{(shift weight foot to foot)} & 1 & Target line \\
6 & Wash and dry hands, throw the towel into the bin & 0 &  \\
\multicolumn{4}{@{}l}{\textit{Corridor}} \\
7 & Read the door numbers on the way to the office \emph{(slight jog)} & 1 & Door-number plates \\
\multicolumn{4}{@{}l}{\textit{Office}} \\
8 & Hang the penguin figurine on the wall \emph{(stand on one leg)} & 1 & Hook \\
9 & Crouch under the table for the scooter cable and plug it into the socket on the table \emph{(crouch)} & 1 & Socket / plug \\
10 & Pull out the chair and sit down & 0 &  \\
11 & Erase the words on the paper with blue white-out \emph{(rock the chair back and forth)} & 1 & Words under the tip \\
12 & Insert a wire into the small hole in the table$^{\ast}$ & 1 & Hole \\
13 & Connect the HDMI cable to the monitor \emph{(swivel the chair left and right)} & 1 & HDMI port \\
14 & Insert the key into the keyring & 1 & Keyring gap \\
15 & Open the door when someone knocks, come back and sit down$^{\ast}$ & 0 &  \\
16 & Assemble the SD card and plug it into the connector & 1 & SD slot \\
17 & Turn off the external electrical outlet & 1 & Outlet switch \\
18 & Pack up the motherboard and put the AirPods back into the case \emph{(shift weight foot to foot)} & 1 & AirPods slot \\
\multicolumn{4}{@{}l}{\textit{Corridor}} \\
19 & Take the SD card to the library; glasses off and back on with one hand only$^{\ast}$ \emph{(light jog)} & 0 &  \\
\multicolumn{4}{@{}l}{\textit{Library}} \\
20 & Sit down and connect the SD-card connector to the laptop & 1 & Laptop port \\
21 & Copy the whiteboard note onto the paper while the other person erases part of the board & 1 & Whiteboard words / pen tip \\
22 & Staple two pages together$^{\ast}$ & 1 & Page corner \\
23 & Do the exercises (set B); copy each answer onto the whiteboard & 7 & Pen tip; marker on the board \\
24 & Tell the recorder, sit still and look straight ahead for 30 s & 0 &  \\
\bottomrule
\end{tabular}
\captionof{table}{\new{\textbf{GS4 (Scene 1, multi-space office): GS2 rooms with disturbances (high disturbance).} Steps with a movement are done while performing it.}}\label{tab:supp_script_JS4}
\end{center}
\par\medskip

\begin{center}\scriptsize\setlength{\tabcolsep}{2.5pt}\renewcommand{\arraystretch}{0.95}\captionsetup{font=scriptsize,hypcap=false}
\begin{tabular}{@{}r>{\raggedright\arraybackslash}p{3.85cm}c>{\raggedright\arraybackslash}p{2.55cm}@{}}
\toprule \# & Task & \shortstack{Scripted\\\pva events} & Precise visual target \\ \midrule
\multicolumn{4}{@{}l}{\textit{Electrical engineering bench}} \\
1 & Calibration on the phone app & 1 & Calibration dot \\
2 & Locate the drawer marked with orange tape & 1 & Orange tape on the drawer handle \\
3 & Grab the orange(-taped) cutter from the drawer & 0 & Cutter handle \\
4 & Push the drawer back & 0 &  \\
\multicolumn{4}{@{}l}{\textit{Wire-spool wall}} \\
5 & Cut the white wire at the dot mark & 1 & Dot mark on the wire / cutter jaws on it \\
6 & Cut the yellow and the blue wire at their dot marks & 2 & Dot mark / cutter jaws \\
7 & Put down the yellow wire & 0 &  \\
\multicolumn{4}{@{}l}{\textit{Walk}} \\
8 & Bring the white and blue wire to the bench & 0 &  \\
\multicolumn{4}{@{}l}{\textit{Bench}} \\
9 & Take out previously clamped wires / clamp the new ones in the alligator clips & 1 & Alligator-clip jaws on the wire end \\
10 & Plug each end of the red-black wire into its socket & 1 & Socket opening \\
\multicolumn{4}{@{}l}{\textit{Outside}} \\
11 & Push the red broom handle into the wall clip & 1 & Wall clip \\
\multicolumn{4}{@{}l}{\textit{Grey drawer cabinet}} \\
12 & Find the drawer labelled `WASHER \#8', take 5 washers & 1 & `WASHER \#8' label, then washers \\
13 & Take one alcohol-wipe packet, put it in the pocket & 1 & Packet at the box opening \\
\multicolumn{4}{@{}l}{\textit{Room floor}} \\
14 & Locate the X mark and the rectangle on the floor & 1 & Tape X mark \\
15 & Put the washers on the X and the 4 corners of the rectangle & 1 & Mark receiving the washer \\
\multicolumn{4}{@{}l}{\textit{Wall rack}} \\
16 & Find the yellow wire with a knot & 1 & Knot on the yellow lead \\
\multicolumn{4}{@{}l}{\textit{Walk}} \\
17 & Bring it to the bench & 0 &  \\
\multicolumn{4}{@{}l}{\textit{Bench}} \\
18 & Untangle the knot & 1 & Knot loop at the fingertips \\
19 & Wipe the mark off the wire with the alcohol wipe & 1 & Packet tear notch, then the dot under the wipe \\
\multicolumn{4}{@{}l}{\textit{Sink}} \\
20 & Take the trash to the sink & 0 &  \\
21 & Throw the trash away and wash hands & 0 &  \\
\multicolumn{4}{@{}l}{\textit{Bench}} \\
22 & Sort the coloured wire pieces into the trays of the matching colour & 1 & Tray receiving the piece \\
23 & Pull down the hanging yellow charger box & 1 & Top of the yellow box / its cable \\
\multicolumn{4}{@{}l}{\textit{Bench shelf}} \\
24 & Locate the white machine and plug its cable into the top socket & 1 & Socket receiving the plug \\
25 & Once the machine lights up, turn its four knobs & 1 & The knob under the fingertip \\
\multicolumn{4}{@{}l}{\textit{Bench}} \\
26 & Copy the first-row number onto a piece of paper & 1 & Pen tip on the paper / display digits \\
\bottomrule
\end{tabular}
\captionof{table}{\new{\textbf{MS1 (Scene 2, electrical engineering bench), script 1.}}}\label{tab:supp_script_MS1}
\end{center}
\par\medskip

\begin{center}\scriptsize\setlength{\tabcolsep}{2.5pt}\renewcommand{\arraystretch}{0.95}\captionsetup{font=scriptsize,hypcap=false}
\begin{tabular}{@{}r>{\raggedright\arraybackslash}p{3.85cm}c>{\raggedright\arraybackslash}p{2.55cm}@{}}
\toprule \# & Task & \shortstack{Scripted\\\pva events} & Precise visual target \\ \midrule
\multicolumn{4}{@{}l}{\textit{Electrical engineering bench}} \\
1 & Calibration on the phone app$^\dagger$ & 1 & Calibration dot \\
\multicolumn{4}{@{}l}{\textit{Table}} \\
2 & Locate the measuring tape on the table & 1 & Tape-measure case \\
3 & Walk to the other side of the table, measure its width, secure the tape & 1 & Tape hook on the far edge, graduation at the near edge \\
4 & Copy the width onto the piece of paper & 1 & Pen tip on the answer line \\
5 & Put the tape back & 0 &  \\
6 & Measure the black block with the caliper and write its width/length on the paper$^\dagger$ & 2 & Caliper jaws on the block edge; LCD reading \\
\multicolumn{4}{@{}l}{\textit{---}} \\
7 & Breadboard: locate breadboard, 10 $\Omega$ resistor, red and yellow LEDs, plug them in$^{\circ}$ & 0 &  \\
\multicolumn{4}{@{}l}{\textit{Walk}} \\
8 & Walk outside & 0 &  \\
\multicolumn{4}{@{}l}{\textit{Outside}} \\
9 & Grab the grey broom, sweep 5 times, put it back in the wall clip & 1 & Wall clip receiving the handle \\
\multicolumn{4}{@{}l}{\textit{Grey drawer cabinet}} \\
10 & Locate the white charger in the grey drawer & 1 & The charger in the drawer \\
\multicolumn{4}{@{}l}{\textit{Bench}} \\
11 & Bring it to the bench and locate the AirPods case on the shelf & 1 & AirPods case \\
12 & Plug the USB-C cable into the case and the charger into the socket & 2 & USB-C port; socket holes \\
\multicolumn{4}{@{}l}{\textit{Table}} \\
13 & Open the green toolbox, take the tweezers and pick the tiny blue parts into the marked spot$^\dagger$ & 2 & Tweezer tips on the tiny part; drop spot \\
\multicolumn{4}{@{}l}{\textit{Tool cabinet}} \\
14 & Locate the drawer with the blue tape, grab the box with the blue tape, push the drawer back & 1 & Blue tape marker / label \\
\multicolumn{4}{@{}l}{\textit{Bench}} \\
15 & Pick the green screwdriver from the set & 1 & Green screwdriver / bit slot \\
\multicolumn{4}{@{}l}{\textit{Shelf}} \\
16 & Unscrew the screw & 1 & Screw head at the screwdriver tip \\
17 & Screw it back in & 1 & Screw hole \\
\multicolumn{4}{@{}l}{\textit{Bench}} \\
18 & Put the green screwdriver back in its slot & 1 & Empty slot in the set \\
\multicolumn{4}{@{}l}{\textit{Chair}} \\
19 & Untie and tie your shoe & 1 & Shoelace / knot \\
\bottomrule
\end{tabular}
\captionof{table}{\new{\textbf{MS2 (Scene 2, electrical engineering bench), script 2.} In the checked videos no participant did the breadboard step, and all did a toolbox-and-tweezers task and a caliper task that are not in the script; the order of the bench tasks varies.}}\label{tab:supp_script_MS2}
\end{center}
\par\medskip

\begin{center}\scriptsize\setlength{\tabcolsep}{2.5pt}\renewcommand{\arraystretch}{0.95}\captionsetup{font=scriptsize,hypcap=false}
\begin{tabular}{@{}r>{\raggedright\arraybackslash}p{3.85cm}c>{\raggedright\arraybackslash}p{2.55cm}@{}}
\toprule \# & Task & \shortstack{Scripted\\\pva events} & Precise visual target \\ \midrule
\multicolumn{4}{@{}l}{\textit{Bench}} \\
1 & Calibration on the phone app$^\ddagger$ & 1 & Calibration dot \\
\multicolumn{4}{@{}l}{\textit{Table}} \\
2 & Pick up the instruction sheet (drawing + measurement lines) and read it$^\ddagger$ & 0 &  \\
\multicolumn{4}{@{}l}{\textit{Shelf by the door}} \\
3 & Fetch an item from the open shelf by the room door (wood pieces)$^\ddagger$ & 1 & The item on the shelf \\
\multicolumn{4}{@{}l}{\textit{Other room}} \\
4 & Walk to the next room and take a tool from the red tool cart$^\ddagger$ & 1 & Drawer / tool in the red cart \\
\multicolumn{4}{@{}l}{\textit{Table}} \\
5 & Get the green toolbox from under the table and open it$^\ddagger$ & 0 &  \\
6 & Take small parts out of the clear containers / bags and assemble them$^\ddagger$ & 1 & Small part at the fingertips \\
7 & Use the hammer on the piece$^\ddagger$ & 1 & Hammer head / contact point \\
\multicolumn{4}{@{}l}{\textit{Wire-spool wall}} \\
8 & Cut a piece of wire at the wire-spool wall$^\ddagger$ & 1 & Wire at the cutter jaws \\
\multicolumn{4}{@{}l}{\textit{Table}} \\
9 & Measure with the multimeter (probes on the part) and read the display$^\ddagger$ & 2 & Probe tips on the contacts; display digits \\
10 & Write the reading on the instruction sheet$^\ddagger$ & 1 & Pen tip on the answer line \\
11 & Measure the piece with the caliper$^\ddagger$ & 1 & Caliper jaws on the edge; LCD \\
12 & Write the caliper value on the sheet$^\ddagger$ & 1 & Pen tip on the answer line \\
13 & Handle / tie the small part, pack up$^\ddagger$ & 0 &  \\
\bottomrule
\end{tabular}
\captionof{table}{\new{\textbf{MS3 (Scene 2, electrical engineering bench), script 3.}}}\label{tab:supp_script_MS3}
\end{center}
\par\medskip

\begin{center}\scriptsize\setlength{\tabcolsep}{2.5pt}\renewcommand{\arraystretch}{0.95}\captionsetup{font=scriptsize,hypcap=false}
\begin{tabular}{@{}r>{\raggedright\arraybackslash}p{3.85cm}c>{\raggedright\arraybackslash}p{2.55cm}@{}}
\toprule \# & Task & \shortstack{Scripted\\\pva events} & Precise visual target \\ \midrule
\multicolumn{4}{@{}l}{\textit{Bench 1}} \\
1 & Calibration on the phone app & 1 & Calibration dot \\
2 & Wear gloves & 1 & Glove cuff / fingers \\
3 & Unscrew the cap of the distilled-water bottle & 1 & Bottle cap \\
4 & Pipette 120 / 150 $\mu$L into the PCR tubes & 2 & Pipette tip at the tube opening; volume dial \\
\multicolumn{4}{@{}l}{\textit{Bench 2}} \\
5 & Place the two tubes symmetrically in the mini-centrifuge and spin down three times & 2 & Tube slots in the rotor \\
6 & Record the position number of the tube & 1 & Number / pen tip on the paper \\
7 & Pipette 200 $\mu$L from the tube into the beaker$^\dagger$ & 1 & Pipette tip at the beaker \\
8 & Open the lids of the two Petri dishes & 2 & Petri-dish lid edge \\
9 & Place a coverslip in the other Petri dish with tweezers & 2 & Coverslip edge at the tweezer tips \\
10 & Pour the water from the beaker into the dish to cover the glass & 1 & Liquid level over the coverslip \\
11 & Check the number on the beaker$^{\ast}$ & 1 & Beaker graduation \\
\multicolumn{4}{@{}l}{\textit{Sink / bin}} \\
12 & Wash out & 0 &  \\
\multicolumn{4}{@{}l}{\textit{---}} \\
13 & Record on paper$^{\circ}$ & 0 &  \\
\multicolumn{4}{@{}l}{\textit{Bench 1}} \\
14 & With the 5 ml serological pipette, pipette 5 / 4 / 3 ml into the small glass, then pour into the dish & 3 & Graduation on the serological pipette; tip at the glass \\
15 & Wash out$^{\ast}$ & 0 &  \\
16 & Check the number on the beaker$^{\ast}$ & 1 & Beaker graduation \\
\bottomrule
\end{tabular}
\captionof{table}{\new{\textbf{WL1 (Scene 3, biochemistry wet lab; gloves).}}}\label{tab:supp_script_WL1}
\end{center}
\par\medskip

\begin{center}\scriptsize\setlength{\tabcolsep}{2.5pt}\renewcommand{\arraystretch}{0.95}\captionsetup{font=scriptsize,hypcap=false}
\begin{tabular}{@{}r>{\raggedright\arraybackslash}p{3.85cm}c>{\raggedright\arraybackslash}p{2.55cm}@{}}
\toprule \# & Task & \shortstack{Scripted\\\pva events} & Precise visual target \\ \midrule
\multicolumn{4}{@{}l}{\textit{Cable machine}} \\
1 & Walk to the machine with the red handle, push the handle down, and align the metal arm with the number 5 & 2 & Red handle; number 5 on the metal arm \\
2 & Find the weight 4.5 on the same machine and set the red weight knob to it & 1 & 4.5 mark at the red knob \\
\multicolumn{4}{@{}l}{\textit{Equipment rack}} \\
3 & Find the black handle at the top of the rack and take it off & 1 & Black handle on its hook \\
\multicolumn{4}{@{}l}{\textit{Cable machine}} \\
4 & Clip the handle securely onto the machine's metal hook & 1 & Clip and hook \\
5 & Pull the handle toward you five times, letting it return each time & 1 (5) & Handle (one event, or one per pull) \\
\multicolumn{4}{@{}l}{\textit{Free weights}} \\
6 & Find two 5\,kg plates, carry them one at a time, and slide them onto the bar & 3 & 5\,kg label; bar sleeve \\
7 & Take two collars from the white bucket and attach one to each side of the bar & 3 & Collar on the bar sleeve \\
\multicolumn{4}{@{}l}{\textit{Bench}} \\
8 & Perform two bench-press repetitions and return the bar to its rest & 0 &  \\
\multicolumn{4}{@{}l}{\textit{Weight machines}} \\
9 & Find a machine that is not in use and stand in front of it & 0 &  \\
10 & Set the selector to the second-lightest weight and perform two repetitions & 1 & Selector pin at the weight plate \\
\multicolumn{4}{@{}l}{\textit{Lockers}} \\
11 & Find the far-right locker in the top row and turn its combination dials to 3090 & 2 & Locker; dial digits \\
\multicolumn{4}{@{}l}{\textit{Wall bar}} \\
12 & Pull the removable bar out of its wall holder and secure it in another holder & 2 & Bar end; holder opening \\
\multicolumn{4}{@{}l}{\textit{Yoga mats}} \\
13 & Take a yoga mat from storage and lay it flat in an open space & 1 & Mat on the hanger \\
14 & Do one push-up on the mat & 0 &  \\
15 & Stand up and hang the mat back on its hanger & 2 & The mat's two holes on the hanger pegs \\
\multicolumn{4}{@{}l}{\textit{Rope rack}} \\
16 & Find the yellow-and-black jump rope and untangle its knot & 3 & Rope on the rack; knots \\
17 & Put the rope back & 0 &  \\
18 & Take down the black jump rope and untangle its knots the same way & 2 & Knots \\
\multicolumn{4}{@{}l}{\textit{Walk}} \\
19 & Return the rope and walk to the water refill station & 0 &  \\
\multicolumn{4}{@{}l}{\textit{Water station}} \\
20 & Hold the water bottle upright and unscrew the cap completely & 1 & Cap thread \\
21 & Fill the bottle under the dispenser, stop the flow, and screw the cap back on & 2 & Water level; cap thread \\
\bottomrule
\end{tabular}
\captionof{table}{\new{\textbf{GYM (Scene 4, gym weight room).} The five pulls count as one scripted event (or five); each rope has two knots.}}\label{tab:supp_script_GYM}
\end{center}
\par\medskip

\begin{center}\scriptsize\setlength{\tabcolsep}{2.5pt}\renewcommand{\arraystretch}{0.95}\captionsetup{font=scriptsize,hypcap=false}
\begin{tabular}{@{}>{\raggedright\arraybackslash}p{2.45cm}>{\raggedright\arraybackslash}p{2.6cm}>{\raggedright\arraybackslash}p{2.6cm}@{}}
\toprule Task (tier) & Set A (GS1, GS3) & Set B (GS2, GS4) \\ \midrule
Read a passage and circle the answer keywords (L4) & Honeybees passage; queen, nectar, wax cells, pollen & Water-cycle passage; evaporate, condensation, precipitation, oceans and lakes \\
Solve equations, showing the substeps (L3 / L4) & x$^2$+1=5; 2x+3=11; (x$-$2)(x+3)=0; 3(x+4)$-$2x & x$^2$$-$3=6; 3x$-$2=13; (x$-$4)(x+1)=0; 2(x+5)$-$3x \\
Fill out an intake form (small character boxes) (L4) & ID, DOB, age, checkboxes & ID, DOB, session number, checkboxes \\
Copy a reference figure (L4) & House figure & Rocket figure \\
Plot points and draw a line (L5) & (2,3), ($-$1,$-$2), (0,4); y = x + 1 & (3,1), ($-$2,$-$3), (0,4); y = x $-$ 2 \\
Trace, connect dots, shade (L4 / L5) & Spiral + star; dots 1$\rightarrow$10$\rightarrow$1; shade circle & Hexagon + lightning bolt; dots 1$\rightarrow$8$\rightarrow$1; shade triangle \\
Label a diagram (L4) & Plant: flower, leaf, stem, roots & Tree: canopy, branch, trunk, roots \\
\bottomrule
\end{tabular}
\captionof{table}{\new{\textbf{Pen-and-paper exercises} that form the last step of every GS script, done at a table. Each sheet is a small-target writing or drawing task; the tier (L3--L5) is the intended level of visual precision. The sheets are shown in \cref{fig:exercise_sheets,fig:exercise_sheets_b}.}}\label{tab:supp_exercises}
\end{center}
\begin{figure*}[t]
  \centering
  \begin{minipage}[t]{0.243\linewidth}\centering\includegraphics[page=1,width=\linewidth,trim=18 24 18 6,clip]{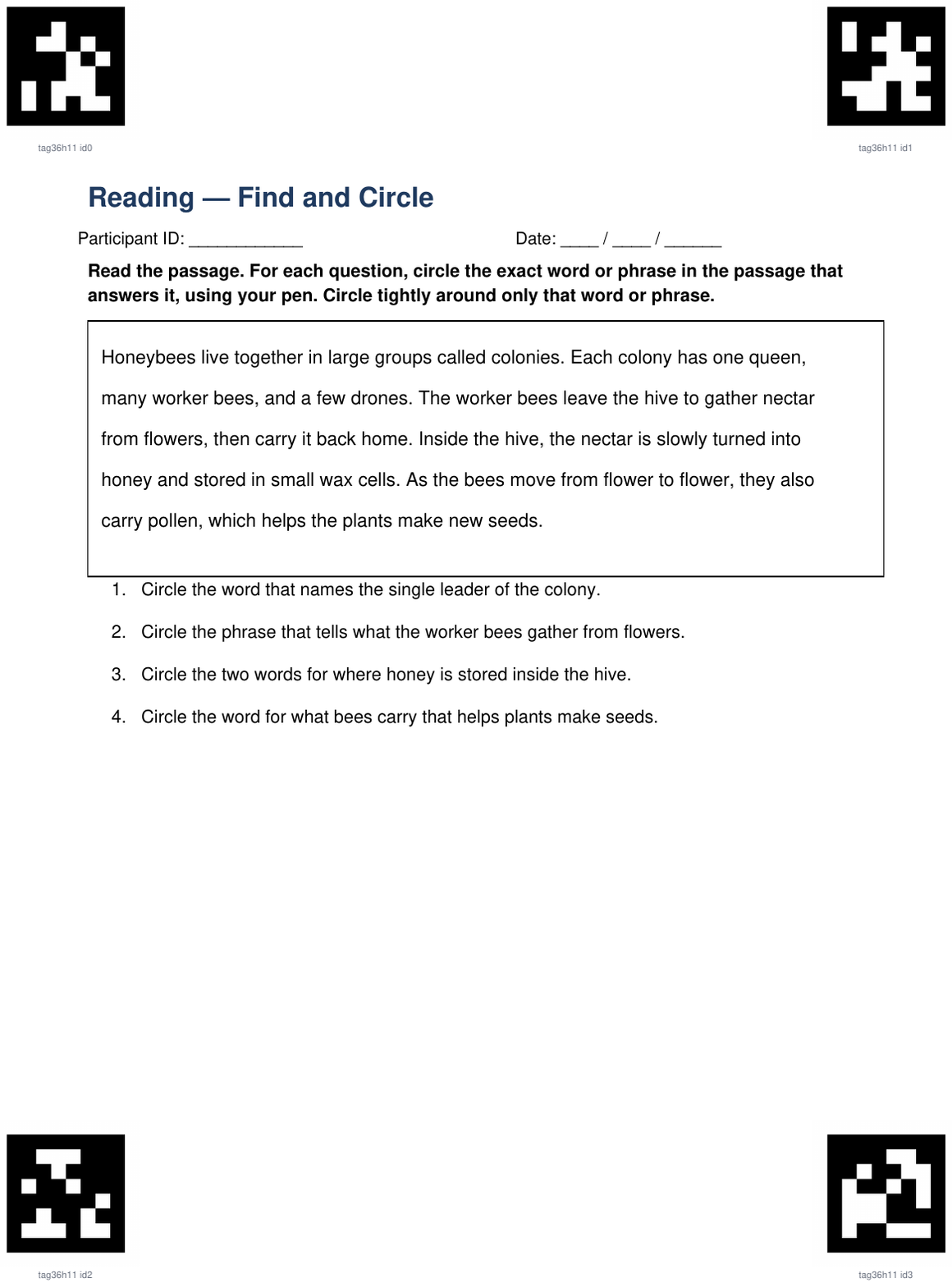}\\[-1pt]{\scriptsize (a) Reading: find and circle}\end{minipage}\hfill\begin{minipage}[t]{0.243\linewidth}\centering\includegraphics[page=2,width=\linewidth,trim=18 24 18 6,clip]{figures/exercises/set_a.pdf}\\[-1pt]{\scriptsize (b) Mathematics: show your work}\end{minipage}\hfill\begin{minipage}[t]{0.243\linewidth}\centering\includegraphics[page=3,width=\linewidth,trim=18 24 18 6,clip]{figures/exercises/set_a.pdf}\\[-1pt]{\scriptsize (c) Fill out the form}\end{minipage}\hfill\begin{minipage}[t]{0.243\linewidth}\centering\includegraphics[page=4,width=\linewidth,trim=18 24 18 6,clip]{figures/exercises/set_a.pdf}\\[-1pt]{\scriptsize (d) Copy the figure}\end{minipage}\\[4pt]
  \begin{minipage}[t]{0.243\linewidth}\centering\includegraphics[page=5,width=\linewidth,trim=18 24 18 6,clip]{figures/exercises/set_a.pdf}\\[-1pt]{\scriptsize (e) Plot on the grid}\end{minipage}\hspace{0.0093\linewidth}\begin{minipage}[t]{0.243\linewidth}\centering\includegraphics[page=6,width=\linewidth,trim=18 24 18 6,clip]{figures/exercises/set_a.pdf}\\[-1pt]{\scriptsize (f) Trace, connect, shade}\end{minipage}\hspace{0.0093\linewidth}\begin{minipage}[t]{0.243\linewidth}\centering\includegraphics[page=7,width=\linewidth,trim=18 24 18 6,clip]{figures/exercises/set_a.pdf}\\[-1pt]{\scriptsize (g) Label the diagram}\end{minipage}\hspace*{\fill}
  \caption{\todo{\textbf{Pen-and-paper exercise sheets, set A} (last step of GS1 and GS3; \cref{tab:supp_exercises}). The sheets are handed to the participant one at a time; each states its goal in writing, and the instructor gives only that goal without pointing to where to look. The square markers at the corners are AprilTag markers that locate the sheet in the egocentric video.}}
  \label{fig:exercise_sheets}
\end{figure*}

\begin{figure*}[t]
  \centering
  \begin{minipage}[t]{0.243\linewidth}\centering\includegraphics[page=1,width=\linewidth,trim=18 24 18 6,clip]{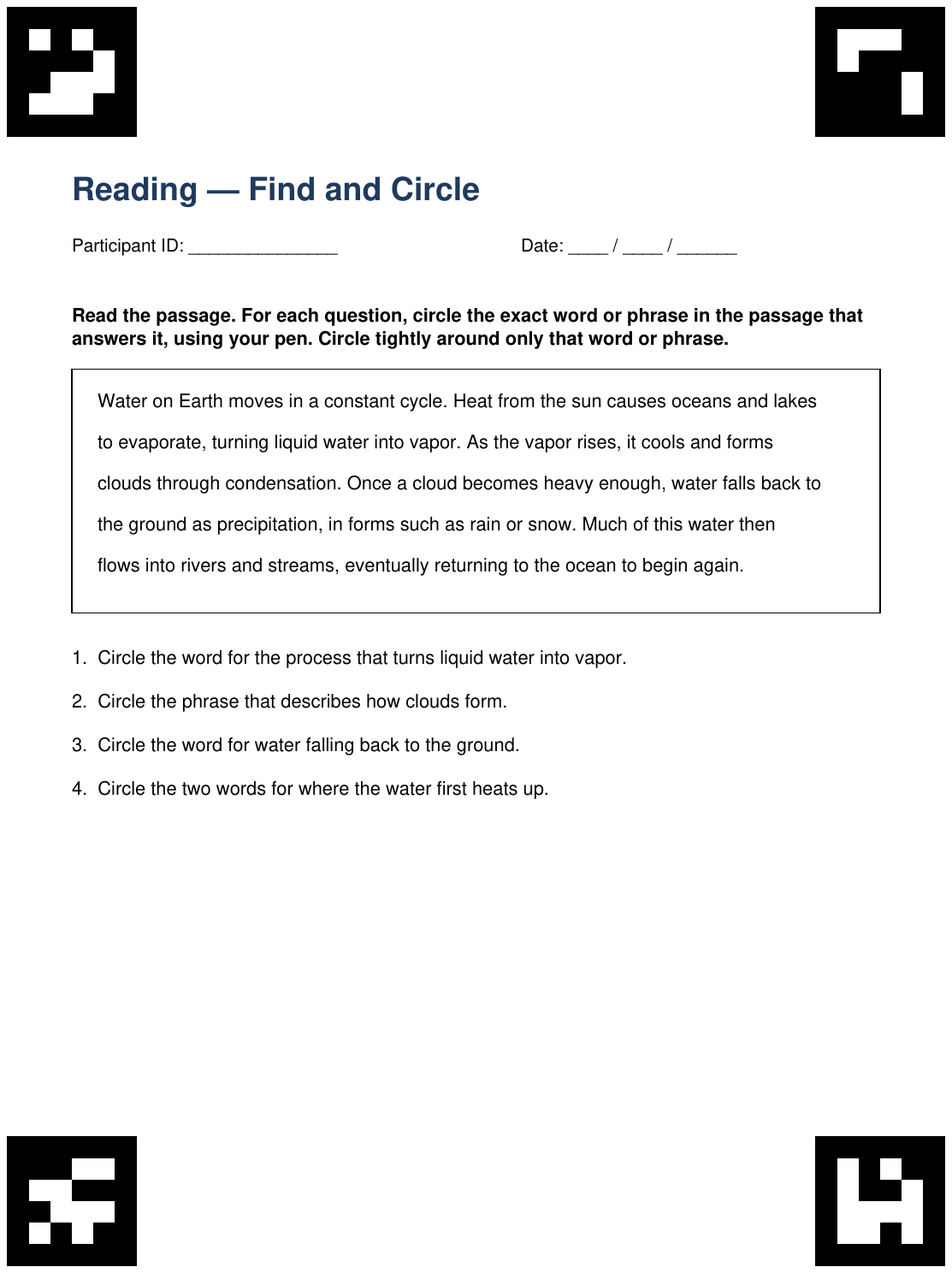}\\[-1pt]{\scriptsize (a) Reading: find and circle}\end{minipage}\hfill\begin{minipage}[t]{0.243\linewidth}\centering\includegraphics[page=2,width=\linewidth,trim=18 24 18 6,clip]{figures/exercises/set_b.pdf}\\[-1pt]{\scriptsize (b) Mathematics: show your work}\end{minipage}\hfill\begin{minipage}[t]{0.243\linewidth}\centering\includegraphics[page=3,width=\linewidth,trim=18 24 18 6,clip]{figures/exercises/set_b.pdf}\\[-1pt]{\scriptsize (c) Fill out the form}\end{minipage}\hfill\begin{minipage}[t]{0.243\linewidth}\centering\includegraphics[page=4,width=\linewidth,trim=18 24 18 6,clip]{figures/exercises/set_b.pdf}\\[-1pt]{\scriptsize (d) Copy the figure}\end{minipage}\\[4pt]
  \begin{minipage}[t]{0.243\linewidth}\centering\includegraphics[page=5,width=\linewidth,trim=18 24 18 6,clip]{figures/exercises/set_b.pdf}\\[-1pt]{\scriptsize (e) Plot on the grid}\end{minipage}\hspace{0.0093\linewidth}\begin{minipage}[t]{0.243\linewidth}\centering\includegraphics[page=6,width=\linewidth,trim=18 24 18 6,clip]{figures/exercises/set_b.pdf}\\[-1pt]{\scriptsize (f) Trace, connect, shade}\end{minipage}\hspace{0.0093\linewidth}\begin{minipage}[t]{0.243\linewidth}\centering\includegraphics[page=7,width=\linewidth,trim=18 24 18 6,clip]{figures/exercises/set_b.pdf}\\[-1pt]{\scriptsize (g) Label the diagram}\end{minipage}\hspace*{\fill}
  \caption{\todo{\textbf{Pen-and-paper exercise sheets, set B} (last step of GS2 and GS4): the same seven tasks as set A (\cref{fig:exercise_sheets}) with different content.}}
  \label{fig:exercise_sheets_b}
\end{figure*}
\section{Ethics, Privacy, and Licensing}
\label{supp:ethics}
\anonhide{\todo{Details of the ethics approval and informed consent are withheld for anonymous review.}}{}

\subsection{Face Anonymization}
\label{supp:egoblur}
Egocentric recordings capture the faces of bystanders, of other participants, and of the wearer in mirrors and reflective surfaces.
We blur them with EgoBlur~\cite{raina2023egoblur}, the face and license-plate anonymization model released for Project Aria recordings.
The face detector is applied to every frame of the RGB stream of every recording, and each detected face box is blurred before frames are extracted for labeling, keyframe clips of candidate \pva events, or benchmark inputs, so annotators and evaluated models only see anonymized frames.
\todo{We use the EgoBlur Gen1 face model.
Because Aria RGB frames are stored rotated by 90$^\circ$, detection runs on the frame rotated upright, and the boxes are rotated back.
We keep detections with a score above 0.7 (lower than the default 0.9, because a manual review found side-view and distant faces scoring between 0.7 and 0.9), after merging overlapping boxes (non-maximum suppression at intersection over union 0.3).
Each box is enlarged by 15\% and blurred with EgoBlur's elliptical box blur (an elliptical mask inside the box, box-filter kernel of half the frame size).
To cover frames in which the detector briefly loses a face, each box is also blurred on the two frames before and after it.
Only the face model is applied; the license-plate model is not used because the recordings are indoors.
The blurred video is re-encoded with H.264 at high quality (CRF 18) at the original frame rate.}
\todo{The threshold was tuned by inspecting one full recording by hand; about 7\% of the frames contain at least one blurred face.}
Blurring changes only image regions around faces.
The IMU, gaze, hand, and EEG streams are not altered, and faces are not \pva targets in our scripts, so the anonymization does not remove any task-relevant target.
\todo{Screens, documents, and other text in the scene are not blurred; the example figures in this paper are cropped to exclude identifying signage.}
\section{\todo{Behavior Detector Algorithm}}
\label{supp:alg}
\Cref{alg:candidates} gives the complete \todo{behavior detector} (Stage~1) summarized in \cref{sec:candidates} and \cref{fig:pipeline} of the main paper.
\begin{algorithm}[t]
  \caption{Candidate \pva interval detection \todo{with multimodal fusion} and keyframe selection}
  \label{alg:candidates}
  \small
  \begin{algorithmic}[1]
    \Require Synchronized RGB frames, \new{generic (uncalibrated) gaze direction $K(t)$}, and IMU resampled to $f{=}10$\,Hz; thresholds $\tau_H, \tau_G, \tau_C$
    \Ensure Candidate \pva events (intervals $\{E_e\}$) with keyframes $\{i^*_e\}$
    \For{each sample $i$}
      \State $S^H_i \gets$ head stability from acceleration variation and RMS angular velocity (1.0\,s window)
      \State $S^G_i \gets$ gaze stability from \new{$\lVert \mathrm{d}K/\mathrm{d}t \rVert_2$} and dispersion \new{of $K$} (0.8\,s window)\new{; offset-invariant, so no per-user calibration}
      \State $N_i, C_i \gets$ number of wearer hands and max.\ hand-detection confidence ($C_i{=}0$ if none)
      \State $z_i \gets \mathbb{I}[S^H_i \ge \tau_H \wedge S^G_i \ge \tau_G \wedge N_i \ge 1 \wedge C_i \ge \tau_C]$ \Comment{multimodal fusion}
    \EndFor
    \State $z \gets \textsc{MedianFilter}(z, 0.5\,\text{s})$
    \State Bridge inactive gaps $\le 0.7$\,s; drop active runs $< 0.6$\,s
    \State Merge active runs separated by $< 2.0$\,s $\Rightarrow$ intervals $\{E_e\}$
    \For{each interval $E_e$}
      \State $Q_i \gets (S^H_i + \epsilon)(S^G_i + \epsilon)(C_i + \epsilon)$ for $i \in E_e$ with $z_i{=}1$
      \State $i^*_e \gets \arg\max_i Q_i$ \Comment{keyframe selection, fusion score $Q_i$}
    \EndFor
    \State \Return $\{(E_e, i^*_e, S^H_{i^*_e}, S^G_{i^*_e}, C_{i^*_e})\}$
  \end{algorithmic}
\end{algorithm}

\Cref{fig:detector_example} of the main paper shows the \todo{behavior detector}'s signals around one key-insertion event, where head stability, gaze stability, and wearer-hand confidence stay above threshold for about 6\,s and the keyframe is placed where their product peaks.
\new{\Cref{fig:detector_trace} shows the \todo{behavior detector}'s signals and decisions over a complete recording.}
\begin{figure*}[t]
  \centering
  \includegraphics[width=\linewidth]{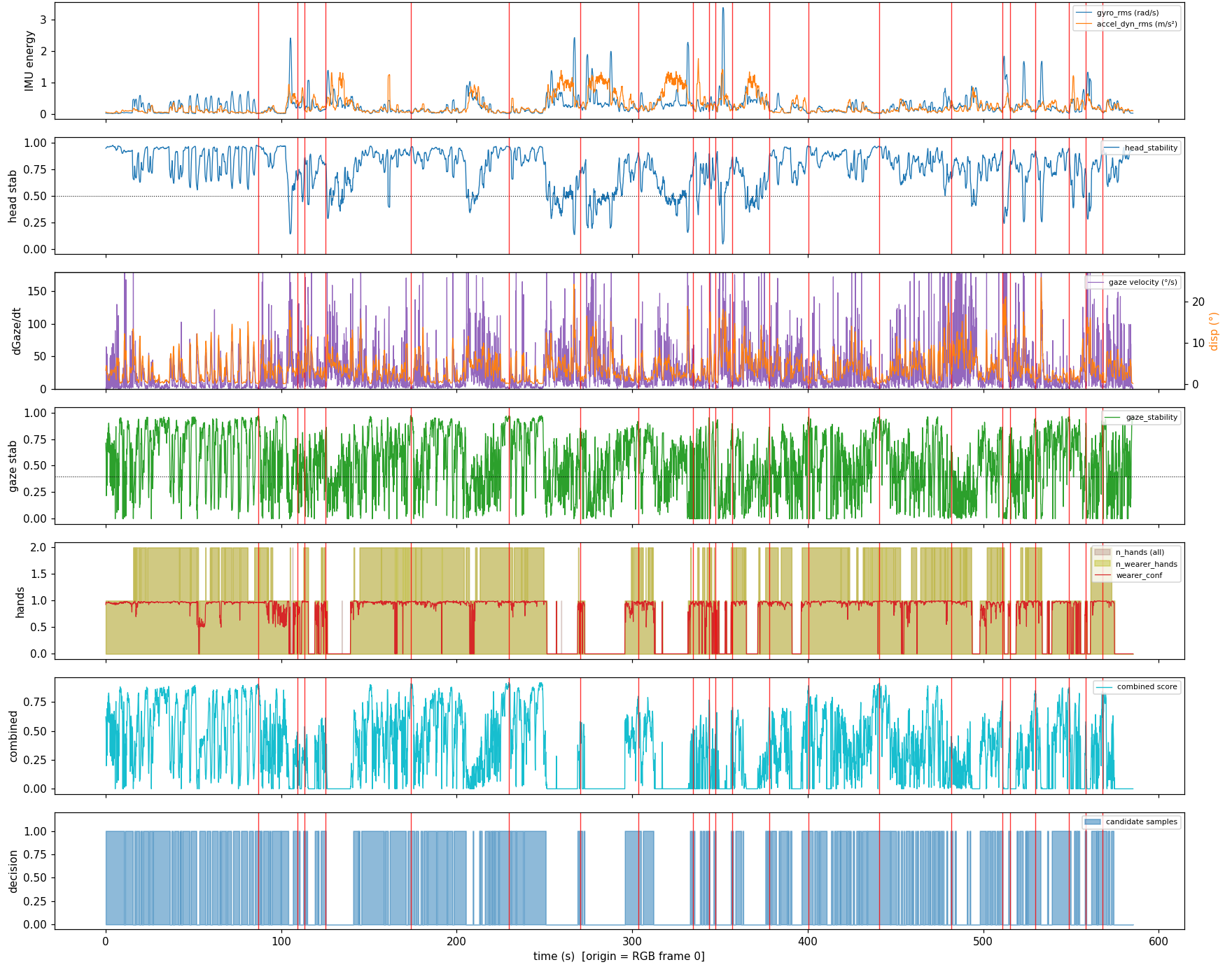}
  \caption{\textbf{\todo{The behavior detector (Stage~1)} on a full recording.}
  One scripted session of about 9.8\,min; time is measured from the first RGB frame.
  From top to bottom: IMU energy (RMS angular velocity and dynamic acceleration); head stability $S^H_i$ with its threshold $\tau_H{=}0.5$ (dotted); gaze velocity $\lVert \mathrm{d}K/\mathrm{d}t \rVert$ and dispersion (right axis), computed from the generic, uncalibrated gaze; gaze stability $S^G_i$ with $\tau_G{=}0.4$; number of detected hands and wearer hands, with wearer-hand confidence $C_i$; the \todo{fusion score} $Q_i$ (\cref{eq:keyframe}); and the samples that pass \todo{multimodal fusion}, $z_i$ (\cref{eq:fusion}).
  Red lines mark the 22 keyframes that remain after temporal filtering and merging.
  Many samples pass the rule, but they collapse into 22 candidate \pva events, so Stage~2 is invoked 22 times for the whole recording.
  No candidate \pva events are proposed while the wearer's hands are out of view (\eg 255--295\,s).}
  \label{fig:detector_trace}
\end{figure*}

\para{Multiple keyframes per event}
A long event can contain several separate moments of precise attention, \eg cutting three wires one after another.
The brief gaze shifts between them are too short to split the event.
We therefore keep the events and $i^*_e$ unchanged and add a keyframe at every distinct attention peak inside $E_e$.
$Q_i$ is smoothed with a 0.3\,s centered running median to give $\tilde Q_i$.
Keyframes are the local maxima of $\tilde Q_i$ within the event that pass \todo{multimodal fusion} ($z_i{=}1$) and satisfy three conditions.
Each peak reaches $\tilde Q_i \ge 0.6$.
Between two consecutive keyframes the score dips by at least 0.2 (topographic prominence), \ie attention is released.
Two keyframes are at least 2\,s apart.
The base keyframe $i^*_e$ is always kept.
A peak within 2\,s of it is merged into it, so the single-keyframe set is a subset of the multi-keyframe set.
Each keyframe also gets a moment window, the width of its peak at half prominence.
This yields \todo{9,824 keyframes for 3,837 events (7,338 for 2,625 in our recordings and 2,486 for 1,212 in AEA; 2.6 per event on average}; most short events keep a single keyframe).

\para{Suppressing other people's hands}
\todo{Every detected hand is treated as the wearer's unless it clearly belongs to another person.
We chose this direction on purpose: another person's hand that is kept only creates a false candidate \pva event, which validation later rejects (C4 requires the wearer's own hand to act on the target), but a wearer hand that is wrongly removed loses a real \pva event without any trace.
The filter relies on a simple fact: the wearer's own shoulders never appear in their egocentric view, so a visible upper body belongs to someone else.
MediaPipe Pose (lite model, up to three poses per frame) runs on every analysis frame, and a pose counts as another person only if
(i)~it shows a face (nose and an eye or ear with visibility $\geq0.5$);
(ii)~it is upright, with the nose above the shoulders and the shoulders above the hips;
(iii)~it spans at least 30\% of the frame height; and
(iv)~it persists for at least three consecutive analysis frames.
The upright and size tests are needed because MediaPipe sometimes builds a false ``person'' from the wearer's own reclined body and a nearby face-like object (a stuffed animal, a face on a screen); such poses are upside down and small (at most 15\% of the frame height, against 38--55\% for a real person in front of the wearer). The persistence test removes poses that appear only in isolated frames.
A detected hand is then assigned to that person if its wrist lies within 0.1 frame heights (aspect-corrected) of one of the person's visible wrist or finger landmarks, or inside the person's torso box (shoulders, elbows, wrists, and hips, widened by 3\% of the frame width), which catches hands whose pose wrist is mislocalized, for example in the lap.
Hands whose wrist lies in the bottom 10\% of the frame, where the wearer's arms enter, are never removed, and when no person passes the tests, no hand is removed.
Earlier versions also used the forearm direction, tracking over time, and the size and height of the hand, but each of these removed some of the wearer's own hands (\eg in top-down grips), so we dropped them.
The filter still misses an instructor who is only partly in view, such as an arm reaching in from the side without a visible face (\cref{supp:criteria}).}

\para{Gloved hands in the wet lab}
\todo{In the wet-lab sessions, participants put on blue nitrile gloves partway through the script.
On 140 hand-labeled wet-lab frames, MediaPipe Hands~\cite{lugaresi2019mediapipe} found none of the 207 gloved wearer hands, and the instructor's bare hands took their place: 26 of the 43 ``wearer'' boxes in gloved frames were the instructor's.
Stage~1 therefore lost the hand cue on the gloved steps (pipetting, opening tubes, dispensing), which are among the most precise, and found false candidate \pva events on the instructor's hands instead.
We process the wet-lab recordings in a glove-aware mode that adds two steps and leaves the rest of the method unchanged.
\emph{Recoloring.}
Blue-glove pixels (HSV hue 95--125, saturation $\geq70$, value $\geq50$, cleaned by morphological opening and closing and slightly dilated) are repainted in a skin tone that keeps the image's shading, and MediaPipe Hands runs on this recolored frame; landmarks, pinch distance, and grip are computed from it as for bare hands.
On the labeled frames, this finds 133 of the 207 gloved wearer hands (64\%, from 0\%).
Because recoloring alone lost bare hands before the gloves were put on, hand tracking runs on both the original and the recolored frame, with two separate trackers, and a hand from the recolored frame is added only if its box overlaps no hand from the original frame (intersection over union below 0.3).
\emph{Instructor rule.}
The wearer counts as gloved when the median share of glove pixels in the lower half of the frame over the preceding 10\,s exceeds 1.5\% (0.05--0.4\% before gloving, 2--10\% when gloved).
While the wearer is gloved, a hand whose box is mostly bare skin (glove pixels $<12\%$, skin pixels $>15\%$ in YCrCb) is assigned to the instructor; a participant who removed the gloves midway stays below the threshold, so their own bare hands are kept.
With this mode, the eight wet-lab recordings yield 205 candidate \pva events with 820 keyframes, against 209 candidate \pva events with 479 keyframes before.
All other recordings use the \todo{behavior detector} unchanged.}

\para{Relation to fixation detection}
Like a fixation detector, Stage~1 ignores scene semantics (apart from hands), but differs in three ways.
Rather than compensating ego-motion with IMU or optic flow as head-mounted fixation detectors must~\cite{kinsman2012ego,larsson2016head,drews2024strategies}, it requires a stable head, so low eye-in-head velocity implies stable gaze in the world; hand evidence restricts candidate \pva events to manual engagement, when gaze guides the hands~\cite{land1999roles,johansson2001eyehand}; and bridging and merging join the fixations and corrective saccades between related points (\eg key tip and keyhole) into one interval of seconds.

\section{Annotation Guidelines and Tooling}
\label{supp:annotation}
\todo{This section extends \cref{sec:annotation} of the main paper.
\Cref{supp:labeling} gives the instructions for labeling our scripted recordings, \cref{supp:edge_cases} the decision rules and edge cases shared by both parts, \cref{supp:aea_annotation} the AEA protocol, interface (\cref{fig:aea_interface}), and the spatial agreement of the annotated targets, and \cref{supp:boundaries} how event boundaries are set.
Agreement on the \pva labels themselves (AEA votes, Fleiss $\kappa=0.38$) and the criterion-level analysis are in \cref{supp:criteria}.}

\subsection{Script-Anchored Labeling Protocol}
\label{supp:labeling}
Our labels start from the recording scripts (\cref{sec:collection} of the main paper).
\new{Before recording, five human experts reviewed every proposed task step of each scene's script, and \todo{a step was included as a scripted \pva event} only if all five agreed that it requires precise visual attention and satisfies C1--C8.}
Each script lists its steps and the number of scripted \pva events expected in each step (\cref{supp:scripts}; \eg 26 steps with 20 scripted events in MS1), and these tables define the ground truth.
The tables are too short to label a clip directly, and participants do not always follow them exactly, so labeling proceeds in three stages with \todo{large commercial VLMs (Claude Opus~5.5 and GPT-5.5)} as assistants and a human as the final judge.

\para{Reference description of each script}
From the script table and the recordings of several participants, the model writes a detailed description of every scripted \pva event:
(i)~what is visible: the key objects and the small foveal target (\eg the dot mark on a wire, the ``washer \#8'' label, the top socket), where the event happens, and what precedes and follows it;
(ii)~what the wearer does: the goal, why looking is needed, which of C1--C8 should hold and why, and which hand acts and which holds; and
(iii)~what varies: steps that participants often merge, split, reorder, or skip, scripted steps that are not \pva (\eg carrying a part to the bench), and common false candidate \pva events such as adjusting the EEG cap, looking around before calibration, idle looking after the script ends, or glancing at machines while walking.
We add annotator notes on how each participant's run differed from the script.

\para{Validation (\taskdet labels)}
For each keyframe of a candidate \pva event and its $\pm$5\,s clip, the model matches the candidate \pva event to a scripted \pva event, or marks it as \emph{unscripted} or as a \emph{transition} between steps. It then describes the objects, the action, whose hands act, and where the gaze lands; judges C1--C8 with evidence (\cref{tab:pva_criteria_main} of the main paper); and labels the candidate \pva event a true positive (TP) or false positive (FP), with a confidence and the matched step.
The sensor signals can support a label but cannot override what the video clearly shows: a stable gaze while pushing with a flat palm is not a \pva event, and neither is a precise action performed by another person.
After each recording, scripted events that no candidate \pva event covers are listed as misses, which gives the share of events that Stage~1 finds.

\para{Localization (\taskloc labels)}
For each TP, a tight ROI $\tgtreg$ is drawn on the keyframe around the foveal target, named in words (\eg ``top socket of the white machine''), with $\tgtpt$ at its center and a visibility flag (visible, occluded, or not visible); coordinates are normalized to $[0,1000]$.
The box does not include the hand, the middle of a held object when the action is aimed at a smaller part of it, or the whole extent of a large object; targets that are hidden or outside the frame are marked as such instead of being guessed.

\subsection{\todo{Decision Rules and Edge Cases}}
\label{supp:edge_cases}
\todo{Each criterion is judged as pass, fail, or uncertain with written evidence, and the overall \pva label must agree with the following rules, applied in order:
(R0)~if the acting hand belongs to another person and there is no joint action (handing over, receiving, guiding), the candidate \pva event is not \pva;
(R1)~if task necessity (C1) fails, it is not \pva;
(R2)~if C1 is uncertain, \todo{C2, C4, and C6} decide and the candidate \pva event is marked borderline;
(R3)~if at least two of C2, C4, and C6 fail, or one fails together with C3 or C8, it is not \pva;
(R4)~if at least two of C2, C4, and C6 pass and none fails, it is \pva;
(R5)~otherwise it is not \pva unless the keyframe lies inside a scripted precise step.
\todo{Under these rules, a candidate \pva event that fails C2 is not \pva unless its keyframe lies inside a scripted precise step, so C2 acts as a necessary criterion (\cref{tab:pva_criteria_main} of the main paper).}
Target size (C2) is judged on the part that matters for the action (the contact, insertion, or alignment point), not on the whole object, and C7 (practice) counts against a candidate \pva event only when practice removes the need to look, never when a small part has to be aligned.

\para{Counted as \pva}
Visual search for a small marker or label (tape on a drawer, a printed label, a dot on a wire) counts even without hand contact.
Every keyframe inside one long precise step (picking washers, tweezing parts, pipetting) counts, and so does fixating the dot of the eye-tracking calibration app.

\para{Not counted as \pva}
Adjusting the EEG headset or the glasses, or a hand in front of the camera; idle looking before calibration or after the script ends; coarse reach-and-grasp of a large object, putting things down, closing drawers or latches; the approach or regrasp 1--2\,s before the precise contact, while gaze is not yet on the contact point; pauses between sub-steps while searching for the next target; walking, sitting down, and washing or drying hands; and careful looking outside any scripted step.

\para{Debatable cases}
Reading a worksheet, an instruction card, or a book meets C2 and C6 while the hand only holds the paper; medium-size gym targets (sliding a plate onto a barbell sleeve, picking a handle from the cable rack) meet C1 while C2 is borderline; and a reach into clutter can be accepted unanimously in AEA (a bowl from a full shelf), although grasping a mug is our example of a C1 failure.
In AEA, near-identical actions can fall on both sides of the majority threshold of three votes (\cref{supp:aea_consistency}), which is one reason the subsets with at least four and with five votes can serve as stricter test sets (\cref{supp:criteria}).}

\subsection{AEA Annotation Protocol and Interface}
\label{supp:aea_annotation}
\new{AEA has no scripts, so its ground truth comes from human consensus.
Five university student annotators independently reviewed the 1,212 \todo{candidate \pva events that Stage~1 found in} the \todo{143} AEA recordings.
For each candidate \pva event, they determined whether it was a valid \pva event, identified its foveal target, and drew a tight ROI around that target; the reference keypoint is the ROI center.
They also gave criterion-level judgments on C1--C8 (\cref{tab:pva_criteria_main} of the main paper).
\todo{Acceptance by at least three of the five annotators defines the \pva label, which yields 621 events; 421 of them are accepted by at least four and 231 by all five, so the unanimous subset can serve as a stricter test set.}

\Cref{fig:aea_interface} shows the review workflow.
Annotators pick a recording from the script list, which also shows their progress, and a keyframe of a candidate \pva event from the event strip.
The context clip shows the video around the candidate \pva event for cases where one image is not enough to decide.
In the answer panel, annotators give the overall \pva label and tick the criteria that support it, and then draw a tight box around the foveal target.
The interface shows the box center, which becomes the target point, so annotators can check it; all coordinates are stored relative to the image size.
C1 asks whether the action would fail or become much more error-prone if the wearer did not look closely at the target, as when inserting a key into a lock but not when grasping a mug. C2 asks whether the target is small compared with the whole field of view; there is no fixed size cutoff.
Annotators decided the overall label from all criteria together, and the ticked criteria record their reasons.

\para{Accepted events}
\Cref{fig:aea_stats} summarizes the 621 accepted events.
Using digital devices, mostly tapping a phone near the start and end of each recording, is the largest activity group (27.2\%), and accepted events also include eating, reading, pouring, cooking, dressing, and handling packages.
The foveal targets vary: on-screen elements account for 24.5\%, followed by food or small discrete items, openings or receptacles, broad surfaces, alignment points, controls, and printed marks.
Fine actions aimed at the target account for 65.2\%; the rest are whole-hand actions (24.3\%) and events without hand contact (10.5\%), so \pva events are not limited to fine manipulation.
Annotators ticked task necessity (C1, 90.6\%) and hand--eye consistency (C4, 77.4\%) most often; motion stability (C8) holds for every candidate \pva event by design, because Stage~1 requires a stable head and gaze.

\para{Inter-annotator agreement}
For the 621 accepted events, we compared the \todo{available} target points of the annotators.
For each annotator, we compare their point with the mean point of the other \todo{annotators}.
The median distance is 1.93$^\circ$, and the median distance between two annotators is 2.39$^\circ$, about the size of the fovea and much smaller than the median target width of 13$^\circ$.
A few points lie farther away: the 95th percentile of the distance is 10.1$^\circ$.
No annotator stands out: the median distance between any two annotators ranges from 1.5$^\circ$ to 3.3$^\circ$.
The annotated points are much closer together than the size of the boxes: their median spread is 5.9\% of the target size, about ten times smaller than the box.
The annotation noise also averages out over several targets: when a gaze correction is fitted to the annotated points, its remaining error falls from 1.89$^\circ$ with one target to 0.78$^\circ$ with eight and 0.50$^\circ$ with twenty.}

\begin{figure*}[t]
  \centering
  \includegraphics[width=\linewidth]{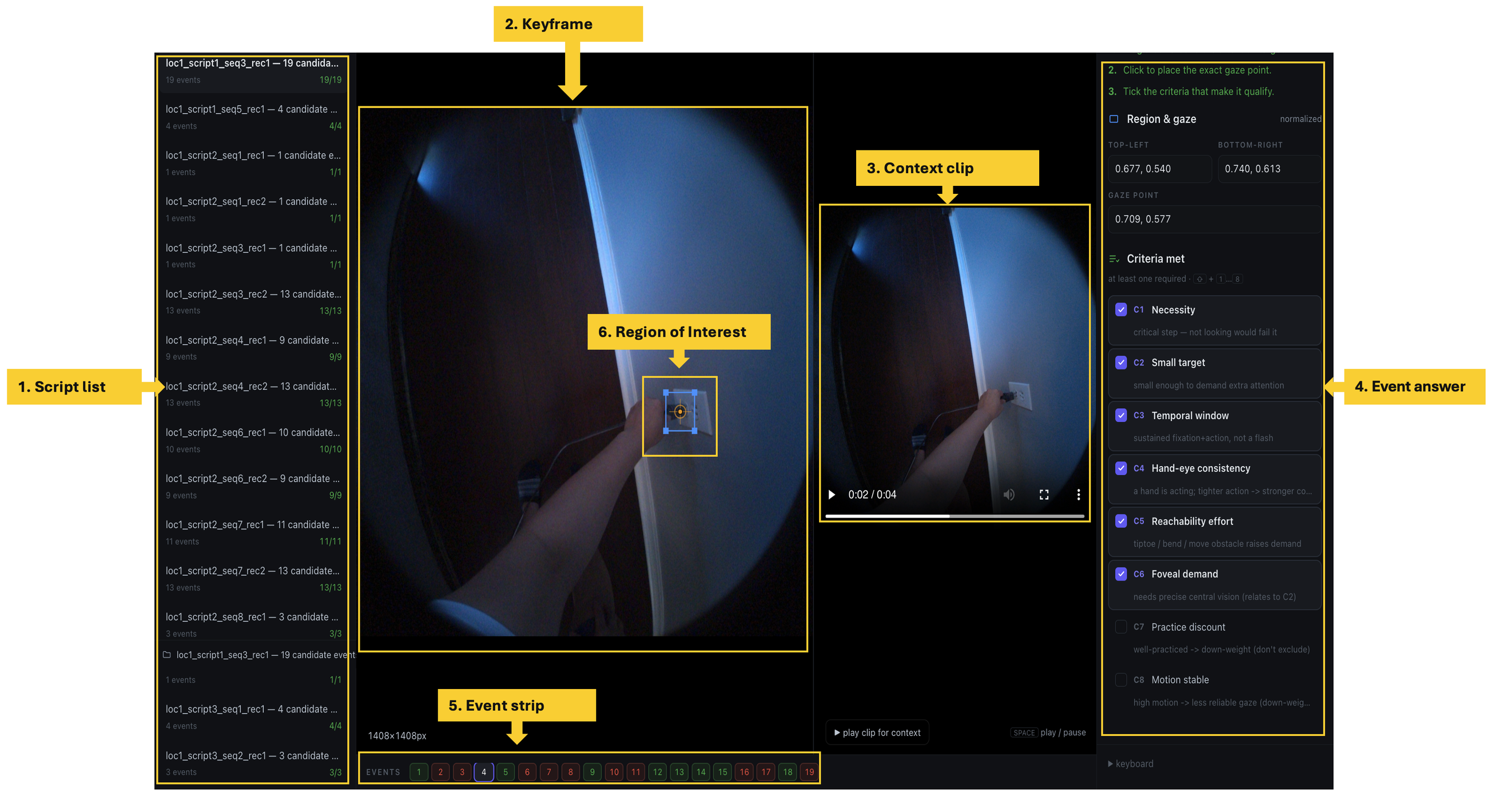}
  \caption{\new{\textbf{AEA annotation interface.} Annotators select a candidate \pva event from (1) the script list and (5) the event strip, inspect (2) its keyframe and (3) context clip, record (4) the overall judgment and C1--C8, and draw (6) a tight ROI around the foveal target. The point inside the box is its center, which serves as the target point.}}
  \label{fig:aea_interface}
\end{figure*}

\begin{figure*}[t]
  \centering
  \includegraphics[width=\linewidth]{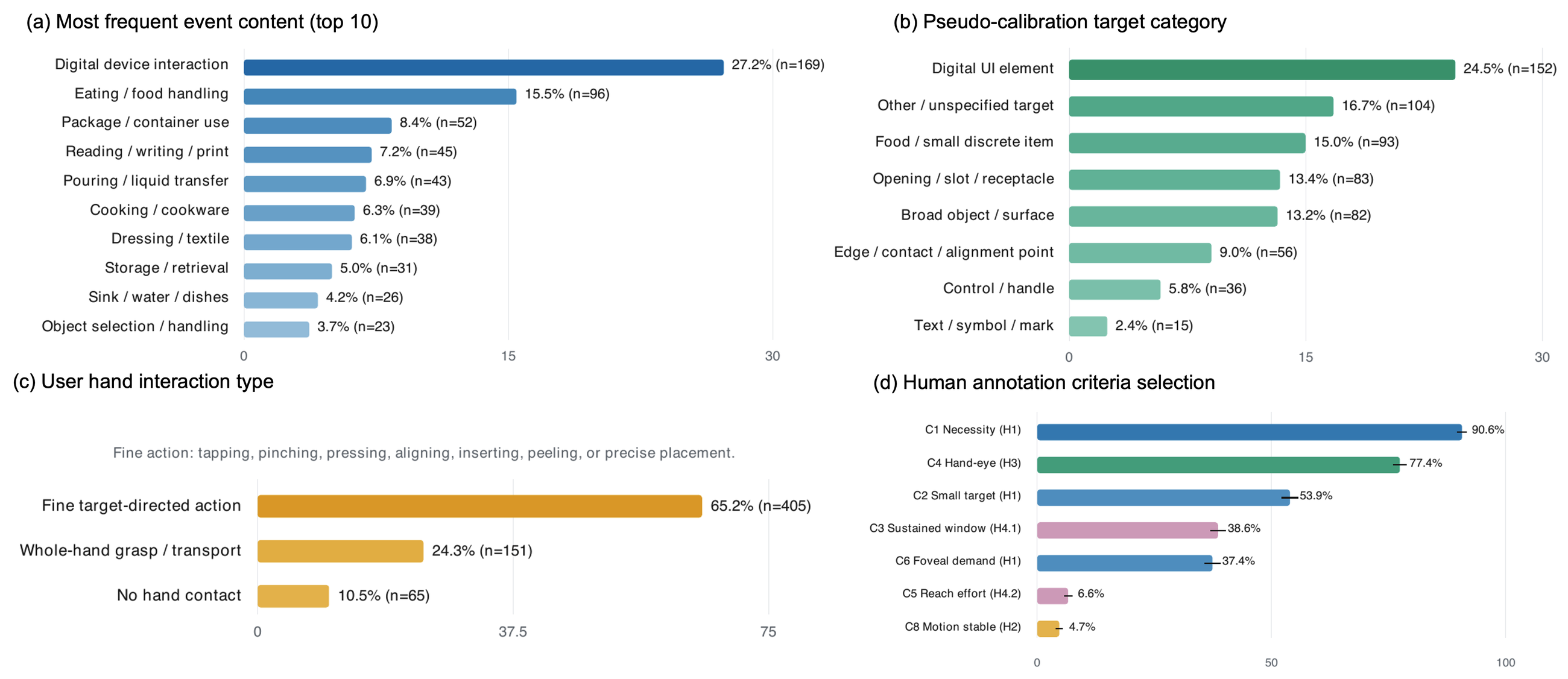}
  \caption{\new{\textbf{Content of the 621 AEA events accepted by annotators.} (a)~Most frequent activity categories. (b)~Foveal-target categories. (c)~Wearer-hand interaction types; fine target-directed actions include tapping, pinching, pressing, aligning, inserting, peeling, and precise placement. (d)~How often each criterion was ticked when an annotator accepted a candidate \pva event. Categories are mutually exclusive within (a)--(c); several criteria can be selected per event.}}
  \label{fig:aea_stats}
\end{figure*}

\subsection{Event Boundaries}
\label{supp:boundaries}
\new{The temporal boundaries $[\tstart, \tend]$ of every released event, in our recordings and in AEA, are those of the interval $E_e$ of its candidate \pva event (\cref{sec:candidates} of the main paper).
$E_e$ is computed at 10\,Hz from the sequence $z_i$ (\cref{eq:fusion} of the main paper), which is 1 when head stability, gaze stability, and a wearer hand are all present: $z_i$ is median-filtered over 0.5\,s, gaps of at most 0.7\,s are filled, runs shorter than 0.6\,s are dropped, and runs less than 2.0\,s apart are merged.
Annotators and the labeling model see the candidate \pva event's $\pm$5\,s clip with every frame marked as before, inside, or after the detected interval, together with its keyframe, and judge whether the interval as a whole is a \pva event; they do not move its start or end.
The boundaries therefore mark the period in which head, gaze, and hand are all steady around the inspection, not the exact moment attention shifts.
For this reason, analyses locked to an event time such as the ERP epochs of \taskeeg are aligned to the keyframe $i^*_e$ (\cref{eq:keyframe} of the main paper) rather than to $\tstart$, and long events with several attention peaks carry one keyframe per peak (\cref{supp:alg}).}
\section{\todo{Dataset Statistics}}
\label{supp:stats}
\todo{This section adds per-script statistics to \cref{sec:stats} of the main paper.
\ours has 220 recordings (23.93\,h): our 77 recordings (16.35\,h) from 23 participants (aged 19--26; 11 female, 12 male) and the 143 AEA recordings (7.58\,h).
Our recordings last 6.1--24.4\,min (mean 12.7\,min), and office scripts run about twice as long as the others.
Participants recorded a median of three recordings (range 1--9) over a median of three scripts, and six participant--script pairs were recorded twice (both recordings are kept).
73 recordings from 21 participants have synchronized EEG; in the other four, the headset disconnected or recorded no usable signal.
One AEA recording yields no candidate \pva event.
All event counts in this section are Stage-1 candidate \pva events (\cref{sec:candidates} of the main paper), not validated \pva events; in AEA, 621 of the 1,212 candidate \pva events are labeled \pva (\cref{supp:aea_annotation}).}

\begin{table*}[t]
  \centering\footnotesize\setlength{\tabcolsep}{4.2pt}
  \begin{tabular}{@{}llrrrcr rcrrccr@{}}
    \toprule
    & & \multicolumn{5}{c}{Recordings} & \multicolumn{7}{c}{Stage-1 candidate \pva events} \\
    \cmidrule(lr){3-7}\cmidrule(l){8-14}
    Script & Scene & Rec. & Subj. & Hours & Length (min) & EEG & Events & Per rec. & Per min & \shortstack{Per scr.\\event} & Duration (s) & Time & KF/event \\
    \midrule
    GS1 & Office              & 10 &  9 & 2.72 & 10.8--20.1 & 10 &   397 & 41.5 (22--51) & 2.43 & 1.80 &  4.9 (1.9--13.6) & 58.6\% & 3.56 \\
    GS2 & Office              &  8 &  8 & 2.19 & 11.8--18.6 &  8 &   327 & 41.5 (27--56) & 2.49 & 1.89 &  4.7 (2.0--12.1) & 57.5\% & 3.46 \\
    GS3 & Office + dist.      &  6 &  5 & 2.06 & 16.0--24.4 &  6 &   375 & 62.5 (45--74) & 3.04 & 2.31 &  4.1 (1.7--8.8)  & 49.7\% & 2.43 \\
    GS4 & Office + dist.      &  4 &  4 & 1.32 & 17.7--21.7 &  4 &   264 & 67 (56--74)   & 3.33 & 2.79 &  3.6 (1.7--8.0)  & 45.0\% & 2.11 \\
    MS1 & EE bench            & 12 & 11 & 1.89 &  7.2--11.3 & 12 &   346 & 29 (22--36)   & 3.05 & 1.45 &  4.6 (2.0--11.3) & 46.8\% & 2.29 \\
    MS2 & EE bench            & 14 & 13 & 2.04 &  6.1--11.6 & 13 &   339 & 24 (18--36)   & 2.77 & 1.26 &  5.4 (2.0--13.6) & 53.5\% & 2.80 \\
    MS3 & EE bench            &  3 &  3 & 0.53 &  8.6--13.0 &  3 &    66 & 22 (19--25)   & 2.08 & 2.00 &  4.5 (1.4--16.6) & 45.6\% & 3.38 \\
    WL1 & Wet lab             &  8 &  8 & 1.34 &  7.4--13.8 &  6 &   205 & 23 (19--35)   & 2.54 & 1.21 & 10.5 (3.3--24.6) & 75.5\% & 4.00 \\
    GYM & Gym                 & 12 & 10 & 2.25 &  8.5--16.2 & 11 &   306 & 24 (16--42)   & 2.26 & 0.86 &  3.1 (1.4--6.5)  & 25.1\% & 1.75 \\
    \midrule
    Ours & 4 scenes           & 77 & 23 & 16.35 & 6.1--24.4 & 73 & 2,625 & 29 (16--74)   & 2.68 & --   &  4.6 (1.8--11.8) & 50.6\% & 2.80 \\
    AEA  & Everyday           & 143 & -- & 7.58 & --          & -- & 1,212 & 6 (0--41)     & 2.66 & --   &  2.8 (1.3--7.4)  & 33.7\% & 2.05 \\
    \midrule
    Total & 9 scenes          & 220 & -- & 23.93 & --         & 73 & 3,837 & --            & 2.67 & --   &  3.9 (1.6--10.3) & 45.2\% & 2.56 \\
    \bottomrule
  \end{tabular}
  \caption{\todo{\textbf{Recordings and Stage-1 candidate \pva events per script.} Rec.: recordings. Subj.: number of different participants (a participant can record several scripts). EEG: recordings with EEG. Per rec.: median (range) number of candidate \pva events per recording. Per min: candidate \pva events per minute. Per scr.\ event: median number of candidate \pva events per recording divided by the number of scripted \pva events of the script (\cref{tab:supp_scripts_overview}); a value above one means that Stage~1 splits a scripted step into several candidate \pva events or also finds candidate \pva events in steps that are not \pva. Duration: median (interquartile range) of the candidate \pva event length. Time: share of recording time covered by candidate \pva events. KF/event: keyframes per candidate \pva event.}}
  \label{tab:supp_stats_events}
\end{table*}

\begin{table*}[t]
  \centering\footnotesize\setlength{\tabcolsep}{5pt}
  \begin{tabular}{@{}l ccccccc rcccc@{}}
    \toprule
    & \multicolumn{7}{c}{\todo{Behavior-detector} cues at keyframes (median)} & \multicolumn{4}{c}{Frame compression of $\pm$5\,s keyframe clips} \\
    \cmidrule(lr){2-8}\cmidrule(l){9-12}
    Script & $S^H$ & $S^G$ & $C$ & Two hands & Grip & $Q$ & Single KF & Clips & Frames kept & Mean fps & Kept \\
    \midrule
    GS1  & 0.936 & 0.868 & 0.967 & 69.0\% & 0.41 & 0.754 & 59.2\% & 1,414 & 13 (7--35) & 1.45 &  7.2\% \\
    GS2  & 0.930 & 0.861 & 0.970 & 64.2\% & 0.41 & 0.742 & 59.6\% & 1,132 & 13 (7--35) & 1.50 &  7.5\% \\
    GS3  & 0.909 & 0.865 & 0.964 & 62.1\% & 0.40 & 0.733 & 69.1\% &   913 & 16 (9--34) & 1.65 &  8.2\% \\
    GS4  & 0.913 & 0.860 & 0.972 & 61.6\% & 0.43 & 0.732 & 72.3\% &   557 & 16 (10--33) & 1.67 & 8.3\% \\
    MS1  & 0.914 & 0.878 & 0.972 & 59.3\% & 0.57 & 0.755 & 62.1\% &   793 & 20 (8--40) & 2.05 & 10.2\% \\
    MS2  & 0.915 & 0.880 & 0.974 & 58.1\% & 0.49 & 0.751 & 57.2\% &   950 & 16 (7--44) & 1.84 &  9.2\% \\
    MS3  & 0.932 & 0.882 & 0.974 & 69.1\% & 0.46 & 0.772 & 54.5\% &   223 & 14 (6--39) & 1.61 &  8.0\% \\
    WL1  & 0.927 & 0.894 & 0.971 & 64.6\% & 0.32 & 0.771 & 40.5\% &   820 & 18 (6--39) & 1.85 &  9.2\% \\
    GYM  & 0.882 & 0.862 & 0.967 & 42.9\% & 0.32 & 0.686 & 78.4\% &   536 & 21 (6--39) & 2.10 & 10.4\% \\
    \midrule
    Ours & 0.921 & 0.872 & 0.970 & 62.0\% & 0.42 & 0.746 & 62.8\% & 7,338 & 16 (6--44) & 1.71 &  8.5\% \\
    AEA  & 0.895 & 0.854 & 0.973 & 43.7\% & 0.34 & 0.720 & 74.3\% & 2,486 & 17 (6--45) & 1.84 &  9.1\% \\
    \bottomrule
  \end{tabular}
  \caption{\todo{\textbf{\todo{Behavior-detector} cues and frame compression per script.} \todo{Behavior-detector} cues are medians over all keyframes: head stability $S^H$, gaze stability $S^G$, wearer-hand confidence $C$, and \todo{fusion score} $Q$ (\cref{eq:keyframe} of the main paper); all are well above the \todo{behavior-detector} thresholds ($\tau_H{=}0.5$, $\tau_G{=}0.4$, $\tau_C{=}0.5$). Two hands: share of keyframes in which both wearer hands are detected. Grip: the \todo{behavior detector}'s score for a pinch-like hand shape, which is recorded but not used to select candidate \pva events. Single KF: share of candidate \pva events with only one keyframe. Frames kept: median (range) number of frames, out of the 201 frames of a $\pm$5\,s clip, that the frame sampler keeps (\cref{supp:sampling}). Mean fps: kept frames per second. Kept: share of all frames kept.}}
  \label{tab:supp_stats_cues}
\end{table*}

\begin{figure*}[t]
  \centering
  \includegraphics[width=\linewidth]{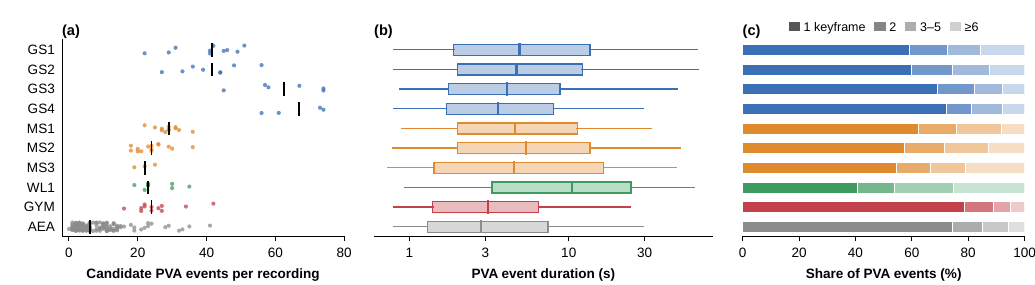}
  \caption{\todo{\textbf{Stage-1 candidate \pva events per script.} (a)~Candidate \pva events per recording (dots; bar: median). (b)~Candidate \pva event duration (log scale; box: quartiles; whiskers: 5th--95th percentiles). (c)~Share of candidate \pva events with 1, 2, 3--5, and $\geq$6 keyframes (darker: fewer). Colors follow the scenes of \cref{fig:stats} of the main paper.}}
  \label{fig:supp_stats_scripts}
\end{figure*}

\todo{\para{Observations}
Stage~1 finds 0.9--2.8 candidate \pva events per scripted \pva event (\cref{tab:supp_stats_events}), usually more than one. This is expected, because Stage~1 is tuned to miss as few events as possible, and it is why the candidate \pva events must be validated in Stage~2; in AEA, 51.2\% of the candidate \pva events are accepted.
GS3 and GS4 repeat the tasks of GS1 and GS2 while the participant jogs or performs other movements, and these movements break the looking into shorter pieces: more candidate \pva events per minute (3.0--3.3 \vs 2.4--2.5), shorter candidate \pva events (median 3.6--4.1 \vs 4.7--4.9\,s), and fewer keyframes per candidate \pva event (2.1--2.4 \vs 3.5--3.6).
The gym is the hardest scene for Stage~1. Its candidate \pva events are the shortest and cover the least recording time, it is the only script with fewer candidate \pva events than scripted \pva events, and its keyframes have the lowest head stability and the fewest two-handed grips (\cref{tab:supp_stats_cues}). Whole-body exercise probably keeps the head from being still long enough, so the gym likely has the most missed events.
Wet-lab candidate \pva events are the longest and have the most keyframes, as expected from long pipetting sequences; gloves lower the grip score, but the hand confidence stays at 0.97.
The longest candidate \pva event (377\,s) is a seated pen-and-paper exercise at the end of a GS1 recording.
The frame sampler keeps more frames where the view changes faster (GYM and MS1, about 2 frames per second) and the fewest in GS1 and GS2 (about 1.5 per second; \cref{fig:supp_stats_scripts}).}
\todo{Every recording starts with the eye-tracking calibration, in which the wearer holds a phone and fixates a small dot shown at the center of its screen. The wearer has to look closely at this small dot, so the calibration meets the criteria (C1, C2, C6) and counts as a \pva event; it is the first scripted \pva event of every script (\cref{supp:scripts}). With a steady head, steady gaze, and both hands on the phone, it is always found by Stage~1.}

\subsection{\todo{Criteria and Behavior Analysis}}
\label{supp:criteria}
\begin{figure*}[t]
  \centering
  \includegraphics[width=0.78\linewidth]{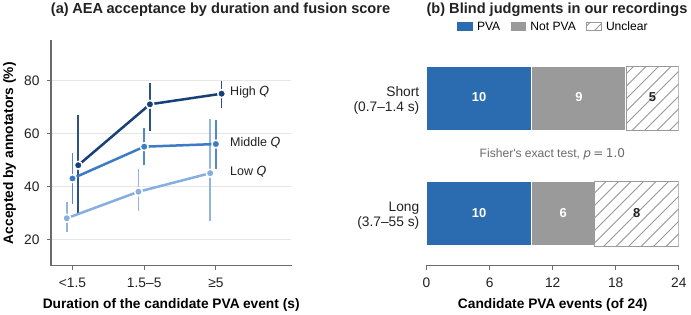}
  \caption{\todo{\textbf{Duration (C3) and human acceptance, continued from \cref{fig:stats}d of the main paper.} (a)~Share of AEA candidate \pva events that at least three of five annotators accept, by duration, within each third of the \todo{fusion score} $Q$ (\cref{tab:c3_tertiles}; bars: 95\% Wilson intervals; lines slightly offset for legibility). Longer candidate \pva events are accepted more often at every level of $Q$ (odds ratio 1.78 for 1.5\,s or longer; Cochran--Mantel--Haenszel test, $p=1.4{\times}10^{-4}$), so duration is not only a stand-in for $Q$. (b)~In our scripted recordings, 24 short (0.7--1.4\,s) and 24 long (3.7--55\,s) candidate \pva events, calibration excluded, judged without seeing their duration, are \pva about equally often.}}
  \label{fig:duration}
\end{figure*}

\todo{This section gives the full analysis behind \cref{tab:criteria_summary} of the main paper.
We ask two questions: which of the criteria C1--C8 actually predict whether people call a candidate \pva event a \pva event, and how gaze, head, and hands behave during \pva events.
We use three sources of evidence:
(i)~the AEA human labels, compared with sensor measurements of the 1,183 AEA candidate \pva events that have votes from all five annotators;
(ii)~a blind scoring of C1--C8 by the vision--language model Claude Opus~5.5 on a random half of all candidate \pva events; and
(iii)~a manual inspection of sampled candidate \pva events.
In this section, an AEA candidate \pva event is \emph{accepted} if at least three of its five annotators labeled it \pva, and \emph{rejected} otherwise.
$Q$ is the \todo{fusion score} of \cref{eq:keyframe} of the main paper, taken at the base keyframe of the candidate \pva event: the product of head stability, gaze stability, and wearer-hand confidence, between 0 and 1, which is high when the head and gaze are still and the wearer's hand is engaged. $Q$ is the only signal Stage~1 has, so we use it as the reference that every other measurement must beat.
Two statistics recur. The \emph{AUC} is the probability that a randomly chosen accepted candidate \pva event has a higher value of a measurement than a randomly chosen rejected one (0.5: no better than chance; 1: perfect separation). The \emph{odds ratio} is the factor by which the odds of acceptance change, for example when a criterion is met; values above 1 mean more acceptance and values below 1 less.
The sensor measurements cover all 3,808 candidate \pva events with gaze (our 2,625 and AEA's 1,183) and are taken at the base keyframe or in a window from 3\,s before to 2\,s after the candidate \pva event starts:
\emph{gaze--hand distance} is the angle between the gaze point and the nearest point of the wearer's hand;
\emph{fixation} is the length of the fixation that contains the keyframe;
\emph{head rotation} is the gyroscope rate at the keyframe; and
\emph{contraction} is how much the gaze spread shrinks once the candidate \pva event starts (spread in the 3\,s before divided by spread inside the candidate \pva event).}

\subsubsection{\todo{Consistency of the AEA Labels}}
\label{supp:aea_consistency}
\begin{table}[t]
  \centering\footnotesize\setlength{\tabcolsep}{4.5pt}
  \begin{tabular}{@{}lrrrrrr|r@{}}
    \toprule
    \pva votes (of 5) & 0 & 1 & 2 & 3 & 4 & 5 & 3 or more \\
    \midrule
    Events & 221 & 174 & 167 & 200 & 190 & 231 & 621 \\
    Share (\%) & 18.7 & 14.7 & 14.1 & 16.9 & 16.1 & 19.5 & 52.5 \\
    \bottomrule
  \end{tabular}
  \caption{\todo{\textbf{How many of the five AEA annotators voted \pva}, for the 1,183 candidate \pva events with five annotators. A candidate \pva event is labeled \pva with three or more votes.}}
  \label{tab:aea_votes}
\end{table}
\todo{Each AEA candidate \pva event was labeled by five independent annotators (a sixth label set duplicates one of them).
For the 1,183 candidate \pva events with all five votes, the number of \pva votes is spread almost evenly from zero to five (\cref{tab:aea_votes}).
The 621 \pva labels are majority decisions: only 231 of them are unanimous, and 421 have at least four votes.
Agreement between annotators is fair (Fleiss' $\kappa=0.38$).
\new{Two reasons explain why agreement is only fair.
First, \pva events are less distinct in AEA than in our scripted recordings.
Everyday activities such as folding clothes, cooking, and tidying up involve mostly large targets and routine actions, and the AEA candidate \pva events differ from ours accordingly: they are shorter (median 2.8 \vs 4.6\,s), cover less of the recording time (34\% \vs 51\%), and show both wearer hands less often (44\% \vs 62\% of keyframes; \cref{tab:supp_stats_events,tab:supp_stats_cues}), and Claude Opus~5.5 judges only 24\% of them \pva, against 65\% of ours (\cref{supp:criteria_scoring}).
Many AEA candidate \pva events are therefore borderline, and borderline cases split the annotators; the clear ones do not, since accepted AEA candidate \pva events behave like ours (\cref{tab:behavior_profile}).
Second, deciding from a video whether someone needed to look closely is a subjective judgment.
People are poor judges even of their own eye movements~\cite{clarke2017people,kok2017even}: in the debriefs after our recordings, some participants said they had not looked at a scripted \pva target that their recorded gaze shows they did fixate.
Annotators who see only the video face the same difficulty for another person, which is why our recordings take their ground truth from the script rather than from human impressions.}
Part of the disagreement comes from annotators using the criteria very differently.
Among the candidate \pva events they accepted, individual annotators ticked C3 for 1--98\%, C6 for 4--82\%, and C7 for 0--60\%; only C1 (74--100\%) and C4 (16--97\%) were ticked by most annotators.
Very similar actions can end up on different sides of the three-vote line: two consecutive shirt-folding candidate \pva events from one recording received two and three votes, and three book-reading candidate \pva events received two, two, and three.
Folding clothes and packing receive three votes even though their targets are large and the actions routine (C2 and C7 fail), while phone use receives four or five.
Occasionally a single annotator boxes the wrong region, such as a person on the couch or an area outside the image.
For this reason, the 421 candidate \pva events with at least four votes and the 231 unanimous ones can serve as stricter test sets.}

\subsubsection{\todo{Criteria That Predict the Human Labels}}
\label{supp:criteria_predict}
\todo{\para{Duration (C3)}
Longer candidate \pva events are accepted more often, with a jump at about 1.5\,s (\cref{fig:stats}d of the main paper).
By duration, the share accepted is 34\% for 0.6--1\,s, 33\% for 1--1.5\,s, 51\% for 1.5--2\,s, 53\% for 2--3\,s, 55\% for 3--5\,s, 63\% for 5--10\,s, and 73\% for 10\,s or more; overall, 33\% of candidate \pva events shorter than 1.5\,s are accepted against 61\% of longer ones (Fisher's exact test, $p=8{\times}10^{-18}$).
Longer candidate \pva events also tend to have a higher \todo{fusion score} $Q$ (Spearman correlation 0.69), so duration might only matter through $Q$.
To check, we split the candidate \pva events into three equal groups by $Q$ (\cref{tab:c3_tertiles,fig:duration}a).
Within each group, longer candidate \pva events are still accepted more often, and the odds of acceptance are 1.78 times higher for candidate \pva events of 1.5\,s or longer (Cochran--Mantel--Haenszel test, $p=1.4{\times}10^{-4}$).
In a logistic regression, each doubling of duration multiplies the odds of acceptance by 1.44 (95\% CI 1.33--1.56), and by 1.12 once $Q$ is also in the model ($z=2.2$); $Q$ alone separates accepted from rejected candidate \pva events slightly better than duration alone (AUC 0.70 \vs 0.66, where 0.5 is chance and 1 is perfect).
This supports C3, and it suggests that people need to see about 1.5\,s of sustained looking, longer than the 0.6\,s minimum in \cref{tab:pva_criteria_main} of the main paper, before they call it precise attention.
Three limits apply.
Stage~1 never produces candidate \pva events shorter than 0.6\,s, so the lower limit itself cannot be tested.
Annotators watch the whole clip, so they may partly be applying C3 themselves, although they tick C3 for only 31--46\% of their accepts.
And in our own scripted recordings, duration on its own says little: we judged 48 of our candidate \pva events without seeing their durations (24 of 0.7--1.4\,s and 24 of 3.7--55\,s, calibration excluded), and the short ones were judged \pva, not \pva, and unclear (\cref{fig:duration}b) 10, 9, and 5 times, against 10, 6, and 8 for the long ones (Fisher's exact test, $p=1.0$).
Many short office candidate \pva events are brief pieces of a longer writing or reading action, so the interval of the candidate \pva event is shorter than the real look-and-act period.
Duration should therefore not be used to filter candidate \pva events on its own.}

\begin{table}[t]
  \centering\footnotesize\setlength{\tabcolsep}{4pt}
  \begin{tabular}{@{}lcccc@{}}
    \toprule
    \todo{Fusion score} $Q$ & $<$1.5\,s & 1.5--5\,s & $\geq$5\,s & Fisher's $p$ \\
    \midrule
    Lowest third  & 28\% (232) & 38\% (141) & 45\% (22)  & 0.022 \\
    Middle third  & 43\% (96)  & 55\% (189) & 56\% (109) & 0.035 \\
    Highest third & 48\% (23)  & 71\% (96)  & 75\% (275) & 0.013 \\
    \bottomrule
  \end{tabular}
  \caption{\todo{\textbf{Share of AEA candidate \pva events accepted, by duration}, within each third of the \todo{fusion score} $Q$ (number of candidate \pva events in parentheses). Fisher's $p$ compares candidate \pva events shorter than 1.5\,s with the rest.}}
  \label{tab:c3_tertiles}
\end{table}

\todo{\para{Sensor measurements as stand-ins for the criteria}
For each criterion we chose one or more measurements from the glasses' sensors or from the annotators' target boxes, and compared accepted with rejected AEA candidate \pva events (\cref{tab:proxies}).
Three results stand out.
First, all measurements but one differ between accepted and rejected candidate \pva events: each is correlated with the number of \pva votes (Spearman correlation, Holm-corrected for 20 tests; $p<10^{-9}$, and $p=1.4{\times}10^{-4}$ for a partner's hand in view). The exception is the precision-grip score, which is the same for both groups (0.35 \vs 0.34).
Second, only measurements of what $Q$ does not see add information. The last column of \cref{tab:proxies} tests each measurement in a model that already contains $Q$. Measurements of stillness, namely gaze and head stability, gaze spread, and head rotation, add little, and so does duration, because $Q$ already captures how still the head and gaze are. Two measurements that $Q$ does not contain add a lot: the distance between gaze and the wearer's hand (C4) and the size of the annotated target (C2). For example, each standard deviation by which gaze is closer to the wearer's hand raises the odds of acceptance 2.3-fold (1/0.44).
Third, the behavior detector could gain from a hand--eye term: adding the gaze--hand distance, whether a partner's hand is in view, and the number of wearer hands to $Q$ raises the AUC from 0.70 to 0.77 (10-fold cross-validation), whereas adding duration, fixation, or head rotation does not.
Two further observations: accepted candidate \pva events more often have gaze directed downward (odds ratio 0.69 per standard deviation of gaze pitch), which fits close work at the hands rather than hard-to-reach targets (C5); and ``small'' is relative, since the median annotated target is 15.5$^\circ$ wide and only 0.5\% are narrower than 5$^\circ$.}

\begin{table*}[t]
  \centering\footnotesize\setlength{\tabcolsep}{4pt}
  \begin{tabular}{@{}llcccc@{}}
    \toprule
    Criterion & Sensor measurement & \shortstack{Median, accepted\\\vs rejected} & \shortstack{Correlation\\with votes} & AUC & \shortstack{Odds ratio\\beyond $Q$ ($p$)} \\
    \midrule
    C2 small target & size of the annotated target box$^\dagger$ & 21.7$^\circ$ \vs 35.7$^\circ$ & $-0.42$ & 0.71 & 0.45 ($7{\times}10^{-22}$) \\
    C2 small target & precision-grip score at the keyframe & 0.35 \vs 0.34 & $-0.03$ & 0.48 & 0.92 (0.18) \\
    C3 temporal window & candidate \pva event duration & 4.1 \vs 1.9\,s & 0.31 & 0.66 & 1.16 (0.14) \\
    C4 hand--eye & gaze to wearer-hand distance & 6.3$^\circ$ \vs 13.1$^\circ$ & $-0.42$ & 0.70 & 0.44 ($1.5{\times}10^{-24}$) \\
    C4 hand--eye & annotated target to hand distance$^\dagger$ & 2.2$^\circ$ \vs 5.8$^\circ$ & $-0.21$ & 0.60 & 0.63 ($3{\times}10^{-10}$) \\
    C4 hand--eye & number of wearer hands at the keyframe & 1 \vs 0 & 0.21 & 0.60 & 1.44 ($1{\times}10^{-8}$) \\
    C4 hand--eye & partner's hand in view (accepted if yes / no) & 33\% \vs 55\% & $-0.12$ & 0.54 & 0.80 (0.001) \\
    C6 foveal demand & gaze stability at the keyframe & 0.88 \vs 0.79 & 0.36 & 0.69 & 1.18 (0.24) \\
    C6 foveal demand & gaze spread & 2.5$^\circ$ \vs 3.0$^\circ$ & $-0.23$ & 0.62 & 0.89 (0.09) \\
    C6 foveal demand & annotated target to gaze distance$^\dagger$ & 8.5$^\circ$ \vs 10.8$^\circ$ & $-0.20$ & 0.62 & 0.56 ($4{\times}10^{-13}$) \\
    C8 motion stability & head stability at the keyframe & 0.89 \vs 0.80 & 0.33 & 0.68 & 1.01 (0.92) \\
    C8 motion stability & head rotation over the candidate \pva event (RMS) & 0.16 \vs 0.22\,rad/s & $-0.25$ & 0.63 & 1.10 (0.28) \\
    \midrule
    reference & \todo{fusion score} $Q$ & 0.73 \vs 0.59 & 0.37 & 0.70 & -- \\
    \bottomrule
  \end{tabular}
  \caption{\todo{\textbf{Sensor measurements of the criteria, accepted \vs rejected AEA candidate \pva events} (1,183 candidate \pva events; $^\dagger$962 candidate \pva events, those with at least one accepting annotator, who drew the target box). Correlation: Spearman correlation with the number of \pva votes. AUC: how well the measurement alone separates accepted from rejected candidate \pva events (0.5: chance; 1: perfect). Odds ratio beyond $Q$: change in the odds of acceptance per standard deviation of the measurement, in a logistic regression that also contains the \todo{fusion score} $Q$ (below 1: larger values make acceptance less likely); a value near 1 means the measurement adds nothing to what $Q$ already captures. Medians are taken over the interval of the candidate \pva event, so they differ slightly from the keyframe values in \cref{tab:behavior_profile}. The gaze used by the \todo{behavior detector} is offset by a few degrees, so target--gaze distances are only comparable with each other.}}
  \label{tab:proxies}
\end{table*}

\subsubsection{\todo{Blind Scoring of C1--C8 by Claude Opus~5.5}}
\label{supp:criteria_scoring}
\todo{\para{Scoring procedure}
The AEA annotators did not judge C1--C8 consistently, so to test which criteria matter to people we had each criterion judged separately by a model.
\emph{Sample.} We drew a random half of the candidate \pva events of every recording with a fixed seed: 1,314 of our 2,625 and 606 of AEA's 1,212, so that every participant, script, and scene is represented in proportion.
\emph{Input.} Each candidate \pva event is shown as a strip of five frames, 1\,s before the start, just after the start, the base keyframe, just before the end, and 1\,s after the end, with the gaze point and the hand boxes of the wearer and of other people drawn in, above plots of gaze speed, head rotation, and gaze--hand distance over time.
\emph{Scorer.} Sixteen instances of Claude Opus~5.5 (\texttt{claude-opus-5-5}) followed our written labeling guidelines (\cref{supp:labeling}) and answered yes, no, or cannot tell for each of C1--C8, and gave an overall \pva label.
\emph{Blinding.} The instances did not see dataset labels, recording names, or AEA votes, and all scores were saved before we compared them with the votes.
\emph{Consistency.} 192 strips (10\%) were scored twice by different instances. The two scores agree on the overall label for 92\% of these strips (Cohen's $\kappa=0.84$; 1: perfect agreement, 0: chance), and on C1, C2, C4, C6, and C7 with $\kappa$ of 0.81--0.87. Agreement is lower for C5 (0.64), C3 (0.59), and C8 (0.56), which are judged from the motion plots; there, the two instances often differed on how much motion just before or after the candidate \pva event should count.
The comparisons with AEA votes use the 580 scored AEA candidate \pva events that have all five annotators; \cref{tab:criteria_tests} gives the results for each criterion.}

\begin{table*}[t]
  \centering\footnotesize\setlength{\tabcolsep}{4.2pt}
  \begin{tabular}{@{}lc cc cc c c@{}}
    \toprule
    & & \multicolumn{2}{c}{Judged met (\%)} & \multicolumn{2}{c}{AEA accepted (\%) when} & Odds ratio & Accepted AEA \\
    \cmidrule(lr){3-4}\cmidrule(lr){5-6}
    Criterion & $\kappa$ & \todo{\ours} & AEA & met ($n$) & not met ($n$) & ($p$) & that meet it (\%) \\
    \midrule
    C1 task necessity      & 0.81 & 67 & 26 & 86 (149) & 48 (420) & 6.6 ($3{\times}10^{-16}$) & 39 \\
    C2 small target        & 0.84 & 71 & 29 & 80 (166) & 48 (399) & 4.3 ($7{\times}10^{-12}$) & 41 \\
    C3 temporal window     & 0.59 & 88 & 88 & 62 (512) & 32 (68) & 3.4 ($2{\times}10^{-5}$) & 93 \\
    C4 hand--eye           & 0.86 & 83 & 74 & 73 (426) & 15 (151) & 15.4 ($6{\times}10^{-36}$) & 93 \\
    C5 reachability        & 0.64 & 6 & 4 & 48 (21) & 59 (559) & 0.6 (0.48) & 3 \\
    C6 foveal demand       & 0.87 & 67 & 24 & 82 (137) & 49 (419) & 4.8 ($1{\times}10^{-11}$) & 35 \\
    C7 practice discount   & 0.80 & 67 & 26 & 81 (149) & 50 (418) & 4.4 ($3{\times}10^{-11}$) & 37 \\
    C8 motion stability    & 0.56 & 89 & 85 & 59 (492) & 52 (88) & 1.3 (0.48) & 86 \\
    \bottomrule
  \end{tabular}
  \caption{\todo{\textbf{How each criterion, as judged by Claude Opus~5.5, relates to the AEA human labels.}
  $\kappa$: Cohen's $\kappa$ between two Claude Opus~5.5 instances that scored the same 192 candidate \pva events (1: perfect agreement, 0: chance).
  \emph{Judged met}: share of the scored candidate \pva events for which Claude Opus~5.5 judged the criterion to hold, in our recordings and in AEA.
  \emph{AEA accepted when met / not met}: among the 580 scored AEA candidate \pva events with five annotators, the share accepted by at least three annotators, separately for those that meet the criterion and those that do not; $n$: number of candidate \pva events.
  \emph{Odds ratio}: how many times higher the odds of acceptance are when the criterion is met (Fisher's exact test, Holm-corrected for nine tests).
  \emph{Accepted AEA that meet it}: share of the accepted AEA candidate \pva events that meet the criterion; a criterion that people treat as required would be close to 100\%.
  Reading example: C4 is met by 83\% of our and 74\% of AEA's candidate \pva events; AEA annotators accept 73\% of the candidate \pva events that meet C4 but only 15\% of those that do not.}}
  \label{tab:criteria_tests}
\end{table*}

\todo{\para{The criteria that matter most to annotators}
When all eight scored criteria enter one logistic regression of AEA acceptance, hand--eye consistency (C4) has by far the largest effect: meeting C4 multiplies the odds of acceptance by 12.2 ($z=9.1$). Duration (C3; odds ratio 2.5, $z=2.7$) and target size (C2; 4.5, $z=2.5$) add smaller effects. C1, C6, and C7 add nothing once C2 is in the model, because Claude Opus~5.5 usually marks these four criteria together, so their effects cannot be told apart.
C4 and C3 are close to necessary for a unanimous \pva label, but C1 is not: of the 112 candidate \pva events that all five annotators accept, 94\% meet C4 and 96\% meet C3, but only 49\% meet C1.
In other words, annotators often accept a candidate \pva event even when looking closely was not necessary, as long as the wearer's hand acts on something. Of the 420 candidate \pva events that fail C1, 201 were accepted, 90\% of them with the wearer's hand acting on an object; among the candidate \pva events that fail C1, 66\% are accepted when C4 is met and 14\% when it is not.
On these 580 candidate \pva events, the scored criteria predict the majority vote better than $Q$ (AUC 0.79 \vs 0.68, and 0.83 for both together; 10-fold cross-validation).
Claude Opus~5.5's own overall \pva label is stricter than the annotators': it calls only 35\% of the accepted candidate \pva events \pva, while it agrees with 92\% of the rejections ($\kappa=0.25$ with the majority vote). The candidate \pva events it calls \pva still receive more votes, 3.8 on average against 2.3 for the rest.
Three criteria cannot be tested well. C5 is met too rarely (6\% of our candidate \pva events, 4\% of AEA's). C8 is met by 85 to 89\% of candidate \pva events, because Stage~1 already requires a stable head and gaze. C7, the practice discount, asks whether repeating a task removes the need to look, but each participant performed a script only once or twice (six participant--script pairs were recorded twice); its scores therefore reflect whether Claude Opus~5.5 judged an action routine, not a measured effect of practice.

\para{Activities where annotators and the criteria disagree}
\Cref{fig:activity,tab:criteria_activity} group the scored candidate \pva events by activity and compare, for each activity, the share that AEA annotators accept with the share that Claude Opus~5.5 judges \pva under C1--C8.
The two disagree most for everyday hand activities with large targets: annotators accept most candidate \pva events of eating (82\%), washing (65\%), cooking (64\%), laundry (61\%), and opening doors or the fridge (58\%), whereas Claude Opus~5.5 judges at most 8\% of them \pva.
They agree on reading (86\% accepted \vs 89\% judged \pva), buttons (77\% \vs 64\%), and phone use (88\% \vs 68\%), and both treat watching other people as not \pva (18\% \vs 1\%).
Annotators thus count any moment in which vision guides the hands on an object, whereas the criteria count only steps that need precision, which is why our labels are stricter than the AEA labels.}

\begin{figure}[t]
  \centering
  \includegraphics[width=\linewidth]{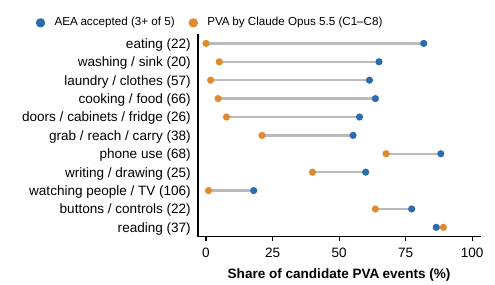}
  \caption{\todo{\textbf{Where human labels and the criteria disagree.} For the 580 scored AEA candidate \pva events with five annotators, the share accepted by at least three annotators (blue) and the share Claude Opus~5.5 judged \pva under C1--C8 (orange), by activity (keyword groups from Claude Opus~5.5's notes; groups with at least 20 candidate \pva events; number of candidate \pva events in parentheses). A long line means annotators accept what the criteria reject.}}
  \label{fig:activity}
\end{figure}

\todo{\para{Behavior changes gradually with the number of criteria met}
For the 1,796 scored candidate \pva events of both datasets in which all four \todo{necessary and core} criteria (C1, C2, C4, C6) were scored, we count how many of the four Claude Opus~5.5 judged met, from zero to four.
As this count rises from zero to four, the median head rotation at the keyframe falls from 0.19 to 0.07\,rad/s (Spearman $\rho=-0.42$), the gaze--hand distance shrinks from 23.7$^\circ$ to 3.8$^\circ$ ($\rho=-0.43$), the fixation grows from 0.52 to 1.06\,s ($\rho=0.24$), and the gaze spread shrinks more at the start of the candidate \pva event, by 1.46$\times$ rising to 2.29$\times$ ($\rho=0.17$); all $p<10^{-12}$, with the same direction in both datasets.
The more precision a step needs, the stiller the head, the closer the hand to gaze, and the longer the look, and this changes step by step rather than switching on or off, so a graded \pva score could complement the binary label.
The sensor measurements also predict the individual criteria that Claude Opus~5.5 scored (AUC in our recordings / in AEA): fixation length predicts C3 (0.90 / 0.84), gaze--hand distance C4 (0.91 / 0.82), head rotation C8 (0.83 / 0.78), fixation length C6 (0.71 / 0.54), and target size C2 (0.59, AEA only).

\para{Our recordings compared with AEA}
Claude Opus~5.5 judges 65.4\% [62.9--68.0] of our candidate \pva events \pva, against 24.1\% of AEA's (Fisher's exact test, $p<10^{-60}$); by scene, 71\% in the wet lab, 69\% in the office, 61\% at the bench, and 55\% in the gym.
The content criteria are met about 2.5 times as often in our recordings as in AEA (C1 67\% \vs 26\%, C2 71\% \vs 29\%, C6 67\% \vs 24\%, C7 67\% \vs 26\%), as expected from scripts built around precise steps, while C3, C5, and C8 are met about equally often.
Within our recordings, sensor measurements at the keyframe separate the candidate \pva events judged \pva from the rest with AUC 0.74 for head rotation, 0.70 for fixation length, and 0.66 for gaze--hand distance.
The candidate \pva events judged non-\pva often look like \pva events to the sensors, with a still head and the hands near gaze, as when washing hands; only understanding the scene can reject them, which is the job of Stage~2 and what \taskdet tests.
Participants who performed the same script do not differ significantly, so the task rather than the person determines how precise attention is used.

\para{An earlier pilot on single keyframes}
Before the clip-based scoring, a smaller pilot used only the base keyframe image: one Claude Opus~5.5 instance judged C1, C2, C4, C5, and C7 for 252 candidate \pva events, 144 from AEA (24 for each number of votes, zero to five) and 108 of ours (12 per script).
Its results agree with the clip-based scoring.
The share accepted rose with the number of \todo{criteria} met among C1, C2, and C4: 8\%, 55\%, 65\%, and 73\% for zero to three, with 0.89 to 3.40 votes on average.
In a model with all criteria, only C4 kept an effect (odds ratio 8.5, $z=4.0$), and all 24 unanimously accepted candidate \pva events had the wearer's hand on the target.
The rule ``C1 and at least one of C2 and C4'' agreed with the majority vote with $\kappa=0.38$, the same as the agreement among the annotators themselves.
The pilot estimated that 75\% of our candidate \pva events are \pva; the larger clip-based scoring gives 65\%.}

\begin{table}[t]
  \centering\scriptsize\setlength{\tabcolsep}{2.4pt}
  \begin{tabular}{@{}lrrrrrrrr@{}}
    \toprule
    Activity & $n$ & Ours & AEA & \pva & C4 & Fix. & Head & G--H \\
    \midrule
    calibration app & 70 & 67 & 3 & 99 & 99 & 1.67 & 0.03 & 7.0 \\
    lock / key / dial & 26 & 23 & 3 & 92 & 96 & 1.04 & 0.11 & 4.7 \\
    writing / drawing & 309 & 284 & 25 & 92 & 96 & 0.91 & 0.08 & 6.0 \\
    pipetting / tubes & 72 & 72 & 0 & 86 & 93 & 1.43 & 0.05 & 1.7 \\
    gym pins / collars / hooks & 60 & 58 & 2 & 85 & 97 & 0.80 & 0.17 & 2.9 \\
    reading & 133 & 92 & 41 & 84 & 78 & 0.57 & 0.08 & 8.5 \\
    parts / drawers / bins & 90 & 82 & 8 & 82 & 93 & 1.04 & 0.08 & 2.4 \\
    wire / solder / connector & 159 & 159 & 0 & 79 & 89 & 1.09 & 0.12 & 1.5 \\
    phone use & 87 & 17 & 70 & 71 & 93 & 0.85 & 0.07 & 4.1 \\
    buttons / controls & 33 & 11 & 22 & 67 & 97 & 1.50 & 0.10 & 2.7 \\
    grab / reach / carry & 122 & 84 & 38 & 16 & 88 & 0.60 & 0.22 & 4.2 \\
    doors / cabinets / fridge & 60 & 33 & 27 & 5 & 77 & 0.79 & 0.18 & 5.5 \\
    cooking / food & 79 & 6 & 73 & 4 & 86 & 1.37 & 0.12 & 9.5 \\
    laundry / clothes & 73 & 11 & 62 & 3 & 99 & 0.68 & 0.21 & 4.7 \\
    washing / sink & 52 & 31 & 21 & 2 & 87 & 0.79 & 0.17 & 7.2 \\
    watching partner / people / TV & 124 & 15 & 109 & 1 & 11 & 1.03 & 0.12 & 18.1 \\
    walking / posture & 23 & 20 & 3 & 0 & 30 & 0.53 & 0.29 & 26.7 \\
    eating & 22 & 0 & 22 & 0 & 91 & 1.33 & 0.11 & 15.9 \\
    \bottomrule
  \end{tabular}
  \caption{\todo{\textbf{Scored candidate \pva events by activity} (both datasets; keyword groups from Claude Opus~5.5's notes; groups with at least 20 candidate \pva events). $n$, Ours, AEA: number of candidate \pva events. \pva, C4: share Claude Opus~5.5 judged \pva and share meeting C4 (\%). Fix.: median fixation at the keyframe (s). Head: median head rotation (rad/s). G--H: median gaze--hand distance ($^\circ$). The eye-tracking calibration counts as \pva, as in our labels, because the wearer fixates a small dot on the phone screen.}}
  \label{tab:criteria_activity}
\end{table}

\subsubsection{\todo{\pva Insights}}
\label{supp:insights}
\todo{\Cref{tab:behavior_profile} compares the behavior of all candidate \pva events with gaze, by group.
On head rotation, gaze--hand distance, duration, and contraction, all four of our scenes look like the accepted AEA candidate \pva events and unlike the rejected ones ($p\geq0.13$ against accepted AEA candidate \pva events; $p<10^{-12}$ between accepted and rejected).
In other words, the candidate \pva events in our scripted recordings show the same behavior that people label as \pva in everyday life.
We summarize what the measurements show.}

\begin{table*}[t]
  \centering\footnotesize\setlength{\tabcolsep}{4.5pt}
  \begin{tabular}{@{}lrcccccc@{}}
    \toprule
    Group & $n$ & Duration (s) & Fixation (s) & Contraction & Head rotation (rad/s) & Gaze--hand ($^\circ$) & Gaze off target at +1\,s \\
    \midrule
    AEA accepted  & 621  & 4.1 & 1.10 & 2.13$\times$ & 0.10 & 6.0  & 67\% \\
    AEA rejected  & 562  & 1.9 & 0.71 & 1.49$\times$ & 0.20 & 13.3 & 83\% \\
    \midrule
    Ours: office  & 1,363 & 4.2  & 0.81 & 1.99$\times$ & 0.10 & 5.5 & 68\% \\
    Ours: EE bench & 751  & 5.0  & 0.76 & 1.99$\times$ & 0.10 & 4.8 & 67\% \\
    Ours: wet lab & 205   & 10.5 & 1.15 & 2.34$\times$ & 0.06 & 3.8 & 58\% \\
    Ours: gym     & 306   & 3.1  & 0.69 & 2.05$\times$ & 0.15 & 7.2 & 72\% \\
    Ours: all     & 2,625 & 4.6  & 0.81 & 2.04$\times$ & 0.10 & 5.4 & 67\% \\
    \midrule
    Ours \vs AEA accepted ($p$) & & 0.14 & $3{\times}10^{-12}$ & 0.17 & 0.74 & 0.13 & -- \\
    AEA accepted \vs rejected ($p$) & & $9{\times}10^{-22}$ & $8{\times}10^{-14}$ & $4{\times}10^{-13}$ & $5{\times}10^{-25}$ & $1{\times}10^{-29}$ & -- \\
    Across our scenes ($p$) & & $5{\times}10^{-17}$ & $4{\times}10^{-7}$ & 0.03 & $9{\times}10^{-22}$ & $4{\times}10^{-5}$ & -- \\
    \bottomrule
  \end{tabular}
  \caption{\todo{\textbf{Behavior during Stage-1 candidate \pva events} (medians; all candidate \pva events with gaze). Fixation, head rotation, and gaze--hand distance are measured at the base keyframe. Contraction: how much the gaze spread shrinks once the candidate \pva event starts (spread in the 3\,s before divided by spread inside). Gaze off target at +1\,s: share of candidate \pva events whose gaze is more than 3$^\circ$ from the keyframe target 1\,s after the keyframe. $p$: Mann--Whitney test for two groups, Kruskal--Wallis test for the four scenes.}}
  \label{tab:behavior_profile}
\end{table*}

\todo{\begin{enumerate}[leftmargin=*,itemsep=1pt,topsep=2pt]
\item \textbf{Search, then focus.} The gaze spread drops from about 6.5$^\circ$ in the 3\,s before a candidate \pva event to about 3$^\circ$ inside it, and the drop is larger for accepted than for rejected AEA candidate \pva events (the spread shrinks 2.13-fold \vs 1.49-fold). This holds even at the same $Q$: in a logistic regression that also contains $Q$, each standard deviation of additional shrinkage multiplies the odds that annotators accept the candidate \pva event by 1.29. People first look around for the target, then hold their gaze on it.
\item \textbf{The head stops.} Head rotation at the keyframe is half as fast for accepted as for rejected candidate \pva events (0.10 \vs 0.20\,rad/s), and it slows down more from before the candidate \pva event ($p=2.2{\times}10^{-4}$). Keeping the head still lets the eyes hold a small target, similar to the stillness that athletes show just before a precise movement (the ``quiet eye'').
\item \textbf{Harder steps get longer, stiller looks.} Accepted AEA candidate \pva events have longer fixations than rejected ones (1.10 \vs 0.71\,s). The same holds as a gradual trend: among the candidate \pva events scored by Claude Opus~5.5, the more of the four \todo{necessary and core} criteria (C1, C2, C4, C6) a candidate \pva event meets, the slower the head (0.19 to 0.07\,rad/s from zero to four criteria met), the closer gaze and the wearer's hand (23.7$^\circ$ to 3.8$^\circ$), and the longer the fixation (0.52 to 1.06\,s; \cref{supp:criteria_scoring}).
\item \textbf{Eye and hand arrive together.} Using a 3$^\circ$ threshold, we find no sign of the eye arriving before the hand: in the pilot candidate \pva events where Claude Opus~5.5 found C4 met, the median difference between gaze and hand reaching the target is 0.00\,s (eye first in 42\%, hand first in 47\%; $p=0.48$). Earlier studies find the eye 0.5--1\,s ahead at the start of a reach. Our candidate \pva events start only once gaze is stable, so that early look falls before the candidate \pva event, and the candidate \pva event covers the later phase in which eye and hand meet at the contact point. The wearer's hand is within 3$^\circ$ of the target at the keyframe in 35\% of accepted and 17\% of rejected AEA candidate \pva events, and in 32--47\% of ours.
\item \textbf{The eyes move on before the hand is done.} One second after the keyframe, gaze is already off the target in 67\% of accepted AEA candidate \pva events, 58--72\% of ours, and 83\% of rejected ones. The eyes are needed at the moment of contact and then move to the next target while the hand finishes. The most informative keyframes are therefore near the start of a candidate \pva event, which supports placing extra keyframes early and the base keyframe at the moment of greatest stability. At the end of a candidate \pva event, \pva events hold gaze longer: 1\,s after the end, gaze has left the target in 66\% of our candidate \pva events Claude Opus~5.5 judges \pva against 84\% of the others, so in a third of \pva events the wearer is still checking the result (a pen stroke, a seated pipette tip) after the candidate \pva event ends.
\item \textbf{The task shapes the behavior.} All measurements differ between our four scenes (Kruskal--Wallis test, $p$ from $9{\times}10^{-22}$ to 0.03; \cref{tab:behavior_profile}). The wet lab is the most demanding scene: it has the longest candidate \pva events and fixations, the stillest head, the wearer's hand closest to gaze, and the wearer's hand on the target in 47\% of its keyframes. The gym is the least demanding, and the office and the bench lie in between. The fixations in our candidate \pva events are shorter than those in accepted AEA candidate \pva events, although head stillness and gaze--hand distance are the same; our scripts chain many small sub-steps, such as worksheet items, wires, and parts drawers, so each fixation is short. Longer candidate \pva events also have longer fixations ($\rho=0.50$).
\item \textbf{People link precise attention to the hand.} The human labels follow whether the wearer's hand acts on the target (C4) more than whether looking is necessary (C1). Annotators treat precise attention as vision that guides the hand, and they rarely count looking without acting (reading, watching a partner's move), even when vision is clearly needed. This suggests including the acting wearer hand in the definition and naming hands-free search for a small label or marker as a separate case.
\end{enumerate}
Two cautions apply to these insights.
First, Stage~1 starts a candidate \pva event only when gaze and head have become stable. Every candidate \pva event therefore shows the gaze spread dropping and the head and eyes settling at its start, simply because of how it was detected, so findings 1 and 2 on their own do not show that this is how people behave. What does not come from the detection rule are the differences between accepted and rejected candidate \pva events and the gradual trends with the number of criteria met, because every candidate \pva event, accepted or not, was found by the same rule.
Second, finding 4 rests on distances measured as angles from the center of the camera image, and its 3$^\circ$ threshold is close to the measurement error of the hand tracker. It means only that we cannot detect the eye arriving before the hand, not that it never does.}

\subsubsection{\todo{Manual Inspection and Implications}}
\label{supp:inspection}
\todo{\para{Inspection procedure}
This inspection is a qualitative check, not a measurement: one of us looked closely at a small, deliberately varied set of candidate \pva events to find recurring failure patterns that the numbers above cannot show. The rates in this section come from the 1,183 AEA candidate \pva events with human votes and the 1,920 candidate \pva events scored by Claude Opus~5.5. For the inspection we drew 38 candidate \pva events from our recordings and drew the gaze point on each keyframe: from each of the eight non-gym scripts, one at random, the longest, one shorter than 1.5\,s, and the one with the lowest $Q$ (32), plus six from the gym.
We also looked at 15 AEA candidate \pva events with each annotator's target box and vote.
Judged by one of us against C1--C8 (\cref{tab:audit}), 13 of the 38 look like \pva events, 10 clearly do not, 11 are debatable, and 4 are the eye-tracking calibration.
The aim was to find recurring patterns, not to estimate rates.}

\begin{table}[t]
  \centering\footnotesize\setlength{\tabcolsep}{4pt}
  \begin{tabular}{@{}lcccc@{}}
    \toprule
    Sampled as & \pva & Not \pva & Debatable & Calibration \\
    \midrule
    Random (11)        & 5  & 1  & 4  & 1 \\
    Longest (9)        & 7  & 0  & 0  & 2 \\
    Shorter than 1.5\,s (9) & 1 & 3 & 4 & 1 \\
    Lowest $Q$ (9)     & 0  & 6  & 3  & 0 \\
    \midrule
    All (38)           & 13 & 10 & 11 & 4 \\
    \bottomrule
  \end{tabular}
  \caption{\todo{\textbf{Manual inspection} of 38 sampled candidate \pva events from our recordings (one reader, single keyframes). Four of the seven longest candidate \pva events judged \pva are whole pen-and-paper exercises.}}
  \label{tab:audit}
\end{table}

\todo{\begin{enumerate}[leftmargin=*,itemsep=1pt,topsep=2pt]
\item \textbf{The eye-tracking calibration is always found.} Stage~1 finds the calibration at the start of nearly every recording, and it counts as a \pva event (\cref{supp:stats}). Candidate \pva events that start in the first 100\,s and last at least 10\,s contain about 13\% of our keyframes, and all 16 we checked are the calibration; many of the longest candidate \pva events (up to 104\,s) are calibrations.
\item \textbf{Candidate \pva events with a low $Q$ are rarely \pva.} None of the nine lowest-$Q$ samples looks like \pva: they show carrying a keyboard or device, opening a door or fridge, reaching for a glove box, a glance at the desk, or a hand at the edge of the frame. This supports using $Q$ as a baseline in the main results.
\item \textbf{Long candidate \pva events combine several actions.} The four longest office candidate \pva events are whole pen-and-paper exercises (101--377\,s, 22--74 keyframes). Their content is \pva, but a single label then covers minutes of writing, reading, and pauses.
\item \textbf{Stage~1 checks that a hand is engaged, not that it works on what the eyes look at.} Its hand cue only asks whether a wearer hand is visible and engaged anywhere in the image. A candidate \pva event is therefore also found when the eyes look at one thing and the hands do another: typing while reading the screen, reading the materials list while holding a hammer, or pointing at a barbell while walking. Checking that the hand acts on the fixated target would remove these cases (implication~(v) below).
\item \textbf{Other people's hands are not always removed.} Stage~1 removes a hand only when it can attribute the hand to another person whose face and upright upper body are visible (\cref{supp:alg}). In two of the twelve candidate \pva events at the start of a recording that we checked, the instructor holds a phone in view of the wearer, so only the instructor's hand and arm are visible; Stage~1 then treats that hand as the wearer's, and the candidate \pva event is kept. Validation rejects such cases when the wearer's own hand does not act on the target (C4).
\item \textbf{The gaze offset is visible but small.} The gaze marker often sits a few degrees beside the target (to the left of the pen tip, beside the pin), consistent with the 1.5--2.5$^\circ$ difference between Meta's generic gaze model and MPS gaze.
\item \textbf{The clearest examples are the expected ones:} inserting the weight-stack pin, reading the digital caliper, labeling a whiteboard drawing, and assembling small parts in a clear box.
\end{enumerate}
The keyframe pilot (\cref{supp:criteria_scoring}) judged 27 of the 108 candidate \pva events from our recordings, one quarter, as not \pva. These 27 were at the sink (8: washing hands, a kettle, a paper towel), looking at something far away (7), holding a phone or sheet while looking elsewhere (6), coarse grasps or reaches (3), pushing a door (1), and moving a pipette toward a tube before contact (1).

\para{Debatable cases}
The debatable cases we met are the ones listed in \cref{supp:edge_cases}: reading, medium-size gym targets, and grasps in clutter; recommendation~(iii) below addresses them.

\para{Recommended changes to the criteria and the labeling guidelines}
By \emph{labeling guidelines} we mean the written instructions that the annotators and the labeling model follow when they decide whether a candidate \pva event is a \pva event (\cref{supp:labeling,supp:edge_cases}); the criteria C1--C8 themselves are defined in \cref{tab:pva_criteria_main} of the main paper.
The analyses and the inspection above suggest six changes.
(i)~\emph{Calibration.} Keep the eye-tracking calibration labeled as a \pva event (item~1 above).
(ii)~\emph{Stricter AEA test sets.} Because AEA majority votes are noisy, also report AEA results on the 421 candidate \pva events with at least four of five votes.
(iii)~\emph{Debatable cases.} Add explicit guideline rules for the debatable cases above, reading and medium-size targets, and state what it means for each criterion to hold, so that annotators tick the criteria consistently.
(iv)~\emph{Which criteria decide.} Present C1, C2, C4, and C6 as the criteria that decide the label. Since annotators accept routine manipulation that fails C1, either stop calling C1 required or state explicitly that such manipulation is not \pva. Revise C7, which adds nothing beyond C1, and C5, which rarely applies.
(v)~\emph{Stage~1.} Add a hand--eye term to the \todo{fusion score} $Q$ that checks whether the wearer's hand acts on the fixated target.
(vi)~\emph{Graded label.} Consider a graded \pva score next to the binary label, since behavior changes gradually with the number of criteria met.

\para{Limitations}
All scorers are instances of the same model, so their agreement with each other is probably higher than that of independent raters would be.
Five frames and a plot are not the full clip, and small parts, other people's hands mistaken for the wearer's, and the gaze offset at close range make phone and reading candidate \pva events the least certain.
The data contain too few repetitions of the same task by the same participant to test the practice discount (C7).
The manual inspection and the pilot reflect one reader's judgment, and Claude Opus~5.5's scores of our recordings cannot test C1 on their own, because only AEA has labels made independently of Claude Opus~5.5.}
\begin{figure*}[!t]
  \centering
  \includegraphics[width=\linewidth]{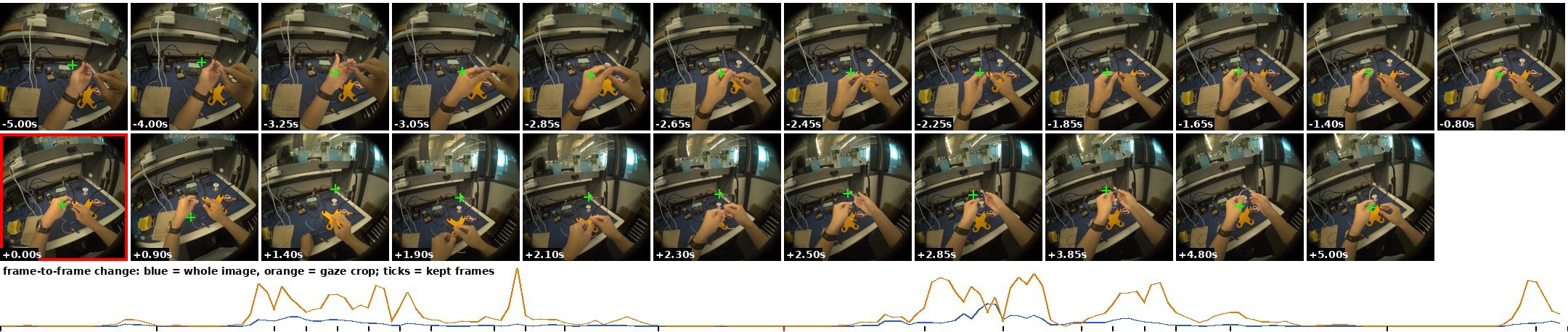}\\[-1pt]
  {\small (a) Electrical engineering bench, assembly: 23 of 201 frames (2.3\,fps).}\\[4pt]
  \includegraphics[width=\linewidth]{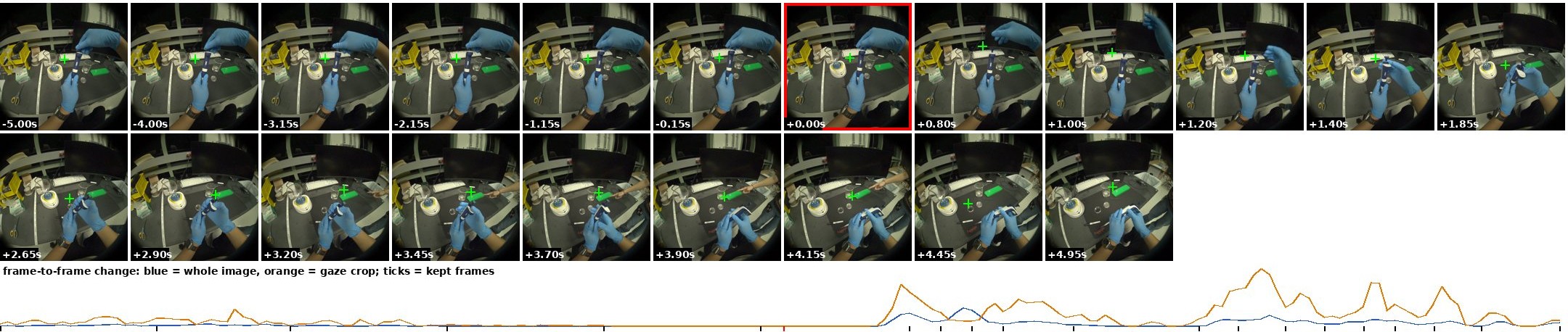}\\[-1pt]
  {\small (b) Wet lab, work at a tube rack: 21 of 201 frames (2.1\,fps).}\\[4pt]
  \includegraphics[width=\linewidth]{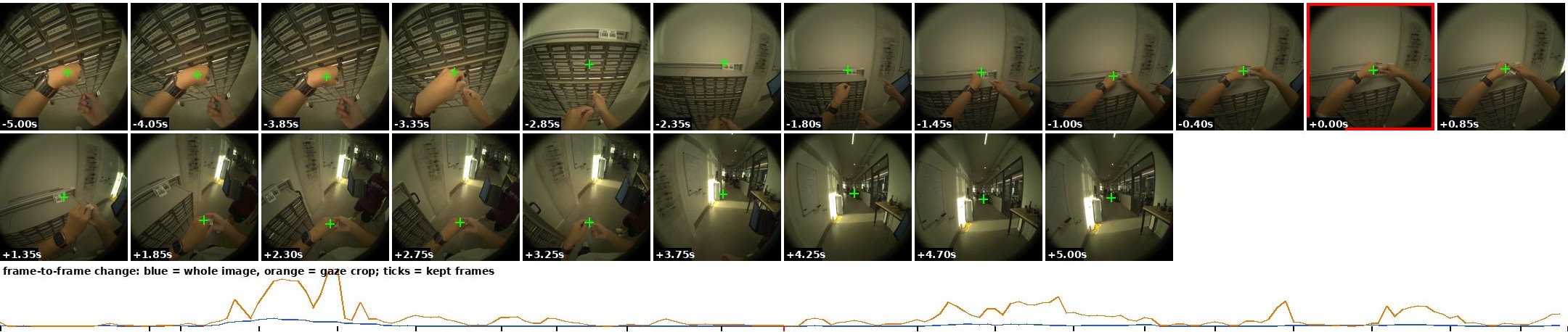}\\[-1pt]
  {\small (c) Electrical engineering bench, a placement at a wall rack followed by walking: 21 of 201 frames (2.1\,fps).}
  \caption{\textbf{Frames kept by the adaptive sampler} for three $\pm$5\,s keyframe clips. The red frame is the \pva keyframe and $+$ marks the gaze point (shown for illustration). Under each clip: frame-to-frame change of the whole image (blue) and the gaze crop (orange); the ticks along the bottom axis mark the kept frames. Frames are dense during hand actions (a, and after the keyframe in b), about one per second while little changes (before the keyframe in b), and thinned to at most 2\,fps during head turns and walking (c).}
  \label{fig:sampling}
\end{figure*}
\section{Benchmark and Evaluation Details}
\label{supp:experiments}

\subsection{\todo{Metrics}}
\label{supp:metrics}
\todo{\taskdet uses accuracy, and precision, recall, and F1 with \pva as the positive class; an output that cannot be parsed counts as non-\pva.
For \taskloc, models predict a box on a $1000{\times}1000$ grid over the square keyframe, and the error between the center $\pred{\tgtpt}$ of the predicted box and the center $\tgtpt$ of the annotated ROI is normalized by the image width $W$ (the keyframe is square),
\begin{equation}
  d(\pred{\tgtpt}, \tgtpt) = \frac{\lVert \pred{\tgtpt} - \tgtpt \rVert_2}{W}.
  \label{eq:center_error}
\end{equation}
PCK@$\tau$ (percentage of correct keypoints) is the share of \pva keyframes with $d \le \tau$, for $\tau = 5\%$ (about 70\,px) and $10\%$; a keyframe without a predicted point counts as a miss, and the median $d$ is taken over predicted points.
\taskeeg uses accuracy, macro-F1, and the recall of each class, averaged over the folds of leave-one-subject-out cross-validation (\cref{supp:eeg_cls}).}

\subsection{Adaptive Frame Sampling}
\label{supp:sampling}
\begin{table}[!t]
  \centering
  \footnotesize
  \setlength{\tabcolsep}{3pt}
  \begin{tabular}{l ccc ccc}
    \toprule
     & \multicolumn{3}{c}{EE bench (MS1)} & \multicolumn{3}{c}{Wet lab} \\
    \cmidrule(lr){2-4}\cmidrule(lr){5-7}
     & Ours & Global & Unif. & Ours & Global & Unif. \\
    \midrule
    Frames / 10\,s clip  & 24 & 24 & 25 & 18 & 16 & 19 \\
    Residual, image $\downarrow$ & \textbf{0.080} & \textbf{0.080} & 0.175 & \textbf{0.072} & 0.073 & 0.114 \\
    Residual, gaze $\downarrow$  & \textbf{0.313} & 0.327 & 0.434 & \textbf{0.278} & 0.317 & 0.365 \\
    Longest gap (s)      & 1.0 & 1.0 & 0.45 & 1.0 & 1.0 & 0.6 \\
    Keyframe kept        & 61/61 & 61/61 & 61/61 & 75/75 & 75/75 & 75/75 \\
    \bottomrule
  \end{tabular}
  \caption{\textbf{Adaptive frame sampling.} Medians over keyframe clips. Residual: 95th-percentile change between each dropped frame and the kept frame that represents it, on steady-head frames; lower means less visual change is lost. Global: our sampler without the gaze-crop trigger. Unif.: uniform sampling with the same number of frames, keyframe included.}
  \label{tab:sampling}
\end{table}
Each keyframe comes with a $\pm$5\,s clip at 20\,fps (201 frames), far more than a VLM can take as input.
Sampling frames uniformly spends many of them on still moments and can miss brief hand actions, so we keep a frame only when the content has changed since the last kept frame.

\para{Change measure}
Every frame is reduced to a $64{\times}64$ grayscale fingerprint (decoded at $352{\times}352$ from the $1408{\times}1408$ RGB stream).
A second, $32{\times}32$ fingerprint is taken from a crop of 300 source pixels around the gaze point, using the generic gaze estimate of the glasses (\cref{sec:candidates} of the main paper); when no valid gaze sample lies within 4 frames, the crop is centered.
Before two frames are compared, their relative shift is estimated by phase correlation with a Hann window and undone, so head motion alone does not register as change; a shift of more than 8 of the 64 pixels counts as a new view.
The change between two fingerprints is $d = 1 - \rho$, where $\rho$ is their Pearson correlation over the overlapping region.
The gaze crop of the current frame is compared with the same scene region of the earlier frame, not the same pixel position, so a saccade to a static object is not counted as change.

\para{Selection rule}
Scanning the clip in time, frame $i$ is kept if, relative to the last kept frame,
(i)~the whole-image change exceeds $\tau_g{=}0.08$,
(ii)~the gaze-crop change exceeds $\tau_z{=}0.4$,
(iii)~it is the \pva keyframe, which is always kept, or
(iv)~1\,s has passed.
Kept frames are at least 0.2\,s apart (at most 5\,fps), and at least 0.5\,s apart (at most 2\,fps) while the head turns fast, \ie when the gyroscope RMS exceeds 0.4\,rad/s; all keyframes in the test recordings lie below this level (maximum 0.34\,rad/s).
The keyframe is exempt from both spacing limits, and the last frame is added if it is more than 1\,s after the last kept one.
The thresholds were chosen by a sweep on 16 clips.
\todo{Gaze only decides which frames are kept: no gaze point or gaze crop is shown to the models, also in \taskloc, where gaze is withheld. Without the gaze-crop trigger, the sampler keeps almost the same frames (Global in \cref{tab:sampling}: the same 24 frames per clip in the EE bench and 16 instead of 18 in the wet lab, with the same image residual).}

\para{Evaluation}
We ran the sampler on all keyframe clips of two recordings, an electrical engineering bench session (MS1, 61 clips) and a wet-lab session (75 clips), and compared it with uniform sampling of the same number of frames (keyframe included).
For each dropped frame we measure its residual change $d$ to the kept frame that represents it (the last kept frame before it), take the 95th percentile over a clip's dropped frames while the head is steady, and report the median over clips.
Steady-head frames are used because frames during fast head turns are thinned on purpose and because \pva events occur with a steady head.
\Cref{tab:sampling} summarizes the results.
At the same frame budget, adaptive sampling halves the residual change on the whole image in the bench session and lowers it by a third in the wet lab, and it misses 24--28\% less change at the gaze point.
Over all frames, including the deliberately thinned head turns, the two methods are comparable (0.28 \vs 0.26 for the whole image in the bench session).
Without the gaze-crop trigger, the sampler keeps slightly fewer frames in the wet lab (16 \vs 18) and misses more change at the gaze point.
Uniform sampling has shorter maximum gaps (0.45--0.6\,s \vs 1.0\,s), because adaptive sampling concentrates frames on hand actions: kept frames cluster at washer placements, wires dropped into trays, and pipette tips entering tubes, while still moments receive about one frame per second (\cref{fig:sampling}).
\todo{This evaluation covers the two recordings above; the number of kept frames for all 9,824 keyframe clips is reported per script in \cref{tab:supp_stats_cues}.}

\subsection{\todo{Task 1 and Task 2 Results: Zero-Shot, Few-Shot, and Fine-Tuned}}
\label{supp:task1_results}
\begin{table*}[t]
  \centering
  \small
  \setlength{\tabcolsep}{3pt}
  \begin{tabular}{@{}lccccc|cccc@{}}
    \toprule
    & \multicolumn{5}{c|}{Accuracy (\%)} & \multicolumn{4}{c}{All keyframes (\%)} \\
    \cmidrule(lr){2-6}\cmidrule(l){7-10}
    Model & Office & EE bench & Wet lab & AEA & All & P & R & F1 & Unparsed \\
    \midrule
    Baseline: all \pva & 83.7 & 69.5 & 61.3 & 18.9 & 58.3 & 58.3 & 100 & 73.6 & 0 \\
\csname @@input\endcsname tables/bench_supp_t1.tex 
    \bottomrule
  \end{tabular}
  \caption{\todo{\textbf{\taskdet results on the 1,009 test keyframes} (office 404, EE bench 190, wet lab 93, AEA 322; 588 labeled \pva). No test keyframe appears among the few-shot examples or in the fine-tuning data, and AEA keyframes count as \pva only when all five annotators accept them. Precision (P): share of the model's \pva answers that are correct; recall (R): share of the \pva keyframes the model finds; F1: their harmonic mean. The baseline labels every keyframe \pva, so its accuracy in each scene equals the share of \pva keyframes there. Unparsed: number of answers that could not be read or were ``uncertain'' (186 of the 207 for zero-shot MiniCPM-V-4.5), counted as non-\pva; an answer that is not valid JSON but states its label is scored by that label (see text). LLaVA-OV: LLaVA-OneVision. $^\dagger$Run with a second version of the evaluation code (one prompt per task, 15 frames). $^\ast$Closed-source; may share data or training with the model that helped with labeling. \todo{$^\ddagger$Second fine-tuning run for \taskdet only (see text).} --: not available.}}
  \label{tab:task1_results}
\end{table*}

\begin{table*}[t]
  \centering
  \small
  \setlength{\tabcolsep}{3.6pt}
  \begin{tabular}{@{}lccc|ccc|ccc|ccc@{}}
    \toprule
    & \multicolumn{3}{c|}{Office} & \multicolumn{3}{c|}{EE bench} & \multicolumn{3}{c|}{Wet lab} & \multicolumn{3}{c}{AEA} \\
    Model & P & R & F1 & P & R & F1 & P & R & F1 & P & R & F1 \\
    \midrule
    Baseline: all \pva & 83.7 & 100 & 91.1 & 69.5 & 100 & 82.0 & 61.3 & 100 & 76.0 & 18.9 & 100 & 31.9 \\
\csname @@input\endcsname tables/bench_supp_t1scene.tex 
    \bottomrule
  \end{tabular}
  \caption{\todo{\textbf{\taskdet precision (P), recall (R), and F1 (\%) per scene} for the runs in \cref{tab:task1_results}, with \pva as the positive class. Bold: highest value in each column among the models (baseline excluded); a precision of 100 can come from a model that answers \pva only a few times.}}
  \label{tab:task1_scene}
\end{table*}

\begin{table*}[t]
  \centering
  \small
  \setlength{\tabcolsep}{3.6pt}
  \begin{tabular}{@{}lccc|ccc|ccc|cccc@{}}
    \toprule
    & \multicolumn{3}{c|}{Office (189)} & \multicolumn{3}{c|}{EE bench (117)} & \multicolumn{3}{c|}{Wet lab (36)} & \multicolumn{4}{c}{All (343)} \\
    Model & Ans. & PCK@5 & $d$ & Ans. & PCK@5 & $d$ & Ans. & PCK@5 & $d$ & Ans. & PCK@5 & $d$ & PCK@10 \\
    \midrule
\csname @@input\endcsname tables/bench_supp_t2.tex 
    \bottomrule
  \end{tabular}
  \caption{\todo{\textbf{\taskloc results per scene} on the 343 \pva test keyframes with an annotated target ROI (office 189, EE bench 117, wet lab 36, and one AEA keyframe). Ans.: share of keyframes for which the model gives a target point (\%); a model that judges a keyframe non-\pva gives none. PCK@5, PCK@10: share of targets whose predicted point lies within 5\% or 10\% of the image width of the ROI center (\%), counting a missing point as a miss. $d$: median distance in \% of the image width (1\%${\approx}$14\,px${\approx}$1.3$^\circ$) over the predicted points. The baseline always predicts the image center. MiniCPM-V-4.5 and InternVL3.5-8B were run 4-shot for \taskdet only. $^\dagger$Second version of the evaluation code and $^\ast$closed-source, as in \cref{tab:task1_results}.}}
  \label{tab:task2_scene}
\end{table*}

\todo{\Cref{tab:task1_results,tab:task1_scene,tab:task2_scene} break down the results of \cref{tab:main_results} of the main paper by scene.
Only 19\% of the AEA keyframes are \pva, against 61--84\% in our scenes.
A model that labels every keyframe \pva therefore reaches 58.3\% accuracy and an F1 of 73.6\% overall, while on AEA the opposite answer, never \pva, would be 81.1\% accurate.

\para{Zero-shot (no examples)}
Qwen3.8-Max, a closed-source model, is the most accurate (89.6\%; F1 91.3\%), followed by the open Qwen3.5-4B (83.7\%; F1 85.5\%) and the closed-source Claude Sonnet 5.5 (78.2\%; F1 80.5\%).
Claude Sonnet 5.5 is cautious on AEA, where it finds only 21\% of the \pva keyframes.
The other open models have a lower F1 than the all-\pva baseline (0--71.4\%), mostly because they reject too many keyframes: Qwen3-VL-8B finds only 18\% of the EE-bench \pva keyframes, Qwen3.5-9B and Qwen3.5-2B reject almost every keyframe (recall 2.9\% and 5.6\%), and Molmo2-8B rejects every one.
MiniCPM-V-4.5 answers ``uncertain'' for 186 keyframes and gives 21 answers that cannot be read, and Qwen3.5-2B gives 52 that cannot be read; all count as non-\pva.
For \taskloc, Qwen3.8-Max places 61.8\% of the targets within 5\% of the image width and 92.7\% within 10\%, with a median error of 3.8\%.
Among the open models, only Qwen3-VL-8B is clearly better than pointing at the image center (25.7\% of targets within 5\% of the image width, against 7.6\%); the median error of the others is 8.5--28.4\% of the image width, against 12.9\% for the image center, and LLaVA-OneVision-1.5 places almost no target within 5\% (0.6\%).
Claude Sonnet 5.5 is no better than the image center (6.4\%).

\para{Few-shot (four examples)}
For every test keyframe, the prompt includes two \pva and two non-\pva keyframes from training recordings of the same scene; every model sees the same examples, and none comes from a test recording.
The examples help most the models that reject almost every keyframe without them: Qwen3.5-9B rises from 43.3\% to 87.5\% accuracy (F1 from 5.6\% to 89.4\%), above the baseline in every scene.
Most other models start to answer \pva more often (recall 82--97\%).
On AEA, where few keyframes are \pva, only 19--45\% of their \pva answers are then correct, so their F1 stays close to the baseline (70.5--84.8\%).
Qwen3.5-2B errs the other way and misses 38\% of the \pva keyframes, although the examples raise its accuracy from 45.0\% to 68.3\%.
The examples thus seem to teach these models that \pva is common, not what makes a moment need precise vision.
They do not improve \taskloc much either (9.0--14.3\% of targets within 5\%); Qwen3-VL-8B and Qwen3.5-9B judge nearly all wet-lab \pva keyframes non-\pva and so give a point for at most 6\% of the targets there.

\para{Fine-tuning}
We fine-tune Qwen3.5-2B, Qwen3.5-4B, and Qwen3-VL-8B with LoRA, which trains a small set of added weights (rank~8 for Qwen3.5-4B), on the training split.
Accuracy rises from 45.0\% to 84.6\% for Qwen3.5-2B (F1 from 10.6\% to 87.5\%), from 83.7\% to 88.9\% for Qwen3.5-4B (F1 from 85.5\% to 90.4\%), most in the wet lab ($+14.0$ points) and on the EE bench ($+10.0$), and from 67.2\% to 87.2\% for Qwen3-VL-8B (F1 from 64.5\% to 88.5\%), which on the EE bench now finds 81\% of the \pva keyframes instead of 18\%.
The fine-tuned Qwen3.5-4B is thus close to the best closed-source model (F1 90.4\% \vs 91.3\%). \todo{A second Qwen3.5-4B run, trained for \taskdet only, without the target box, and stopped at the epoch with the lowest validation loss (the second of three; 0.292 against 0.295 and 0.310), reaches 89.5\% accuracy (F1 91.1\%, recall 92.5\%; $^\ddagger$ in \cref{tab:task1_results,tab:task1_scene}), on par with Qwen3.8-Max (89.6\%, F1 91.3\%); it is the most accurate model on AEA (91.3\%), where its F1 of 75.0\% is the highest of all runs.}
\taskloc improves most for Qwen3-VL-8B: it places 86.8\% of the office targets and 71.4\% of all targets within 5\% of the image width, against 25.7\% before fine-tuning, with a median error of 1.0\% (about 14\,px or 1.3$^\circ$).
Its points are more precise than those of Qwen3.8-Max (median error 1.0\% \vs 3.8\%), but it gives a point for only 74.1\% of the targets, against 96.2\%, because it judges the other keyframes non-\pva; within 10\% of the image width it therefore hits fewer targets (72.3\% \vs 92.7\%).
On AEA it becomes cautious: 92.0\% of its \pva answers are correct, but it finds only 37.7\% of the \pva keyframes.
Fine-tuned Qwen3.5-4B places 48.1\% of the targets within 5\% (76.2\% in the office), with a median error of 3.2\%.
Fine-tuned Qwen3.5-2B finds 92.3\% of the \pva keyframes but gives a target box for only 21.0\% of the 343 targets, so it hits only 11.7\% of them within 5\%.

\para{Two versions of the evaluation code}
The 4-shot runs, zero-shot Qwen3.5-4B, the closed-source runs, and the fine-tuned models use one version, which asks for the \pva label, the C1--C8 judgments, and the target box in a single JSON answer.
The other zero-shot open models ($^\dagger$) were run with a second version, which asks the two tasks in separate prompts on 15 frames sampled around the keyframe; part of the difference between the two groups may come from this.
With the first version, some answers are not valid JSON but still state the label; we score these by that label, which applies to 305 answers of 4-shot Qwen3.5-2B, one of 4-shot Qwen3.5-4B, and 396 and 375 answers of the fine-tuned Qwen3.5-2B and Qwen3.5-4B.
The 4-shot Qwen3-VL-8B row uses examples from the same scene, like the other 4-shot rows; an earlier run without this scene-specific setup reaches 73.8\% accuracy (F1 78.8\%).
For zero-shot Qwen3.5-9B, a more lenient reading of its answers gives the same scores, apart from one fewer unreadable answer.

\para{Compute}
\todo{The zero-shot runs of the open-source models and the 4-shot runs of Qwen3-VL-8B, Qwen3.5-9B, MiniCPM-V-4.5, and InternVL3.5-8B used NVIDIA RTX A6000 GPUs; the 4-shot runs and fine-tuning of Qwen3.5-2B and Qwen3.5-4B used NVIDIA A10 GPUs; Qwen3-VL-8B was fine-tuned on NVIDIA A100 GPUs; and the closed-source models were queried through their APIs.}
Fine-tuning Qwen3-VL-8B with LoRA on two A100 GPUs took about 14.5\,h per epoch, including validation, or 43.4\,h for three epochs, and running it on the 1,009 test keyframes took 9.4\,h; these times exclude about 1.5\,h of setup.
We do not report times for the zero-shot runs, because they were spread over a varying number of GPUs.
\todo{All models are fine-tuned with LLaMA-Factory~\cite{zheng2024llamafactory} using LoRA on all linear layers, with the vision encoder frozen, a learning rate of $10^{-4}$, three epochs, and an effective batch size of 4; answers are decoded greedily.}}

\Needspace{5\baselineskip}
\subsection{\todo{\taskdet on a Gym Recording}}
\label{supp:gym_test}

\todo{The gym is the hardest of our scenes for Stage~1 (\cref{supp:stats}), and the test split of \cref{tab:main_results} of the main paper holds no gym recording.
We therefore tested \todo{five} models on the 51 keyframes of one gym recording, labeled by the script step each falls in (\cref{tab:gym_test}).
\todo{The \taskdet-only Qwen3.5-4B fine-tuning run ($^\ddagger$, \cref{supp:task1_results}) is the most accurate (80.4\%; F1 83.9\%): it is right on every calibration and exercise keyframe and on 14 of 15 fine alignments.} Without fine-tuning, Qwen3.8-Max is the most accurate (76.5\%; F1 80.0\%); \todo{both label most other actions, gross movements and actions outside the script, \pva (40.0\% correct).}
4-shot Qwen3.5-4B labels nearly every keyframe \pva (recall 96.3\%), so it is right on calibration and fine alignment but wrong on most exercise repetitions and other actions.
4-shot Qwen3.5-2B does the opposite: it rejects most keyframes, including every calibration keyframe, and finds only 40.7\% of the \pva keyframes.
Claude Sonnet 5.5 misses half of the fine alignments (46.7\% correct).
In the gym, the wearer's hands are on the equipment both in \pva steps and during exercise, and no model separates the two reliably.}
\begin{center}
  \captionsetup{hypcap=false}
  \footnotesize
  \setlength{\tabcolsep}{1.5pt}
  \begin{tabular}{@{}l c cccc c@{}}
    \toprule
    & & \multicolumn{2}{c}{4-shot} & \multicolumn{2}{c}{Zero-shot$^\ast$} & \todo{LoRA$^\ddagger$} \\
    \cmidrule(lr){3-4}\cmidrule(lr){5-6}\cmidrule(l){7-7}
    Keyframes & $n$ & \shortstack{Qwen3.5\\2B} & \shortstack{Qwen3.5\\4B} & \shortstack{Qwen3.8\\Max} & \shortstack{Claude\\Sonnet 5.5} & \todo{\shortstack{Qwen3.5\\4B}} \\
    \midrule
    \multicolumn{7}{@{}l}{\textit{\pva by the script (accuracy, \%)}} \\
    Calibration           & 12 & 0.0  & \textbf{100}  & 83.3 & 83.3 & \todo{\textbf{100}} \\
    Fine alignment        & 15 & 73.3 & \textbf{93.3} & \textbf{93.3} & 46.7 & \todo{\textbf{93.3}} \\
    \midrule
    \multicolumn{7}{@{}l}{\textit{Non-\pva by the script (accuracy, \%)}} \\
    Exercise repetition  & 9  & \textbf{100}  & 33.3 & \textbf{100}  & 88.9 & \todo{\textbf{100}} \\
    Other actions         & 15 & \textbf{93.3} & 13.3 & 40.0 & 46.7 & \todo{40.0} \\
    \midrule
    All: accuracy (\%)    & 51 & 66.7 & 60.8 & 76.5 & 62.7 & \todo{\textbf{80.4}} \\
    All: precision (\%)   &    & \textbf{91.7} & 57.8 & 72.7 & 65.4 & \todo{74.3} \\
    All: recall (\%)      &    & 40.7 & \textbf{96.3} & 88.9 & 63.0 & \todo{\textbf{96.3}} \\
    All: F1 (\%)          &    & 56.4 & 72.2 & 80.0 & 64.2 & \todo{\textbf{83.9}} \\
    \bottomrule
  \end{tabular}
  \captionof{table}{\todo{\textbf{\taskdet on 51 keyframes of one gym recording}, grouped by the script step they fall in. Keyframes in calibration and fine-alignment steps are \pva; exercise repetitions and other actions, \ie gross movements and actions outside the script, are not. Precision, recall, and F1 treat \pva as the positive class. $^\ast$Closed-source. \todo{$^\ddagger$Fine-tuned for \taskdet only (\cref{supp:task1_results}).} One answer of Qwen3.5-2B could not be read and counts as non-\pva.}}
  \label{tab:gym_test}
\end{center}

\todo{\para{Fine-tuned Qwen3-VL-8B on all gym recordings}
We also ran the fine-tuned Qwen3-VL-8B, the same checkpoint as in \cref{tab:main_results} of the main paper, on all 536 keyframes of the 12 gym recordings, which were added to \ours after fine-tuning and were not used in training (\cref{tab:gym_sft}).
By the script, 343 of these keyframes are \pva, and 202 of those have a target ROI.
Accuracy falls from 87.2\% on the test split to 67.9\%, and the F1 of 74.3\% is below the 78.0\% of labeling every keyframe \pva: the model accepts 40\% of the non-\pva keyframes and misses 28\% of the \pva ones.
For \taskloc, it gives a point for only 57.4\% of the gym targets, and 49.0\% lie within 5\% of the image width (median error 2.0\%, against 1.0\% on the test split).
Accuracy per recording ranges from 43.4\% to 82.8\%.
Together with \cref{tab:gym_test}, this makes the gym, where the hands stay on the equipment through precise steps and exercise alike, the hardest scene of \ours and an open challenge.}
\par\noindent\begin{minipage}{\linewidth}\centering
  \captionsetup{hypcap=false}
  \footnotesize
  \setlength{\tabcolsep}{2.4pt}
  \begin{tabular}{@{}l r cccc ccc@{}}
    \toprule
    & & \multicolumn{4}{c}{\taskdet (\%)} & \multicolumn{3}{c}{\taskloc} \\
    \cmidrule(lr){3-6}\cmidrule(l){7-9}
    Keyframes & $n$ & Acc. & Prec. & Rec. & F1 & P@5 & P@10 & $d$\,(\%) \\
    \midrule
    Test split & 1,009 & 87.2 & 93.4 & 84.0 & 88.5 & 71.4 & 72.3 & 1.0 \\
    Gym (12 rec.) & 536 & 67.9 & 76.3 & 72.3 & 74.3 & 49.0 & 54.0 & 2.0 \\
    \quad All \pva & 536 & 64.0 & 64.0 & 100 & 78.0 & -- & -- & -- \\
    Both & 1,545 & 80.5 & 86.9 & 79.7 & 83.1 & 63.1 & 65.5 & 1.3 \\
    \bottomrule
  \end{tabular}
  \captionof{table}{\todo{\textbf{Fine-tuned Qwen3-VL-8B on the gym recordings}, which were not used for fine-tuning. Test split: as in \cref{tab:main_results} of the main paper; All \pva: labeling every gym keyframe \pva. \taskloc is scored on the \pva keyframes with a target ROI (343 in the test split, 202 in the gym); P@5, P@10, and $d$ as in that table.}}
  \label{tab:gym_sft}
\end{minipage}\par

\section{\todo{\ours Applications}}
\label{supp:applications}

\subsection{Implicit Calibration}
\label{supp:calibration}
\begin{figure*}[!p]
  \centering
  \captionsetup[subfigure]{font=footnotesize,skip=2pt,justification=centering}
  \includegraphics[width=\textwidth]{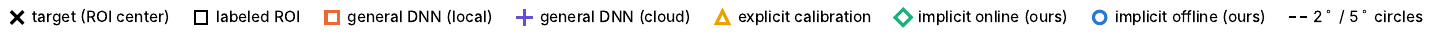}\\[4pt]
  \begin{subfigure}[t]{0.445\textwidth}\centering
    \includegraphics[width=\linewidth]{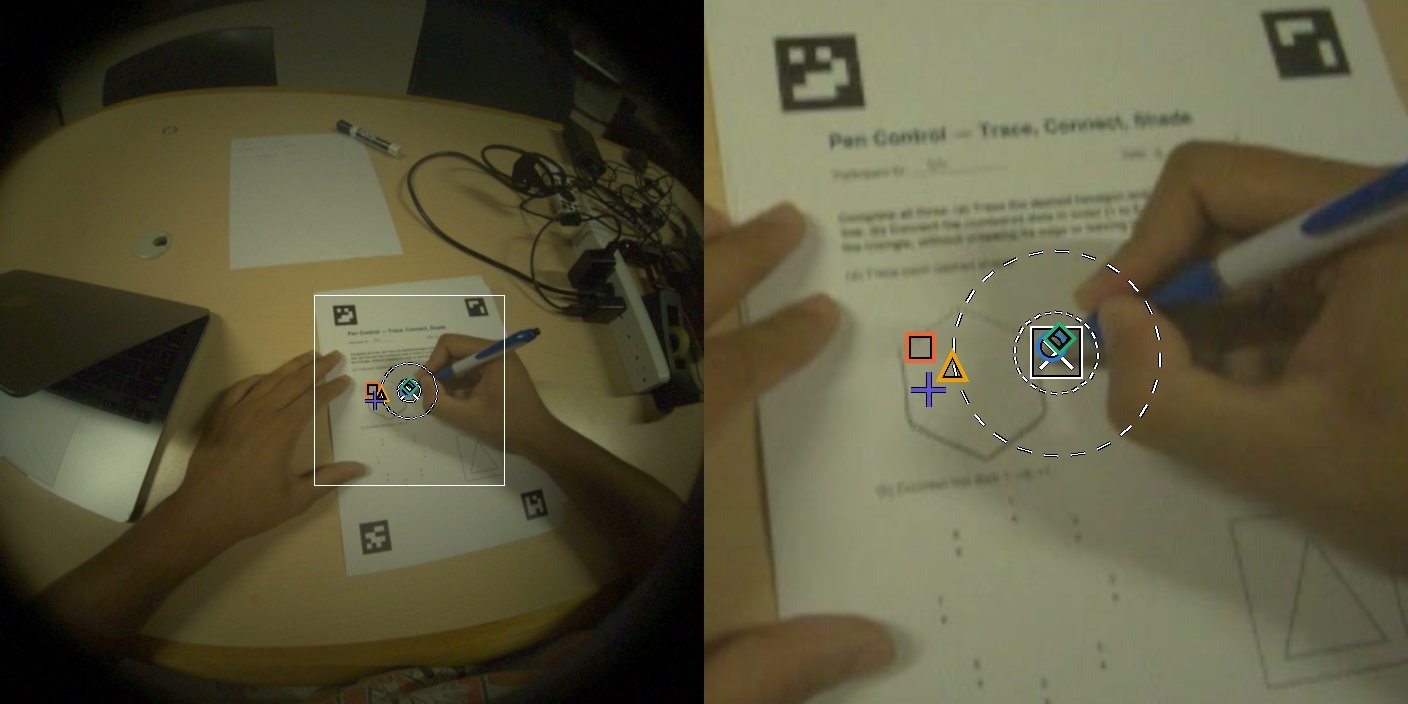}
    \caption{\textbf{Office.} Tracing the edge of a hexagon with a pen.\\[1pt]{\scriptsize\setlength{\tabcolsep}{2.5pt}\begin{tabular}{@{}lccccc@{}}& \multicolumn{2}{c}{general DNN} & & \multicolumn{2}{c}{implicit (ours)}\\& local & cloud & explicit & online & offline\\ \midrule error ($^\circ$) & 6.6 & 6.5 & 5.1 & \textbf{0.7} & \textbf{0.4}\end{tabular}}}
  \end{subfigure}\hfill
  \begin{subfigure}[t]{0.445\textwidth}\centering
    \includegraphics[width=\linewidth]{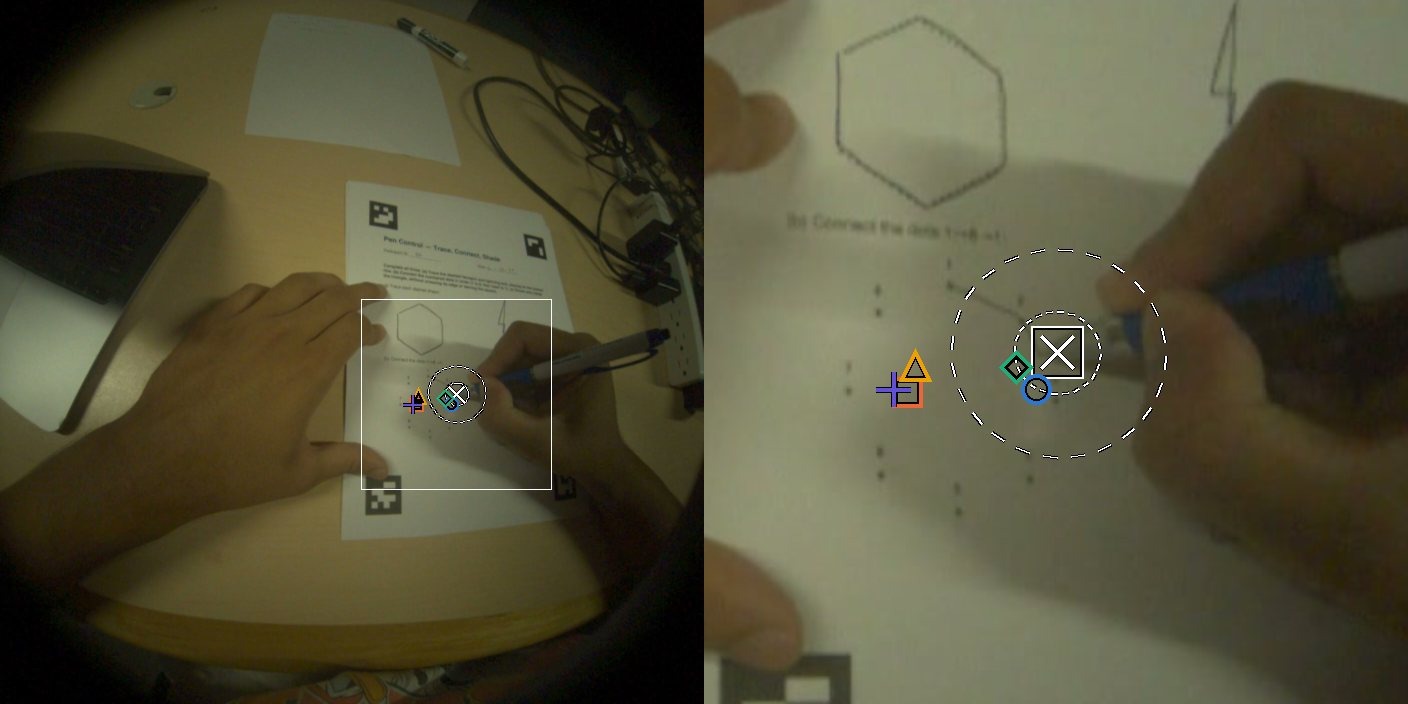}
    \caption{\textbf{Office.} Connecting numbered dots with a pen.\\[1pt]{\scriptsize\setlength{\tabcolsep}{2.5pt}\begin{tabular}{@{}lccccc@{}}& \multicolumn{2}{c}{general DNN} & & \multicolumn{2}{c}{implicit (ours)}\\& local & cloud & explicit & online & offline\\ \midrule error ($^\circ$) & 7.4 & 8.1 & 6.8 & \textbf{2.1} & \textbf{2.1}\end{tabular}}}
  \end{subfigure}\\[8pt]
  \begin{subfigure}[t]{0.445\textwidth}\centering
    \includegraphics[width=\linewidth]{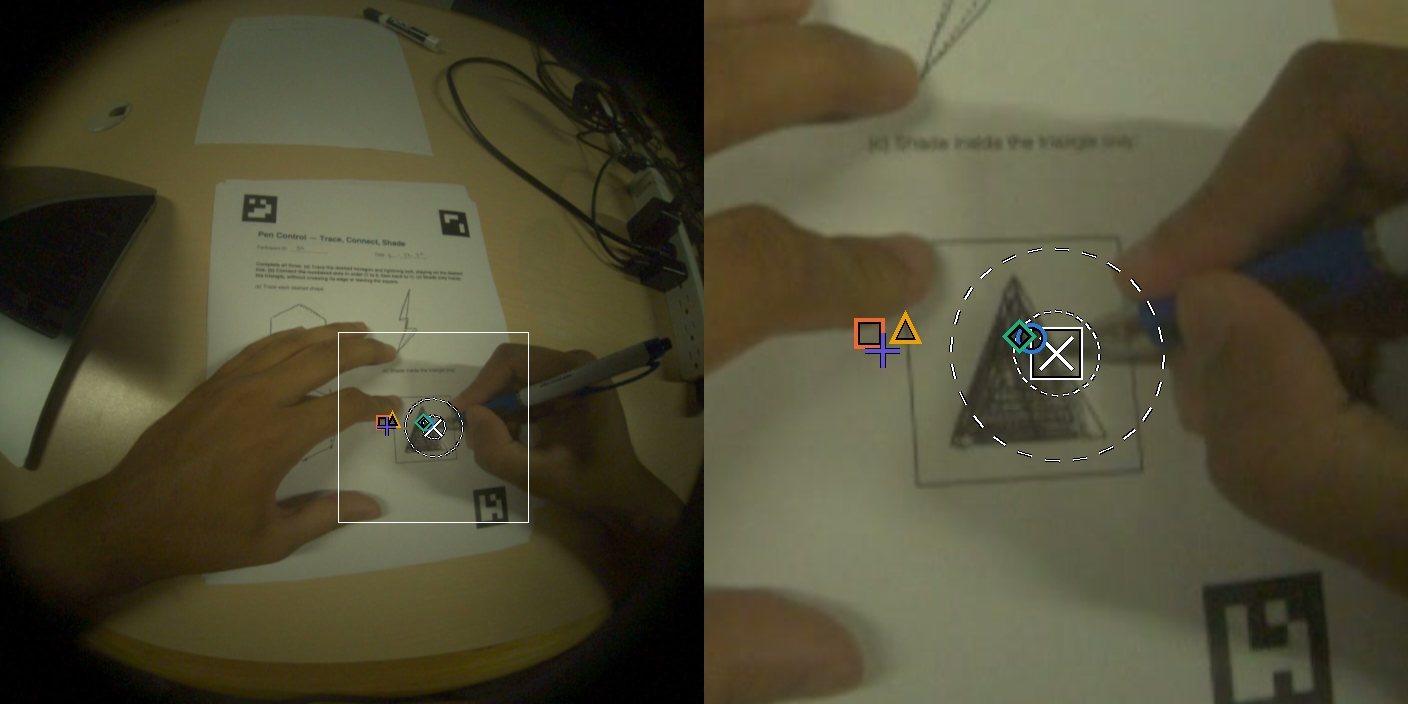}
    \caption{\textbf{Office.} Shading inside a small triangle.\\[1pt]{\scriptsize\setlength{\tabcolsep}{2.5pt}\begin{tabular}{@{}lccccc@{}}& \multicolumn{2}{c}{general DNN} & & \multicolumn{2}{c}{implicit (ours)}\\& local & cloud & explicit & online & offline\\ \midrule error ($^\circ$) & 9.0 & 8.3 & 7.3 & \textbf{1.9} & \textbf{1.4}\end{tabular}}}
  \end{subfigure}\hfill
  \begin{subfigure}[t]{0.445\textwidth}\centering
    \includegraphics[width=\linewidth]{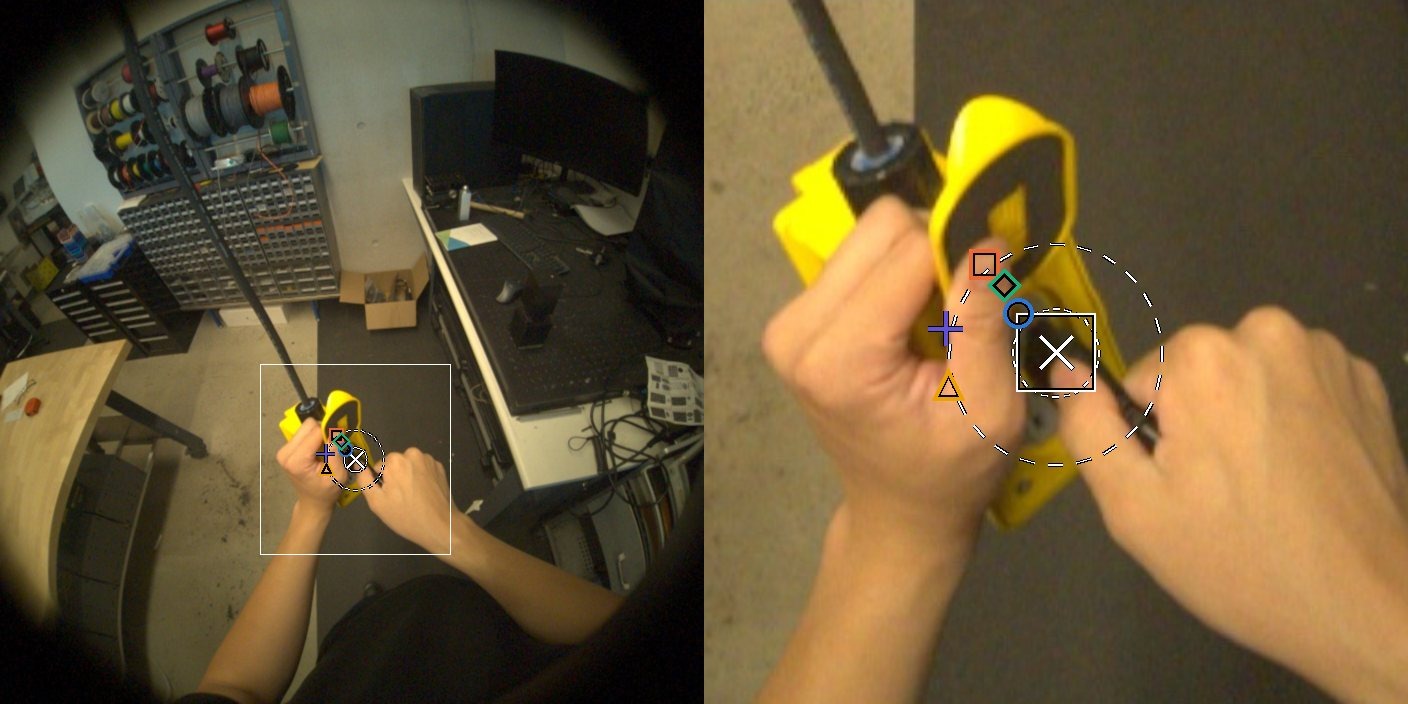}
    \caption{\textbf{EE bench.} Plugging a power cable into a socket.\\[1pt]{\scriptsize\setlength{\tabcolsep}{2.5pt}\begin{tabular}{@{}lccccc@{}}& \multicolumn{2}{c}{general DNN} & & \multicolumn{2}{c}{implicit (ours)}\\& local & cloud & explicit & online & offline\\ \midrule error ($^\circ$) & 5.3 & 5.3 & 5.2 & \textbf{3.9} & \textbf{2.5}\end{tabular}}}
  \end{subfigure}\\[8pt]
  \begin{subfigure}[t]{0.445\textwidth}\centering
    \includegraphics[width=\linewidth]{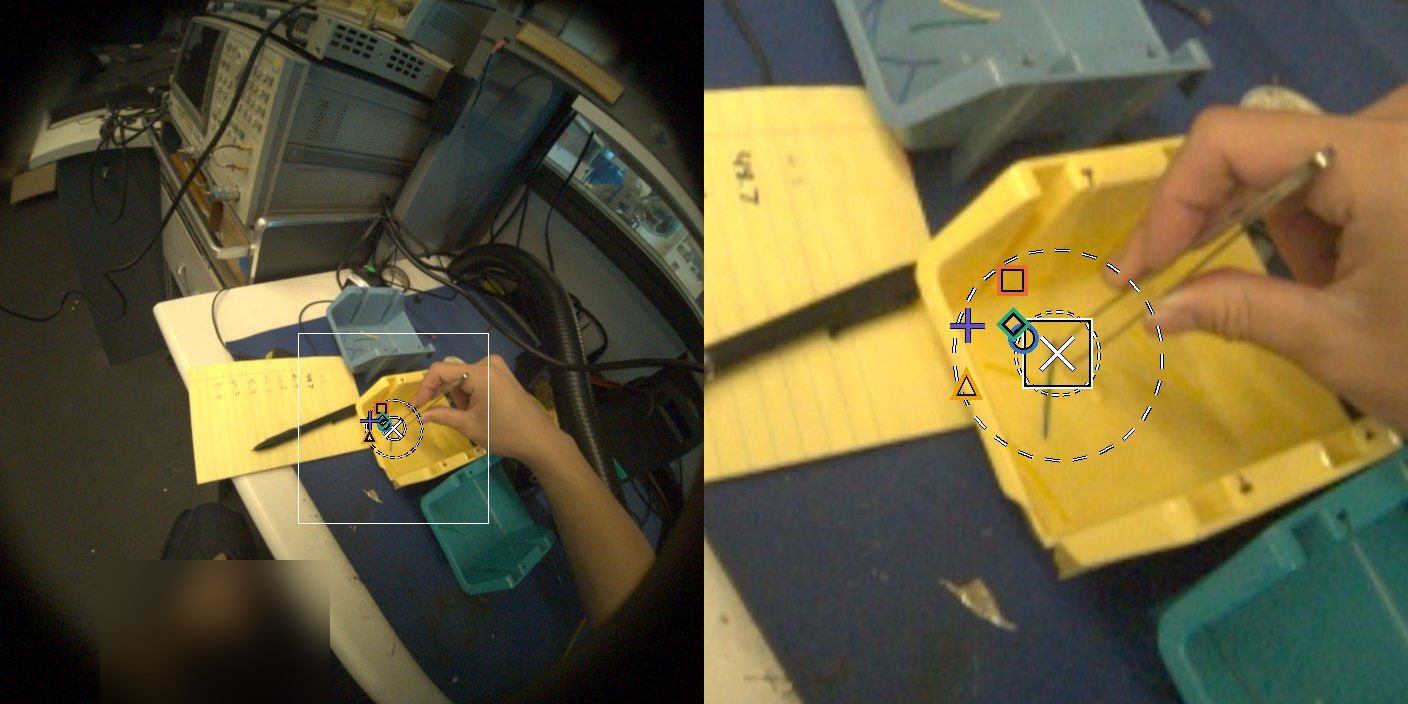}
    \caption{\textbf{EE bench.} Guiding tweezers inside an enclosure.\\[1pt]{\scriptsize\setlength{\tabcolsep}{2.5pt}\begin{tabular}{@{}lccccc@{}}& \multicolumn{2}{c}{general DNN} & & \multicolumn{2}{c}{implicit (ours)}\\& local & cloud & explicit & online & offline\\ \midrule error ($^\circ$) & 4.1 & 4.6 & 4.7 & \textbf{2.5} & \textbf{1.8}\end{tabular}}}
  \end{subfigure}\hfill
  \begin{subfigure}[t]{0.445\textwidth}\centering
    \includegraphics[width=\linewidth]{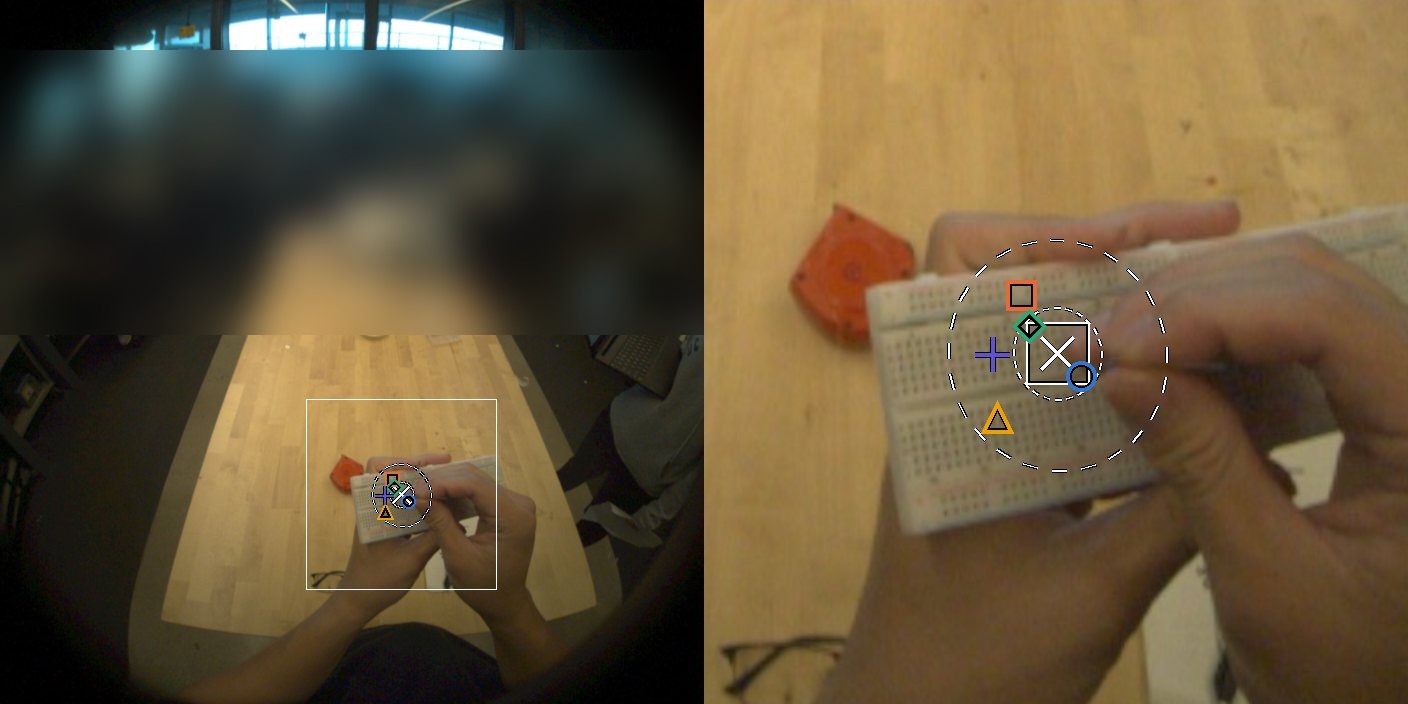}
    \caption{\textbf{EE bench.} Inserting a component into a breadboard hole.\\[1pt]{\scriptsize\setlength{\tabcolsep}{2.5pt}\begin{tabular}{@{}lccccc@{}}& \multicolumn{2}{c}{general DNN} & & \multicolumn{2}{c}{implicit (ours)}\\& local & cloud & explicit & online & offline\\ \midrule error ($^\circ$) & 3.0 & 3.0 & 4.0 & \textbf{1.7} & \textbf{1.4}\end{tabular}}}
  \end{subfigure}
  \caption{\todo{\textbf{Gaze at \pva targets before and after calibration} in the office (a--c), on the electrical engineering bench (d--g), in the wet lab (h--l), and in AEA (m); continued on the next page. \textbf{How to read each panel.} Left: the full keyframe; right: an enlarged view around the target. The thin white box is the labeled region of interest (ROI) around the foveal target, and the white $\times$ at its center is the target point the wearer must look at. Each colored marker is where one gaze estimate falls on the image, drawn at the target depth so that a perfect estimate would sit exactly on the $\times$: orange square and purple plus, Meta's pre-trained \emph{general gaze-prediction DNN} without calibration to the wearer, the default output of the glasses~\cite{projectariaeyetracking,projectariaeyetrackingdocs}: \emph{local} is the open-source model that we run on the glasses' eye-camera images, and \emph{cloud} is the same kind of estimate returned by Meta's cloud processing service, Machine Perception Services~\cite{projectariaeyegazeformat}; the two differ by a median of about 2$^\circ$; yellow triangle, \emph{explicit} calibration (Meta's personalized gaze after the wearer follows targets on a phone screen at the start of the session); green diamond, \emph{implicit online} (ours), corrected using only \pva events that occurred \emph{earlier} in the same recording, as a deployed system would; blue circle, \emph{implicit offline} (ours), corrected using all other \pva events of the recording, an upper bound for the same model. The dashed circles mark 2$^\circ$ (about one foveal diameter) and 5$^\circ$ around the target. The table under each panel gives each method's angular error to the target in degrees (lower is better; bold: ours). AEA has no explicit calibration, and its implicit model is fitted only on AEA recordings. Bystanders and ID badges are blurred.}}
  \label{fig:calib_examples}
\vspace*{-6pt}
\end{figure*}

\begin{figure*}[!p]
  \ContinuedFloat
  \centering
  \captionsetup[subfigure]{font=footnotesize,skip=1pt,justification=centering}
  \begin{subfigure}[t]{0.452\textwidth}\centering
    \includegraphics[width=\linewidth]{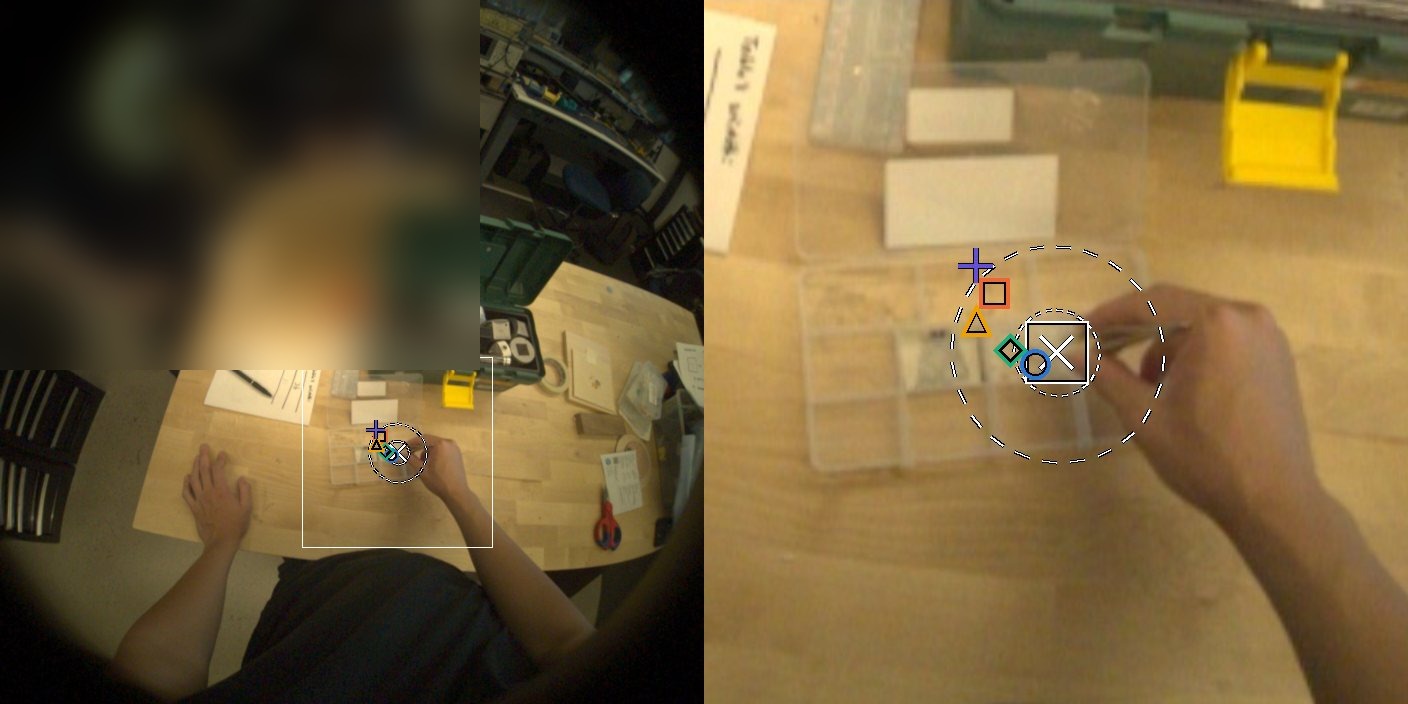}
    \caption{\textbf{EE bench.} Picking a small part from an organizer with tweezers.\\[1pt]{\scriptsize\setlength{\tabcolsep}{2.5pt}\begin{tabular}{@{}lccccc@{}}& \multicolumn{2}{c}{general DNN} & & \multicolumn{2}{c}{implicit (ours)}\\& local & cloud & explicit & online & offline\\ \midrule error ($^\circ$) & 4.0 & 5.6 & 4.1 & \textbf{2.2} & \textbf{1.2}\end{tabular}}}
  \end{subfigure}\hspace{0.05\textwidth}
  \begin{subfigure}[t]{0.452\textwidth}\centering
    \includegraphics[width=\linewidth]{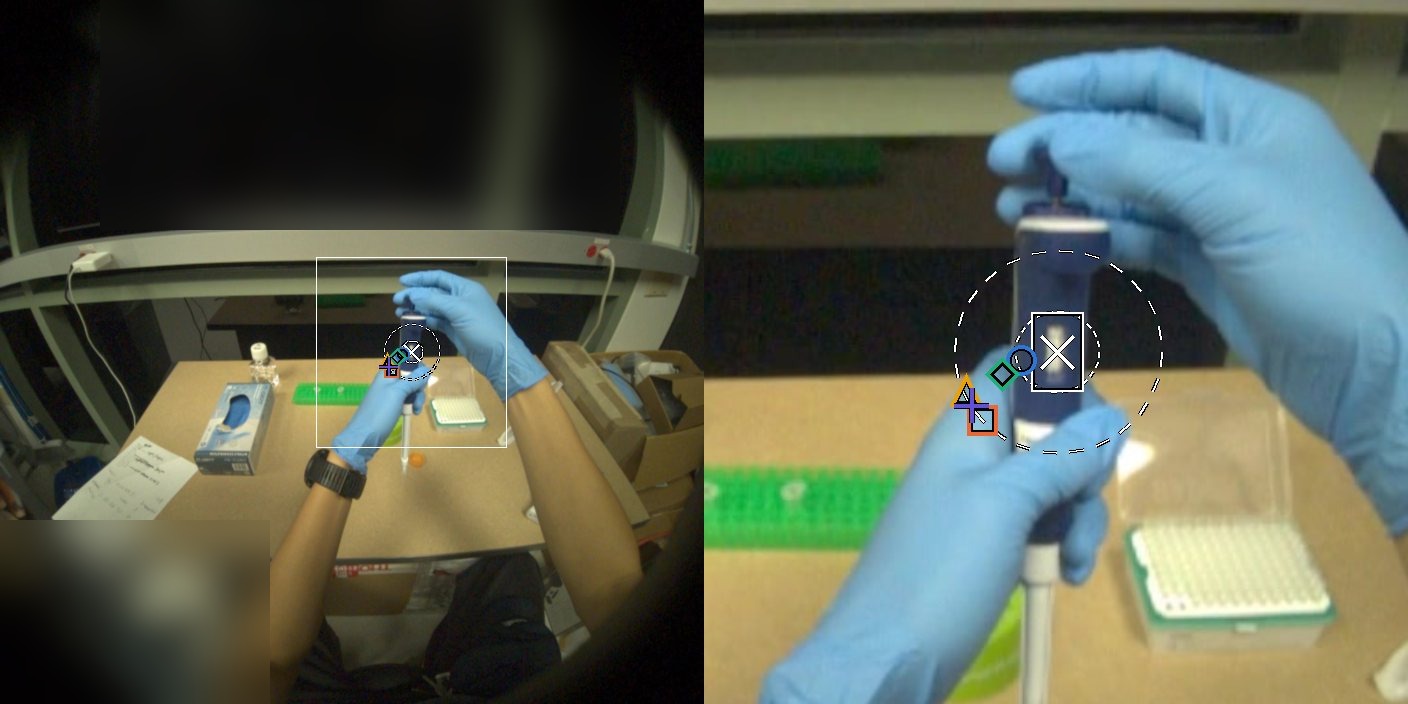}
    \caption{\textbf{Wet lab.} Reading the volume display of a pipette.\\[1pt]{\scriptsize\setlength{\tabcolsep}{2.5pt}\begin{tabular}{@{}lccccc@{}}& \multicolumn{2}{c}{general DNN} & & \multicolumn{2}{c}{implicit (ours)}\\& local & cloud & explicit & online & offline\\ \midrule error ($^\circ$) & 5.0 & 5.0 & 4.9 & \textbf{2.9} & \textbf{1.8}\end{tabular}}}
  \end{subfigure}\\[4pt]
  \begin{subfigure}[t]{0.452\textwidth}\centering
    \includegraphics[width=\linewidth]{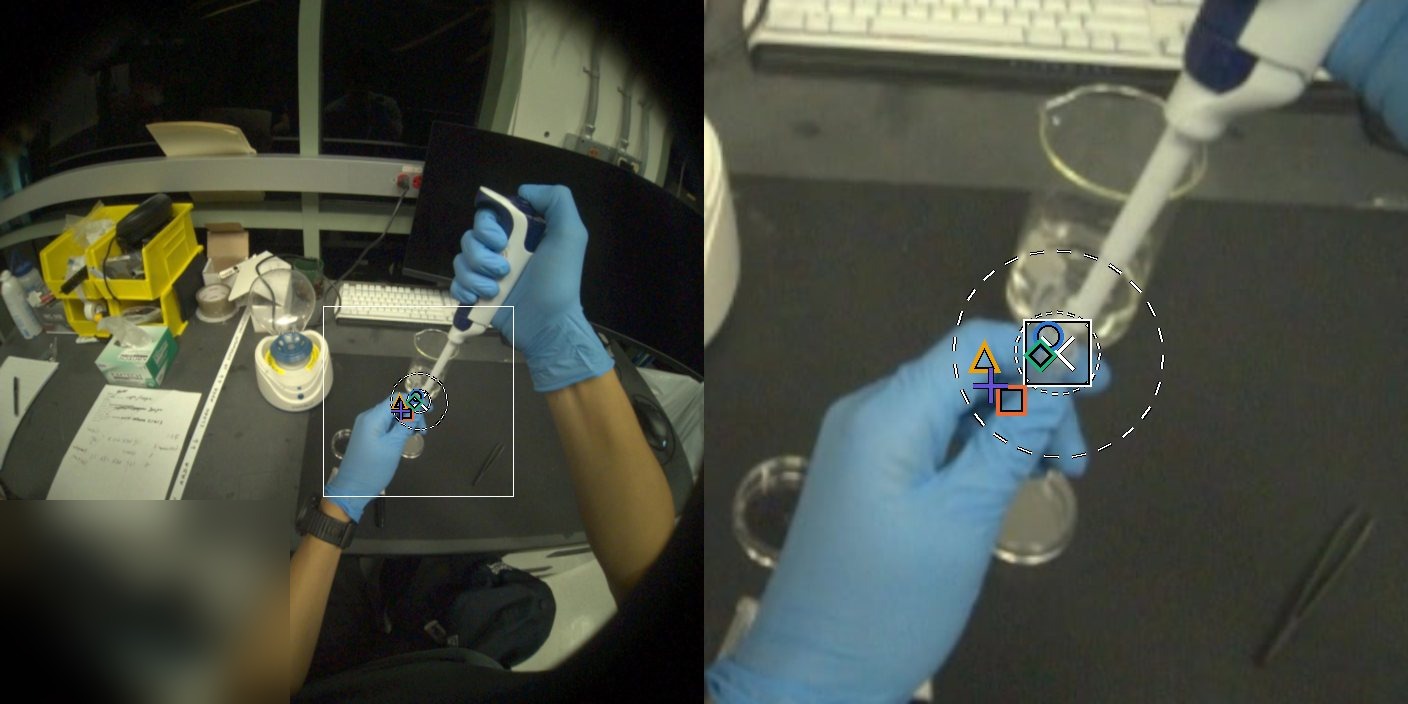}
    \caption{\textbf{Wet lab.} Placing the pipette tip into a beaker.\\[1pt]{\scriptsize\setlength{\tabcolsep}{2.5pt}\begin{tabular}{@{}lccccc@{}}& \multicolumn{2}{c}{general DNN} & & \multicolumn{2}{c}{implicit (ours)}\\& local & cloud & explicit & online & offline\\ \midrule error ($^\circ$) & 3.2 & 3.6 & 3.6 & \textbf{0.9} & \textbf{0.9}\end{tabular}}}
  \end{subfigure}\hspace{0.05\textwidth}
  \begin{subfigure}[t]{0.452\textwidth}\centering
    \includegraphics[width=\linewidth]{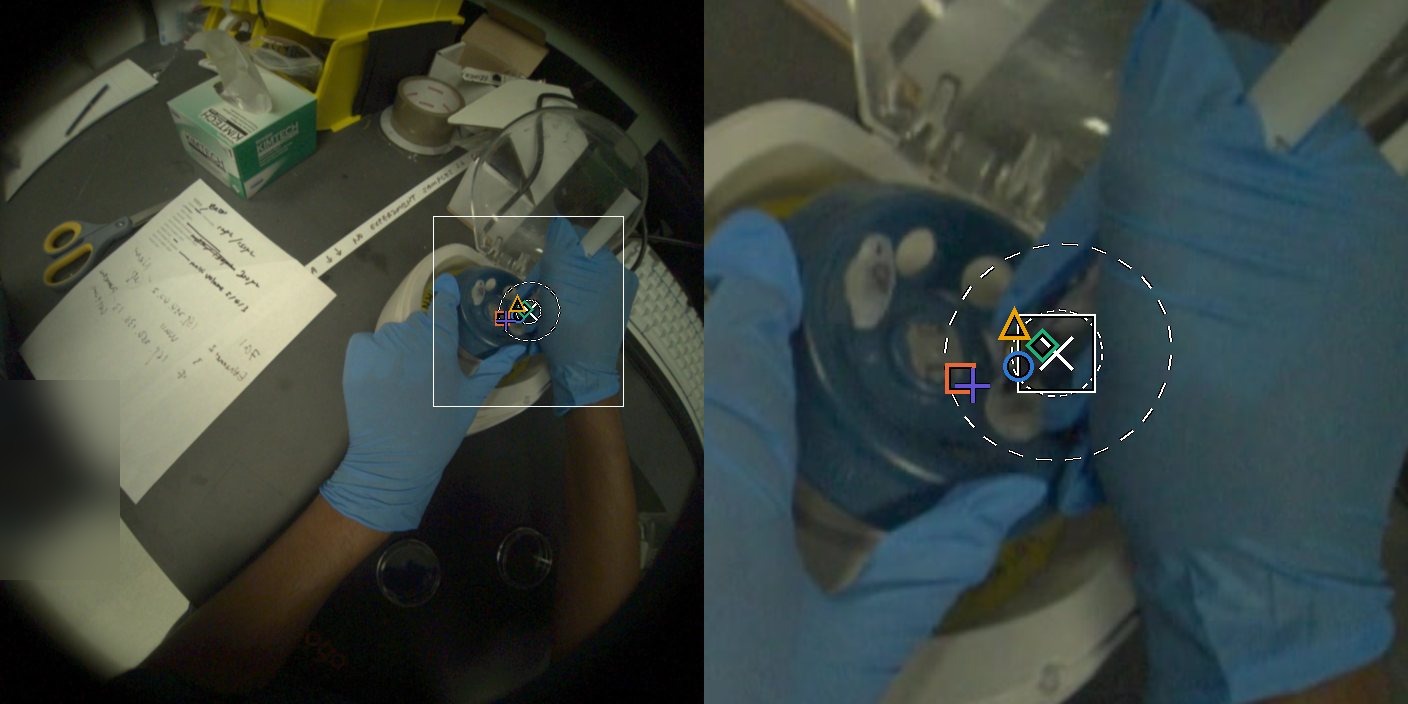}
    \caption{\textbf{Wet lab.} Marking a rotor position with a pen.\\[1pt]{\scriptsize\setlength{\tabcolsep}{2.5pt}\begin{tabular}{@{}lccccc@{}}& \multicolumn{2}{c}{general DNN} & & \multicolumn{2}{c}{implicit (ours)}\\& local & cloud & explicit & online & offline\\ \midrule error ($^\circ$) & 4.4 & 4.0 & 2.4 & \textbf{0.7} & \textbf{1.8}\end{tabular}}}
  \end{subfigure}\\[4pt]
  \begin{subfigure}[t]{0.452\textwidth}\centering
    \includegraphics[width=\linewidth]{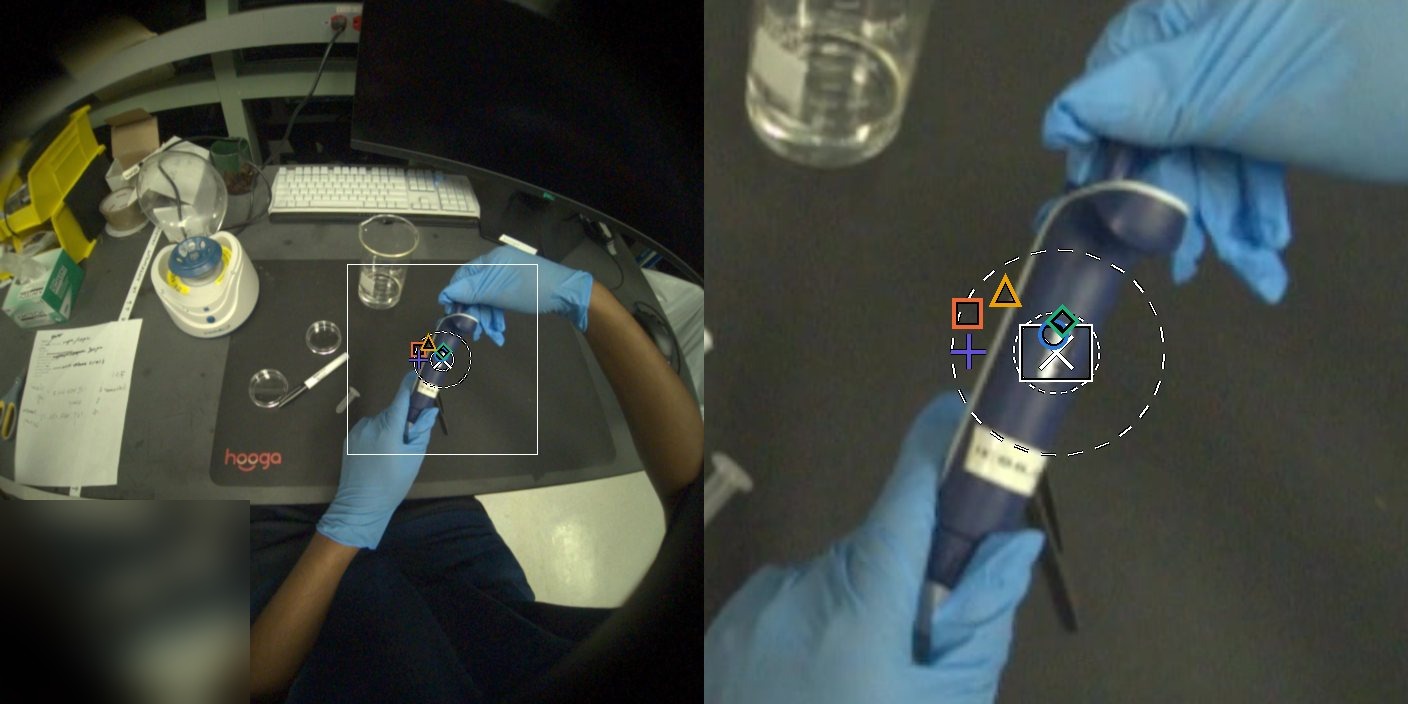}
    \caption{\textbf{Wet lab.} Setting the volume of a pipette.\\[1pt]{\scriptsize\setlength{\tabcolsep}{2.5pt}\begin{tabular}{@{}lccccc@{}}& \multicolumn{2}{c}{general DNN} & & \multicolumn{2}{c}{implicit (ours)}\\& local & cloud & explicit & online & offline\\ \midrule error ($^\circ$) & 4.7 & 4.2 & 3.9 & \textbf{1.5} & \textbf{0.9}\end{tabular}}}
  \end{subfigure}\hspace{0.05\textwidth}
  \begin{subfigure}[t]{0.452\textwidth}\centering
    \includegraphics[width=\linewidth]{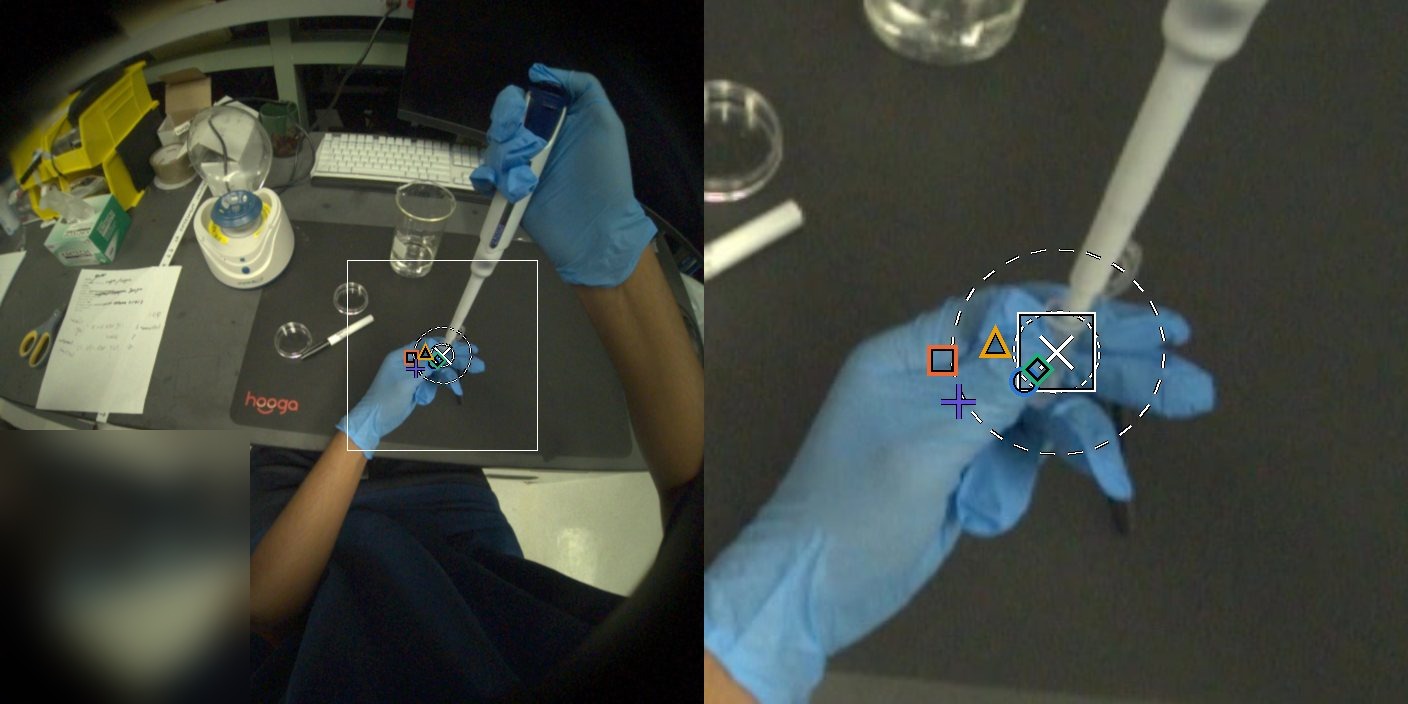}
    \caption{\textbf{Wet lab.} Placing the pipette tip into the receiving opening.\\[1pt]{\scriptsize\setlength{\tabcolsep}{2.5pt}\begin{tabular}{@{}lccccc@{}}& \multicolumn{2}{c}{general DNN} & & \multicolumn{2}{c}{implicit (ours)}\\& local & cloud & explicit & online & offline\\ \midrule error ($^\circ$) & 5.5 & 5.3 & 2.9 & \textbf{1.2} & \textbf{2.1}\end{tabular}}}
  \end{subfigure}\\[4pt]
  \begin{subfigure}[t]{0.452\textwidth}\centering
    \includegraphics[width=\linewidth]{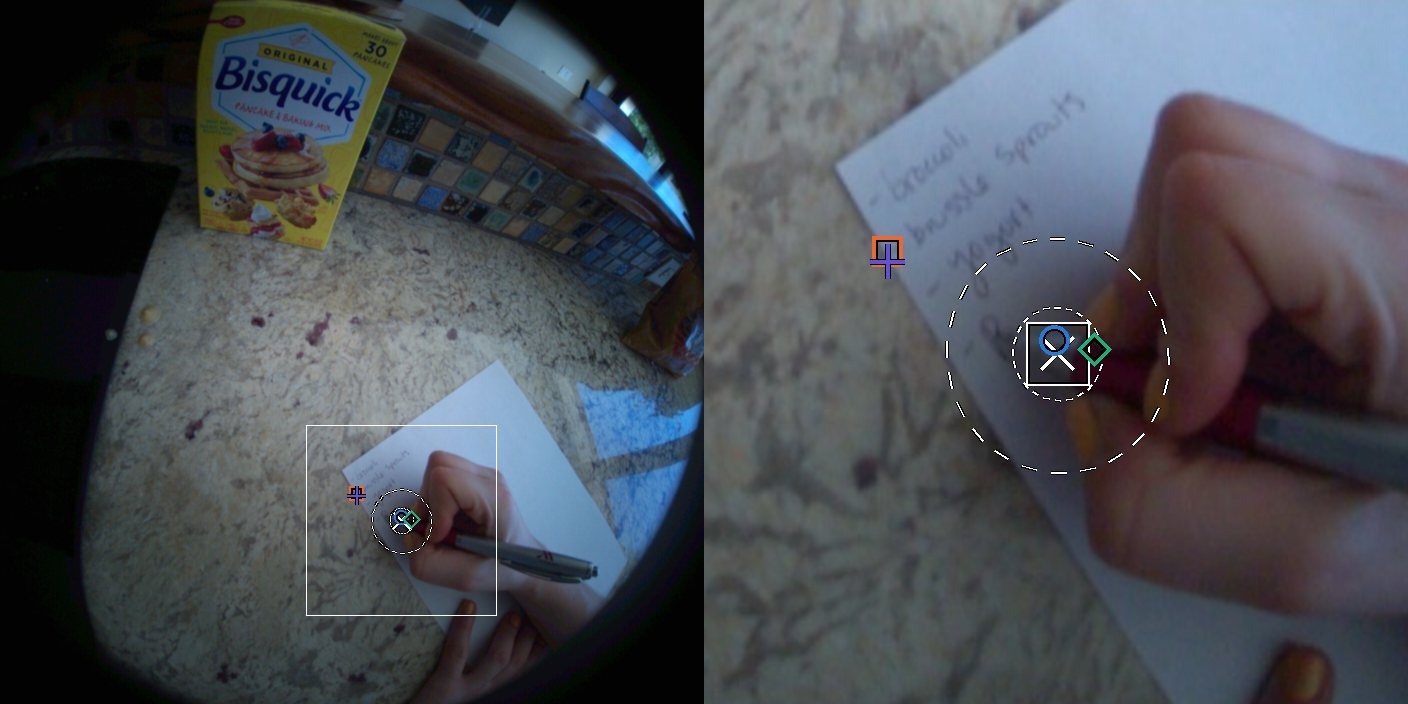}
    \caption{\textbf{AEA.} Writing a shopping list.\\[1pt]{\scriptsize\setlength{\tabcolsep}{2.5pt}\begin{tabular}{@{}lccccc@{}}& \multicolumn{2}{c}{general DNN} & & \multicolumn{2}{c}{implicit (ours)}\\& local & cloud & explicit & online & offline\\ \midrule error ($^\circ$) & 8.9 & 8.7 & -- & \textbf{1.7} & \textbf{0.6}\end{tabular}}}
  \end{subfigure}
  \caption[]{\todo{\textbf{Gaze at \pva targets before and after calibration} (continued; markers as in the legend on the previous page).}}
\vspace*{-6pt}
\end{figure*}

\begin{figure*}[t]
  \centering
  \includegraphics[width=\textwidth]{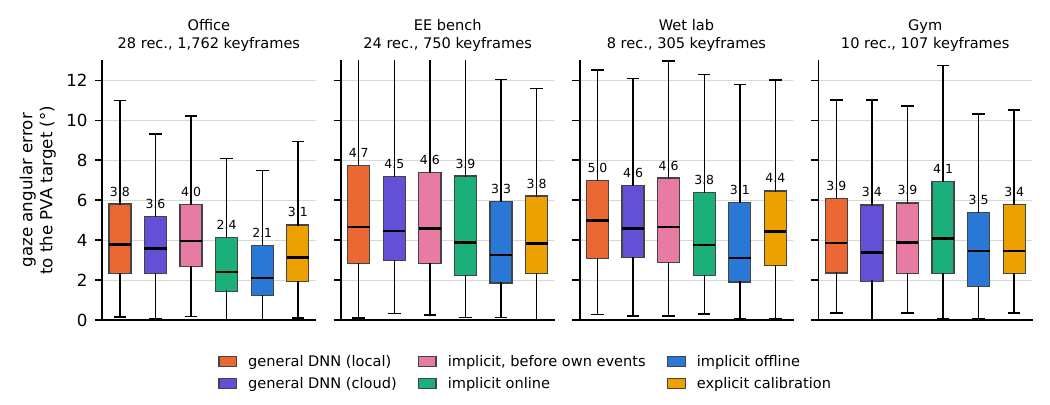}
  \caption{\todo{\textbf{Gaze error per scene for every method} on the same keyframes (excluding the moments Meta's explicit calibration was fitted on); boxes show the interquartile range, the line and label the median, and whiskers 1.5 times the interquartile range. Implicit offline is the most accurate in the office, EE bench, and wet lab, and within 0.1$^\circ$ of the best in the gym; online implicit calibration beats explicit calibration in the office and wet lab but not on the EE bench or in the gym.}}
  \label{fig:calib_scenes}
\end{figure*}

\begin{table}[t]
  \centering
  \small
  \setlength{\tabcolsep}{3pt}
  \begin{tabular}{@{}lrrrrr@{}}
    \toprule
    & Labeled & Non- & \pva, & \pva, ROI & Same \\
    Scene (rec.) & keyfr. & \pva & no ROI & (all) & keyfr. \\
    \midrule
    Office (28)   & 4,016 &   689 & 1,565 & 1,762 & 1,762 \\
    EE bench (29) & 1,966 &   582 &   247 & 1,137 &   750 \\
    Wet lab (8)   &   820 &   281 &   188 &   351 &   305 \\
    Gym (12)      &   536 &   193 &   141 &   202 &   107 \\
    \midrule
    Ours (77)     & 7,338 & 1,745 & 2,141 & \textbf{3,452} & \textbf{2,924} \\
    AEA (143)     & 2,486 & 1,670 &   783 &    33 &    -- \\
    \bottomrule
  \end{tabular}
  \caption{\todo{\textbf{Keyframes used for implicit calibration.} Every keyframe of \ours carries a Stage-2 label; calibration needs a \pva label with a target ROI. \emph{All}: the evaluation set of \cref{tab:calib_all} (all 77 recordings). \emph{Same keyframes}: the subset where every method, including explicit calibration, can be compared (\cref{tab:calib_fair}): it drops 323 keyframes recorded during Meta's own calibration routine, which that calibration was fitted on (EE bench 212, wet lab 46, gym 65), and 205 without an explicit estimate (EE bench 175, gym 30), leaving 70 recordings (EE bench 24, gym 10).}}
  \label{tab:calib_keyframes}
\end{table}

\begin{table*}[t]
  \centering
  \small
  \setlength{\tabcolsep}{5pt}
  \begin{tabular}{@{}lrrcc|ccc|c@{}}
    \toprule
    & & & \multicolumn{2}{c|}{General DNN} & \multicolumn{3}{c|}{Implicit (ours)} & Explicit \\
    Scene & Rec. & Keyframes & local & cloud & before own events & online & offline & calibration \\
    \midrule
    Office & 28 & 1,762 & 3.79 & 3.58 & 3.95 & 2.41 & \textbf{2.09} & 3.13 \\
    EE bench & 24 & 750 & 4.66 & 4.47 & 4.58 & 3.89 & \textbf{3.26} & 3.82 \\
    Wet lab & 8 & 305 & 4.98 & 4.58 & 4.65 & 3.76 & \textbf{3.09} & 4.44 \\
    Gym & 10 & 107 & 3.86 & \textbf{3.37} & 3.87 & 4.07 & 3.46 & 3.44 \\
    \midrule
    All & 70 & 2,924 & 4.05 & 3.87 & 4.13 & 2.83 & \textbf{2.50} & 3.41 \\
    $<2^\circ$ / $<5^\circ$ (\%), All & & & 17 / 62 & 16 / 67 & 14 / 62 & 32 / 73 & 40 / 78 & 23 / 73 \\
    \midrule
    During explicit calibration routine$^\dagger$ & 42 & 323 & 3.42 & 3.30 & 3.14 & 2.81 & 2.76 & \textbf{1.92} \\
    \bottomrule
  \end{tabular}
  \caption{\todo{\textbf{All methods on the same keyframes}: median angular gaze error ($^\circ$) on the 70 recordings where Meta's explicit calibration exists, excluding the moments recorded during its calibration routine (bold: lowest per row). \emph{General DNN}: Meta's standard gaze model, run locally on the eye images or by Meta's cloud service. $^\dagger$Keyframes recorded during the explicit calibration routine, which explicit calibration is fitted to; excluded from all comparisons with it.}}
  \label{tab:calib_fair}
\end{table*}

\begin{figure*}[t]
  \centering
  \includegraphics[width=0.85\textwidth]{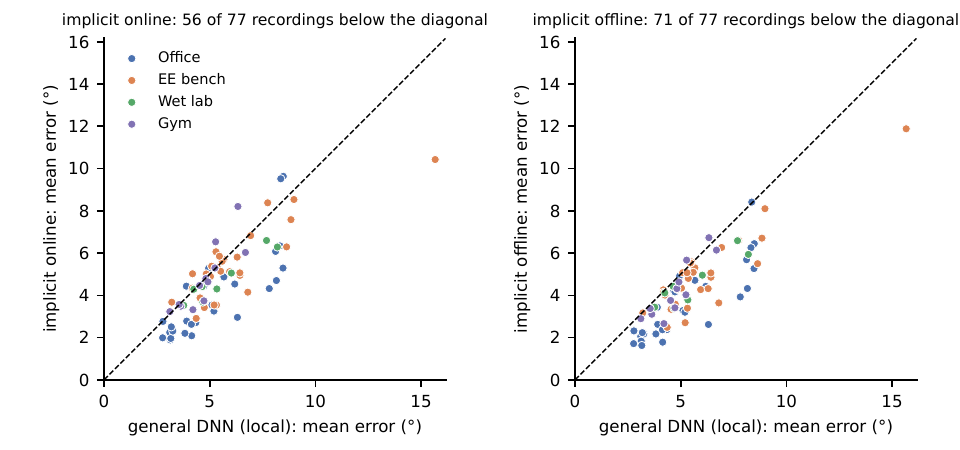}
  \caption{\todo{\textbf{Mean error per recording} of the general DNN against implicit online (left) and offline (right) calibration, one point per recording, colored by scene; points below the diagonal improve.}}
  \label{fig:calib_recordings}
\end{figure*}

\begin{table*}[t]
  \centering
  \small
  \setlength{\tabcolsep}{3.5pt}
  \begin{tabular}{@{}llrrccc@{}}
    \toprule
    Comparison & Keyframes & Median $\Delta$ & Keyframes & Recordings & Recording-mean $\Delta$ & Wilcoxon \\
     & & ($^\circ$) & improved & improved & [95\% CI] ($^\circ$) & $p$ \\
    \midrule
    Implicit online $-$ general DNN & all, 77 rec. & $-0.94$ & 67\% & 56/77 & $-0.78$ [$-1.06$, $-0.52$] & $2.0{\times}10^{-115}$ \\
    Implicit offline $-$ general DNN & all, 77 rec. & $-1.25$ & 73\% & 71/77 & $-1.21$ [$-1.44$, $-0.98$] & $6.9{\times}10^{-198}$ \\
    Before own events $-$ general DNN & all, 77 rec. & $-0.13$ & 54\% & 44/77 & $-0.14$ [$-0.26$, $-0.01$] & $9.1{\times}10^{-5}$ \\
    \midrule
    Explicit calibration $-$ general DNN & same, 70 rec. & $-0.48$ & 62\% & 50/70 & $-0.92$ [$-1.36$, $-0.56$] & $7.4{\times}10^{-54}$ \\
    Implicit online $-$ explicit calibration & same, 70 rec. & $-0.50$ & 59\% & 46/70 & $+0.01$ [$-0.33$, $+0.36$] & $3.9{\times}10^{-22}$ \\
    Implicit offline $-$ explicit calibration & same, 70 rec. & $-0.80$ & 66\% & 55/70 & $-0.46$ [$-0.74$, $-0.15$] & $3.7{\times}10^{-75}$ \\
    General DNN, cloud $-$ local & same, 70 rec. & $-0.12$ & 53\% & 38/70 & $-0.48$ [$-0.86$, $-0.14$] & $3.0{\times}10^{-7}$ \\
    \bottomrule
  \end{tabular}
  \caption{\todo{\textbf{Paired comparisons.} $\Delta$ is the error of the first method minus that of the second, so negative values favor the first. \emph{All}: every keyframe of our 77 recordings; \emph{same}: the 2,924 keyframes of \cref{tab:calib_fair}. Recording-mean $\Delta$ averages $\Delta$ within each recording and then across recordings, with a 95\% bootstrap interval over recordings; the Wilcoxon signed-rank test is over keyframes.}}
  \label{tab:calib_paired}
\end{table*}

\begin{table*}[t]
  \centering
  \small
  \setlength{\tabcolsep}{6pt}
  \begin{tabular}{@{}lrrcccc@{}}
    \toprule
    & & & General DNN & \multicolumn{3}{c}{Implicit (ours)} \\
    \cmidrule(l){5-7}
    Scene & Rec. & Keyfr. & (local) & before own & online & offline \\
    \midrule
    Office & 28 & 1,762 & 3.79 (5.16) & 3.95 (5.18) & 2.41 (3.90) & \textbf{2.09} (3.57) \\
    EE bench & 29 & 1,137 & 4.30 (6.10) & 4.18 (5.94) & 3.71 (5.42) & \textbf{3.24} (5.00) \\
    Wet lab & 8 & 351 & 4.58 (5.47) & 4.34 (5.29) & 3.44 (4.68) & \textbf{3.22} (4.48) \\
    Gym & 12 & 202 & 3.52 (4.81) & 3.77 (4.68) & 3.76 (4.80) & \textbf{3.11} (4.23) \\
    \midrule
    All & 77 & 3,452 & 3.99 (5.48) & 4.03 (5.41) & 2.92 (4.53) & \textbf{2.60} (4.17) \\
    \midrule
    $<2^\circ$ / $<5^\circ$ (\%) & & & 17 / 63 & 15 / 64 & 31 / 73 & 38 / 77 \\
    \bottomrule
  \end{tabular}
  \caption{\todo{\textbf{Implicit calibration on all keyframes} of our 77 recordings: median (mean) angular gaze error ($^\circ$) to the labeled \pva target. \emph{Before own events}: the population model alone; \emph{online}: corrected using only the wearer's earlier \pva events in the recording; \emph{offline}: fitted on all other keyframes of the recording (leave-one-out). Last row: share of keyframes within 2$^\circ$ and 5$^\circ$.}}
  \label{tab:calib_all}
\end{table*}

\begin{figure*}[t]
  \centering
  \includegraphics[width=0.9\textwidth]{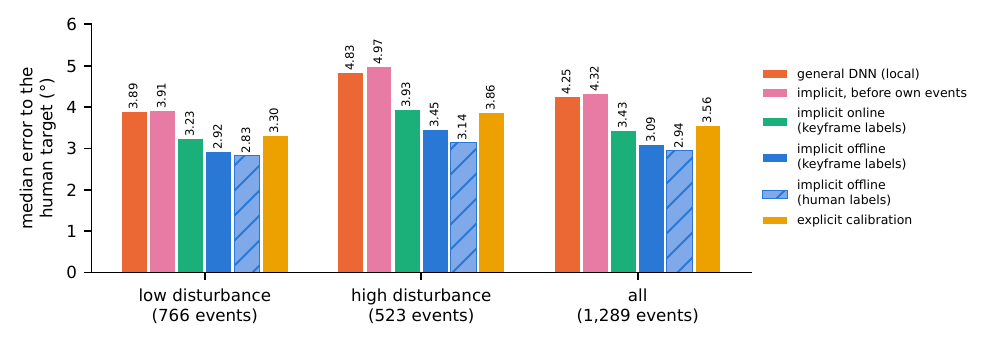}
  \caption{\todo{\textbf{Cross-label check.} Median error against independent human target clicks on the office recordings, for calibration learned only from the keyframe labels (online and offline) and, as a reference, calibration learned from the human clicks themselves (hatched).}}
  \label{fig:calib_crosslabel}
\end{figure*}

\begin{table*}[t]
  \centering
  \small
  \setlength{\tabcolsep}{4.5pt}
  \begin{tabular}{@{}l|ccc|ccc|ccc@{}}
    \toprule
    & \multicolumn{3}{c|}{Office} & \multicolumn{3}{c|}{EE bench} & \multicolumn{3}{c}{Wet lab} \\
    Target depth & \shortstack{General\\DNN} & Explicit & Offline & \shortstack{General\\DNN} & Explicit & Offline & \shortstack{General\\DNN} & Explicit & Offline \\
    \midrule
    explicit-calibration vergence (default) & 3.79 & 3.13 & 2.09 & 4.30 & 3.37 & 3.24 & 4.58 & 4.03 & 3.22 \\
    \midrule
    fixed 0.375\,m & 4.10 & 3.18 & 2.24 & 4.54 & 3.22 & 3.45 & 5.16 & 4.35 & 3.70 \\
    fixed 0.25\,m & 4.38 & 3.47 & 2.25 & 5.79 & 5.10 & 3.44 & 4.82 & 4.60 & 3.69 \\
    fixed 0.5\,m & 5.46 & 4.97 & 2.25 & 5.36 & 3.97 & 3.48 & 6.42 & 5.26 & 3.71 \\
    fixed 1.0\,m & 8.27 & 8.15 & 2.24 & 7.72 & 6.66 & 3.48 & 9.28 & 8.15 & 3.70 \\
    vergence of the uncalibrated model & 6.09 & 5.59 & 2.08 & 5.99 & 5.21 & 3.24 & 6.09 & 5.11 & 3.29 \\
    \midrule
    default depth, $\pm$250\,ms gaze window & 3.77 & 3.13 & 2.09 & 4.33 & 3.37 & 3.25 & 4.51 & 4.03 & 3.24 \\
    \bottomrule
  \end{tabular}
  \caption{\todo{\textbf{Sensitivity to the assumed target depth and the gaze window}: median angular error ($^\circ$). The target pixel is placed on its camera ray at the given depth; because the RGB camera sits about 5.6\,cm from the eyes, a wrong depth shifts the target by several degrees. Errors of the general DNN and of explicit calibration depend strongly on the depth, whereas implicit calibration learns and removes the constant part of the shift.}}
  \label{tab:calib_depth}
\end{table*}

\todo{This section gives the full description and results of the implicit-calibration application of \cref{sec:app_calib} of the main paper.

\para{\pva events as calibration targets}
Head-worn eye trackers are usually calibrated once, by asking the wearer to look at a sequence of known points, and their accuracy degrades when the glasses frame slips, for example during vigorous motion, or when the glasses are taken off and put back on.
Repeating the explicit routine interrupts the wearer.
During a \pva event, the wearer has to look directly at a small target (a keyhole, a pin, a marked line), which can therefore serve as a \todo{pseudo-calibration target}, and \taskloc gives its image coordinate $\tgtpt$.
Each validated event therefore supplies a pair of the measured gaze and the place the wearer must have been looking, which is exactly what a calibration needs, collected during ordinary activity and without any action by the wearer.
Because Stage~1 relies on gaze \emph{stability} and not on gaze \emph{accuracy}, the events can be found with the uncalibrated gaze of the glasses (\cref{sec:candidates} of the main paper).

\para{Data}
\todo{Implicit calibration needs a target to compare the gaze with, so it uses only keyframes labeled \pva whose label has a target ROI; \cref{tab:calib_keyframes} shows how the 9,824 keyframes of \ours reduce to the evaluated sets.
Of the 7,338 keyframes in our 77 recordings, 1,745 are labeled non-\pva (\eg idle looking, coarse grasps, or walking) and have no target by design.
Another 2,141 are labeled \pva but have no ROI: the labeling guidelines (\cref{supp:labeling}) leave the ROI empty when the target is hidden by the hand or out of view, and in practice also when no single small feature can be named.
Across all labeled recordings, the labels' own notes attribute about two thirds of such keyframes to a target that cannot be pinned to one point (\eg any dot of a calibration grid or any character of a text line) and about a fifth to a hidden or out-of-view target, and give no reason for the rest.
These are also the less certain \pva labels: 60\% of them mark the necessity criterion (C1) as uncertain, against 3\% of the keyframes with an ROI.
We exclude them rather than copy an ROI from another keyframe of the same event, because the head moves between keyframes.
The remaining 3,452 keyframes, office 1,762 in 28 recordings, EE bench 1,137 in 29, wet lab 351 in 8, and gym 202 in 12, form the evaluation set; every recording contributes.
The target is the ROI center on the full-resolution keyframe; these are the Stage-2 labels of \cref{sec:annotation} of the main paper, not a separate annotation.
AEA keyframes are evaluated separately with their own model, since AEA recordings come from other wearers and environments; only 33 of the 2,486 AEA keyframes, in 7 of the 143 recordings, have a target ROI, so AEA appears here only as an example (\cref{fig:calib_examples}).}

\para{From keyframes to calibration pairs}
The measured gaze of a keyframe is the mean yaw and pitch of the uncalibrated gaze within $\pm$100\,ms of the frame (four samples at 20\,Hz).
The target pixel is turned into a 3D viewing ray with the factory calibration of the RGB camera and placed at the distance where the wearer's eyes converge (vergence depth), taken from Meta's explicit calibration where it exists (3,248 keyframes; median 0.33--0.38\,m by scene) and otherwise set to the median over all wearers, 0.375\,m; the depth only fixes where the target lies along the ray and is not used by any calibration method (\cref{tab:calib_depth}).
The target direction is expressed in the same frame as the gaze, so a perfect gaze lands exactly on the target pixel.

\para{Calibration model}
The correction is the angular difference between the target direction and the uncalibrated gaze direction, measured horizontally ($x$) and vertically ($y$), and is modeled as in \cref{eq:calib} of the main paper:
\begin{align*}
  \Delta x &= A^{x}x + B^{x}y + C^{x} + N^{x}(x,y),\\
  \Delta y &= A^{y}x + B^{y}y + C^{y} + N^{y}(x,y).
\end{align*}
The population terms $N^{x}$ and $N^{y}$ are shared by all wearers and fitted on the other recordings: a global affine (linear plus offset) map plus 25 smooth bumps (Gaussian basis functions) on a $5{\times}5$ grid over the field of view, which capture errors that vary across the view.
The six user-specific coefficients $A$, $B$, $C$ form an affine correction for offset, scale, and coupling between the two axes; they are pulled toward zero (regularized), so a wearer with few pairs keeps the population model.
All terms are fitted with a robust (Huber) loss that down-weights pairs whose error exceeds $2.5^\circ$, so a few wrong pairs have limited influence, and the model settings (hyperparameters) are chosen among 48 settings by five-fold cross-validation on the training data only.

\para{Evaluation protocols}
\emph{Online} simulates use on the glasses: the population terms and settings come from the other recordings, each recording is replayed in time order, and every keyframe is scored with the model as it was before that keyframe's own pair was added; the user-specific coefficients are first estimated after four pairs and then updated after every three more (by recursive ridge regression, which gives the same result as refitting from scratch).
\emph{Offline} (leave-one-out) scores each keyframe with a model fitted on all other keyframes, including later ones of the same recording, with the settings chosen again without the scored keyframe; it measures how well the correction can be estimated rather than how it behaves in use.
\emph{Before own events} is the population model alone, before any pair of the wearer is used.
As a check that no method sees the answer, replacing a scored keyframe's own target with a wrong one leaves its prediction unchanged (largest change $10^{-16}$\,rad).

\para{Baselines and metric}
\emph{General DNN} is Meta's pre-trained general gaze-prediction DNN without calibration to the wearer, the default output of the glasses~\cite{projectariaeyetracking,projectariaeyetrackingdocs}, either run locally on the eye-camera images (open-source model) or returned by Meta's cloud processing service~\cite{projectariaeyegazeformat}; the two differ by a median of 1.6--2.0$^\circ$ per keyframe.
\emph{Explicit calibration} is Meta's personalized gaze after the wearer follows targets on a phone screen at the start of the session; it is missing in seven of our 77 recordings (five EE-bench and two gym recordings, in which Meta's service found no usable in-session calibration or could not process the recording).
During its own calibration routine, explicit calibration is fitted to those very moments (1.92$^\circ$ on 323 keyframes), so every comparison with it uses the 2,924 keyframes recorded outside the routine that have an explicit estimate (\cref{tab:calib_keyframes}).
The error is the angle between the gaze direction and the target direction.

\para{Results}
\Cref{tab:calib_all} reports all keyframes of the 77 recordings, \cref{tab:calib_fair} and \cref{fig:calib_scenes} compare all six methods on the same keyframes, and \cref{tab:calib_paired} compares methods keyframe by keyframe and recording by recording.
Over all keyframes, online implicit calibration lowers the median error from 3.99$^\circ$ to 2.92$^\circ$ (67\% of keyframes improve; mean change per recording $-0.78^\circ$, 95\% confidence interval [$-1.06$, $-0.52$]; 56 of 77 recordings improve), and offline calibration lowers it to 2.60$^\circ$ ($-1.21^\circ$ [$-1.44$, $-0.98$]; 71 of 77 recordings; \cref{fig:calib_recordings}).
The share of keyframes within 2$^\circ$, about one foveal diameter, rises from 17\% to 31\% online and 38\% offline.
On the same keyframes for every method, the median errors are 4.05$^\circ$ with the general DNN (3.87$^\circ$ from the cloud), 3.41$^\circ$ with explicit calibration, and 2.83$^\circ$ online and 2.50$^\circ$ offline; per recording, online implicit calibration is on par with explicit calibration ($+0.01^\circ$ [$-0.33$, $0.36$]) and offline is better ($-0.46^\circ$ [$-0.74$, $-0.15$]; 55 of 70 recordings), without asking the wearer to do anything.
The gain comes from the wearer's own events: the population model alone changes the median error by only $-0.13^\circ$, whereas the online model reaches $-0.64^\circ$ after the wearer's first 4 events, $-1.11^\circ$ after 13--19, and $-1.20$ to $-1.25^\circ$ after 22 or more.

\para{Differences between scenes}
Online calibration helps most in the office ($-1.23^\circ$ per recording; 24 of 28 recordings improve) and the wet lab ($-0.80^\circ$; 7 of 8), less on the EE bench ($-0.68^\circ$; 18 of 29), and not in the gym ($+0.02^\circ$ [$-0.38$, $0.50$]), where offline calibration still helps ($-0.52^\circ$; 10 of 12).
Gym recordings hold few keyframes (median 16), so the user-specific coefficients are rarely estimated before the recording ends, and many targets are seen during exercise.
Against explicit calibration, implicit calibration is better in the wet lab (online $-0.58^\circ$, offline $-0.97^\circ$; all 8 recordings) and the office (offline $-0.72^\circ$), on par on the EE bench offline ($+0.03^\circ$ [$-0.48$, $0.58$]), and slightly worse there online ($+0.57^\circ$ [$+0.03$, $+1.16$]).

\para{Label quality}
The targets are model-assisted labels, so we test them against independent human target clicks on the office recordings (1,289 events, one rater per recording, collected independently of the keyframe labels; \cref{fig:calib_crosslabel}).
Calibration learned only from the keyframe labels lowers the error against these human targets from 4.25$^\circ$ to 3.43$^\circ$ online and 3.09$^\circ$ offline, against 2.94$^\circ$ when calibrating on the human targets themselves and 3.56$^\circ$ for explicit calibration, so about 88\% of the gain transfers to independent labels; this holds in recordings with both low and high disturbance.
In 86 keyframes all gaze estimates agree within 3$^\circ$ but miss the labeled target by more than 10$^\circ$, usually because the ROI is on another object than the fixated one; they raise every method's error equally and are kept in all numbers above.

\para{Robustness to the target depth}
\Cref{tab:calib_depth} repeats the evaluation with other target depths.
With the general DNN and with explicit calibration, the error depends strongly on the depth (office: 3.79$^\circ$ at the default depth, 4.10$^\circ$ at a fixed 0.375\,m, 8.27$^\circ$ at 1\,m), whereas implicit calibration stays at 2.1--2.2$^\circ$, because a wrong depth mainly adds a constant offset that the correction learns; offline implicit calibration stays below no calibration at every depth and below explicit calibration everywhere except on the EE bench at a fixed 0.375\,m, and a $\pm$250\,ms gaze window gives the same picture.

\begin{figure}[t]
  \centering
  \includegraphics[width=\linewidth]{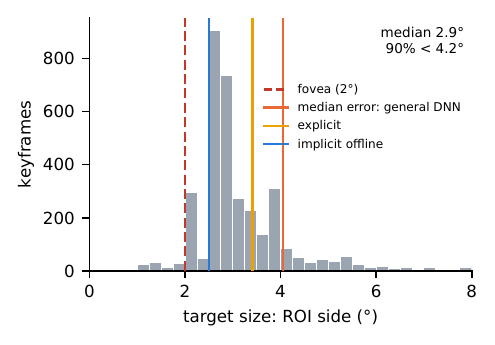}
  \caption{\todo{\textbf{Sizes of the \pva targets} (longer side of the labeled ROI, in degrees) for all 3,452 keyframes, against the fovea (dashed) and the median gaze errors of the general DNN, with explicit calibration, and with implicit offline calibration.}}
  \label{fig:calib_target_size}
\end{figure}

\para{Required target size}
A \pva target can stand in for a calibration point (a pseudo-calibration target) only if the point the wearer looks at is known more precisely than the gaze error being corrected.
The labeled targets are small: the longer side of the ROI has a median of 2.9$^\circ$, about one and a half foveal diameters, and 90\% are below 4.2$^\circ$ (\cref{fig:calib_target_size}), smaller than the median errors of the general DNN (4.05$^\circ$) and with explicit calibration (3.41$^\circ$).
Larger targets fix the looked-at point less precisely: the error of explicit calibration, which does not use the labels, rises from 2.3--3.1$^\circ$ for targets up to 3$^\circ$ to 3.6--4.3$^\circ$ for larger ones, and implicit offline calibration follows the same trend (2.0--2.5$^\circ$ against 2.8--3.6$^\circ$); within recordings the effect is weak but consistent (Spearman $\rho=0.10$, $p=10^{-7}$).
Fitting a per-wearer offset on targets up to a given size shows what this means for calibration: targets up to 3$^\circ$ already give the best result (2.21$^\circ$ on the small targets, against 3.61$^\circ$ with the general DNN), whereas restricting to 2.5$^\circ$ leaves too few pairs (median 3 per wearer; 3.22$^\circ$), and adding larger targets changes the error by less than 0.1$^\circ$, because the robust fit limits their influence.
In practice, a \pva target qualifies as a pseudo-calibration target when its ROI is at most about 3$^\circ$, roughly one and a half foveal diameters and below the gaze error to be removed, which holds for the small, well-defined targets that C2 asks for; collecting enough such pairs matters more than making them smaller still.
These sizes come from the labeled ROIs, which are drawn tightly around the functional point, and the offset analysis is a simplified version of the full model.

\para{Limitations}
The targets come from labels, not from the \todo{behavior detector} and VLM running online, so the numbers measure the calibration given correct \pva events; errors of \taskdet and \taskloc would add wrong pairs.
The target depth uses the explicit calibration's vergence estimate where it exists (\cref{tab:calib_depth} shows the effect of other choices).
How quickly \pva events arrive in everyday use, and hence how long an update takes in wall-clock time, is not measured.}

\begin{figure*}[t]
  \centering
  \includegraphics[width=0.49\textwidth]{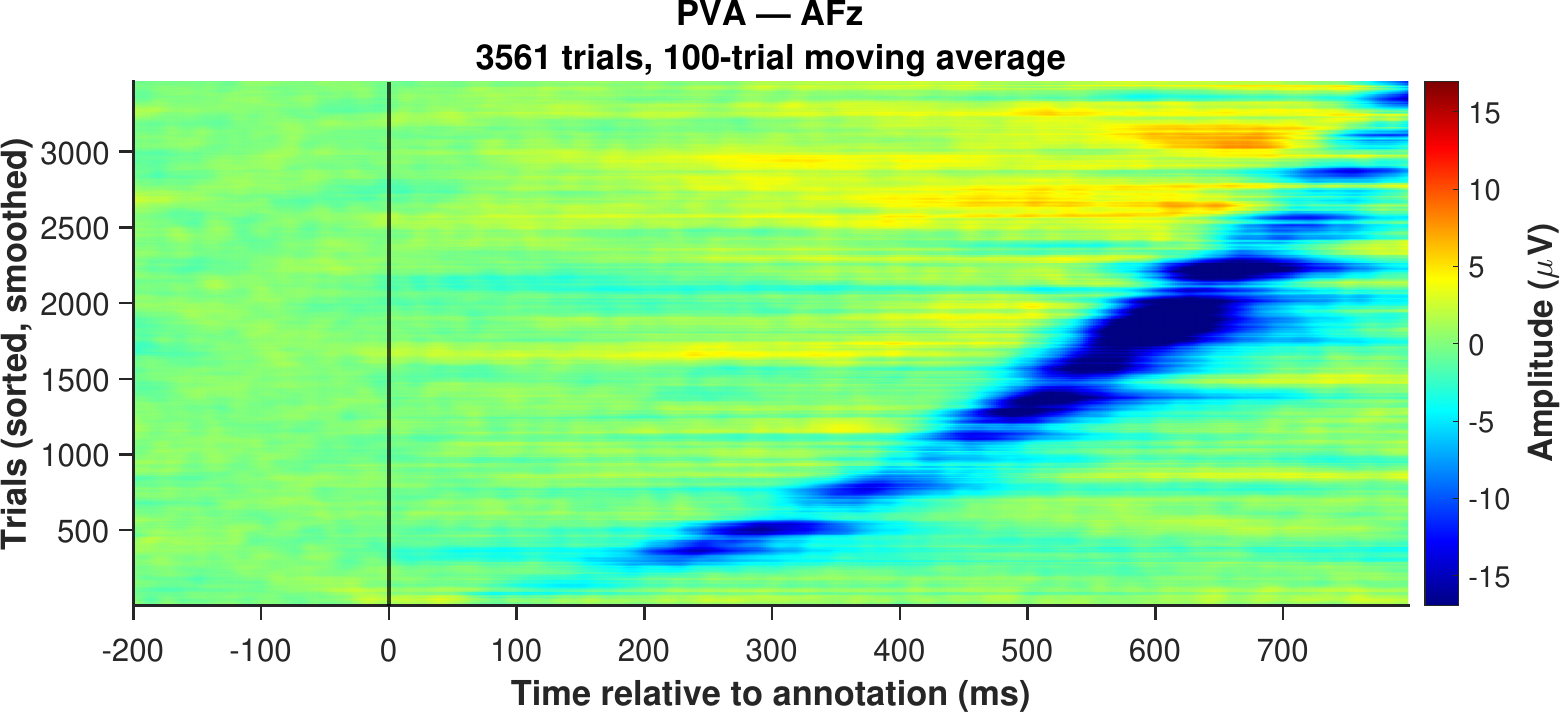}\hfill
  \includegraphics[width=0.49\textwidth]{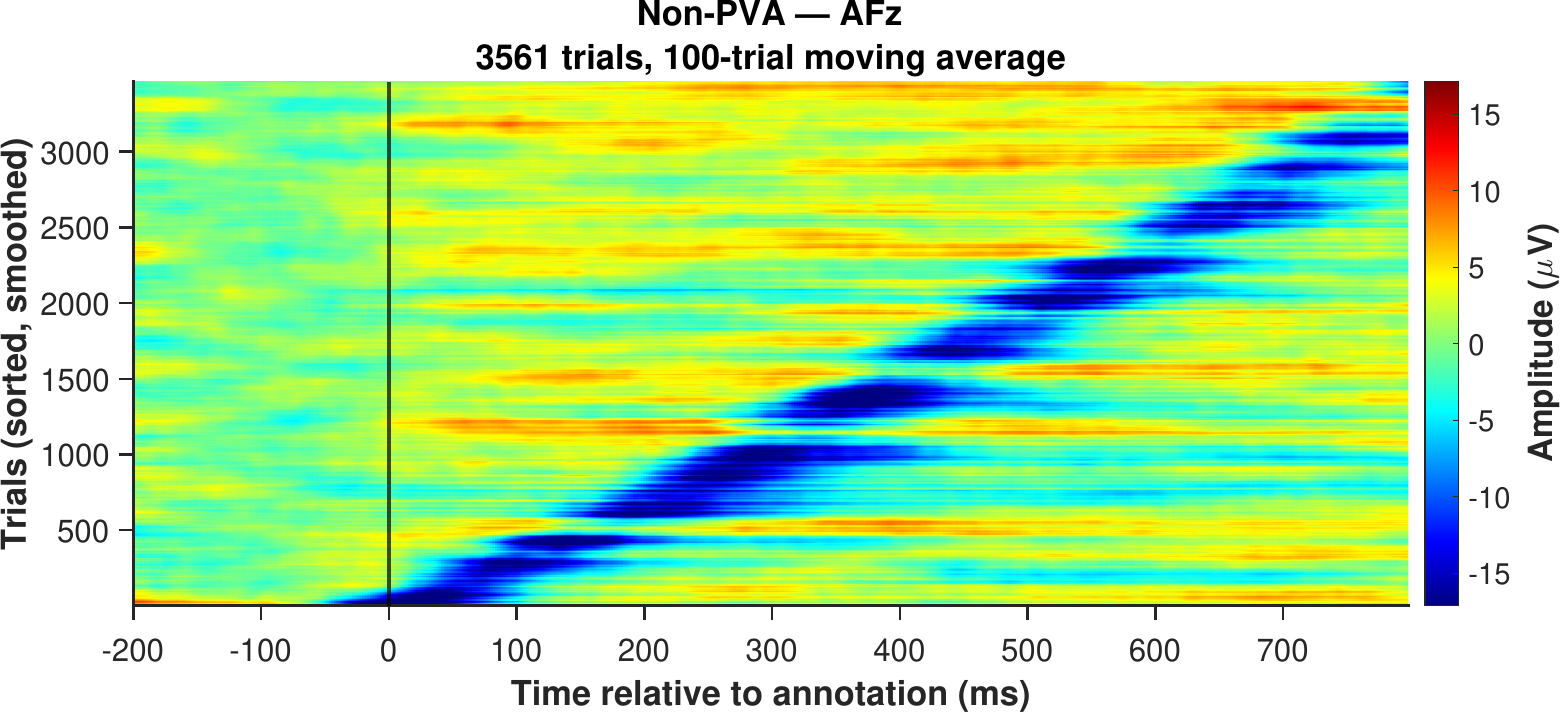}\\[2pt]
  \includegraphics[width=0.49\textwidth]{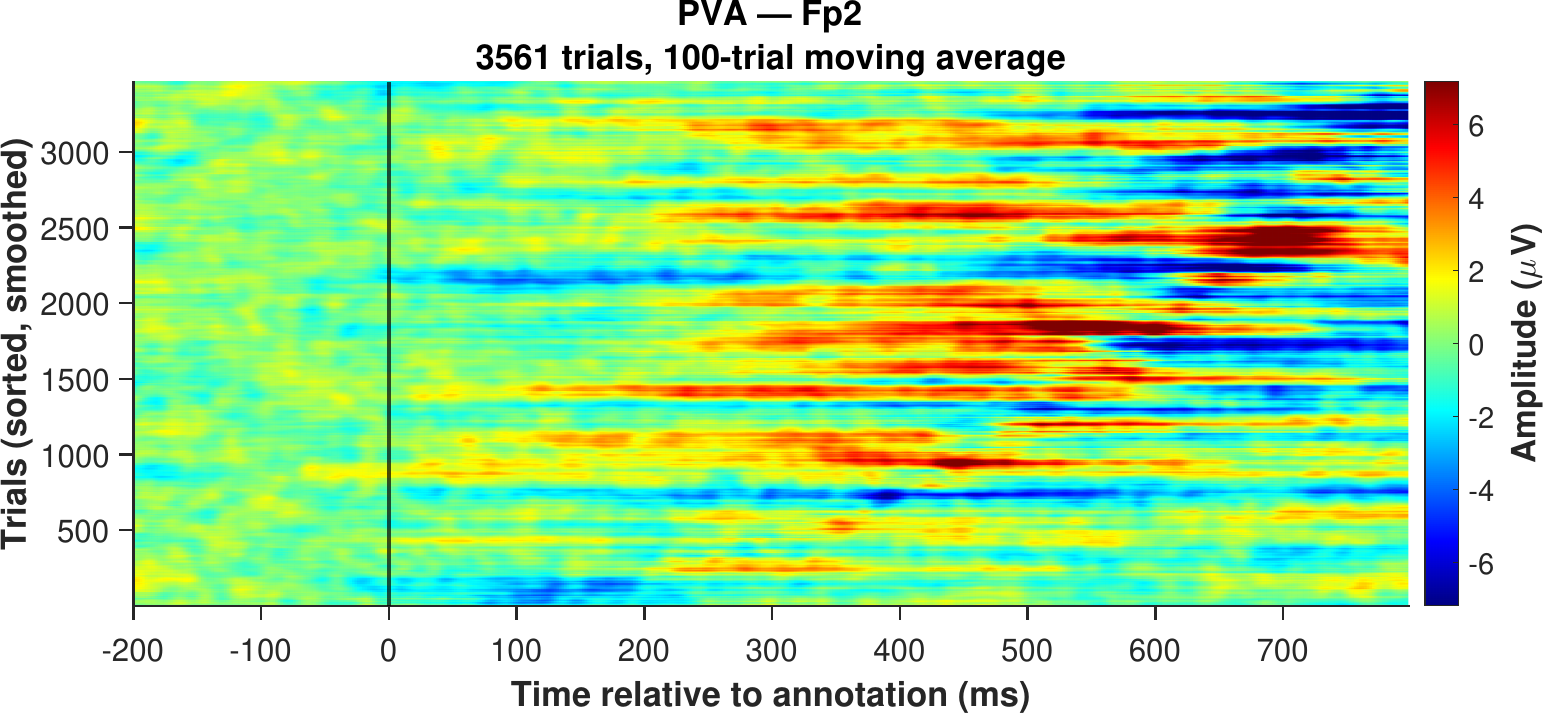}\hfill
  \includegraphics[width=0.49\textwidth]{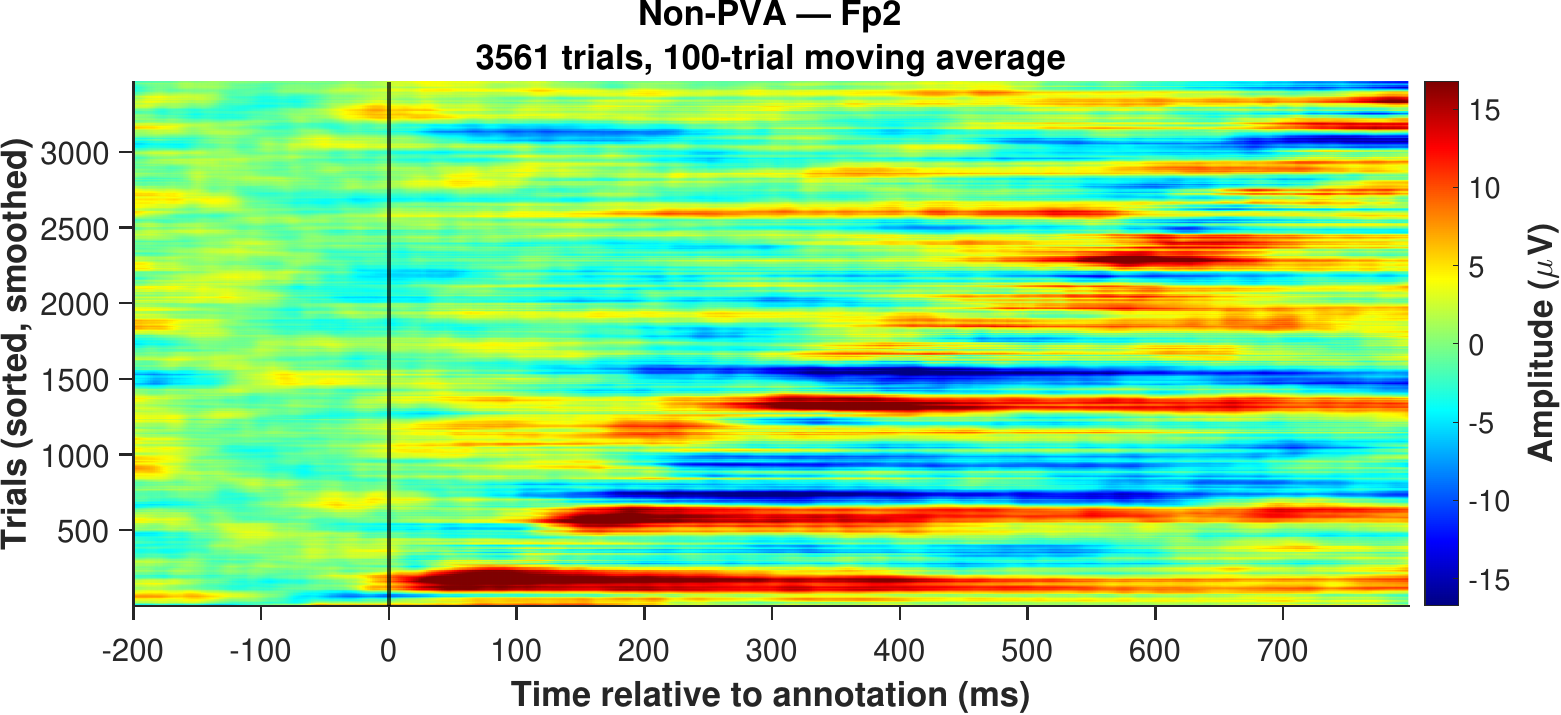}
  \caption{\new{\textbf{Trial-wise EEG amplitude} for \pva (left) and control (right) epochs at AFz (top) and Fp2 (bottom), aligned to the keyframe or the sampled control onset; epochs are sorted by the latency of their largest absolute amplitude and smoothed along the trial axis for display only.}}
  \label{fig:eeg_heatmaps}
\end{figure*}

\begin{figure*}[t]
  \centering
  \includegraphics[width=0.75\textwidth]{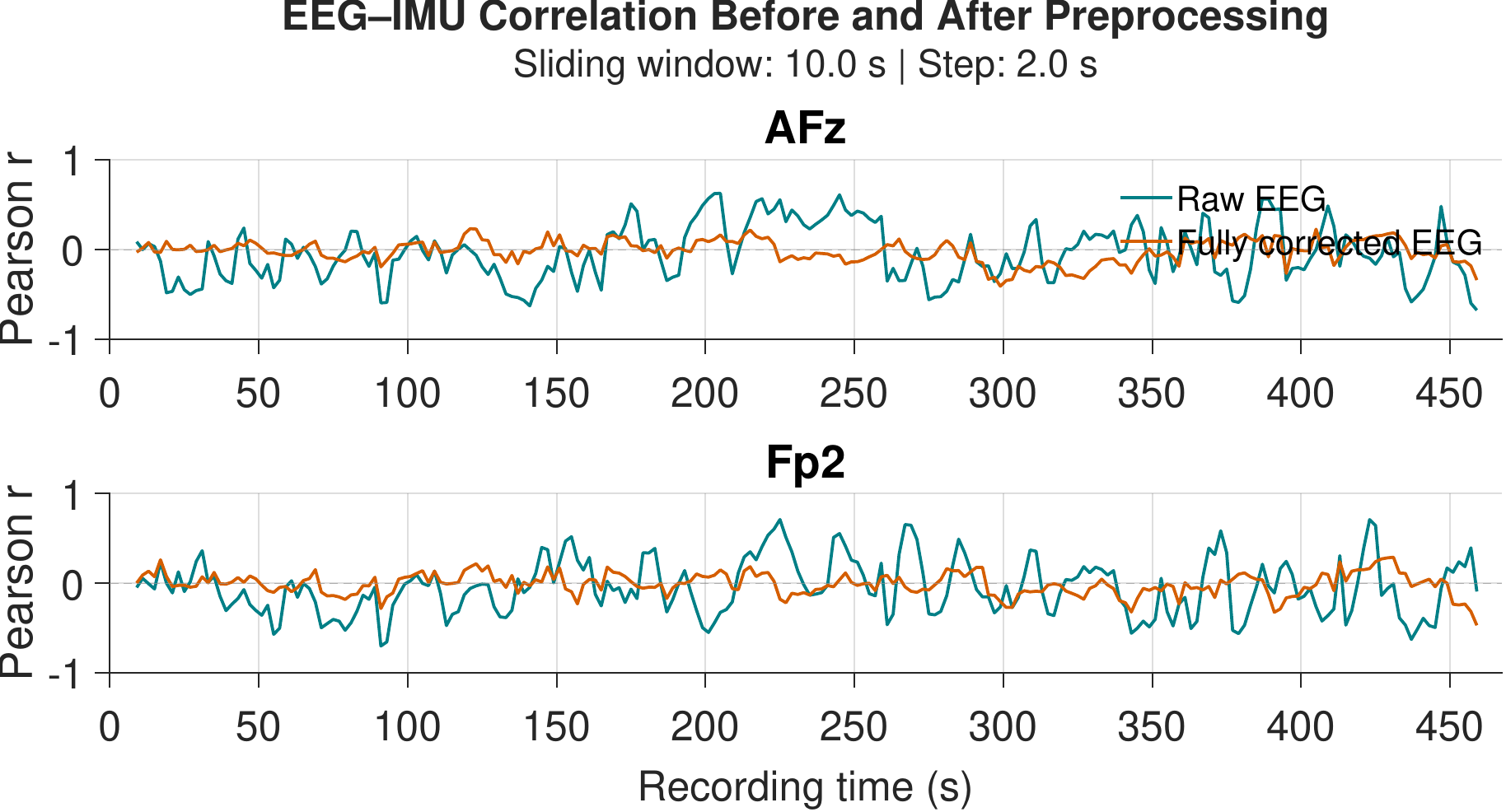}
  \caption{\new{\textbf{EEG--IMU correlation in one representative recording} \todo{(an EE bench session)} before (teal) and after (orange) correction at AFz and Fp2.}}
  \label{fig:eeg_imu}
\end{figure*}

\begin{figure*}[t]
  \centering
  \includegraphics[width=0.75\textwidth]{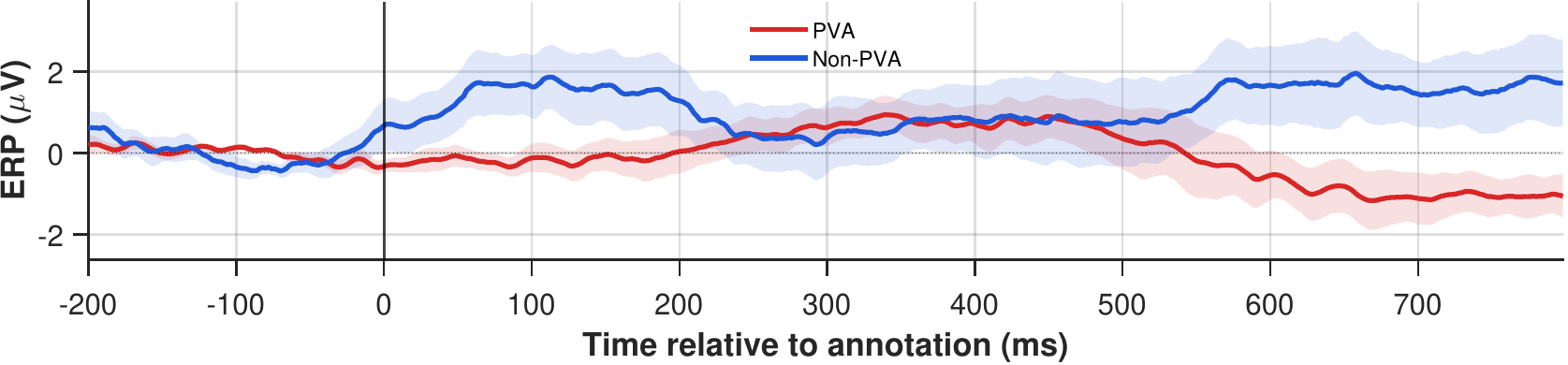}
  \caption{\new{\textbf{ERPs at Fp2}, \pva (red) \vs control (blue), mean $\pm$ SEM over \eegNsubj participants; no cluster survives correction (AFz: \cref{fig:eeg_erp} of the main paper).}}
  \label{fig:eeg_erp_fp2}
\end{figure*}

\subsection{EEG Preprocessing}
\label{supp:eeg_preproc}
\new{\Cref{fig:eeg_pipeline} of the main paper summarizes the pipeline; each EEG recording (AFz and Fp2, 500\,Hz, CGX Patch) is processed as follows.
\begin{enumerate}[leftmargin=*,itemsep=1pt,topsep=2pt]
  \item \textbf{Input and check.} The sampling timeline is reconstructed from packet counters, so missing samples and discontinuities are found, and the recording is split into continuous segments; no filter or epoch crosses a segment boundary.
  \item \textbf{Artifact detection.} Samples are added to an artifact mask if they are NaN or missing, belong to a flat run of at least 2\,s, lie near the amplifier rail, or follow a sudden jump of at least 500\,\textmu V.
  \item \textbf{First filtering.} A fourth-order zero-phase Butterworth band-pass (0.5--45\,Hz) and a 60\,Hz notch remove drift and power-line interference.
  \item \textbf{Quality control on the filtered EEG.} Sliding 2\,s windows (1\,s step) with peak-to-peak amplitude above 500\,\textmu V or a slope above $5{\times}10^4$\,\textmu V/s are added to the artifact mask.
  \item \textbf{Refiltering.} The band-pass and notch filters are re-applied to the raw EEG using the updated artifact mask.
  \item \textbf{IMU motion correction.} Dynamic acceleration from the headset's three-axis accelerometer (slow trends and gravity removed) and its time-lagged copies are regressed onto each channel with ridge regression ($\lambda{=}100$); the model is fitted on valid samples from the earlier part of each segment, kept apart from the samples it is evaluated on, and the predicted motion component is subtracted.
  \item \textbf{Alignment and output.} The cleaned EEG is aligned to the Aria time base by cross-correlating the headset accelerometer with the Aria IMU (offset and linear drift per recording) and saved with its artifact mask.
\end{enumerate}
\textbf{Epochs} span $-200$ to $+800$\,ms around each keyframe (\cref{supp:boundaries}), with baseline correction over $-200$ to $0$\,ms; an epoch is kept only if both channels are valid throughout, and fractional sample positions are linearly interpolated.
\textbf{Control epochs} are sampled from valid EEG of the same recordings, excluding the first 30\,s, at least 2\,s from any \pva event and 1\,s from each other, and pass the same epoching and quality control.
This yields \eegNtrials epochs per class from \eegNsubj participants.}

\todo{\para{Coverage and synchronization}
All 76 EEG runs of the 73 recordings with EEG synchronize to the glasses with good quality: the error left after aligning the EEG and glasses accelerometers has a median of 9.9\,ms (4.7--19.3\,ms) and the clock drift ranges from $-2{,}024$ to $-1{,}103$\,ppm.
\Cref{tab:eeg_coverage} reports, per script, how many keyframes have a full epoch inside the EEG and how many of these pass the amplitude check (maximum absolute amplitude within 100\,\textmu V, no dropped samples, not at the EEG edge) at each channel.
Over all scripts, 91\% of epochs pass at least one channel; acceptance is lowest in the wet lab and the gym, where more epochs exceed 100\,\textmu V.}
\todo{\Cref{tab:eeg_coverage} counts each channel separately over all recordings with EEG; \taskeeg is stricter and keeps an epoch only if both channels are valid throughout (Epochs above), and it uses the \eegNsubj participants of the EEG analysis, which gives \eegNtrials \pva epochs and as many control epochs.}

\begin{table}[t]
  \centering\footnotesize\setlength{\tabcolsep}{3.2pt}
  \begin{tabular}{@{}lrrrccc r@{}}
    \toprule
    Script & Rec. & Keyframes & Full epoch & AFz & Fp2 & Either & ${>}100$\,\textmu V \\
    \midrule
    GS1 & 10 & 1,414 & 1,393 & 86.1 & 90.1 & 94.5 & 17.4 \\
    GS2 &  8 & 1,132 & 1,132 & 88.0 & 86.0 & 93.4 & 19.2 \\
    GS3 &  6 &   913 &   899 & 87.0 & 89.8 & 94.3 & 17.1 \\
    GS4 &  4 &   557 &   556 & 83.8 & 81.3 & 90.1 & 25.0 \\
    MS1 & 12 &   793 &   792 & 83.3 & 84.2 & 91.8 & 24.0 \\
    MS2 & 13 &   854 &   843 & 87.4 & 86.6 & 92.9 & 18.4 \\
    MS3 &  3 &   223 &   217 & 78.8 & 90.3 & 93.1 & 23.5 \\
    WL1 &  6 &   632 &   589 & 73.2 & 73.7 & 80.1 & 32.8 \\
    GYM & 11 &   483 &   431 & 70.5 & 72.4 & 81.2 & 36.9 \\
    \midrule
    All & 73 & 7,001 & 6,852 & 83.9 & 85.0 & 91.3 & 21.9 \\
    \bottomrule
  \end{tabular}
  \caption{\todo{\textbf{EEG coverage and epoch acceptance} in the recordings with EEG. Full epoch: keyframes whose $-200$ to $+800$\,ms epoch lies inside the synchronized EEG. AFz, Fp2, Either: accepted epochs (\%) among those; ${>}100$\,\textmu V: epochs (\%) exceeding 100\,\textmu V at a channel.}}
  \label{tab:eeg_coverage}
\end{table}

\subsection{Effect of Motion Correction}
\label{supp:eeg_imu}
\new{We measure how strongly EEG follows head motion before and after IMU correction with window-wise Pearson correlations between EEG amplitude and the magnitude of dynamic acceleration (10\,s windows, 2\,s step; \cref{fig:eeg_imu}).
For each recording and channel, the mean $|r|$ is computed before and after correction over identical valid windows, and recordings are then averaged (\cref{tab:eeg_imu}).
Correction lowers the mean $|r|$ by \eegRedAFz\% at AFz and \eegRedFp\% at Fp2, and $|r|$ decreases in about four of five windows.
\todo{The residual coupling is small: the mean $|r|$ falls from about 0.23 to 0.08, so head motion goes from explaining about 5\% of the EEG variance in a window ($r^2$) to less than 1\%, and the spread across recordings shrinks by a factor of three to four, so the correction works consistently rather than on a few recordings.
This matters for \taskeeg, because \pva events occur while the head is still and control segments can include motion: without correction, a classifier could separate the two classes from motion artifacts alone, whereas after correction the remaining EEG carries almost no linear trace of head motion, so the \pva effects reflect brain activity rather than movement.}
These numbers measure the change in linear EEG--IMU coupling, not the amount of artifact removed.}
\begin{table}[t]
  \centering\small\setlength{\tabcolsep}{3pt}
  \begin{tabular}{lcccc}
    \toprule
    & Raw $|r|$ & Corrected $|r|$ & Red.\,(\%) & Impr.\,(\%) \\
    \midrule
    AFz & \eegRawAFz & \eegCorAFz & \eegRedAFz & \eegWinAFz \\
    Fp2 & \eegRawFp & \eegCorFp & \eegRedFp & \eegWinFp \\
    \bottomrule
  \end{tabular}
  \caption{\new{\textbf{EEG--IMU correlation before and after motion correction}, mean $\pm$ SD over recordings; Red.: reduction of mean $|r|$; Impr.: windows in which $|r|$ decreased.} \todo{Correction removes about two thirds of the linear coupling between EEG and head motion at both channels.}}
  \label{tab:eeg_imu}
\end{table}

\subsection{Event-Related Potentials}
\label{supp:eeg_erp}
\new{Condition ERPs are averaged within each participant and then with equal weight across the \eegNsubj participants (AFz: \cref{fig:eeg_erp} of the main paper; Fp2: \cref{fig:eeg_erp_fp2}; shading is the SEM across participants).
\Cref{fig:eeg_heatmaps} shows every accepted epoch: rows are epochs ordered by the latency of their largest absolute amplitude within 0--800\,ms and smoothed with a running mean along the trial axis (100 trials for \eegNtrials epochs, scaled with the number of epochs); this smoothing is used only for display.
\pva epochs at AFz show a negative deflection whose latency spreads over 300--700\,ms, whereas control epochs show peaks spread evenly over the epoch.}

\para{Cluster-based permutation test}
\new{\pva and control ERPs are compared with a two-sided, participant-level cluster permutation test on the paired differences (\pva minus control) over 0--800\,ms.
Samples with $|t| > 2.306$ (uncorrected $p<0.05$, 8 degrees of freedom) form clusters, positive and negative separately, and cluster mass is the sum of $|t|$.
The null distribution is exact, from all $2^{\eegNsubj}=\eegNperm$ sign flips of the participants, and uses the maximum cluster mass over both channels and all time points, which controls the family-wise error rate.
At AFz a negative cluster spans \eegClusterAFz\ ($p_\mathrm{FWER}=\eegClusterP$); at Fp2 the conditions differ in the early post-onset interval, but no cluster survives correction.}

\begin{figure}[t]
  \centering
  \includegraphics[width=0.8\linewidth]{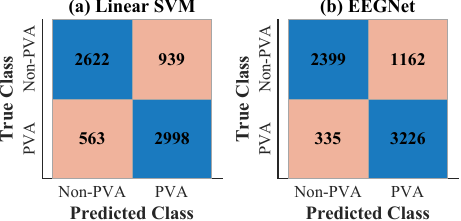}
  \caption{\new{\textbf{Confusion matrices} of (a) the linear SVM and (b) EEGNet, pooled over the \eegNsubj held-out participants (rows: true class; columns: predicted class).}}
  \label{fig:eeg_confusion}
\end{figure}

\subsection{Classification}
\label{supp:eeg_cls}
\begin{table}[t]
  \centering\footnotesize\setlength{\tabcolsep}{6pt}
  \begin{tabular}{lcc}
    \toprule
    Metric (\%) & Linear SVM & EEGNet~\cite{lawhern2018eegnet} \\
    \midrule
    Accuracy        & $77.91 \pm 4.93$  & \todo{$\mathbf{78.54 \pm 3.04}$} \\
    Macro-F1        & $77.55 \pm 5.24$  & \todo{$\mathbf{78.23 \pm 3.17}$} \\
    Non-\pva F1     & $\mathbf{77.29 \pm 5.53}$  & \todo{$76.26 \pm 4.00$} \\
    Non-\pva recall & $\mathbf{76.04 \pm 11.81}$ & \todo{$69.48 \pm 8.14$} \\
    \pva F1         & $77.80 \pm 6.78$  & \todo{$\mathbf{80.19 \pm 3.42}$} \\
    \pva recall     & $79.79 \pm 14.76$ & \todo{$\mathbf{87.60 \pm 8.89}$} \\
    \bottomrule
  \end{tabular}
  \caption{\todo{\textbf{\taskeeg results}: leave-one-subject-out cross-validation over \eegNsubj participants, mean $\pm$ standard deviation over folds (\%); bold: better classifier.}}
  \label{tab:eeg_cls}
\end{table}

\new{The linear SVM uses multi-scale temporal, Hjorth, and cross-channel features of both channels with class-balanced training; EEGNet~\cite{lawhern2018eegnet} learns spatiotemporal filters from the epochs with temporal, depthwise, and separable convolutions.
Both are evaluated with nine-fold leave-one-subject-out cross-validation, and all normalization parameters are estimated from the training participants only.
\Cref{tab:eeg_cls} gives the full results and \cref{fig:eeg_confusion} the confusion matrices pooled over folds: \todo{EEGNet is more accurate overall and finds more \pva epochs, whereas the SVM is more balanced across classes and finds more non-\pva epochs.}}

}{}

\end{document}